\documentclass[11pt,a4paper]{article}

\usepackage[margin=22mm]{geometry}
\usepackage{amsmath,amssymb,amsthm,mathtools,bm}
\usepackage{graphicx,booktabs,array,longtable,enumitem,microtype}
\usepackage{color}
\newcolumntype{L}[1]{>{\raggedright\arraybackslash}p{#1}}
\usepackage[unicode,hidelinks]{hyperref}
\usepackage{bookmark}
\hypersetup{pdflang={en},pdftitle={The Expressive Power of Continuous Chain-of-Thought Reasoning}}
\setlist{nosep,topsep=0.4em}
\allowdisplaybreaks[2]
\numberwithin{equation}{section}
\newcommand{\R}{\mathbb R}\newcommand{\Q}{\mathbb Q}

\newcommand{\clip}{\operatorname{clip}}
\newcommand{\TM}{\mathbf{M}}

\newcommand{\prooftext}
{\par\noindent\textbf{Proof.}\enspace}
\newcounter{statementanchor}
\makeatletter
\newcommand{\Statement}[4]{%
  \par\addvspace{.6\baselineskip}%
  \refstepcounter{statementanchor}%
  \begingroup\def\@currentlabel{#2}\label{#4}%
  \noindent\textbf{#1~#2 (#3).\enspace}\endgroup\ignorespaces}
\makeatother

\title{Turing Equivalence and Characterizing \(\mathsf P\) with Chain of Continuous Thought Softmax Transformers }

\author{%
  Peng Yin \qquad Xiao-Shan Gao\thanks{Corresponding author. Email: xgao@mmrc.iss.ac.cn}\\[0.4em]
  {\small SKLMS, Academy of Mathematics and Systems Science, Chinese Academy of Sciences}\\
  {\small University of Chinese Academy of Sciences}%
}
\date{}
\begin{document}
\maketitle
\begin{abstract}
\noindent
Language models typically produce a chain of thought by generating one token 
at a time. Chain of Continuous Thought (Coconut) is a latent reasoning architecture that carries out intermediate reasoning steps in a continuous hidden space. It feeds the entire final-layer hidden vector at each step directly into the next step, allowing the model to store and update intermediate results in continuous vectors before generating an answer. On logical reasoning tasks that require searching for a proof, Coconut achieved higher accuracy than the explicit chain of thought. 
Theoretical work has also studied how continuous feedback can solve problems such as graph reachability. 
In this paper, we investigate the reasoning expressive power of Coconut: Can an ordinary  causal softmax decoder only transformer (abbr. transformer) with continuous feedback simulate any Turing machine? Which languages can such transformers recognize with polynomially many feedback steps? 
We study transformers of fixed width and depth, with fixed rational parameters, to handle binary inputs of arbitrary length.The precision of the hidden vectors grows polynomially with input length and sequence position. Two configurations are evaluated: one uses geometric common-mode positional encoding, and the other omits positional encoding.
In both settings, for every deterministic Turing machine,
we construct a fixed transformer that simulates it
on every binary input. Given a fixed acceptance gap, the class of languages recognized in either setting is exactly \(\mathsf P\) with a polynomial feedback deadline and exactly \(\mathsf{RE}\) with no deadline.

\end{abstract}

\tableofcontents

\clearpage
\section{Introduction}
\label{sec:1}
A fundamental question in studying the expressive power of large language models is whether transformers can simulate a Turing machine.
Pérez et al. used hard attention to retrieve from the computation history the symbol most recently written to the current tape cell, allowing a Transformer to simulate a Turing machine step by step~\cite{ref13}.
By simulating a recurrent neural network, Bhattamishra et al.\ proved that an encoder--decoder with positional masking and hard attention remains Turing complete even without explicit positional encoding~\cite{ref06}.
Merrill and Sabharwal characterized $\mathsf P$ using discrete chain-of-thought (CoT) reasoning. Their Turing machine simulation uses strictly causal averaging hard attention~\cite{ref05}. The more commonly used softmax assigns positive weight to every visible position, so the exact tape-cell lookup in their proof requires a new construction. Jiang et al. showed that every recursively enumerable language can be recognized by a softmax Transformer with discrete CoT using the same fixed relative positional predicate [9]. Their model differs from a standard decoder only transformer (referred to as transformer throughout the remainder of this paper) in two respects. It scales attention scores by $\log N$, where $N$ is the current sequence length, and allows step functions in the feedforward layers. Without positional encoding, the class of counting programs used in their simulation cannot recognize binary palindromes, so their simulation does not directly establish Turing completeness in that setting.
Li, Mao, and Teng subsequently showed that a sliding-window Transformer without positional encoding can simulate an arbitrary Turing machine~\cite{ref15}. At each step, their model appends a token that determines whether the oldest token is evicted, a departure from standard autoregressive decoding.

Latent reasoning allows a language model to update its intermediate state directly in a continuous vector space without generating a token at each step. This may enable the model to reason more efficiently on some tasks than it can with an explicit chain of thought.
In the latent reasoning phase of Coconut, introduced by Hao et al., the entire final-layer hidden vector from one step serves directly as the input at the next position~\cite{ref04}. This feedback can retain several quantities across steps. Zhu et al.\ have used it to represent a set of reachable vertices simultaneously in graph search~\cite{ref14}. 

In this paper, we investigate whether Coconut-style continuous feedback~\cite{ref04} allows a transformer to simulate any Turing machine on inputs of arbitrary length while retaining the entire prefix and using causal softmax, ReLU feedforward layers, and LayerNorm. Two settings are studied: one uses geometric common-mode positional encoding, and the other omits positional encoding.
We prove that for every deterministic Turing machine, each of the two settings admits a fixed finite-precision transformer that simulates the machine on every binary input when the number of feedback steps is unrestricted. 
With a fixed acceptance gap and a polynomial feedback deadline, the class of fixed rational decoders in each setting recognizes exactly the languages in $\mathsf P$.

We use the feedback vector to store and update a Turing machine configuration. The input is a raw binary string delimited by the beginning-of-sequence marker BOS and the end-of-sequence marker EOS. The transformer uses causal softmax and ReLU feedforward layers and applies LayerNorm to the full residual vector after each sublayer. We fix its stabilizer $\varepsilon\in\mathbb Q_{>0}$. For each deterministic Turing machine $\TM$, we construct a transformer with rational parameters that simulates $\TM$ on every finite binary input. Its width, depth, parameters, and finite-arithmetic rule are fixed at construction time for all input lengths and all simulation times.
Two settings are considered.

\textbf{Geometric common-mode positional encoding.}
The construction fixes a rational base $B>1$ from the target machine's tape alphabet and uses the positional term $-(i-1)\log B$ in every coordinate at position $i$. We call this \emph{geometric common-mode positional encoding} (abbr. geometric PE). With this encoding, the transformer obtains the initial configuration of the target Turing machine at EOS, and each subsequent feedback step simulates exactly one machine transition (Theorem~\ref{result:thm:1}). With a fixed acceptance gap and no prescribed deadline, positive instances may be accepted at any finite step. Under this convention the languages recognized by fixed rational decoders with geometric PE form the class $\mathsf{RE}$ of recursively enumerable languages.
We now require the feedback deadline to be a fixed polynomial
in the input length n with nonnegative integer coefficients. Let $\mathcal C_{\mathrm{geom},\varepsilon}^{\mathrm{LN}}$ denote the class of binary languages recognized by fixed rational decoders with geometric PE under that convention. We prove that
\[
\mathcal C_{\mathrm{geom},\varepsilon}^{\mathrm{LN}}=\mathsf P.
\]

\textbf{No positional encoding.}
{Kazemnejad et al.\ found that, among the five settings they compared, decoder-only transformers without positional encoding achieved the best overall length generalization across ten tasks~\cite{ref07}. This result suggests that omitting explicit positional encoding may improve generalization to longer inputs on some tasks.}
When $\operatorname{PE}(i)=0$, the attention mechanism uses causal prefixes and boundary markers to obtain information about order.
The first difficulty arises when reading the input is that the strings $01$ and $10$ have identical symbol counts, yet the Turing machine sees different symbols at its initial head position.
{Jiang et al.\ showed that without relative positional encoding, CoT C-RASP, the counting model used in their discrete chain-of-thought construction, cannot recognize binary palindromes~\cite{ref09}. This result illustrates one difficulty in proving Turing completeness for softmax Transformers without positional encoding, since the counting model alone cannot simulate a Turing machine on arbitrary binary inputs.}
For any fixed network without positional encoding (NoPE), the fixed embeddings and LayerNorm over the full residual vector bound the absolute attention scores by a constant $C$ independent of input length. For the softmax formula~\eqref{eq:2.2}, in a prefix of length $J$ any one position has reference attention weight at most $e^{2C}/J$, making it difficult for a single attention head to select a designated position directly. Kazemnejad et al.\ observed that under uniform causal attention, reading the unique BOS marker gives the reciprocal $1/J$ of the prefix length and thus provides positional information~\cite{ref07}.
{As Huang et al.\ observes, the reciprocal signals of neighboring positions become arbitrarily close as the prefix grows, making it difficult to distinguish those positions directly from the BOS signal~\cite{huang2025length}.}
We use the weight assigned to BOS in causal prefixes of different lengths to obtain positional information. Through repeated weighted reads, the transformer recovers the original input in order within polynomially many feedback steps. Each subsequent feedback step again simulates exactly one machine transition (Theorem~\ref{result:thm:3}).
Under the same fixed acceptance gap and with no prescribed feedback deadline, the class of fixed rational NoPE decoders likewise recognizes exactly $\mathsf{RE}$. Under the polynomial deadline above, let $\mathcal C_{\mathrm{POST},\varepsilon}$ denote the class of binary languages recognized by fixed rational NoPE decoders. Then
\[
\mathcal C_{\mathrm{POST},\varepsilon}=\mathsf P.
\]
Theorems~\ref{result:thm:2} and~\ref{result:thm:nope-P} prove the two polynomial-deadline equalities. Corollary~\ref{result:cor:6} gives the corresponding no-deadline characterizations.

\textbf{Why do polynomially many feedback steps characterize $\mathsf P$?}
The constructions above realize every language in $\mathsf P$ in each positional setting within polynomially many feedback steps. The converse requires a polynomial-time simulation for every fixed rational decoder in either setting.

We read a numerical value from the transformer's hidden vector to determine acceptance. On a positive instance, this value must reach the upper threshold at least once by the deadline. On a negative instance, it must stay at or below the lower threshold throughout that period. The two thresholds differ by a fixed positive amount. Section~\ref{sec:6} shows how a deterministic Turing machine executes the actual finite updates, including the cache writes, and compares each stored acceptance coordinate with the upper threshold. For any fixed recognizer in either setting, a polynomial number of feedback steps costs polynomially many bit operations.

{In summary, we make two contributions.
\begin{itemize}
    \item 
For any deterministic Turing machine, we construct a fixed causal softmax transformer that uses rational parameters, finite arithmetic, and full hidden-state feedback to simulate the machine on all binary inputs.
With geometric common-mode   positional encoding, the decoder loads the initial configuration at EOS.    
Without positional encoding, it recovers the input in order and completes    initialization within polynomially many feedback steps. In both cases,  each subsequent feedback step simulates one discrete machine transition. The two stack coordinates are allowed numerical error. Our bound on that error guaranties correct symbol reads at every finite time.

\item A single coordinatewise rule evaluates the entire run, from the first prompt row onward. Each recognizer fixes a precision schedule as a function of the supplied input length and the current position. A Turing machine can reproduce these numerical updates. With a fixed acceptance gap, each of the two model classes recognizes exactly $\mathsf P$ under a polynomial feedback deadline and exactly $\mathsf{RE}$ when the deadline is removed.
\end{itemize}}

\section{Model and computational conventions}
\label{sec:2}
\subsection{A fixed transformer with full hidden-state feedback}
\label{sec:2.1}
Fix a transformer of width $d$ with $D_{\rm blk}$ blocks and fixed head counts and head widths. Its embeddings, affine projection parameters, and feedforward network (FFN) parameters are rational. A positive rational number $\varepsilon$ is specified before the construction. For $w=w_1\cdots w_n\in\{0,1\}^*$, let $N=n+2$ and take the base inputs to be
\[
z_1=\operatorname{emb}(\mathrm{BOS}),\qquad z_{j+1}=\operatorname{emb}(w_j),\qquad z_N=\operatorname{emb}(\mathrm{EOS}).
\]
At every raw or feedback position $i\ge1$, the reference first-block input is $h_i^{(0)}=z_i+\operatorname{PE}(i)$. The NoPE model sets $\operatorname{PE}(i)=0$. The geometric PE uses a fixed rational base $B>1$ and sets
\begin{equation}\operatorname{PE}(i)=-(i-1)\log B\,\mathbf1_d.\label{eq:2.1}\end{equation}
Every coordinate receives the same offset, hence the term \emph{common-mode}. The offset itself is linear in position. The term \emph{geometric} refers to the input-reading attention head, whose weights on successive visible positions decrease in a geometric progression with a ratio of $1/B$ (see~\eqref{eq:4.1}).

Consider an attention head in the transformer block $\ell$. At each position $j$, the head applies three fixed affine maps to the block input $h_j^{(\ell-1)}$ to obtain the query $q_j$, key $k_j$, and value $v_j$, all in $\mathbb R^{d_h}$.

To compute attention at position $i$, the head takes the inner product of the current query $q_i$ with the key $k_j$ at each visible position $j\le i$ and normalizes the resulting scaled scores to obtain weights $\alpha_{ij}$. The head outputs the weighted sum of the corresponding value vectors,
\begin{equation}
  \alpha_{ij}
  =\frac{\exp(q_i^\top k_j/\sqrt{d_h})}
         {\sum_{r\le i}\exp(q_i^\top k_r/\sqrt{d_h})},
  \qquad
  o_i=\sum_{j\le i}\alpha_{ij}v_j .
  \label{eq:2.2}
\end{equation}
Thus $k_j$ determines, together with the current query, how much weight position $j$ receives, and $v_j$ is the vector that the position contributes to the sum.

As positions are processed in order, each head in each layer stores the keys and values it has computed. These pairs, indexed by position, form its \emph{key--value cache} (KV cache). At position $i$, the head first appends $(k_i,v_i)$ to its cache and then uses $q_i$ to read the keys and values at positions $1$ through $i$. The current position therefore participates in attention, and each earlier key and value retains the value it had when written.

Combining all attention heads, a transformer block computes
\begin{equation}\begin{aligned}
\widehat h_i^{(\ell)}&=\operatorname{LN}_{\varepsilon}\bigl(h_i^{(\ell-1)}+W_O^{(\ell)}\operatorname{Concat}_a o_{i,a}^{(\ell)}\bigr),\\
h_i^{(\ell)}&=\operatorname{LN}_{\varepsilon}\bigl(\widehat h_i^{(\ell)}+W_2^{(\ell)}\rho(W_1^{(\ell)}\widehat h_i^{(\ell)}+b_1^{(\ell)})+b_2^{(\ell)}\bigr),\\
\operatorname{LN}_{\varepsilon}(x)&=\frac{x-\bar x\mathbf1_d}{\sqrt{d^{-1}\|x-\bar x\mathbf1_d\|_2^2+\varepsilon}},\qquad \bar x=d^{-1}\mathbf1_d^\top x.
\end{aligned}\label{eq:2.3}\end{equation}
Here $\rho$ is coordinatewise ReLU. In our constructions the head width is a perfect square $d_h=r^2$ for a positive integer $r$. Multiplying the query projection by $r$ then exactly cancels the division by $\sqrt{d_h}$ in~\eqref{eq:2.2} while keeping the projection parameters rational.

Write $y_i$ for the final-layer vector stored at position $i$ under the numerical rule in Section~\ref{sec:finite-arithmetic}. Equations~\eqref{eq:2.1}--\eqref{eq:2.3} specify the operations evaluated by the rule. After EOS the full finite output is fed back according to
\begin{equation}z_{N+t}=y_{N+t-1},\qquad t\ge1.\label{eq:2.4}\end{equation}
Positions $1,\ldots,N$ are the initial prompt positions, each starting from its designated token embedding. Each subsequent feedback position starts from the entire output at the preceding position. The subscript $\mathrm{raw}$ marks quantities associated with the original prompt tokens. For example, the four marker coordinates in the NoPE construction correspond to $\mathrm{BOS}$, $0$, $1$, and $\mathrm{EOS}$. When present, PE is added at the input to every prompt and feedback position.

\subsection{Turing machine simulation and language recognition}
\label{sec:2.2}
This section outlines the key ideas behind building a transformer that can simulate a Turing machine.

Given a deterministic Turing machine $\TM$ and a positive rational number $\varepsilon$ (the LayerNorm stabilizer), we construct a transformer for each of the two settings, one with geometric PE and one without positional encoding. Each transformer's width, depth, and parameters are fixed at construction time. The same transformer handles every finite binary input, and the number of steps needed for simulation does not have to be specified in advance.
The target machine has a single tape infinite in both directions. We represent the tape contents relative to the current head position. The top of the right stack gives the scanned symbol, and an empty right stack is read as a blank.

For the two machine constructions, set $t=0$ when the initial configuration of $\TM$ on $w$ is ready. From the next feedback step onward, each step simulates one \emph{target transition}, namely one application of the transition rule of $\TM$. After $t$ target transitions the stored feedback vector encodes the corresponding machine configuration. Subsequent steps preserve a halting configuration. A \emph{pass} is one forward computation through all transformer blocks. Section~\ref{sec:finite-arithmetic} specifies the finite arithmetic used by each recognizer.

In the NoPE construction, the transformer needs several feedback steps to build the initial configuration of $\TM$. A group of hidden coordinates records the current stage of loading. We call this marker the \emph{control state}. For example, during bit-by-bit input recovery, one control state specifies that the next branch is to be selected using the bit just read. In one pass, the transformer writes the next control state according to whether that bit is $0$ or $1$. The new control state is fed back with the hidden vector and determines which update rule is applied next. Loading uses only finitely many control states. The data update and the choice of the next state for each control state are fixed when the transformer is constructed and implemented by its parameters. We call these states and their update rules the \emph{source program}, and one elementary update under these rules a \emph{source-program transition}. The same states can be used repeatedly, so the number of steps needed for loading can grow with input length. In our construction, the transformer performs one such elementary update per pass (Appendix~\ref{sec:A.4}).

To determine acceptance, we designate the $j$th coordinate of the final-layer hidden vector as the \emph{acceptance coordinate} and choose rational thresholds $\ell_0<h_0$. The index $j$ and both thresholds are fixed across all inputs. Write $g=h_0-\ell_0$ for the acceptance gap.

For an input $w$ of length $n$, EOS lies at $N=n+2$. Counting from EOS, the acceptance coordinate after $s$ feedback steps is $(y_{N+s})_j$. Here $s=0$ corresponds to EOS itself, and $s$ includes any subsequent feedback steps used for loading.

For inputs in the language $L$, the acceptance coordinate must reach or exceed $h_0$ at some observation time. For inputs outside $L$, it must remain at or below $\ell_0$ at every observation time. We specify the observation times for the polynomial-deadline and unrestricted cases below.

\textbf{Polynomial deadline.}
Each recognizer specifies a fixed polynomial $H$
with nonnegative integer coefficients as its feedback deadline.
For an input of length $n$, we inspect the acceptance coordinate
at each $s=0,1,\ldots,H(n)$, starting at EOS.

The recognizer \emph{recognizes $L$ with deadline $H$} if, for every input $w$ of length $n=|w|$,
\begin{equation}
\begin{aligned}
w\in L
&\quad\Longrightarrow\quad
  \text{there exists }s\in\{0,\ldots,H(n)\}\text{ such that }(y_{N+s})_j\ge h_0,\\
w\notin L
&\quad\Longrightarrow\quad
  \text{for every }s\in\{0,\ldots,H(n)\}\text{ we have }(y_{N+s})_j\le\ell_0.
\end{aligned}
\label{eq:2.5}
\end{equation}
The input is accepted as soon as the acceptance coordinate reaches the upper threshold. If it has still not reached the upper threshold after the check at $s=H(n)$, the input is rejected. Observing the run through the deadline requires computing $J=N+H(n)$ positions in total, including the $N$ prompt positions.

\textbf{No deadline.}
The transformer may continue taking feedback steps indefinitely. For every $w\in L$, we require $(y_{N+s})_j\ge h_0$ for some finite integer $s\ge0$. For every $w\notin L$, we require $(y_{N+s})_j\le\ell_0$ for all integers $s\ge0$. Thus every input in $L$ is accepted in finitely many steps, while the transformer may run forever on an input outside $L$.

For fixed $\varepsilon\in\mathbb Q_{>0}$, let $\mathcal C_{\mathrm{geom},\varepsilon}^{\mathrm{LN}}$ and $\mathcal C_{\mathrm{POST},\varepsilon}$ denote the classes of binary languages recognized with a polynomial deadline and a fixed acceptance gap by fixed rational decoders of Section~\ref{sec:2.1} with geometric PE and NoPE, respectively. Each recognizer uses the coordinatewise evaluation rule
with base precision
\[
  q_i =
  \begin{cases}
    a(n+i+2)^2, & \text{for geometric PE},\\
    a(n+i+2)^9, & \text{for NoPE},
  \end{cases}
\]
where $a$ is a positive integer fixed by the recognizer. In the geometric setting each recognizer fixes its own rational base $B>1$ in~\eqref{eq:2.1}.
Under the no-deadline convention, we denote the corresponding language classes by
$\mathcal{C}^{\mathrm{LN},\infty}_{\mathrm{geom},\varepsilon}$
and $\mathcal{C}^{\infty}_{\mathrm{POST},\varepsilon}$,
respectively.

We consider binary inputs throughout. The symbols of any fixed finite alphabet can be represented by binary strings of equal length. This encoding increases the input length by only a constant factor and preserves both polynomial-time decidability and Turing recognizability.

\subsection{Finite arithmetic for feedback and recognition}
\label{sec:finite-arithmetic}

We use the deterministic numerical update of Appendix~J
with the precision schedules of Section~2.2,
both with and without a feedback deadline.
For either polynomial-deadline language class $\mathcal C$ defined in
Section~2.2, let $\mathcal C[h]$ denote the class of languages recognized
under the same conventions with a polynomial feedback deadline $H$
satisfying $H(n)=O(h(n))$ as $n\to\infty$.

We write $\mathrm{TIME}_1(t(n))$ for the class of languages decidable
by a deterministic single-tape Turing machine in $O(t(n))$ worst-case
time on inputs of length $n$.

The evaluator knows the length of the supplied prompt from the first row. The NoPE network itself obtains its input length from the EOS feature. No stopping time or target-machine instruction enters the precision schedule.

Each coordinate written to a binary grid with $s$ fractional bits is rounded by $\operatorname{Round}_s(x)=2^{-s}\lfloor 2^s x\rfloor$. Appendix~\ref{sec:J} specifies the storage and working precisions, including guard bits for the elementary functions. Old cache entries retain their original encodings. At every feedback step, the decoder receives the entire vector actually written on the preceding row. Acceptance is tested on the designated stored coordinate.

The real-valued formulas define a reference trajectory for the error analysis. In the finite run, to say that a vector encodes a configuration means that its control and the ordered symbols of its two stacks decode correctly. Section~\ref{sec:K.run} proves this property through every finite simulation time. Stack access, control selection, and the handoff to the target machine are implemented by the fixed decoder weights.

\section{Representing and updating Turing machine configurations}
\label{sec:3}

In this section, we show how to simulate one Turing machine transition with transformers.
Once the input has been loaded, the transformer simulates one Turing machine transition per feedback step. Each step takes as input a hidden vector that encodes the current control state and the tape contents relative to the read/write head.
Given the current state and the symbol under the head, the decoder applies the transition rule to determine which symbol to write, how to move the head, and which state to enter. The output is a hidden vector that encodes the updated configuration in the same way. Its acceptance bit indicates whether the machine is now in an accepting state. This vector serves
as the input to the next feedback step.

\paragraph{How the hidden vector represents a number.}
Consider the acceptance flag from the preceding section. It is $0$ while the machine has not yet accepted and $1$ when it enters an accepting state. We call these numbers the \emph{logical values} of the flag.
Take the hidden width to be $d=2p$, where $p\ge4$. The reference formulas collect the logical coordinates in a vector $s\in\mathbb R^p$ and represent it by
\[
  y=\kappa P(s),\qquad
  P(s)=\begin{pmatrix}s\\-s\end{pmatrix},\qquad \kappa>0 .
\]
Previous work has used this pairing of positive and negative copies to ensure that the input to LayerNorm has mean zero~\cite{ref01,ref11}.
The two reference coordinates corresponding to $s_r$ are $\kappa s_r$ and $-\kappa s_r$. We reserve a carrier coordinate $h$ with $s_h=1$. For a stored vector $y$ the decoded logical coordinate is $\widehat s_r=y_r/y_h$, using the two coordinates in the positive half. In the reference representation $y_h=\kappa$ and $\widehat s_r=s_r$. Appendix~\ref{sec:J} rounds coordinates individually. Inside the network, the feedforward layers can use the half-difference $(y_r-y_{p+r})/2$ to cancel a common offset. The state and tape symbols of the stored output are decoded from its positive-half ratios. Appendix~\ref{sec:K.run} proves that the carrier stays positive and that decoding gives the correct configuration after every transition.

\paragraph{A machine configuration and its two stacks.}
{We take the cell under the head as the origin of the two-sided tape. A head move shifts this origin by one cell.} If the current state is $q$, we set $\chi=e_q$, so that only the component corresponding to $q$ is one. A separate bit $a_{\rm acc}$ indicates whether the current state is accepting.

Following the two-stack encoding of Siegelmann and Sontag~\cite{ref12}, we split the tape at the head and store its contents in two stacks. Bhattamishra et al.\ also used this representation in their Transformer simulation of a Turing machine~\cite{ref06}. Starting at the top, the left stack contains the symbols to the left of the head, from nearest to farthest. The top of the right stack holds the current cell, followed by the cells to its right in order. For example, when the machine writes a symbol and moves right, it pushes the written symbol onto the left stack and pops the old current cell from the right stack. The new top of the right stack is the new current cell.

Each stack is encoded by a real number, denoted by $L_s$ or $R_s$. Number the $m_s$ tape symbols $1,\ldots,m_s$ and let $B_s=2m_s+2$. A stack with symbol numbers $d_1,\ldots,d_L$ from top to bottom has encoding
\[
  S=\sum_{j=1}^{L}d_jB_s^{-j},\qquad
  0\le S\le U_s:=\frac{m_s}{B_s-1}<\frac12.
\]
The empty stack has encoding $0$ and reads as a blank. An explicitly stored blank occupies a nonzero digit. For a nonempty stack, $B_sS=d_1+S_{\rm tail}$, where $S_{\rm tail}\in[0,U_s]$ is the encoding obtained by removing the top symbol. The intervals $[d_1,d_1+U_s]$ for distinct top symbols are disjoint, so ReLU functions can identify the top symbol exactly on valid encodings (Appendix~\ref{sec:A.1}). Pushing a symbol numbered $b$ and popping the top symbol give, respectively,
\[
  \operatorname{push}_b(S)=\frac{b+S}{B_s},
  \qquad
  \operatorname{pop}_{d_1}(S)=B_sS-d_1.
\]
When the top detector identifies an empty stack, its pop branch writes zero. Appendix~\ref{sec:A.robust-run} places the transition regions of the top detectors inside the gaps between digit intervals. To specify what it means for a stored vector to encode the whole stack, let $\widehat S=y_s/y_h$ be the positive-half ratio for the corresponding stack coordinate $s$ and let $S$ encode a stack of length $L$. If $B_s^L|\widehat S-S|$ is below a fixed margin $\gamma>0$, repeated top detection and removal recover all $L$ symbols and then the empty marker. After $k\le L$ correct removals the error is $B_s^k|\widehat S-S|\le\gamma$. This decoding test describes the information in a single stored vector. The simulated machine reads only the stack tops required for its next transition.

\paragraph{From one configuration to the next.}
The current control state and the two stack tops determine how the machine's transition rule updates the configuration. The network computes a candidate for each branch and selects one using the state and stack tops at the start of the step. The same branch supplies the new control state, both new stacks, and the acceptance flag. Once the machine halts, every subsequent step preserves its decoded halting configuration. Appendices~\ref{sec:A.2} and~\ref{sec:A.robust-run} give the stack operations and the rational ReLU circuit used in the target phase.

These updates act directly on coordinates stored at a common scale. For example, to push a symbol, the circuit uses the physical stack coordinate $u=\kappa S$ and the carrier coordinate $y_h=\kappa$. To push symbol number $b$, it computes
\[
  \frac{b y_h+u}{B_s}
    =\kappa\frac{b+S}{B_s}
    =\kappa\,\operatorname{push}_b(S).
\]
This gives the new stack encoding at the same scale. Constants in other updates are likewise represented as multiples of the carrier. For a register with a fixed range, we may also choose a rational unit $\eta_r>0$ at construction time and store the value $x_r$ as the logical coordinate $s_r=\eta_r x_r$. The unit $\eta_r$ is fixed throughout the run, while the physical value $\kappa s_r$ varies with the current scale.

\paragraph{How a fixed network performs an update.}
The operations within a transition have dependencies. For example, a stack top must be identified before the corresponding branch can be selected. We group the circuit operations in dependency order and implement each group in one transformer block. If $v$ contains the state, carrier, and temporary coordinates used by a group, its update has the form
\[
  H(v)=Av+D\rho(Cv),
\]
where $A,C,D$ are fixed rational matrices and $\rho$ is coordinatewise ReLU. Since constants are expressed as multiples of the carrier, $H(\lambda v)=\lambda H(v)$ for every $\lambda>0$.

Fix a positive rational $K$. Using the residual construction of Chiang et al.~\cite[Lemma~19]{ref11}, we choose the FFN to output $P(KH(v)-v)$ on paired input $P(v)$. Adding the residual gives
\[
  P(v)+P(KH(v)-v)=K P(H(v)).
\]
Successive blocks carry out the groups of operations in order. The last block writes the new state and clears the temporary coordinates simultaneously. The next feedback step reuses the same blocks to execute the next transition. Appendix~\ref{sec:A.4} gives the matrices.

\paragraph{How LayerNorm changes the common scale.}
For the reference computation, a logical acceptance bit of one gives a physical acceptance coordinate equal to the carrier $\kappa$. To obtain an input-independent gap in the stored readout, we need a uniform positive lower bound on the carrier and a bound on the coordinatewise rounding error.

First consider the reference normalization of a pure computation block, whose attention output is zero. The input $\kappa P(s)$ has mean zero. Before rounding, its first LayerNorm maps it to $\lambda P(s)$, where
\[
  \lambda^{-2}=\frac{\|s\|_2^2}{p}+\varepsilon\kappa^{-2}.
\]
By the preceding calculation, the FFN and residual yield $\lambda K P(H(s))$, which the second LayerNorm maps to $\kappa'P(H(s))$. The block output thus represents the desired $H(s)$. Writing $c=\kappa^{-2}$ and $c'=(\kappa')^{-2}$, we obtain
\begin{equation}
  c'=\frac{\|H(s)\|_2^2}{p}
     +\frac{\varepsilon}{K^2}
       \left(\frac{\|s\|_2^2}{p}+\varepsilon c\right).
  \label{eq:3.1}
\end{equation}

Equation~\eqref{eq:3.1} gives the reference common scale. A read block also includes its attention increment. Appendices~\ref{sec:B.3} and~\ref{sec:C.5} derive the scale bounds for the two reference constructions. Appendix~\ref{sec:K.run} uses the local accuracy of the coordinatewise evaluator and the stack operations on each selected branch to bound the errors for arbitrarily many target transitions.

\section{Turing completeness of transformers with geometric PE}
\label{sec:4}
With geometric common-mode positional encoding, the transformer loads the input at EOS and subsequently simulates one target transition per feedback step.

\Statement{Theorem}{1}{Finite-precision Turing completeness with geometric PE}{result:thm:1}
For every deterministic Turing machine $\TM$ and $\varepsilon\in\mathbb Q_{>0}$, there is a fixed transformer with rational trainable parameters and the geometric PE of~\eqref{eq:2.1}. It uses the coordinatewise evaluation rule of Appendix~\ref{sec:J} with the precision schedule of Section~2.2. On every binary input $w$, the transformer loads the initial configuration of $\TM$ on $w$ at EOS and simulates one transition per subsequent feedback step, with a fixed acceptance gap.
Thus, this class of transformers is Turing complete. Moreover,
\[
  \mathcal{C}^{\mathrm{LN},\infty}_{\mathrm{geom},\varepsilon}
  = \mathsf{RE}.
\]

\Statement{Theorem}{2}{Polynomial-time recognition with geometric PE}{result:thm:2}
Fix $\varepsilon\in\mathbb Q_{>0}$. 
Under the coordinatewise evaluation rule, the polynomial feedback deadline, and fixed acceptance gap of Section~\ref{sec:2}, the full class of fixed rational transformers with geometric PE can recognize exactly the languages in $\mathsf P$. 
More precisely,for every eventually positive polynomial time bound $t$,
\[
  \mathsf{TIME}_1(t(n))
  \subseteq \mathcal C^{\mathrm{LN}}_{\mathrm{geom},\varepsilon}[t(n)]
  \subseteq \mathrm{TIME}_1\!\left((n+t(n))^{24}\right).
\]
Thus
\[
  \mathcal C_{\mathrm{geom},\varepsilon}^{\mathrm{LN}}=\mathsf P .
\]
 \noindent\textit{Remark.}
Section~6 proves the reverse inclusions in Theorems~1 and~2
by showing how a deterministic Turing machine can simulate
any fixed rational decoder with geometric PE.


\subsection{Loading the initial configuration at EOS}
\label{sec:4.1}

Let $w=w_1\cdots w_n$ be the input, with EOS at $N=n+2$. In the two-stack representation of Section~\ref{sec:3}, the machine starts in state $q_0$ with an empty left stack. The right stack holds $w_1,\ldots,w_n$ in order from the top. Thus, the main task in loading the input is to obtain the right-stack encoding at EOS.
\[
  S_w=\sum_{j=1}^{n}(1+w_j)B_s^{-j},
  \qquad B_s=2m_s+2,
\]
where $m_s$ is the size of the tape alphabet and the input symbols $0,1$ have numbers $1,2$, respectively.

Geometric PE supplies precisely the weights in this sum in the reference computation. At position $\ell$, the encoding adds the same number $c_\ell=-(\ell-1)\log B_s$ to every coordinate. The base embedding has mean zero, so taking the mean gives $c_\ell$, while taking half the difference of the two coordinates in the appropriate pair recovers the symbol value. Equations~\eqref{eq:B.4}--\eqref{eq:B.6} in Appendix~\ref{sec:B.1} give fixed rational projections for both operations. By~\eqref{eq:B.9}, the read head assigns attention score $c_\ell$ to position $\ell$, giving the reference weights
\begin{equation}
  \alpha_{i\ell}
  =\frac{B_s^{-(\ell-1)}}{Z_i},
  \qquad
  Z_i=\sum_{r=0}^{i-1}B_s^{-r},
  \qquad 1\le \ell\le i .
  \label{eq:4.1}
\end{equation}

The read head uses the weights in~\eqref{eq:4.1} to sum the value vectors, defined in~\eqref{eq:B.8} of Appendix~\ref{sec:B.1}. Since the $j$th input bit is at position $j+1$ and BOS is at position $1$, the two readings at EOS are
\begin{equation}
  u_N
  = \sum_{j=1}^{n}\alpha_{N,j+1}\frac{1+w_j}{m_s}
  = \frac{S_w}{m_s Z_N},
  \qquad
  u_B
  = \alpha_{N,1}
  = \frac{1}{Z_N}.
  \label{eq:4.2}
\end{equation}
It follows that $m_su_N=u_BS_w$. If $u_B$ represents the logical carrier value $1$, then $m_su_N$ represents the required right stack $S_w$ at the same scale.

It remains to write these two numbers into the configuration. At EOS, the EOS marker enables the initialization branch of the feedforward layer, which writes $u_B$ and $m_su_N$ at a common scale to the carrier and right-stack coordinates, respectively, and sets the left stack to zero. Appendix~\ref{sec:B.2} gives the implementation. By~\eqref{eq:B.23}, the physical values of the carrier and right-stack coordinates after normalization are $\kappa$ and $\kappa S_w$, respectively, for some $\kappa>0$. The read block thus outputs the logical configuration
\begin{equation}
  (\chi,L_s,R_s)=(e_{q_0},0,S_w).
  \label{eq:4.3}
\end{equation}
For example, if $m_s=3$ and $w=110$, the right stack has encoding $2/8+2/8^2+1/8^3=145/512$. For the empty input the sum is empty and the right stack is zero.

Initialization is enabled only at EOS. At the end of this pass, the network switches the control phase from initialization to execution and preserves the configuration in~\eqref{eq:4.3}. A machine transition is enabled by the execution flag at the start of a pass, so the first transition occurs exactly at the first feedback position after EOS. Appendix~\ref{sec:B.2} gives the fixed matrices for these writes and the phase change.

\subsection{The common scale and subsequent simulation}
\label{sec:4.2}

At EOS the BOS anchor satisfies $u_B=1/Z_N\ge(B_s-1)/B_s$. Equations~\eqref{eq:B.26}--\eqref{eq:B.29} give a uniform positive lower bound on the reference carrier. The stored EOS vector approximates this reference to the accuracy required to distinguish all $n$ symbols. On later passes the attention head still reads the retained history. Its output is confined to the observation slots, which the execution branch clears before writing the new target configuration (Appendix~\ref{sec:B.standard-run}).

\textbf{Proof Sketch of Theorem~\ref{result:thm:1}.}
The reference EOS state in~\eqref{eq:4.3} contains a stack of length $n$. Appendix~\ref{sec:B.standard-run} applies the finite-window estimate of Appendix~\ref{sec:J.6} to all $N=n+2$ prompt rows. With $k_0=2$, a sufficiently large fixed $a$ bounds the EOS error by $cB_s^{-n}$ for a sufficiently small transformer-dependent constant $c>0$. Thus, the actual EOS vector determines all input symbols, the initial state, and its acceptance status. The same precision schedule covers every later position. Appendix~\ref{sec:K.run} proves that each stack operation preserves correct symbol decoding under the subsequent local errors. The transition selected from the old state writes its successor and the corresponding acceptance flag, giving the claimed simulation and fixed gap.
Taking $M$ to recognize an arbitrary $L \in \mathsf{RE}$ gives
$\mathsf{RE} \subseteq
\mathcal{C}^{\mathrm{LN},\infty}_{\mathrm{geom},\varepsilon}$.
The reverse inclusion follows from Theorem~5.

\hfill$\square$

\textbf{Proof Sketch of Theorem~\ref{result:thm:2}.}
Let $L\in\mathrm{TIME}_1(t(n))$ and let $\TM$ be a deterministic
single-tape decider for $L$ with absorbing halting states. Write
$d=\deg t$. Since $t(n)=\Theta((n+1)^d)$, choose an integer $A\ge1$
such that $p_{\TM}(n)=A(n+1)^d$ bounds the running time on every input.
Theorem~\ref{result:thm:1} loads the initial configuration at EOS
and simulates one target transition per feedback step. With the
fixed acceptance gap, this gives a recognizer for $L$ with
deadline $H(n)=p_{\TM}(n)=O(t(n))$.

Conversely, fix a recognizer for
$L\in\mathcal C^{\mathrm{LN}}_{\mathrm{geom},\varepsilon}[t(n)]$
with deadline $H(n)=O(t(n))$. Replay the prescribed numerical updates
and test the stored acceptance coordinate from EOS through position
$J=n+2+H(n)$, as in Theorem~\ref{result:thm:4}. The single-tape bound
in Appendix~\ref{sec:J.6} gives time
$O(J^{24})=O((n+t(n))^{24})$.
Taking the union over polynomial bounds gives
$\mathcal C^{\mathrm{LN}}_{\mathrm{geom},\varepsilon}=\mathsf P$.
\hfill$\square$

\textbf{Model size and computing complexity.}\enspace
For a Turing machine $\TM$ with $m_q$ states and $m_s$ tape symbols,
let $C=m_q(m_s+1)^2$. Appendix~\ref{sec:B.size} shows that The PE transformer we construct for $\TM$ can be chosen
with $O(C^2)$ parameters when all matrix entries are counted.
For fixed $\varepsilon$, each parameter has an exact rational
encoding of $O(\log(2+C))$ bits.

At every position $i$ on an input of length $n$, each newly stored key, value, or output coordinate uses $q_i+O_{\TM,\varepsilon}(\log(i+1)+1)$ fractional bits, where $q_i=a(n+i+2)^{2}$ with a sufficiently large fixed integer $a$ (Appendix~K). The integer part needs at most $O_{\TM,\varepsilon}(\log(i+1)+1)$ bits.Under a polynomial feedback deadline, a deterministic Turing
machine can simulate the entire run of the fixed transformer
in time polynomial in $n$ (Appendices~H.4 and~J.6).
\section{Turing completeness of transformers without position encoding}
\label{sec:5}
We construct a fixed decoder that recovers the input without positional encoding and simulates the target machine under the coordinatewise evaluation rule of Appendix~\ref{sec:J}.

At EOS the transformer records a position-dependent reading from which the program recovers the input length $n$. It then queries the input $n$ times, combines the readings into an encoding, decodes it bit by bit, and pushes the bits onto the target right stack. Table \ref{tab-coor} identifies the coordinates used in this process.

\paragraph{Coordinate layout.}
We use the paired representation $\kappa P(s)$ from Section~\ref{sec:3}, with $s\in\mathbb R^p$, $P(s)=(s,-s)^\top$, and logical carrier $s_h=1$.
The first $24$ half-vector coordinates are listed below so that the quantities used in this section can be traced from their creation to their subsequent storage and use.
The table gives logical values. Multiplication by the common scale $\kappa$ gives the corresponding physical values. The negative partner of coordinate $r$ has index $p+r$.

\begin{table}[!hb]
    \centering
\begin{tabular}{@{}r
  >{\raggedright\arraybackslash}p{0.28\linewidth}
  >{\raggedright\arraybackslash}p{0.57\linewidth}@{}}
\toprule
Index & Variable & Role\\
\midrule
1 & $h$ & Common-scale carrier\\
2--5 & $R_{\rm BOS},R_0,R_1,R_{\rm EOS}$
     & Four raw token markers\\
6 & $u$ & Positional feature produced by the first read block\\
7,8 & $a,U$ & Initialization flag and saved length feature\\
9--12 & $Q,C,I,\tau_{\rm clk}$
      & Query, capture flag, wait flag, and clock\\
13--15 & $z_1,z_2,v$ & Intermediate clock values\\
16,17 & $A_f,B_f$ & Current attention read buffers\\
18,19 & $A_{\rm new},B_{\rm new}$
      & Protected results of the current capture\\
20,21 & $A,B$ & Observations returned to the caller\\
22 & $\mathrm{ACCEPT}$ & Target acceptance bit\\
23,24 & $L_s,R_s$ & Target left and right stacks\\
\bottomrule
\end{tabular}
    \caption{Roles of the first 24 half-vector coordinates}
    \label{tab-coor}
\end{table}

Additional coordinates are reserved for the target control, program control, digital work stacks, backups, and arithmetic workspace. Their number is fixed when the network is constructed. Appendix~\ref{sec:C.1} gives the full layout. We state the two theorems first and prove them at the end of the section.

\Statement{Theorem}{3}{Finite-precision Turing completeness without positional encoding}{result:thm:3}
For every deterministic Turing machine $\TM$ and $\varepsilon\in\mathbb Q_{>0}$, there is a fixed rational NoPE decoder using the coordinatewise rule of Appendix~\ref{sec:J} with the precision schedule of Section~2.2. On every input $w\in\{0,1\}^n$, it loads the initial configuration of $\TM$ on $w$ within $C_{\TM,\varepsilon}(n+1)^9$ feedback steps after EOS, where $C_{\TM,\varepsilon}$ is effectively computable. It then simulates one transition per feedback step with a fixed acceptance gap.
Thus, this class of transformers is Turing complete. Moreover,
\[
  \mathcal{C}^{\infty}_{\mathrm{POST},\varepsilon}
  = \mathsf{RE}.
\]
\Statement{Theorem}{4}{Polynomial-time recognition without positional encoding}{result:thm:nope-P}
Fix $\varepsilon\in\mathbb Q_{>0}$. Under the coordinatewise evaluation rule, polynomial feedback deadline and fixed acceptance gap of Section~\ref{sec:2}, the full class of fixed rational NoPE decoders recognizes exactly the languages in $\mathsf P$.
More precisely,for every eventually positive polynomial time bound $t$,
let $h(n)=t(n)+(n+1)^9$. Then
\[
  \mathsf{TIME}_1(t(n))
  \subseteq \mathcal C_{\mathrm{POST},\varepsilon}[h(n)]
  \subseteq \mathrm{TIME}_1\!\left(h(n)^{94}\right).
\]
Thus
\[
   \mathcal C_{\mathrm{POST},\varepsilon}=\mathsf P .
\]
\noindent\textit{Remark.}
Section~6 proves the reverse inclusions in Theorems~3 and~4
by showing how a deterministic Turing machine can simulate
any fixed rational NoPE decoder.

We first analyze the reference decoder, in which the softmax and LayerNorm formulas are evaluated exactly. Its loading program uses approximate moment coefficients, calibrates physical queries and computes each ratio to a prescribed accuracy. Sections~\ref{sec:5.1}--\ref{sec:5.3} show that these computations establish the reference initial configuration within the stated number of passes. Appendix~\ref{sec:K.run} then proves that the actual coordinatewise evaluation reaches a state from which that configuration and every subsequent configuration can be decoded.

\subsection{From embeddings and attention readouts to the initial target stack}
\label{sec:5.1}

\paragraph{Embeddings and representation.}
Appendices~\ref{sec:C.1}--\ref{sec:C.2} give the full coordinate table, embedding matrix, and rational projections. The raw input sequence is
\[
\mathrm{BOS},w_1,\ldots,w_n,\mathrm{EOS},
\]
of length $N=n+2$. As in Section~\ref{sec:3}, we use the paired representation $P(s)=(s,-s)$. We take the half-width $p$ to be a sufficiently large perfect square, giving hidden width $2p$.
The first five half-vector coordinates are the scale carrier $h$ and the four raw token markers $R_{\rm BOS},R_0,R_1,R_{\rm EOS}$, in that order. The table gives the four raw half-embeddings $r_t$. The full embedding is $\operatorname{emb}(t)=P(r_t)$.

\begin{table}[!hb]
\begin{center}
\begin{tabular}{c|ccccc|c}
\toprule
Token $t$ & $h$ & $R_{\rm BOS}$ & $R_0$ & $R_1$ & $R_{\rm EOS}$ & Other coordinates\\
\midrule
$\mathrm{BOS}$ & 1 & 1 & 0 & 0 & 0 & 0\\
$0$            & 1 & 0 & 1 & 0 & 0 & 0\\
$1$            & 1 & 0 & 0 & 1 & 0 & 0\\
$\mathrm{EOS}$ & 1 & 0 & 0 & 0 & 1 & 0\\
\bottomrule
\end{tabular}
\end{center}
    \caption{Raw half-embeddings for BOS, 0, 1, and EOS}
    \label{tab-2}
\end{table}
Each raw half-embedding therefore has a squared norm $2$, independently of the input bit. The sixth coordinate $u$ holds the positional feature, and $e_u=e_6$ is its basis vector in the half-vector space. All subsequent coordinates are zero in the raw embeddings. Each read block uses two attention heads of width $p$. Write $\mathbf b_1,\mathbf b_2$ for the first two unit vectors in head space.

\paragraph{The first read block generates a positional feature from the visible prefix.}
The attention matrices in Appendix~\ref{sec:C.1} specify two heads for the first read block. \textcolor{black}{In the reference computation their outputs at raw position $i$ are}
\[
o_i^{(1,0)}=\frac1i\mathbf b_1,
\qquad
o_i^{(1,+)}=\frac{e}{i+e-1}\mathbf b_1.
\]
The output projection subtracts the uniform-head output from the enhanced-head output and writes the difference to $u$, giving
\[
f_i=\frac{e}{i+e-1}-\frac1i
    =\frac{(e-1)(i-1)}{i(i+e-1)}.
\]
For token $t$ at position $i$, adding the attention output to the input gives the paired vector $P(r_t+f_i e_6)$. Its logical half-vector has squared norm $2+f_i^2$.
The first block's FFN and residual connection implement the fixed gain $K$. \textcolor{black}{After the two LayerNorm operations, its reference output is}
\[
h_i^{(1)}=\kappa_iP(r_t+f_i e_6),
\qquad
\kappa_i=
\frac{K}{\sqrt{A_0(2+f_i^2)+\varepsilon^2}},
\qquad A_0=\frac{K^2+\varepsilon}{p}.
\]
The second block then generates the positional key
\[
k_i=\frac{\kappa_i f_i}{p}.
\]
Thus $f_i,\kappa_i,k_i$ depend only on the position and the fixed parameters, independently of the input bits. Appendix~\ref{sec:C.1} chooses $p,K$ so that $0\le k_i\le1/8$. Section~\ref{sec:5.2} uses this bound to estimate the effect of query error on the readout. Appendix~\ref{sec:C.4} proves that the keys at distinct prompt positions are distinct and gives a quantitative separation bound.

\paragraph{Recovering the input length from the EOS readout.}
At the first feedback step, the eighth logical coordinate of the reference vector holds $U=f_N$, where $N=n+2$ includes BOS and EOS. Lemma~\ref{result:lem:C.length-search} uses the separated values of this feature to recover the exact integers $N$ and $n=N-2$ on the work tape.

For $n=0$, it constructs the target initial configuration for the empty input directly. For now assume $n\ge1$ and write
\[
J_{\rm in}=\{2,\ldots,n+1\},\qquad b_j=w_{j-1}.
\]
All raw markers vanish at feedback positions. The two heads in the first read block therefore have identical query vectors, and their output contributions cancel upon subtraction.

\paragraph{The second read block takes a measurement and passes it to subsequent feedback steps.}
Appendix~\ref{sec:C.2} gives the matrices and derives the computations below. \textcolor{black}{Table~\ref{tab-3} gives the reference cache.}
\begin{table}[!hb]
\begin{center}
\begin{tabular}{lll}
\toprule
Position $i$ & $k_i$ & $v_i$\\
\midrule
BOS & $0$ & $(\kappa_1/p)\mathbf b_2$\\
Input position $j\in J_{\rm in}$ & $k_j\mathbf b_1$
  & $(\kappa_jb_j/(2p))\mathbf b_1$\\
EOS & $k_N\mathbf b_1+(\kappa_N/p)\mathbf b_2$ & $0$\\
Feedback position & $0$ & $0$\\
\bottomrule
\end{tabular}
\end{center}
    \caption{Reference keys and values in the second read block}
    \label{tab-3}
\end{table}

At absolute position $i$, the second read block takes its query from the ninth coordinate of the incoming vector $\kappa P(s)$. The program writes the logical value $s_Q=-q$ to the query slot. The physical query used by attention is
\[
  \lambda=Q_{\rm phys}=\kappa s_Q=-\kappa q,
\]
where $\kappa$ is the scale on entry to the second block on this pass. If the scale $\kappa$ at the time of the read were known in advance, setting $q=\ell/\kappa$ would give the target physical query $-\kappa q=-\ell$ exactly. However, the program must write $-q$ several forward passes before the read. Layer normalization changes the scale during those passes, and the value $q$ itself enters the normalization. Thus the scale $\kappa$ at read time depends on the unknown $q$.

The program first fixes the waiting time and then computes how $q$ determines the physical query after that wait. \textcolor{black}{For $m$ clock doublings and exact normalizations during the wait through the first block of the capture pass, Appendix~\ref{sec:E.3} gives the reference relation}
\[
  \lambda=-\kappa q=-\frac{q}{\sqrt{H+\alpha_m q^2+R}} .
\]
Here $H=\alpha_m S+\gamma_m$, where $S=4+\|Y\|_2^2$ and $Y$ contains the data saved before this query. The remainder $R$ accounts for the effect of the scale at the start of the wait on the current read. The program chooses a waiting time that makes $R$ small enough for the required precision.
For a zero target query it takes $q=0$. For a target query $-\ell$ with $\ell>0$, once the waiting time is fixed the program computes the rational coefficients $\alpha_m$ and $\gamma_m$ exactly on the digital work tape. To determine the magnitude $q$ to write, it first approximates $S/p$ from below using the saved data, then uses this approximation to compute a lower approximation to the required square root. Appendix~\ref{sec:E.4} specifies the precision for this computation.
For a dyadic target magnitude $\ell\in[0,1/8]$ and requested tolerance $\xi=2^{-t}$, Lemma~\ref{result:lem:E.1} gives $|\lambda_{\rm actual}+\ell|<\xi$. Here $\lambda_{\rm actual}$ denotes the physical query reached by the reference decoder after the wait.

\textcolor{black}{At a physical query $\lambda$, Lemma~\ref{result:lem:C.read-two} expresses the two unrounded reference-cache readings in units of the incoming carrier as}
\[
  A_f=\frac{\gamma}{2p\kappa}
       \sum_{j\in J_{\rm in}}\kappa_j b_j e^{\lambda k_j},
  \qquad
  B_f=\frac{\gamma}{p\kappa}\,\kappa_1>0 .
\]
\textcolor{black}{Here $d_E=\kappa\kappa_N/p$ is the score increment at EOS, $Z=\sum_{j\le i}e^{\lambda k_j}$, $\Delta_E=e^{\lambda k_N}(e^{d_E}-1)$, and $\gamma=1/Z-1/(Z+\Delta_E)$.} The scale at raw prompt position $j$ is $\kappa_j$. The first reading, $A_f$, is a weighted sum of the input bits. The second, $B_f$, reads a known value supplied by BOS. Since both come from the same read, they share the factor $\gamma/(p\kappa)$.

Taking the ratio and dividing by the input length $n$ gives
\[
  \frac{A_f}{nB_f}
  =t(\lambda)
  :=\frac1n\sum_{j\in J_{\rm in}}\omega_j b_j e^{\lambda k_j},
  \qquad
  \omega_j=\frac{\kappa_j}{2\kappa_1}.
\]
We now choose $n$ query points so that these sums determine the bit at every input position. Appendix~\ref{sec:F.1} gives the recovery formula.

\paragraph{From queries to moments and from moments to the input encoding.}
We first derive the formula that recovers the encoding from the moments. Let
\[
q_{\rm grid}=2^{\lceil\log_2 n\rceil},\qquad
\lambda_r=-\frac{r}{8q_{\rm grid}},\qquad
x_j=\exp\!\left(-\frac{k_j}{8q_{\rm grid}}\right).
\]
Then $e^{\lambda_rk_j}=x_j^r$, so the ideal normalized readings become
\begin{equation}
m_r=t(\lambda_r)
=\frac1n\sum_{j=2}^{n+1}\omega_jb_jx_j^r,
\qquad 0\le r<n.
\label{eq:5.1}
\end{equation}
The unknowns in these equations are the input bits $b_j$ at their original positions. The nodes $x_j$ are distinct and the weights $\omega_j$ are nonzero, so the weighted Vandermonde matrix is invertible. To give a computable form of its inverse, define
\[
L_j(x)=\prod_{\substack{k\in J_{\rm in}\\k\ne j}}
\frac{x-x_k}{x_j-x_k}
=\sum_{r=0}^{n-1}c_{j,r}x^r,
\qquad
d_{j,r}=\frac{nc_{j,r}}{\omega_j}.
\]
Since $L_j(x_k)=\mathbf1_{\{j=k\}}$,
\[
\sum_{r=0}^{n-1}d_{j,r}m_r
=\frac1{\omega_j}\sum_{k\in J_{\rm in}}\omega_kb_kL_j(x_k)=b_j.
\]
The nodes need not occur in numerical order along the input. The index $j$ retains the correspondence with the original position. Appendix~\ref{sec:F.1} proves the inversion formula.

The fixed-width implementation keeps only the current measurement and one accumulator. We therefore combine the individual bit recovery formulas by defining
\[
\begin{aligned}
a_r&=\sum_{j=2}^{n+1}4^{-(n+2-j)}d_{j,r},\\
T_{\rm code}&=\sum_{r=0}^{n-1}a_rm_r
             =\sum_{j=2}^{n+1}b_j4^{-(n+2-j)},\\
c_n&=\sum_{k=1}^{n}4^{-k},\qquad
S_{\rm in}=c_n+T_{\rm code}
          =\sum_{k=1}^{n}(1+w_{n+1-k})4^{-k}.
\end{aligned}
\]
Computing the reversed base-four encoding $S_{\rm in}$ directly from this formula would require the exact coefficients $a_r$ and ideal moments $m_r$. Although the input length and fixed parameters determine $a_r$, the exponential nodes $x_j$ and weights $\omega_j$ used to compute it generally have no finite binary expansion. Appendix~\ref{sec:F.2} shows how to compute an approximation $\widehat a_r$ to $a_r$ from approximations to the nodes and weights.
The program also has no direct access to the ideal moment $m_r=t(\lambda_r)$ at the target query $\lambda_r$. Its calibrated physical query lies within the prescribed tolerance of $\lambda_r$. Applying Lemma~\ref{result:lem:F.ratio} to the two readings $(A,B)$ gives an approximation $t_r$ to $m_r$ with the error in Section~\ref{sec:5.2}. In each round the program scales down $\widehat a_r t_r$ by the same factor and adds it to the accumulator. After all $n$ rounds it restores the original scale, clips the result to $[0,1]$, and adds the exactly generated offset $c_n$. The resulting value $z_0$ approximates $S_{\rm in}$.

The coefficients $a_r$ can amplify errors in the moments, and removing each base-four digit multiplies the error in the remainder by four. Appendix~\ref{sec:G.3} works back from the decoding tolerance to the required precisions for coefficients, queries and ratios. Appendix~\ref{sec:G.5} proves that every reference capture occurs within the position budget. Lemmas~\ref{result:lem:F.accumulate}--\ref{result:lem:F.code-init} then give
\[
  \lvert z_0-S_{\rm in}\rvert < 4^{-n}/64 .
\]
Lemma~\ref{result:lem:F.decode} shows that even after the amplification incurred in decoding successive digits, the error in the remainder is less than $1/256$ before each read. Valid remainders with leading digit $1$ and those with leading digit $2$ are both at distance at least $1/48$ from the transition region of the readout. Thus every read returns the same bit as the exact encoding, and the program recovers $w_n,w_{n-1},\ldots,w_1$ in order.

\paragraph{Recovering the target stack from the reversed encoding.}
The digit $1+b$ represents the input bit $b\in\{0,1\}$. With $\rho(x)=\max\{x,0\}$, use the fixed ReLU readout
\[
\mathcal B(z)=32\rho(z-7/16)-32\rho(z-15/32).
\]
By Lemma~\ref{result:lem:F.decode}, the preceding error bound places the remainder $z$ on the correct plateau at every read. Hence $b=\mathcal B(z)$ is exactly the desired bit. Initialize $R_s=0$ and, after reading each bit, perform the updates
\[
z\leftarrow\operatorname{clip}_{[-1,1]}(4z-1-b),
\qquad R_s\leftarrow\frac{R_s+1+b}{B_s}.
\]
Here $B_s$ is the fixed base of the target machine's stacks. Base four is used only for the intermediate input encoding. The bits are read in the order $w_n,w_{n-1},\ldots,w_1$, so after exactly $n$ rounds the stacks satisfy
\[
R_s=\sum_{j=1}^{n}(1+w_j)B_s^{-j},\qquad L_s=0.
\]
For example, input $110$ gives $S_{\rm in}=13/32$. The program reads $0,1,1$ successively and obtains $R_s=2/B_s+2/B_s^2+1/B_s^3$, with the first input bit at the top. It then discards the approximate remainder, clears the loading workspace, and completes the handoff by installing the target initial control state and its acceptance bit simultaneously. The handoff pass still executes under the old control. The first target transition occurs on the following pass. Appendices~\ref{sec:F.4}--\ref{sec:F.5} give the implementations of exact digit recovery, the target stack, and the handoff.

\subsection{Execution order and precision requirements of the loading program}
\label{sec:5.2}
Section~\ref{sec:5.1} described how to recover the input length, construct the input encoding from query readings, and read the bits from this encoding. We now follow the program in execution order to show how these steps establish the correct initial configuration of the target machine and how the final decoding requirement determines the precision needed at each step.
\paragraph{From the input length to the target stack.}
The program first recovers the prompt length $N$ from the EOS reading and obtains the number of input bits $n=N-2$ (Lemma~\ref{result:lem:C.length-search}). If $n=0$, it starts the target machine with both stacks empty. If $n\ge1$, it computes $V=2^\sigma(n+2)^9$ from $n$ and the integer $\sigma$ chosen at construction time. The budget $V$ bounds the absolute positions of the reads. It allows the program to fix the precision and iteration count for computing the ratios before issuing any query.
For $r=0,\ldots,n-1$ in succession, the program executes the first three steps below, adding one moment's contribution to the partial sum in each round. It executes the fourth step after all $n$ rounds.

\begin{enumerate}[label=(\arabic*)]
\item \emph{Compute the coefficient of the current moment.}
The nodes $x_j$ and weights $\omega_j$ at the input positions determine the coefficient $a_r$ from Section~\ref{sec:5.1}. They depend only on the positions, input length, and fixed parameters, so the program can compute them before reading the input bits. It first approximates the nodes and weights, then applies the interpolation formula to obtain the approximate coefficient $\widehat a_r$, which it retains until the query returns (Appendix~\ref{sec:F.2}).

\item \emph{Calibrate the physical query and obtain the readings.}
The target query for this round is $\lambda_r=-r/(8q_{\rm grid})$. The program can write the logical value $-q$ to the query slot. If $\kappa_{\rm read}$ is the scale at the entrance to the second block at read time, then the physical query used by attention is
\[
  \lambda_{\rm actual}=-\kappa_{\rm read}q .
\]
Because $q$ itself affects $\kappa_{\rm read}$, writing $\lambda_r$ directly into the query slot generally fails to produce the target physical query. The program saves the current coefficient and partial sum. It then uses the target point, the required precision and the saved data to choose a waiting time and a logical magnitude $q$ giving $|\lambda_{\rm actual}-\lambda_r|<\xi$ (Lemma~\ref{result:lem:E.1}).

At the end of the last wait pass, the program sets the read flag to $1$. On the next pass the second block reads the input-bit and BOS channels simultaneously at $\lambda_{\rm actual}$. The program restores the saved coefficient and partial sum and returns the two readings $A,B$ (Lemma~\ref{result:lem:E.capture}).

\item \emph{Compute the moment from the two readings and accumulate its contribution.}
In the reference run, $A$ and $B$ are the logical readings
returned from the same capture .
The two channels share a common attention factor, so
$A/(nB)=t(\lambda_{\rm actual})$.
For a capture at absolute position $i\le V$,
Lemma~\ref{result:lem:F.ratio} returns a value $t_r$ satisfying
$\lvert t_r-A/(nB)\rvert<\nu$.
The program then adds $\widehat a_r t_r/E_{\rm acc}$
to the accumulator.

\item \emph{Recover the target stack from the accumulated sum.}
After all $n$ rounds, the program restores the original scale of the partial sum, clips it to $[0,1]$, and adds the exactly generated offset $c_n$. The result $z_0$ approximates the reversed input encoding. At the precision specified below, the program reads $w_n,\ldots,w_1$ successively from $z_0$, pushing each bit onto the right stack. Thus at the end of loading the left stack is empty and the right stack contains $w_1,\ldots,w_n$ from the top down. The program writes the initial target control state and its acceptance bit. Target transitions begin on the next feedback step (Appendices~\ref{sec:F.4} and~\ref{sec:F.5}).
\end{enumerate}

\paragraph{Encoding precision required for decoding.}
As shown in Section~\ref{sec:5.1}, if $\lvert z_0-S_{\rm in}\rvert<4^{-n}/64$, each bit read falls on the correct plateau of the readout even though removing a base-four digit multiplies the error in the remainder by four (Lemma~\ref{result:lem:F.decode}). It therefore suffices to determine the precision required in each of the first three steps to meet this final encoding error bound.

\paragraph{How coefficient and readout errors affect the encoding.}
Let $\theta$ be the tolerance for approximating a single coefficient $a_r$, and let $\xi$ be the tolerance for the deviation of the physical query $\lambda_{\rm actual}=-\kappa_{\rm read}q$ from its target $\lambda_r$. By Lemma~\ref{result:lem:C.read-two}, the moment function satisfies $|t'(\lambda)|\le 1/16$ throughout the query interval. The mean value theorem gives
\[
  |t(\lambda_{\rm actual})-t(\lambda_r)|
  \le \frac{1}{16}|\lambda_{\rm actual}-\lambda_r|
  \le \frac{\xi}{16}.
\]
Let $m_r=t(\lambda_r)$ be the ideal moment for round $r$. For a capture at position $i\le V$, the ratio error and query displacement give
\[
 |t_r-m_r|
 \le \left|t_r-\frac{A}{nB}\right|
      +|t(\lambda_{\rm actual})-t(\lambda_r)|
 \le \nu+\xi/16 .
\]
Provided that all $n$ captures occur by position $V$, we can sum this bound over all rounds. Since $0\le t_r\le1$, $|\widehat a_r-a_r|\le\theta$, and $\sum_r|a_r|\le C_V$, we obtain
\[
 \left|\sum_{r=0}^{n-1}\widehat a_r t_r-T_{\rm code}\right|
 \le C_V(\nu+\xi/16)+n\theta .
\]
With the precisions in Appendix~\ref{sec:G.3}, the error is at most $(49/128)\delta_{\rm code}<\delta_{\rm code}$. The cutoff argument in Appendix~\ref{sec:G.5} verifies the position condition for all captures of the reference run. Clipping after restoring the original scale cannot increase the error, and adding the exact offset $c_n$ preserves the tolerance required by Lemma~\ref{result:lem:F.decode}.

\paragraph{Coefficient precision in Step 1.}
The input length and the fixed parameters determine a lower bound on the separation of the interpolation nodes. For a given $\theta$ we can therefore fix the required accuracies for the nodes and weights in advance. Lemma~\ref{result:lem:F.coefficients} proves that computation at these precisions gives $\lvert\widehat a_r-a_r\rvert<\theta$.

\paragraph{Physical query precision in Step 2.}
The waiting time controls the influence of the entry scale on the read. The accuracy of the logical magnitude $q$ controls the remaining query error. Lemma~\ref{result:lem:E.1} gives $|\lambda_{\rm actual}-\lambda_r|<\xi$. In the first round the target is zero, and taking $q=0$ gives zero physical query.

\paragraph{Ratio precision in Step 3.}
At a capture position $i\le V$, the two readings satisfy $B\ge (48p^3V^2)^{-1}$ and $0\le A/(nB)\le 1/2$ by Lemma~\ref{result:lem:C.read-two}. The iteration count chosen from $V$ therefore guarantees $|t_r-A/(nB)|<\nu$ by Lemma~\ref{result:lem:F.ratio}.

\subsection{Implementing the loading program in a fixed network and bounding its step count}
\label{sec:5.3}

Section~\ref{sec:5.2} gave the loading program, from input length recovery through initialization of the target machine. We now show that a single fixed transformer executes the entire program and that loading takes polynomially many feedback steps in the input length $n$.

\paragraph{Executing the entire program on a single transformer.}
Fix the target machine $\TM$ and the model parameter $\varepsilon$. The digital computations, queries, accumulation, and decoding described above decompose into finitely many types of elementary operation. For example, computing one coefficient may require reading and writing more digits as the input grows, but each read or write follows the same rule. In the logical representation of the digital work tapes, two stack coordinates represent each digital work tape. The digit string on the tape can grow, and so can the number of feedback steps needed to access it, while the number of coordinates representing that tape stays fixed. Appendix~\ref{sec:D} implements these arithmetic and tape operations.

To compose the routines, we must ensure that each leaves its outputs where the next routine expects its inputs. For example, the coefficient and partial sum computed before a query must be saved until the query ends. On return the program must both restore these data and pass the two readings $A,B$ from that query to the ratio routine so that accumulation can resume. Appendix~\ref{sec:G.1} checks each such handoff throughout loading and verifies that the routines share the same work coordinates, attention read blocks, and cache history. Lemma~\ref{result:lem:A.compose} then combines their elementary operations and call and return rules into one finite program table.

Theorem~\ref{result:thm:fixed-control} implements \emph{one update} of this table in one forward pass of the transformer. The read blocks first produce the observations for the current pass. A fixed rational ReLU circuit then selects the rule for the current control state and computes and writes the new data and control state. Following Section~\ref{sec:3}, we group the circuit operations according to their dependencies and implement each group with one fixed POST-LN block. LayerNorm changes only the common scale of the paired representation, so the successive blocks perform the required logical update (Lemma~\ref{result:lem:A.2}). The entire program table need only be compiled once. For longer inputs or additional query rounds, feedback reuses the same blocks. Both network width and depth are independent of $n$. Appendix~\ref{sec:G.2} gives the full block order and parameter choices.

\paragraph{Number of feedback steps used for loading.}
The ratio computation in Section~\ref{sec:5.2} used a position bound $V$. As long as the read occurs by position $V$, the BOS reading $B$ has a known positive lower bound that determines an iteration count sufficient for the prescribed accuracy. We must now prove that when the computation is scheduled using this budget, loading does indeed finish by position $V$. This will justify the choice of budget without circularity.

\Statement{Lemma}{2}{Conditional upper bound on the number of loading steps}{result:lem:2}
Fix $\TM,\varepsilon$. For any input length $n\ge1$ and integer $\sigma\ge0$, take the candidate position budget $V=2^\sigma(n+2)^9$. Consider a prefix of the reference run starting with the prompt and ending at or before handoff. Call it valid if all captures and completed ratio computations so far meet their specified accuracies and each unfinished operation satisfies its entry conditions.
There is an effectively computable constant $D$, independent of $n,\sigma$, such that every valid prefix occupies at most $D(\sigma+12)^8(n+2)^9$ positions. The count includes the positions already used by an unfinished operation.

\textbf{Proof.}
Appendix~\ref{sec:G.3} specifies the precision required for each computation. Appendix~\ref{sec:G.4} uses these precisions to count the actual feedback steps spent on work-tape reads and writes, query waits, ratio computations, and accumulation. Setting $W=n+2+\lceil\log_2 V\rceil$, each moment costs at most $O(W^8)$ steps, and the full loading program computes just $n$ moments. Including initialization, decoding, and handoff, and using $W\le(\sigma+12)(n+2)$, gives the asserted bound. Appendices~\ref{sec:G.4} and~\ref{sec:G.5} give the individual costs and the estimates for a prefix ending partway through a stage.
\hfill$\square$

\textbf{Proof Sketch of Theorem~\ref{result:thm:3}.}
For $n\ge1$, take $D$ from Lemma~\ref{result:lem:2}, choose $\sigma$ with $2^\sigma\ge4D(\sigma+12)^8$, and set $V=2^\sigma(n+2)^9$. Appendix~\ref{sec:G.5} verifies every reference capture through the cutoff and the entry conditions for every ratio call. If the reference run had not reached handoff by position $V$, its first $V$ positions would form a valid prefix of length at most $V/4$, a contradiction. Thus all $n$ rounds finish, the accumulated error is at most $(49/128)\delta_{\rm code}$, and Lemma~\ref{result:lem:F.decode} recovers every bit. Including the empty input gives
\begin{equation}
 \tau_{\TM,\varepsilon}(w)\le\overline F_{\TM,\varepsilon}(n)
 :=C_{\TM,\varepsilon}(n+1)^9 .
 \label{eq:5.2}
\end{equation}
At reference handoff the left stack is empty and the right stack contains $w$ in order. Its control records the initial state and its acceptance status. Starting from the same prompt, Lemma~\ref{result:lem:H.1} bounds the discrepancy between the reference and coordinatewise trajectories throughout the polynomial loading window. With $k_0=9$, a sufficiently large fixed $a$ gives handoff error at most $cB_s^{-n}$ for a sufficiently small fixed $c>0$, including the control and carrier. The stored vector thus represents the initial configuration in the sense of Section~\ref{sec:3}. The old control selects the next pass without an external handoff signal. The stack-error estimate in Appendix~\ref{sec:K.run} then gives the correct symbols and acceptance status at every subsequent transition.
Taking $M$ to recognize an arbitrary $L \in \mathsf{RE}$ gives
$\mathsf{RE} \subseteq \mathcal{C}^{\infty}_{\mathrm{POST},\varepsilon}$.
The reverse inclusion follows from Theorem~5.
\hfill$\square$

\textbf{Proof Sketch of Theorem~\ref{result:thm:nope-P}.}
Let $L\in\mathrm{TIME}_1(t(n))$ and let $\TM$ be a deterministic
single-tape decider for $L$ with absorbing halting states. For
$d=\deg t$, choose an integer $A\ge1$ such that
$p_{\TM}(n)=A(n+1)^d$ bounds the running time on every input.
Choose an integer $C_0\ge C_{\TM,\varepsilon}$ in~\eqref{eq:5.2}.
By Theorem~\ref{result:thm:3}, the decoder loads within $C_0(n+1)^9$
feedback steps and then simulates one target transition per step.
The acceptance gap holds before handoff, at handoff, and during
the simulation, by Appendix~\ref{sec:K.run}. The decoder therefore
recognizes $L$ with deadline
\[
  H(n)=C_0(n+1)^9+p_{\TM}(n)=O(h(n)).
\]

Conversely, fix a recognizer for
$L\in\mathcal C_{\mathrm{POST},\varepsilon}[h(n)]$
with deadline $H(n)=O(h(n))$. Replay the prescribed numerical updates
and test the stored acceptance coordinate from EOS through position
$J=n+2+H(n)$, as in Theorem~\ref{result:thm:4}. Since
$h(n)=t(n)+(n+1)^9$, we have $J=O(h(n))$. The single-tape bound in
Appendix~\ref{sec:J.6} gives time $O(J^{94})=O(h(n)^{94})$.
Taking the union over polynomial bounds gives
$\mathcal C_{\mathrm{POST},\varepsilon}=\mathsf P$.
\hfill$\square$

\par\noindent\textbf{Model size and precision.}\enspace
For a Turing machine $\TM$ with $m_q$ states and $m_s$ tape symbols,
let $C=m_q(m_s+1)^2$. The NoPE transformer we construct for $\TM$
has $O(C^2)$ parameters, each representable exactly in
$O(\log(2+C))$ bits for fixed $\varepsilon$
(Appendix~\ref{sec:G.size}). 

At position $i$ on an input of length $n$, each newly stored key,
value, or output coordinate uses $q_i+c_{\rm store}$ fractional bits,
where $q_i=a(n+i+2)^9$. The constants $a$ and $c_{\rm store}$ depend
only on $\TM$ and $\varepsilon$
(Appendices~\ref{sec:J.5} and~\ref{sec:K.run}).
Under a polynomial feedback deadline, a deterministic Turing machine
can simulate the entire run in time polynomial in $n$
(Appendix~\ref{sec:H.3}).

\emph{Remark (Precision at handoff).}
Once loading is complete, we can recover the entire input from the
feedback vector alone. Its $d$ coordinates must therefore distinguish
all $2^n$ binary inputs of length $n$, so at least one coordinate
takes $2^{n/d}$ or more distinct values. Since $d$ is fixed, that
coordinate needs $\Omega(n)$ bits in the worst case.

\section{Bit simulation and language recognition}
\label{sec:6}
Sections~4 and~5 establish one inclusion
by constructing transformers
that simulate Turing machines.
For the reverse inclusion, we show that
a deterministic Turing machine can simulate
any fixed transformers in our model.

\subsection{Executing the prescribed finite update}
\label{sec:6.1}
\Statement{Theorem}{5}{Bit simulation of a finite observation window}{result:thm:4}
Fix a rational decoder of Section~\ref{sec:2.1} with geometric PE or NoPE. Also fix positive integers $a$ and $k_0$ and rational acceptance thresholds.
On inputs of length $n$, evaluate the decoder at position $i$ using the
rule of Appendix~J with base precision $q_i=a(n+i+2)^{k_0}$. On input $w\in\{0,1\}^n$ and a nonnegative integer $H$, a deterministic Turing machine decides whether the stored acceptance coordinate reaches the upper threshold at EOS or at one of the next $H$ positions. Its bit running time is polynomial in $J=n+2+H$ for this fixed recognizer.

\prooftext The bit machine computes each $q_i$ and executes the update in Appendix~\ref{sec:J.5}, starting with empty caches. In the geometric case it also performs the evaluation in Appendix~\ref{sec:J.6} with row bound $i$. Each row reads the stored keys and values, including its own newly written entries. Each feedback row takes the preceding stored output as its full input vector before the positional term is added. Thus an induction on rows reproduces the actual finite encodings. Rational comparison with the upper threshold includes equality. Writing $Q=\max_{i\le J}q_i$, we have $Q\le a(2J+2)^{k_0}$. The NoPE cost bound~\eqref{eq:H.5} and the geometric cost bound of Appendix~\ref{sec:H.4} are polynomial in $J$ and $Q$, including all cache scans and temporary arithmetic.\hfill$\square$

\subsection{Recognition without a deadline}
\label{sec:6.4}
\Statement{Corollary}{6}{Recognition without a deadline under coordinatewise rounding}{result:cor:6}
Fix $\varepsilon\in\mathbb Q_{>0}$. With a fixed acceptance gap and the no-deadline convention of Section~\ref{sec:2.2}, the class of languages recognized by fixed rational decoders using the evaluation rule of Appendix~J and the precision schedules
of Section~2.2 is $\mathsf{RE}$ in each positional setting.

\prooftext Given a Turing recognizer, use the decoder of Section~\ref{sec:4} or~\ref{sec:5}. Appendix~\ref{sec:K.run} proves that the stored acceptance coordinate distinguishes all nonaccepting observations from an accepting state for arbitrarily many transitions, including an accepting initial state at handoff. Conversely, a Turing machine executes one finite update at a time and accepts as soon as the designated stored coordinate reaches the upper threshold. Every individual update terminates by Theorem~\ref{result:thm:4}. This procedure recognizes the language.\hfill$\square$

\section{Related work}
\label{sec:7}

\textbf{Continuous feedback and machine configurations.}
During latent reasoning, Coconut, introduced by Hao et al., feeds the entire final-layer hidden vector from the preceding step directly into the next position~\cite{ref04}.
Zhu et al.\ use this feedback rule to solve directed graph reachability. One feedback vector can represent several vertices reached so far, and the next step continues the search along their outgoing edges~\cite{ref14}.
For general computation, Roberts gives a decoder-only simulation of a Turing machine in which the output vector at each step is appended to the input sequence. The construction uses hard attention and explicit positional information~\cite{ref08}.
“Pérez et al. [13] feed generated vectors back into an encoder–decoder and use hard attention to retrieve the symbol written on the last visit to a tape cell. Our decoder instead stores the two sides of the tape in the latest hidden vector and updates them directly after loading.”
Li, Svete, Sabharwal, and Merrill simulate a word random-access machine (Word RAM) with a network of fixed width and logarithmic precision. At each step, their construction writes both a discrete symbol and a continuous vector of fixed dimension, then uses averaging hard attention to retrieve the value most recently written to a specified address~\cite{ref10}.
We use Coconut's feedback rule to store the machine state and the two sides of the tape in the same final-layer hidden vector. Once the target Turing machine is specified, the decoder's width, depth, and parameters are fixed. Section~\ref{sec:3} shows that even when LayerNorm acts on the full residual vector after every sublayer, one feedback step exactly implements one machine transition after loading is complete.

\textbf{Loading the raw input into the machine configuration.}
The use of real numbers to represent the tape goes back to Siegelmann and Sontag's construction for recurrent networks with rational weights. In their model, input symbols arrive one at a time, so the network can update a stack as it reads each symbol~\cite{ref03,ref12}.
In our model, all input bits precede EOS, and feedback begins only after EOS. Thus, even given a two-stack simulation of the tape, we must show how to initialize both stacks from the raw prompt.
With geometric PE, the attention weights on successive input bits decrease by a fixed factor. A single weighted sum at EOS therefore gives the quantity needed to represent the input stack (Section~\ref{sec:4}).
Without positional encoding, Kazemnejad et al.\ observe that uniform attention to a causal prefix of length $i$ containing a unique BOS marker yields a signal of $1/i$ from that marker, which distinguishes the positions~\cite{ref07}.
Knowing the position alone does not recover the symbol at that position. Hahn proves that, in the fixed-depth soft-attention model he studies, replacing one nonfinal symbol in an input of length $n$ changes the representation at the final position by only $O(1/n)$~\cite{ref18}.
Section~\ref{sec:5} obtains a positional signal from BOS. After EOS, the decoder repeatedly queries the full prefix retained in the cache and combines the resulting weighted readouts into an encoding of the input. The same decoder can thus recover the input bit by bit and construct the correct initial configuration within polynomially many feedback steps.

\textbf{Turing machine simulation with discrete chains of thought.}
Bhattamishra et al.\ show that an encoder--decoder with hard attention can simulate a recurrent network using a positional mask even in the absence of explicit positional encoding~\cite{ref06}.
For a decoder that generates one discrete token per step, Merrill and Sabharwal use strictly causal averaging hard attention and projected pre-normalization to show that polynomially many generation steps characterize $\mathsf P$. Their simulation also permits the removal of positional encoding~\cite{ref05}.
With softmax attention and a discrete chain of thought, Jiang et al.\ add a fixed bias that depends jointly on two positions to the attention scores. They thereby obtain a recognition result for recursively enumerable languages over general finite alphabets.
They also show that without this positional relation, their class of counting programs, CoT C-RASP, cannot recognize binary palindromes~\cite{ref09}.
Li, Mao, and Teng give a different construction without positional encoding. A generated token can determine whether to evict the oldest token in the window. Changes in the symbol counts within the window reveal which symbol was evicted, enabling the network to simulate a Turing machine~\cite{ref15}.
In our model, attention retains the full prefix throughout. Differences in how positions respond to BOS provide the information needed to recover the input order, and the full hidden vector carries subsequent machine configurations.

\textbf{From feedback steps to Turing machine running time.}
Prior work studies the precision of softmax computations from two perspectives.
Brösamle and Eckstein incorporate rounding of activations and attention weights into the model and allow network width and depth to increase with context length to simulate discrete chain-of-thought computation~\cite{ref16}.
Chiang proves that uniform constant-depth threshold circuits can approximate a single forward pass of a fixed-depth softmax encoder to high precision~\cite{ref17}.
Our finite-precision decoders feed the entire stored hidden vector into the next step. Later positions read the keys and values in the cache. A Turing machine executes this finite computation step by step and tests the designated acceptance coordinate directly. Under a polynomial deadline this execution takes polynomial time. With no deadline it recognizes the language by continuing the same run until the upper threshold is reached.
Appendix~\ref{sec:J} specifies the coordinatewise evaluator. Appendix~\ref{sec:K.run} bounds how numerical error in a stored stack can affect later symbol reads, including after arbitrarily many feedback steps.

\section{Conclusion}
\label{sec:8}

For every deterministic Turing machine, we construct a finite-precision causal softmax transformer that simulates it on raw binary input by feeding its entire final-layer hidden vector into the next step. For each target machine, one transformer with fixed depth, width, and parameters handles inputs of every length. The two constructions differ primarily in how they establish the initial configuration. Geometric PE loads the configuration at EOS. NoPE uses at most $C_{\TM,\varepsilon}(n+1)^9$ further feedback steps. Once loading is complete, one feedback step in either construction exactly simulates one machine transition.
With a fixed acceptance gap, the languages recognized by fixed rational decoders under the coordinatewise rule are exactly $\mathsf P$ with a polynomial feedback deadline and exactly $\mathsf{RE}$ without a deadline. The precision schedule is fixed before evaluation. It uses the complete prompt length and the current position and can grow without bound along an infinite run.

For either input loader, an error incurred by a stack write can later be amplified by popping symbols. Weighting that error by the current stack depth gives a summable bound for all subsequent steps. This ensures correct decoding of the machine configuration throughout the run (Appendix~\ref{sec:K.run}).

A direct open question is how many feedback steps are necessary to establish the initial configuration without positional encoding. Our degree-nine polynomial upper bound comes from a particular input recovery procedure. Can one design a faster procedure, and can one prove a lower bound on the number of steps required?
A second question concerns the computational advantage of continuous feedback itself. With the same attention operator, numerical precision, and cache conditions, is there a class of tasks for which continuous hidden-state feedback requires strictly fewer steps than discrete token feedback?
Finally, we specify the transformer parameters through explicit construction. Whether training can learn a similar procedure for recovering the input in order, and whether the learned procedure can generalize to longer inputs remain open questions about the learnability of these constructions.

\section*{Acknowledgment}
This paper is supported by the Robotic AI-Scientist Platform of the Chinese Academy of Sciences, the Strategic Priority Research Program of CAS (XDA0480502), and the National Natural Science Foundation of China (12288201).

\section*{Declaration of AI usage}

The authors proposed the research questions and devised the modular proof framework
formalized in Lemma~\ref{result:lem:A.compose} and
Theorem~\ref{result:thm:fixed-control}. The framework combines routines
for input loading and Turing machine simulation into a single
finite-control program whose elementary updates are specified by rational
ReLU circuits. It then compiles the program as a whole into a fixed
Transformer decoder that executes one elementary transition per forward
pass and runs the program through continuous hidden-state feedback.
GPT Astra helped the authors work out the constructions for some of the routines,
resolve technical details at their interfaces, and derive the precision
bounds needed for the routines to work correctly together. All 
these constructions, the interfaces between routines, and the error
estimates were checked by the authors, who are responsible for the correctness of the results. 

\clearpage
\section*{Guide to the Proof Appendices}
\markboth{Guide to the Proof Appendices}{Guide to the Proof Appendices}
\addcontentsline{toc}{section}{Guide to the Proof Appendices}
Appendix~\ref{sec:A} shows how to compile a finite-control program into a fixed decoder. With geometric common-mode positional encoding, Appendix~\ref{sec:B} proves that the decoder establishes the target Turing machine's initial configuration at the end-of-input marker EOS. Appendix~\ref{sec:B.standard-run} verifies the geometric read interface used by the coordinatewise construction. Without positional encoding, loading takes multiple feedback steps. Appendix~\ref{sec:C} first shows how to generate a positional feature at each prompt position, then how to recover the input length $n$ from the feature saved at EOS. For nonempty inputs, Appendix~\ref{sec:E} shows how to calibrate the physical query to the required accuracy and obtain two values $A,B$ in the same read. Here $A$ is a weighted reading of the input bits and $B$ is the reading from the start marker BOS. Appendix~\ref{sec:F} approximates the exponential moment needed in each round by the ratio $A/(nB)$, then takes a weighted sum over the rounds and recovers the input bit by bit, pushing it onto the target machine's right stack.

Appendix~\ref{sec:A.operations} lists the elementary operations used by the loading program. Appendix~\ref{sec:D} implements them. The \hyperref[sec:routine-index]{index of routine lemmas} below gives the lemma and page number for each routine. Appendix~\ref{sec:G.1} explains how these routines run on the same decoder. It uses Lemma~\ref{result:lem:A.compose} to verify that they share a consistent storage layout and read rules, and the \hyperref[sec:G.interface-audit]{handoff table} identifies the step that consumes each routine's output. Appendix~\ref{sec:G.3} works back from the error allowed for correct decoding to the query precision required in each round. Appendices~\ref{sec:G.4}--\ref{sec:G.5} then bound the number of feedback steps in each stage, giving the loading bound $C_{M,\varepsilon}(n+1)^9$ in Theorem~\ref{result:thm:3}.

Section~\ref{sec:6} bounds the cost of replaying the actual coordinatewise updates. Appendices~\ref{sec:H}--\ref{sec:J} give the finite-window stability and evaluation estimates. Appendix~\ref{sec:K.run} applies those estimates through handoff and controls subsequent stack errors over an unbounded run. The network tests the stack tops and writes the next control at each step.

\paragraph{Index of routine lemmas.}
\phantomsection\label{sec:routine-index}
\pdfbookmark[1]{Index of routine lemmas}{routine.index}
{\small
\begin{longtable}{@{}L{.13\textwidth}L{.68\textwidth}L{.08\textwidth}@{}}
\toprule Number & Routine or read interface & Page\\\midrule\endfirsthead
\toprule Number & Routine or read interface & Page\\\midrule\endhead
Lemma~\ref{result:lem:C.read-one} & Position feature from the first read block & \pageref{result:lem:C.read-one}\\
Lemma~\ref{result:lem:C.read-two} & Two-channel capture in the second read block & \pageref{result:lem:C.read-two}\\
Lemma~\ref{result:lem:C.initialize} & Initialization and the BOOT transition & \pageref{result:lem:C.initialize}\\
Lemma~\ref{result:lem:C.parse} & Parsing the six constant fields & \pageref{result:lem:C.parse}\\
Lemma~\ref{result:lem:C.compare} & Separated-threshold comparison and Boolean sampling & \pageref{result:lem:C.compare}\\
Lemma~\ref{result:lem:C.length-search} & Doubling search and integer bisection for the length & \pageref{result:lem:C.length-search}\\
Lemma~\ref{result:lem:G.digital} & Field access and bitwise integer arithmetic & \pageref{result:lem:G.digital}\\
Lemma~\ref{result:lem:G.exp} & Upper and lower bounds for the exponential & \pageref{result:lem:G.exp}\\
Lemma~\ref{result:lem:G.certified-eval} & Computing length thresholds, interpolation nodes, and weights & \pageref{result:lem:G.certified-eval}\\
Lemma~\ref{result:lem:D.horner} & Exact multiplication of an analog value by a finite binary fraction & \pageref{result:lem:D.horner}\\
Lemma~\ref{result:lem:D.square} & Approximating the square by piecewise linear interpolation & \pageref{result:lem:D.square}\\
Lemma~\ref{result:lem:D.multiply} & Approximating a real product with two squarings & \pageref{result:lem:D.multiply}\\
Lemma~\ref{result:lem:D.mul-lower} & A nonnegative lower approximation to a product & \pageref{result:lem:D.mul-lower}\\
Lemma~\ref{result:lem:D.square-lower} & A nonnegative lower approximation to a square & \pageref{result:lem:D.square-lower}\\
Lemma~\ref{result:lem:E.wait} & The wait clock and entry into capture & \pageref{result:lem:E.wait}\\
Lemma~\ref{result:lem:E.profile} & Two rational coefficients for the capture scale & \pageref{result:lem:E.profile}\\
Lemma~\ref{result:lem:E.saved-norm} & Computing the normalized sum of squares from the backup & \pageref{result:lem:E.saved-norm}\\
Lemma~\ref{result:lem:E.root-input} & Preparing a square-root input with a positive lower bound & \pageref{result:lem:E.root-input}\\
Lemma~\ref{result:lem:E.root-lower} & A one-sided approximation to the square root & \pageref{result:lem:E.root-lower}\\
Lemma~\ref{result:lem:E.query-seed} & The two outputs of query preparation & \pageref{result:lem:E.query-seed}\\
Lemma~\ref{result:lem:E.capture} & Capturing the readout and returning to the caller & \pageref{result:lem:E.capture}\\
Lemma~\ref{result:lem:F.polynomial} & Generating the shared polynomial table & \pageref{result:lem:F.polynomial}\\
Lemma~\ref{result:lem:F.coefficients} & Computing the weighted coefficients for one moment & \pageref{result:lem:F.coefficients}\\
Lemma~\ref{result:lem:F.ratio} & Recovering a moment from two readouts of the same capture & \pageref{result:lem:F.ratio}\\
Lemma~\ref{result:lem:F.accumulate} & Accumulating moments and bounding the encoding error & \pageref{result:lem:F.accumulate}\\
Lemma~\ref{result:lem:F.rescale} & Rescaling the accumulated value within bounded range & \pageref{result:lem:F.rescale}\\
Lemma~\ref{result:lem:F.code-init} & Constant encodings and decoder initialization & \pageref{result:lem:F.code-init}\\
Lemma~\ref{result:lem:F.decode} & Exact decoding by READ--SAMPLE--UPDATE & \pageref{result:lem:F.decode}\\
Lemma~\ref{result:lem:F.handoff} & Handing off the exact target configuration and its acceptance bit together & \pageref{result:lem:F.handoff}\\
\bottomrule
\end{longtable}}

\paragraph{Notation across subsystems.} The table distinguishes the input encoding, the target stacks, and their physical representations. It also identifies symbols with distinct local meanings. Each local definition applies only within the indicated subsystem.
\begin{longtable}{@{}L{.19\textwidth}L{.75\textwidth}@{}}
\toprule Symbol & Meaning in context\\\midrule\endfirsthead
\toprule Symbol & Meaning in context\\\midrule\endhead

$d,p$ & Hidden width $d$ and half-width $p=d/2$. In the stack operations of Appendix~\ref{sec:A}, $d$ also denotes a symbol index. Section~\ref{sec:3} uses $d_j$ for the index of the $j$th symbol on the stack and $b$ for the index of the symbol to be pushed.\\[.5em]
$\chi,q_0,Q_{\mathrm{acc}}$ & Target control vector, initial target state, and set of accepting states. The unit vector $e_q$ selects the target state $q$.\\[.5em]
$L_s,R_s$ & Exact encodings of the left and right target stacks in base $B_s$.\\[.5em]
$S_{\mathrm{in}}$ & Reversed base-four input encoding in Section~\ref{sec:5} and Appendix~F. Its approximation is decoded into exact bits, which then form the target stack $R_s$.\\[.5em]
$\kappa,\kappa_i,\eta_r$ & Respectively, the varying common physical scale, the fixed scale cached at a prompt position, and the fixed unit of a register.\\[.5em]
$f_i,\mathbf b_r,e_r$ & Respectively, a scalar position feature, a unit vector in head space in Appendices B and C, and a unit vector for the logical half-vector. The input bit $b_j$ is a scalar.\\[.5em]
$k_j,x_j,m_r$ & Cached scalar key, interpolation node, and ideal moment in NoPE recovery. The returned approximate moment is $t_r$.\\
$A_f,B_f;A,B$ & The current logical observation channels and their returned values. The intermediate protected pair is $A_{\rm new},B_{\rm new}$. The anchor channel is distinct from the scale carrier.\\
$U,U_s$ & The saved EOS feature $U=f_N$ in NoPE, and the upper bound for valid target stack encodings in Section~\ref{sec:3} and Appendix~\ref{sec:A}, respectively.\\
$B,B_s,\mathcal B(z)$ & Base of the fixed external PE, target stack base, and Boolean digit readout, respectively. In the ratio routine, $B$ alone denotes the returned anchor.\\
$K$ & FFN gain in Appendices~\ref{sec:A}--\ref{sec:G} and an upper bound on the key norm in the numerical analysis.\\
$H,H(v)$ & In the numerical simulation, $H$ denotes the feedback horizon. In the query calibration of Section~\ref{sec:5.1} and Appendix~\ref{sec:E.3}, $H=\alpha_m S+\gamma_m$. In the compiler, the map $H(v)$ is the augmented logical update.\\
$S,P$ & A generic stack encoding and the pairing map in the representation. Appendix~\ref{sec:E} uses $S=4+\|Y\|_2^2$. The squared norm of a wait state also includes the query term $q^2$ and the sum of squares of the clock coordinates. In Appendix~\ref{sec:G}, $S$ bounds the tape span. In Appendix~\ref{sec:F}, $P(x)$ is the node product polynomial shared by all interpolation rows. In Appendix~\ref{sec:H}, $S_k$ is a complete numerical record.\\
$Y$ & The backup vector in Appendix~\ref{sec:E} and a scalar arithmetic input port in Appendix~\ref{sec:D}. They occupy different coordinates.\\
$q,q_{\rm grid}$ & The query amplitude in Appendix~\ref{sec:E} and the precision parameter for error $2^{-q}$ in Appendices~\ref{sec:H}--\ref{sec:J}. The power-of-two moment grid uses $q_{\rm grid}$.\\
$q_{\rm store},q_{\rm work}$ & The number of stored fractional bits per persistent coordinate and the local function precision, including guard bits for summation. Neither quantity bounds the size of all temporary integers or the total memory.\\
$J,V$ & Total number of evaluated positions and absolute position budget for loading in their respective bounds. In matrix formulas, $J=[I_p\ 0]$ extracts a half-vector. In the bounds for a numerical attention head, $V$ bounds the value-vector norm.\\
$\operatorname{Round}_s(x)$ & Rounding to $s$ fractional bits in Appendix~\ref{sec:J}. The target right stack is denoted by $R_s$.\\
$z_{\rm norm},J_-,x_-$ & Names used for the norm accumulator and two square-root preparation coordinates in the tables of Appendix~\ref{sec:C} and the formulas of Appendix~\ref{sec:E}.\\
Subscripted $\tau$ & $\tau_{\rm phase}$ is the PE control variable, $\tau_{\rm clk}$ the NoPE clock, and $\tau_{M,\varepsilon}(w)$ the actual loading time.\\\bottomrule
\end{longtable}

\appendix
\section{Updating a loaded configuration}
\label{sec:A}
This appendix gives the finite-control compilation shared by both loaders and the target-machine simulator. We first describe stack operations on an encoded target configuration, then extend the construction to source programs with digital tapes and bounded analog registers. In Section~\ref{sec:A.4}, Theorem~\ref{result:thm:fixed-control} shows how one computation chain implements one step of an entire finite source program. Lemma~\ref{result:lem:A.compose} then shows how proofs for individual routines establish the global hypotheses of the theorem. The following appendices verify the individual routines and their calling conventions and prove correctness, termination, and cost bounds for the algorithms.

The NoPE compilation proceeds as follows. First, Lemma~\ref{result:lem:A.1} implements a stack read, a write, and a head move in one finite-circuit update. Next, Lemma~\ref{result:lem:A.2} gives the matrices that realize the circuit with standard blocks, and \eqref{eq:A.4} describes how normalization changes the scale across these blocks. Theorem~\ref{result:thm:fixed-control} combines these constructions so that a fixed network executes one source instruction per pass. Finally, Lemma~\ref{result:lem:A.compose} shows how to apply the theorem to the entire loader. Appendices~C, D, E, and F prove that each part establishes the required successor state, and Appendix~G combines these conditions in the final layout. Once the target machine takes over, each pass again executes the transition of Lemma~\ref{result:lem:A.1}.
\subsection{Stack encoding and exact symbol detection}
\label{sec:A.1}
The first digit of a real number encodes the top symbol of a stack. Gaps between the intervals corresponding to distinct leading digits allow a continuous ReLU function to identify symbols exactly on valid encodings. This requires no discontinuous comparison on arbitrary reals.

Number the $m_s$ tape symbols $1,\ldots,m_s$, with blank symbol $b_\square$. Set $B_s=2m_s+2$ and encode a finite stack by

\[
S=\sum_{r=1}^{L}d_r B_s^{-r},\qquad 0\le S\le U_s:=\frac{m_s}{B_s-1}<\frac12.
\]
Both the empty stack and its top marker are $0$, distinct from an explicit blank $b_\square/B_s>0$. For a nonempty stack, $B_s S=d_1+S_{\rm tail}$ with $S_{\rm tail}\in[0,U_s]$. The intervals $[d,d+U_s]$ are disjoint. Let $\rho(x)=\max\{x,0\}$ and $\operatorname{clip}_{[0,1]}(x)=\rho(x)-\rho(x-1)$. Define
\begin{equation}\begin{aligned}
H_k(S)&=\operatorname{clip}_{[0,1]}\!\left(\frac{B_sS-(k-1+U_s)}{1-U_s}\right),&&1\le k\le m_s+1,\\
E_0(S)&=1-H_1(S),& E_k(S)&=H_k(S)-H_{k+1}(S)\quad(1\le k\le m_s).
\end{aligned}\label{eq:A.1}\end{equation}
On a valid encoding exactly one $E_k$ equals $1$ and all the others vanish. Valid encodings comprise finite stacks of the nonzero digits above and zero for the empty stack. The functions need not be Boolean in the gaps between admissible intervals. Pushing and popping are affine operations,
\[
\operatorname{push}_d(S)=\frac{d+S}{B_s},\qquad \operatorname{pop}_d(S)=B_sS-d.
\]
Popping an empty stack uses $d=0$. Only a tape read interprets the empty marker as a blank, setting $\operatorname{read}(0)=b_\square$ and otherwise $\operatorname{read}(d)=d$. Detection is continuous on the real line and exact on the separated sets of valid encodings.

\paragraph{Running example.} Take $m_s=3$ and $B_s=8$. For $R_s=145/512$ we have $8R_s=2+17/64$. Since $17/64<3/7=U_s$, we obtain $E_2(R_s)=1$. Popping gives $17/64$, which represents the suffix $10$. The digit $2$ encodes the input symbol $1$.
\subsection{Two stacks and one machine transition}
\label{sec:A.2}
The top of the right stack holds the current tape cell, and the top of the left stack holds its nearest left neighbor. A transition therefore needs only the control state and the two leading digits. We compute one candidate update for each possible case and select the active case with a Boolean gate. The network evaluates all candidate expressions, so even inactive candidates must have fixed bounds.

\Statement{Lemma}{A.1}{Circuit for a fixed machine}{result:lem:A.1}Every fixed deterministic Turing machine admits a bounded real-vector representation of its configurations in fixed dimension, with an exact update given by a fixed finite rational ReLU circuit. The same conclusion holds for a fixed digital interpreter whose analog instructions belong to the fixed rational affine and ReLU instruction set of Section~\ref{sec:A.3}, provided its stated register bounds, stack validity, and Boolean control invariants hold.

\paragraph{Proof.} Use $x=(\chi,L_s,R_s,a_{\rm acc})$, with one-hot control $\chi$ and a separate acceptance coordinate. The left stack stores the cells to the left of the head, nearest first, and the right stack stores the current cell followed by the cells to its right. Read the old control and both stack tops. These three entries determine the applicable row of the fixed transition table. Denote the observed triple by $(a,u,v)$. For each candidate $(a,u,v)\in Q_M\times\{0,\ldots,m_s\}^2$, its indicator is
\[
T_{a,u,v}=\rho\bigl(\chi_a+E_u(L_s)+E_v(R_s)-2\bigr).
\]
Exactly one indicator equals $1$ on a valid input. For a nonhalting state $a$, read from the fixed transition table
\[
\delta(a,\operatorname{read}(v))=(q^+,d,D).
\]
For a halting state extend the next-state component by $\delta_{\rm state}(a,s)=a$ and use the identity stack candidate. Set $P_R=B_sR_s-v$, $P_L=B_sL_s-u$, and $b_u=\operatorname{read}(u)$. The candidate outputs are
\[
\begin{array}{c|cc}
D&Y_L&Y_R\\\hline
R&(d+L_s)/B_s&P_R\\
L&P_L&(b_u+(d+P_R)/B_s)/B_s\\
S&L_s&(d+P_R)/B_s
\end{array}
\]

On a right move, push the symbol just written onto the left stack and pop the old current cell from the right stack. On a left move, take the new current cell from the old left stack, supplying a blank for the unstored cell if that stack is empty. Every candidate uses the old configuration. To bound even the inactive rows, take $L_s,R_s\in[0,U_s]$. Then $|P_R|,|P_L|\le B_s U_s+m_s$ even for mismatched symbols. Bound each entry in the three rows above and the halting identity row in absolute value, and take a common rational upper bound $B_g$. For $|y|\le B_g$ and $z\in\{0,1\}$, set
\[
G_{B_g}(y,z)=\rho\bigl(y+B_g(z-1)\bigr)-\rho\bigl(-y+B_g(z-1)\bigr).
\]
This gate returns $y$ when $z=1$ and zero otherwise. Summing $G_{B_g}(Y,T)$ over the candidates gives each new stack. The new control is
\[
\chi^+=\sum_{a,u,v}T_{a,u,v}\,e_{\delta_{\rm state}(a,\operatorname{read}(v))}.
\]
Each term is a scalar multiple of a fixed unit vector. Let $Q_{\rm acc}$ be the set of accepting states and impose the invariant $a_{\rm acc}=\sum_{q\in Q_{\rm acc}}\chi_q$ on legal states. At this simultaneous update, the same branch indicators write the separate acceptance coordinate,
\[
a_{\rm acc}^+=\sum_{a,u,v:\ \delta_{\rm state}(a,\operatorname{read}(v))\in Q_{\rm acc}}T_{a,u,v}
=\sum_{q\in Q_{\rm acc}}\chi_q^+.
\]
Since the same indicators computed from the old state write the next control and the acceptance bit simultaneously, the bit becomes one on the very step that first enters $Q_{\rm acc}$. At a halt only the corresponding identity row is selected, preserving the control, stacks, and acceptance bit. For instance, with $R_s=145/512$ as above, reading $1$, writing $0$, and moving right into $q_1$ takes $(e_{q_0},0,145/512)$ to $(e_{q_1},1/8,17/64)$. A fixed multitape interpreter likewise reads a fixed number of stack tops and implements each analog instruction with the finite circuits of Section~\ref{sec:A.3}. One update thus preserves valid stacks and the specified ranges, and the circuit size is determined before the input is given. For two-stack constructions, see \cite{ref03,ref12}.\hfill$\square$

\subsection{Digital control, analog registers, and fixed multitape programs}
\label{sec:A.3}
The program has two ways to read data. Integers are finite symbol strings on digital work tapes, read one symbol at a time with the stack-top detectors above. A bounded real number can also occupy a fixed coordinate of the program state. The program can copy it, halve it, or add it to another number, but has no instruction that directly reads its binary digits. The source program specifies logical operations on these values. These descriptions give the logical action on the reference trajectory. Appendices~\ref{sec:J} and~\ref{sec:K.run} treat the finite coordinatewise computation and the recovery of the discrete target configuration.

We call a designated storage location in the logical vector a \emph{slot}. A slot in which the program holds a real number and operates on it directly is an \emph{analog register}, or \emph{analog slot}. For example, when summing a sequence, the program writes the partial sum to such a register and reads it on the next step to add another term.

The loader uses finitely many analog registers, fixed rational affine maps, copying, clearing, ReLU, absolute value, clipping, and Boolean selection. Each register has a fixed range that every instruction must preserve on valid source configurations. These are the analog instructions covered by Lemma~\ref{result:lem:A.1}. Boundedness alone does not imply that a real function has a finite ReLU circuit. Multiplication and division of unknown reals, variable-length integer arithmetic, and comparisons of arbitrary reals all require separate implementations.

The SAMPLE instruction passes a certified Boolean value to the digital control. Its logical input port $r$ must lie in $[0,1]$ at every source-transition boundary, including transitions on which SAMPLE is inactive. When SAMPLE is active, $r$ must additionally equal $0$ or $1$ exactly. To establish this stronger condition, earlier instructions must already have
placed the readout on a region where its value is identically zero or identically one. We call such a region a Boolean plateau. Given the old control indicator $\chi_{\rm SAMPLE}$, the stack-top indicators $E_i,E_j$, and the input $r$, define
\[
T_{i,j}^1=\rho(\chi_{\rm SAMPLE}+E_i+E_j+r-3),\qquad
T_{i,j}^0=\rho(\chi_{\rm SAMPLE}+E_i+E_j-r-2).
\]
On an inactive transition, $\chi_{\rm SAMPLE}=0$ and $E_i+E_j\le2$, so the two ReLU arguments are at most $r-1\le0$ and $-r\le0$, respectively. Both branches therefore vanish for every $r\in[0,1]$, including non-Boolean values. The global range is essential here. Values above one or below zero are inadmissible even when SAMPLE is inactive. On an active transition with matching stack tops, the outputs are $T_{i,j}^1=r$ and $T_{i,j}^0=1-r$. The active input is Boolean, so exactly one branch is selected. A mismatched pair has $E_i+E_j\le1$, and both branches again vanish. The order of operations is therefore essential. First establish a Boolean plateau, execute SAMPLE on a subsequent transition, and use the selected control state in the next instruction. SAMPLE requires no additional real-comparison oracle.

We sample in the length comparison and in decoding. The former uses $r=(v_{\rm len}+1)/2$, maintaining $v_{\rm len}\in[-1,1]$ and amplifying it to $\pm1$ before sampling. The latter uses $r=b_{\rm read}$, passing the residual encoding to a bit-read function with range $[0,1]$. Lemmas~\ref{result:lem:C.compare} and~\ref{result:lem:F.decode} prove the required separation margins.

Variable-length digital data occupy a fixed number of stacks, although the string lengths and running time can grow. For Appendix~\ref{sec:G.4}, we compile a fixed multitape loader directly. Each of its $k$ tapes uses two stacks. A branch tests the fixed set of $2k$ stack tops and the old control, for example by
\[
\rho\!\left(\chi_a+\sum_{\nu=1}^{2k}E_{u_\nu}(S_\nu)-2k\right).
\]
Each tape is updated by the formulas above, and all updates take effect simultaneously. The number of branches can be large but is independent of the input. During a query an identity update preserves both stack values on every caller-owned tape. An ordinary instruction that stays in place and writes a blank would turn an empty right stack into $b_\square/B_s$, changing the saved representation. The short-address tapes and the dedicated query tapes are fixed before compilation. Symbol moves, clearing previously used tape spans, and arithmetic loops are all charged step by step.
\subsection{A uniform compilation theorem for finite-control programs}
\label{sec:A.4}
We call the algorithm specified before compilation into a Transformer the \emph{source program}. It has finitely many control states, each with rules for updating data and selecting a successor state. The number and roles of the tapes and registers are also determined before compilation. An \emph{elementary transition} specifies one update. Its selection condition uses the control state, stack tops, and specified test outcomes at the start of the step. Its update formulas may use the old registers and observations already obtained by the read blocks of the current pass. The new data and control state are written simultaneously at the end of the step.

Names such as LENGTH and PREP designate routine entry points and, by extension, the routines themselves. A routine generally takes several elementary transitions. For instance, length recovery parses parameters, prepares thresholds, amplifies, and samples. Each operation may require one or more elementary control states. These states and the routine entry states belong to the same finite state set and share a one-hot representation $\pi$. In state $q$, $\pi_q=1$ and every other component is zero. All required states are fixed before compilation and reused on each iteration.

We distinguish a \emph{program loop} from the \emph{computation within an elementary transition}. A program can revisit a control state and execute a sequence of operations repeatedly. Under the hypotheses below, one pass of a fixed network implements one elementary transition, so a program loop runs over successive feedback passes. Within a pass, the network computes the candidate branch outputs in a fixed dependency order, then commits the update indicated by the selection signals. This single-step computation is a finite acyclic circuit. Further iterations require further full forward passes, with the same network depth and work coordinates. The following theorem gives sufficient conditions for such an implementation.

The next theorem specifies the rational matrices and their algebraic action on the logical data supplied to a step. The physical precision and stability of target transitions on the numerical trajectory are treated in Appendices~\ref{sec:J} and~\ref{sec:K.run}.

\Statement{Theorem}{A.U}{Compiling a finite-control program into a fixed network}{result:thm:fixed-control}
Consider a source program specified by elementary transition rules. Let $x$ denote the old persistent state needed in this step, including control coordinates, digital stack encodings, and analog registers. If the pass uses attention reads, let $a$ denote the fresh observations already obtained by the read blocks. Include a logical carrier $h=1$, preserved by every source rule and stored in unit scale. Each control phase specifies data formats and invariants. Let $\mathcal L$ be the set of legal states satisfying the requirements for their respective phases. Assume the following four conditions.

\begin{enumerate}[label=(\arabic*)]
\item \textbf{Fixed storage locations and uniform bounds on logical values.}
The numbers of control states, digital tapes, tape symbols, and analog registers are finite and fixed. Each tape is represented by two valid stacks. The stack strings can grow while the number of coordinates representing the stacks stays fixed. Every persistent coordinate and read port lies in a prescribed interval with rational endpoints independent of input length and step count. The coordinate values themselves need not be rational, and a fixed number of coordinates can store a variable number of bits.

\item \textbf{Each elementary rule admits a fixed finite computation.}
The set $\mathcal E$ of elementary transitions is finite. For each rule $e$, specify
\[
g_e(x,a)=\text{selector for rule $e$},\qquad
c_{e,r}(x,a)=\text{value assigned to $r$ by rule $e$}.
\]
Both are computed by predetermined finite acyclic circuits using only rational affine operations and $\rho(t)=\max\{t,0\}$. Each selector uses the old control for this step. On legal states and observations satisfying the read specification,
\[
g_e(x,a)\in\{0,1\},\qquad \sum_{e\in\mathcal E}g_e(x,a)=1.
\]
Thus exactly one rule is selected at each step. A halting or holding state has an identity rule that preserves the old values. For SAMPLE, one must first establish that the sampled port belongs to $[0,1]$ in every legal phase and equals exactly $0$ or $1$ whenever it is sampled, as in Section~\ref{sec:A.3}.

\item \textbf{Every branch computation is bounded, and the selected update preserves legality.}
Two properties must be verified separately. First, on the input ranges in condition~(1), every intermediate quantity in every selector and candidate circuit has a fixed rational bound. In particular, for every $e,r$ there is a fixed rational $B_{e,r}>0$ such that
\[
|c_{e,r}(x,a)-x_r|\le B_{e,r}.
\]
These bounds must cover inactive branches as well, since the fixed network evaluates them.

Second, the update actually selected and written back must map legal states to legal states, either preserving the current phase invariant or establishing the entry conditions of the next phase. This allows execution to continue. An inactive candidate may exceed the range permitted for a persistent coordinate provided that it satisfies the fixed bound above. Variable-length integer operations and loops must run as repeated elementary transitions. A multiplication or division on unbounded input lengths, or a loop of unbounded length, cannot be taken as a single-step circuit.

\item \textbf{Attention reads establish the required input to the computation.}
When attention observations are used, a separate proof must show that the fixed read blocks and their KV-cache rules supply the prescribed port values within their specified ranges. The read blocks use the fixed rational-parameter model of this paper. They must deliver to the computation chain a paired representation $\kappa P(v)$ with common positive scale, where $P(v)=(v,-v)$ and $\kappa>0$. The logical carrier is $h=1$, and the compiler work slots are clear.

The read must preserve the old control, the carrier, and every other old field needed in this step, writing new observations only to their designated ports. Candidate computations may therefore use observations acquired in the current pass, while the new control becomes available only after the update. Additional transformations, such as initialization, must also be shown to establish the same interface. Attention reads depend on the KV history and the physical scale. The theorem uses their verified outputs directly, without recomputing softmax in a ReLU circuit.
\end{enumerate}

Then a fixed-depth, fixed-width chain of standard POST-LN Transformer blocks can be constructed after the specified read blocks to implement each elementary transition exactly. A single set of fixed rational matrices contains all branches. The control signal selects the update to write back, and the matrices stay fixed. At the end of each pass the network simultaneously updates the data and control and clears the compiler work slots for reuse. Its dimensions are independent of the input length, the lengths of digital strings, and the iteration count.

The guarantee is stepwise. The program can continue on the same network as long as each read interface satisfies condition~(4). Each application must separately establish termination, the total step count, and any positive lower bound on the common physical scale that is uniform in time.

\paragraph{Proof.}
At the start of a pass the read blocks have supplied the old state $x$, the current observations $a$, and the carrier $h=1$ to the computation chain. First compute the selection bit $g_e$ of each rule and its candidate value $c_{e,r}$ for each destination. Process wires in dependency order and retain each computed value in its assigned work slot until all candidates are ready. This requires finite space because the set of rules and each circuit are fixed.

\paragraph{Committing the unique selected candidate.}
Write $y=c_{e,r}-x_r$. Condition~(3) gives a rational $B=B_{e,r}$ for which $|y|\le B$ throughout the input box. Let
\[
 G_B(y,g;h)=\rho(y+B(g-h))-\rho(-y+B(g-h)).
\]
When $h=1$, an inactive rule has $g=0$, making both ReLUs vanish. The selected rule has $g=1$, giving $\rho(y)-\rho(-y)=y$. Accumulate the changes coordinatewise,
\begin{equation}
\begin{aligned}
 \Delta_r&=\sum_{e\in\mathcal E}G_{B_{e,r}}\bigl(c_{e,r}-x_r,g_e;h\bigr),\\
 x_r^+&=x_r+\Delta_r .
\end{aligned}\label{eq:A.uniform-selection}
\end{equation}
By condition~(2) exactly one term corresponds to the selected rule $e_*$, so $x_r^+=c_{e_*,r}$. For any coordinate preserved by that rule, set $c_{e_*,r}=x_r$. The old state remains available throughout this computation. The final group writes all data and the successor control simultaneously and clears the work slots. The new control first selects a rule on the next pass.

\paragraph{Executing the pass in a normalized network.}
The common rational box of condition~(1) bounds the circuit inputs. Given $|z_j|\le M_j$, an affine map has output bounded in magnitude by $|b|+\sum_j|a_j|M_j$, and ReLU preserves this bound. Thus we can choose rational storage units at compile time for every wire, including the additional selection gates and summation wires. Write constants as $bh$ and the update for each dependency group as
\[
 H_\ell(v)=A_\ell v+D_\ell\rho(C_\ell v).
\]
Lemma~\ref{result:lem:A.2} gives the matrices for this group. The two LayerNorm formulas of Section~\ref{sec:A.5} transform $\kappa P(v)$ into $\kappa'P(H_\ell(v))$ with $\kappa'>0$, so consecutive groups compose directly. Condition~(4) supplies the first group with the correct read results and clear work slots. The final group delivers a state in $\mathcal L$ by condition~(3), with the work slots again clear. The same network can therefore be reused whenever the next read satisfies condition~(4). Induction on the number of steps executed gives the stepwise simulation. Loop counters reside on persistent tapes, and the network width and depth remain fixed throughout.\hfill$\square$

\Statement{Lemma}{A.C}{Composition and uniform compilation of local routines}{result:lem:A.compose}
Suppose a program consists of finitely many routines with fixed rules for calls, returns, and scheduling.
Each routine and each step connecting routines is specified by finitely many elementary transitions, whose selectors and candidate updates are fixed finite rational affine--ReLU circuits.
Each control state also has a predicate specifying the data that each slot must hold on entry to the state and the range of admissible values.
If the following three conditions hold, the entire program satisfies the four hypotheses of Theorem~\ref{result:thm:fixed-control}.

\begin{enumerate}[label=(\roman*)]
\item \textbf{Consistent storage conventions and uniform bounds.}
All routines share a fixed storage layout and agree on the encoding, units, and read/write conventions of each field.
The numbers of control states, digital tapes, analog registers, and backup slots are fixed. Each digital tape is represented by a pair of valid stacks, and calls and returns use only these preallocated slots.
All persistent coordinates and read ports have fixed rational bounds independent of input length and step count. These bounds cover every control phase, including temporarily idle slots and data retained for a caller.

\item \textbf{Correct elementary steps and complete transfers between routines.}
Under the current state predicate exactly one local rule is selected, and its update establishes the successor predicate.
On calls and returns, the required inputs occupy the agreed locations, data still needed are protected, and the workspace and return information are ready.
Copying, initialization, protection, and cleanup each have explicit elementary steps that establish their respective successor predicates and count toward the execution cost.
Program initialization establishes the predicate for the first state.
All SAMPLE ports stay in $[0,1]$ and equal exactly $0$ or $1$ whenever sampled.

\item \textbf{The read interface holds in a single final network.}
All routines use the same fixed rational-parameter read blocks and the full KV history maintained under the same rule.
For each read mode used by the program, the read blocks write the specified bounded observations to the designated ports, preserve the old control, the carrier, and data still needed in the step, and deliver a paired representation with common positive scale and clear compiler work slots to the computation chain.
Initialization establishes the interface, and calls and scheduling establish the conditions for the appropriate read mode.
These read properties are proved for the final complete storage layout, network parameters, and block order.
\end{enumerate}

One application of Theorem~A.U to the entire program thus gives one set of fixed network matrices shared by all routines.
Each network pass completes an elementary transition, and loops run by repeating the forward pass. The width, depth, and number of work slots are fixed.
If the read guarantee is conditional on a position budget or scale bound, the composition has the same condition.

\paragraph{Proof.}
Tabulate the control locations of all parts of the program. If the actions at one control location differ between waiting and capture, include the protocol flags with the control in the mode $q$. Since the table is finite, we can choose a common input box for the entire program. Index the old persistent state followed by the fresh observations, and let $[\ell_{q,r},u_{q,r}]$ bound coordinate $r$ in mode $q$. Take
\[
 \mathcal B=\prod_r[\min_q\ell_{q,r},\max_q u_{q,r}].
\]
Condition~(i) includes protected data and temporarily idle slots. Thus this box covers all legal phases of a call, and its rational endpoints are independent of the iteration count. This gives condition~(1) of Theorem~A.U.

\paragraph{Assembling the local branches into a program-wide control table.}
Suppose rule $e$ belongs only to mode $q$, where its local selector is $b_e$. Compute the mode indicator $\iota_q$ from the old control and protocol flags, then set
\[
 \bar b_e=\rho(b_e)-\rho(b_e-1),\qquad g_e=\rho(\iota_q+\bar b_e-1).
\]
In other modes $\iota_q=0$ and $0\le\bar b_e\le1$, so $g_e=0$. In mode $q$, $b_e$ is already Boolean and $g_e=b_e$. By condition~(ii), exactly one rule is selected in that mode. Use identity candidates for unwritten coordinates and an identity rule for halting. Condition~(ii) also gives the global range of the SAMPLE ports and their exact Boolean values at sampling. This proves condition~(2) of Theorem~A.U.

\paragraph{Induction from one local transfer to the next.}
Propagate bounds through each finite circuit, gate by gate, on the common box $\mathcal B$. If $C_{e,r}$ bounds the candidate magnitude and $M_r$ bounds the old magnitude, then $|c_{e,r}-s_r|\le C_{e,r}+M_r$, even for an inactive rule. Now consider the values actually written. Let $I_q(s)$ express the requirements for the control, valid stacks, registers, protected fields, and progress in mode $q$, and take
\[
 \mathcal L=\bigcup_q\{s:\ \iota_q(s)=1,\ I_q(s)\}.
\]
By (ii), initialization enters $\mathcal L$. An ordinary update establishes the next internal state's predicate. During a call or return, each step that copies arguments, protects results, resets, or clears storage likewise establishes its own successor predicate by (ii), until the specified data reach their destinations. An actual update therefore preserves $\mathcal L$, giving condition~(3) of Theorem~A.U. On the same final layout, read blocks, and cache, (iii) supplies the new observations, old state, and clear compiler work slots for this step, exactly as required by condition~(4). With all four conditions in place, apply Theorem~A.U once to the complete control table. If the read guarantee holds only within a given budget, the induction initially gives the stepwise conclusion within that same budget.\hfill$\square$

\paragraph{Entry, workspace ownership, and return conventions.}
\phantomsection\label{sec:A.workspace}
In the composition lemma, each routine must specify its inputs, outputs, writable work locations, and fields to preserve. A workspace is free when its previous user has returned and the caller permits it to be overwritten. It may still contain old values within the declared ranges. Before reading a work value for the first time, the routine must assign it from the current inputs or from a completed intermediate result. If another call would overwrite a result still needed, first copy that result outside its write set. A promise that a slot is zero on return requires an actual clearing transition. The compiler's single-step wires are cleared at every commit, whereas persistent slots used across passes may retain their values.

For a digital work tape one must specify the head position, end marker, and previously used span and charge for actual transfers, clearing, and resets. This allows each call site to be checked against the following sequence,
\[
 \text{current exit}\ \xrightarrow{\ \text{prepare arguments and protect live values}\ }\ \text{next entry}.
\]
The common pure-computation entry $\mathcal P$ for NoPE is specified by the \hyperref[sec:C.call-contract]{entry conventions in Appendix~C}. The \hyperref[sec:D.calling]{calling conventions} in Appendix~\ref{sec:D} and the \hyperref[sec:G.interface-audit]{table of transfers} in Appendix~\ref{sec:G.1} verify the requirements at individual call sites.

\paragraph{Matrix implementation of a single dependency group.}
\Statement{Lemma}{A.2}{Compilation by dependency groups}{result:lem:A.2}A fixed finite rational ReLU circuit $F$ on a fixed rational input box can be implemented by a fixed number of standard POST-LN blocks, applying it once per pass to the paired representation. If $|x_r|\le M_r$, choose a fixed
rational unit $\eta_r=1/\max\{1,M_r\}$ and store $s_r=\eta_r x_r$. Boolean coordinates and the carrier $h=1$ retain unit scale. The transformed circuit is $S_{\rm unit}F(S_{\rm unit}^{-1}s)$, where $S_{\rm unit}=\operatorname{diag}(\eta_r)$. Interval propagation bounds its work wires and inactive candidates for a single evaluation. The source program must independently preserve its prescribed ranges at transition boundaries throughout its loops.

\prooftext Given circuit input $x$, place $s=S_{\rm unit}x$ in the persistent coordinates, clear the work coordinates for this pass, and insert the carrier $h=1$. Process groups in wire dependency order. Each group reads existing coordinates only and stores its outputs where the next group can read them. Its map has the form
\begin{equation}
H_\ell(v)=A_\ell v+D_\ell\rho(C_\ell v),\label{eq:A.2}
\end{equation}
where $A_\ell\in\mathbb Q^{p\times p}$, $C_\ell\in\mathbb Q^{r_\ell\times p}$, and $D_\ell\in\mathbb Q^{p\times r_\ell}$. Constants are multiples of the carrier, and its row is preserved, so $H_\ell(cv)=cH_\ell(v)$ for $c>0$. Preserve the old control and state until the final simultaneous commit,
\[
\operatorname{commit}\circ H_g\circ\cdots\circ H_1(s,0,1)
=\bigl(S_{\rm unit}F(S_{\rm unit}^{-1}s),0,1\bigr).
\]
For instance, if the output of one gate is the ReLU input to the next, place the gates in consecutive dependency groups and pass the intermediate result in a work coordinate. A program loop returns to the next pass after the final commit and reuses the same groups on each iteration.

\paragraph{Implementation with a standard residual connection.} Let $J=[I_p\ 0]$, $P_{\rm mat}=[I_p;-I_p]$, and $H(v)=Av+D\rho(Cv)$. For a fixed positive rational $K$, take
\begin{equation}\begin{gathered}
W_1=\begin{bmatrix}J\\-J\\CJ\end{bmatrix},\qquad
W_2=P_{\rm mat}\begin{bmatrix}KA-I_p&-(KA-I_p)&KD\end{bmatrix},\qquad b_1=b_2=0.
\end{gathered}\label{eq:A.3}\end{equation}
The three row blocks of $W_1$ extract $v,-v,Cv$ from the paired vector. Subtracting the ReLU outputs of the first two recovers $v$, so $W_2$ combines them into $(KA-I_p)v$. The last block supplies $KD\rho(Cv)$. Multiplication by $P_{\rm mat}$ writes the positive and negative halves. Thus
\[
W_2\rho(W_1P(v))=P(KH(v)-v),\qquad P(v)+W_2\rho(W_1P(v))=KP(H(v)).
\]
The FFN subtracts one copy of $v$, which the residual restores. The dimensions of $W_1,W_2$ are $(2p+r)\times2p$ and $2p\times(2p+r)$, respectively. Zero padding gives all groups the same maximum width. A pure-computation block sets its attention output to zero. A read block supplies its post-attention paired vector to the group. Section~\ref{sec:A.5} gives the common scale after the two LayerNorms, so the next group can read coordinates in the same way. Every matrix row has rational entries. If all final row coefficients are dyadic, including the reciprocals of separation gaps, then the resulting matrices are dyadic as well.

\paragraph{Matrix rows for an output coordinate.}
Let $e_h$ select the carrier $x_h=1$. Updating an ordinary slot $r$ requires changing only the rows specified below. All other coordinates use the identity update. When a group is written as $(M,C,D)$ below, substitute $A=M$ into \eqref{eq:A.3}.

For an affine assignment $x_r^+=\ell^Tx$, take
\[
A=I_p+e_r(\ell^T-e_r^T),\qquad C,D\text{ empty}.
\]
Copying, clearing, assigning a constant, and retaining the old value use $\ell=e_j,0,ce_h,e_r$, respectively. Distinct target rows can be replaced simultaneously. For $x_r^+=\rho(\ell^Tx)$, take $A=I_p-e_re_r^T$, $C=\ell^T$, and $D=e_r$.
For fixed rationals $l<u$, clipping has the homogeneous form $lx_h+\rho(\ell^Tx-lx_h)-\rho(\ell^Tx-ux_h)$, implemented by
\[
A=I_p-e_re_r^T+le_re_h^T,\qquad
C=\begin{bmatrix}\ell^T-le_h^T\\\ell^T-ue_h^T\end{bmatrix},\qquad D=[\,e_r\ {-e_r}\,].
\]

In particular, a test with fixed separation uses $\operatorname{clip}_{[0,1]}((y-a)/(b-a))$ for fixed rationals $a<b$. Its value is exactly zero for $y\le a$ and exactly one for $y\ge b$. This output may control a branch only after the promised separation has been established. For a runtime-dependent separation, we iterate a fixed clipping update a provably sufficient number of times with the same weights.

For a Boolean selector $b\in\{0,1\}$ and a fixed rational bound $|y|\le B$, use
\[
G_B(y,b;x_h)=\rho(y+B(b-x_h))-\rho(-y+B(b-x_h)).
\]
For logical $x_h=1$ the output is zero or $y$, and a common positive rescaling preserves this identity. With $y=\ell^Tx$ and $b=x_j$, assignment through the gate uses
\[
A=I_p-e_re_r^T,\qquad
C=\begin{bmatrix}\ell^T+Be_j^T-Be_h^T\\-\ell^T+Be_j^T-Be_h^T\end{bmatrix},\qquad D=[\,e_r\ {-e_r}\,].
\]
A conditional assignment takes the form $x_r^+=x_r+G_B(y-x_r,b;x_h)$. Use $A=I_p$, replace $\ell^T$ by $\ell^T-e_r^T$, and choose $B$ to bound the difference, including on inactive branches. The formulas for exact Boolean selection require bounded $y$ and a Boolean selector.

For a gate $g_\alpha=\rho(\sum_jc_{\alpha j}x_j)$ stored in $w_\alpha$ with fixed unit $s_\alpha>0$, set $C_{\alpha j}=c_{\alpha j}$ and $D_{w_\alpha,\alpha}=s_\alpha$, clearing the target rows in $A$. Later reads divide the coefficient by $s_\alpha$. To form a linear combination, put its coefficients in the same row of $D$. These rows specify the matrices for each group. A final affine commit replaces the persistent coordinates with the computed results and clears the work slots for the next pass.\hfill$\square$

\paragraph{The acceptance coordinate in the final output rows.} Let $e_a$ select the acceptance coordinate and set $u_{\rm acc}=\sum_{q\in Q_{\rm acc}}e_{\chi_q}$. If the final group $H_c(v)=A_cv+D_c\rho(C_cv)$ already outputs the next control, replace only its acceptance row by setting
\[
R_{\rm acc}=I_p-e_ae_a^\top+e_au_{\rm acc}^\top,\qquad
\widetilde A_c=R_{\rm acc}A_c,\quad\widetilde D_c=R_{\rm acc}D_c,\quad\widetilde C_c=C_c.
\]
Using the same old input and gates, this writes the sum of the relevant next-control outputs and requires no new ReLU, wire, or dependency group. Equation~\eqref{eq:A.3} overwrites the old acceptance coordinate. If the next-control increments have been stored before the commit, the row reads $\sum_{q\in Q_{\rm acc}}(\chi_q+\Delta\chi_q)$, using the reciprocal of the storage unit on the increment wires. Appendix~\ref{sec:E.2} gives the NoPE specialization. The carrier, workspace clearing, and other output rows are preserved.
\subsection{Both LayerNorms preserve the logical update}
\label{sec:A.5}
It remains to check the two normalizations in each block. Pairing makes the mean zero, and the carrier-based circuit scales all logical fields together. Thus each normalization changes only the common physical scale. We compute that change explicitly with the positive stabilization term included.

Pure-computation blocks use a zero attention output projection. The read blocks in Appendices~\ref{sec:B} and~\ref{sec:C} handle nonzero attention separately. Since $P(v)$ has mean zero and $\|P(v)\|_2^2=2\|v\|_2^2$, the first LayerNorm maps $\kappa P(v)$ to
\[
\lambda P(v),\qquad \lambda=\frac{\kappa}{\sqrt{\kappa^2\|v\|_2^2/p+\varepsilon}}.
\]
The FFN with its residual gives $\lambda KP(H(v))$, and the second LayerNorm yields
\[
\kappa'P(H(v)),\qquad\kappa'=\frac{\lambda K}{\sqrt{(\lambda K)^2\|H(v)\|_2^2/p+\varepsilon}}>0.
\]

The logical update is exactly $v\mapsto H(v)$. The scale identities above hold without assuming homogeneity of LayerNorm with positive $\varepsilon$. We track the inverse squared scale because its update is affine in the previous inverse squared scale. With $c=\kappa^{-2}$ we obtain
\begin{equation}
c'=\frac{\|H(v)\|_2^2}{p}+\frac{\varepsilon}{K^2}\left(\frac{\|v\|_2^2}{p}+\varepsilon c\right).\label{eq:A.4}
\end{equation}
Each block thus supplies a paired vector with a carrier to the next block. The scales are positive at every finite step. To obtain a fixed positive gap in the acceptance readout over runs of arbitrary length, the recurrence must also account for changes in norm caused by fresh reads. Appendices~\ref{sec:B.3} and~\ref{sec:C.5} give this induction for the two loaders. Appendix~\ref{sec:E} further uses the specific scale to calibrate queries. For common scales and homogeneous circuits, see \cite{ref01,ref11}.

Compute the scale in the final layout including the acceptance row. The bit occupies an existing unit-scale coordinate, equals zero or one in legal states, and contributes at most one to the squared norm of the half-vector. The replacement acceptance row reuses the existing next-control increments and adds no intermediate wires or feedback positions. Choose the perfect square $p$ and the gain $K$ after fixing the entire circuit. The numerical simulation uses constants calculated from these complete matrices, with $\|R_{\rm acc}\|_{2\to2}\le\sqrt{1+|Q_{\rm acc}|}$.

\subsection{Basic operations used in the subsequent constructions}
\label{sec:A.operations}
The table lists the basic operations needed below and the results that justify them. Each uses a fixed number of work coordinates under the range and precision conditions stated here and in the cited lemmas. Integers occupy variable-length digital records, and each work tape is represented by two stack coordinates.

{\small
\begin{longtable}{@{}L{.18\linewidth}L{.56\linewidth}L{.18\linewidth}@{}}
\toprule Operation & Conditions and conclusion & Justification\\\midrule\endfirsthead
\toprule Operation & Conditions and conclusion & Justification\\\midrule\endhead
Writing and clearing & Write a fixed rational or the value of an existing coordinate to a designated coordinate, clear a coordinate, or clip a bounded value to a fixed interval. & Lemma~\ref{result:lem:D.control}\\
Stacks and tape heads & Identify the top symbol, push and pop, read and write the current cell, and move the head. & Sections~\ref{sec:A.1}--\ref{sec:A.2}, Lemma~\ref{result:lem:G.digital}\\
Integer variables and records & Initialize an integer variable at a reserved location, copy or replace a variable-length record, clear the old record, and restore the prescribed head position. & Lemma~\ref{result:lem:G.digital}\\
Integer arithmetic & Perform exact integer addition, subtraction, multiplication, shifts, and comparison. Compute quotient and remainder for a nonzero divisor. & Lemma~\ref{result:lem:G.digital}\\
Conditional transitions & Select a successor using the old control and digital symbols. Any analog port used lies in $[0,1]$ in every legal phase and equals exactly $0$ or $1$ whenever it is sampled. & Lemma~\ref{result:lem:D.control}\\
Intervals and rounding & Compute an enclosure of the true value with rational endpoints or round to a dyadic grid in a specified direction. & Lemmas~\ref{result:lem:G.digital} and~\ref{result:lem:G.certified-eval}\\
Digital exponential & Given a digitally encoded dyadic rational $z\in[-1,1]$, return an enclosure of $\mathrm e^z$ to the requested precision. & Lemma~\ref{result:lem:G.exp}\\
Digital square root & Given a digitally encoded nonnegative rational, use bisection to enclose its square root to the requested precision. & Lemma~\ref{result:lem:G.certified-eval}\\
Digital coefficient times analog value & Given a finite binary fraction $d$ and an analog value $X$ with $|d|,|X|\le1$, compute $dX$ exactly. & Lemma~\ref{result:lem:D.horner}\\
Analog squaring and multiplication & Approximate $X^2$ for $X\in[0,1]$ and $XY$ for $X,Y\in[-1,1]$. On inputs in $[0,1]$, both operations can return a lower approximation to the specified precision. & Lemmas~\ref{result:lem:D.square}--\ref{result:lem:D.square-lower}\\
\bottomrule
\end{longtable}}

The implementations specify the ranges of the work coordinates, the properties of the outputs, and the data to preserve. Lemma~\ref{result:lem:D.compose} gives and proves the conditions for composing them. With a fixed control graph and fixed call depth, the temporary coordinates needed at each level can be allocated in advance and reused in loops. Thus the total number of work coordinates is independent of the record bit lengths and requested precision. Reads, writes, and iterations count toward the computational cost.

Each application must satisfy the range, precision, and preservation conditions of the corresponding lemma and establish the input conditions for the next step. Error estimates for composite computations are given in the respective constructions. For instance, one-sided multiplication returns a lower approximation to the true product, and its accumulated error must still be bounded over repeated iterations. Corollary~\ref{result:cor:C.pure} gives the read interface for ordinary NoPE steps, and Appendix~\ref{sec:E} treats waiting and capture. Section~\ref{sec:G.1} verifies the common coordinate layout and the read conditions on the same network required by Lemma~\ref{result:lem:A.compose}.

\subsection{Target updates with separated stack tests}
\label{sec:A.robust-run}
Write $B=B_s$, $U=U_s$ and $\alpha=(1-U)/4$. In the target simulator,
use the following top detectors in place of those in~\eqref{eq:A.1}:
\[
 \begin{aligned}
 H_k^*(z)&=\operatorname{clip}_{[0,1]}
 \left(\frac{Bz-(k-1+U+\alpha)}{1-U-2\alpha}\right)
 &&(1\le k\le m_s+1),\\
 E_0^*&=1-H_1^*,\qquad E_k^*=H_k^*-H_{k+1}^*
 &&(1\le k\le m_s).
 \end{aligned}
\]
For a legal stack value $S$, each threshold sees either
$BS\le k-1+U$ or $BS\ge k$. Thus throughout $|z-S|\le\alpha/(2B)$
the indicators are exactly the top indicators of $S$. On a candidate
with old top $d$, take $P_0(z)=0$ and $P_d(z)=Bz-d$ for $d\ge1$.
Use $P_u(L_s)$ and $P_v(R_s)$ in the two-stack transition table of
Section~\ref{sec:A.2}, including when the head moves into an unstored cell.
The halting row still preserves both stacks. Choose the selection-gate bounds
on the enlarged box $[-\alpha/B,U+\alpha/B]^2$, using the affine
candidate formulas on every row. These changes preserve the exact transition
on every legal stack. They use the same gates and dependency groups as the
original target branch. The loader's digital work tapes keep their original
stack detectors.

\paragraph{Writing the target control and clearing the other fields.}
Let $w$ denote the proposed half-vector after a simultaneous commit.
Write $h=w_h$, $T=\sum_q w_{\chi_q}$ and put
\[
 R_h(x)=\rho(2x-h/2)-\rho(2x-3h/2),\qquad
 D(y,T)=\rho(y-8T)-\rho(-y-8T).
\]
Define a homogeneous map $H$ by preserving $h,L_s,R_s$ and setting
\[
 H_{\chi_q}(w)=R_h(w_{\chi_q}),\qquad
 H_{\rm ACCEPT}(w)=\sum_{q\in Q_{\rm acc}}R_h(w_{\chi_q}),\qquad
 H_j(w)=b_j h+D(w_j-b_jh,T)
\]
on the remaining indices $j$. In the NoPE layout $b_a=1$ for the
initialization flag. In the geometric layout $b_{\tau_{\rm RUN}}=1$.
All other $b_j$ are zero. Here the subscript $a$ denotes the initialization flag of the NoPE layout. On a reference NoPE loading commit strictly
before handoff, $\chi=\mathrm{ACCEPT}=0$ and $D(y,0)=y$, so $H(w)=w$.
At a target commit, suppose $h>0$, the control ratios are within $1/8$
of their prescribed Boolean values, $T>h/2$, and $|w_j-b_jh|<2h$
on the remaining indices. The control rows then return exactly zero
or $h$ and the other designated rows return exactly $b_jh$.
For fixed width these strict inequalities contain a neighborhood of every
legal target commit; closeness of the entire control vector also ensures
the separate condition on $T$.

\paragraph{Pairing the final residual on every input.}
Write the desired half-vector map as $F(v)=Av+D_*\rho(Cv)$.
The preceding cleaning map is of this form, as is its composition with a
linear commit on its input. For $d=2p$, let $U_{\pm}=[I_p\ {-I_p}]/2$ extract the half-difference and let
$P_{\rm mat}=[I_p;-I_p]$. Set
\[
 W_1=\begin{bmatrix}I_d\\-I_d\\ CU_{\pm}\end{bmatrix},\qquad
 W_2=\begin{bmatrix}KP_{\rm mat}AU_{\pm}-I_d&
 I_d-KP_{\rm mat}AU_{\pm}&KP_{\rm mat}D_*\end{bmatrix},
 \qquad b_1=b_2=0 .
\]
The identity $\rho(z)-\rho(-z)=z$ gives
$z+W_2\rho(W_1z)=KP_{\rm mat}F(U_{\pm}z)$ for every physical input $z$.
In particular, the residual just before the last normalization is exactly
paired even when the incoming coordinates have been rounded separately.
Appendix~\ref{sec:J} computes this residual by rational arithmetic.
It normalizes all coordinates with the same positive approximate denominator
and writes them on the same grid. A zero positive slot is written as zero,
and a slot equal to the positive carrier is written identically to the carrier.
The two rounded halves of a pair sum to at most a fixed multiple of
$2^{-q_i}$ in absolute value, by~\eqref{eq:J.1} and the storage budgets of
Appendix~\ref{sec:J}. This also allows for the final persistent write.
In the target neighborhood, fixing the actual positive carrier and the two
actual positive stack-to-carrier ratios therefore gives a paired target
vector within $C_T2^{-q_i}$ of the stored vector, for a fixed $C_T$.

\paragraph{A scale margin for the target steps.}
On a clean target row use the correct discrete fields and allow each logical
stack value to vary in a sufficiently small fixed neighborhood of its legal
value. For the correct branch each intermediate logical update is a fixed
continuous piecewise-affine map. The legal stacks have compact closure,
the legal boundary vectors have squared half-norm at most $p$, and there
are finitely many groups. Shrinking the neighborhood therefore bounds
every squared logical half-norm by $2p$; it can also be chosen inside the
top-detector plateaus. In the NoPE clean row the two read increments vanish.
In a geometric clean row its read increment has squared half-norm at most
$2$ and occupies the cleared observation slots (Section~\ref{sec:B.standard-run}).
Consequently, if $c=\kappa^{-2}\le16$ at entry,~\eqref{eq:A.4} and the
geometric read recurrence~\eqref{eq:B.27} both give
\[
 c'\le 2+\frac{\varepsilon}{K^2}\{2+16(1+\varepsilon)\}.
\]
In both constructions choose the fixed integer gain to satisfy the previous
requirements and $K^2\ge\varepsilon\{2+16(1+\varepsilon)\}$.
Thus a clean row starting at scale at least $1/4$ has block-output scales
at least $1/\sqrt3>1/2$. This fixed slack permits the local coordinatewise
errors used in Appendix~\ref{sec:K.run}.

\section{Input loading with positional encoding}
\label{sec:B}
At EOS, the PE loader must place the input on the target machine's right stack. The stack encoding is a geometrically weighted sum of nonzero symbol digits, so attention can construct its numerator directly. Softmax also introduces a common denominator. A second channel reads from BOS and serves as a reference with the same denominator.

We call the BOS readout the \emph{anchor observation}. The carrier is a coordinate with logical value one. Writing the anchor observation into the carrier coordinate and the scaled input observation into the right-stack coordinate makes their logical ratio the desired stack value. This encoding requires no division by the network.
\paragraph{State evolution.} At EOS the active fields undergo the transitions
\[
(e=1;h=R_s=0)\longrightarrow(e=1,u_N,u_B;h=R_s=0)
\longrightarrow(h=u_B,R_s=m_su_N).
\]
At a common scale, the final state represents logical values $h=1,R_s=S_w$. The two LayerNorm formulas below give the physical scale factor. The same $u_B$ also initializes the machine control, so no division is needed.

Appendices~\ref{sec:B.1}--\ref{sec:B.3} derive the logical action and the reference scale estimates from the embeddings, attention parameters and update matrices. Section~\ref{sec:B.standard-run} gives the coordinatewise decoder, its accuracy at EOS, and its target update on the actual frozen cache.
\subsection{Embeddings, attention parameters, and observations}
\label{sec:B.1}
Fix the target machine and the register layout of Appendix~\ref{sec:A}. Choose a perfect-square half-width $p=r_h^2$ for a positive integer $r_h$, and use two attention heads of width $p$. Let $e_1,\ldots,e_p$ be the standard basis for the half-vector space. Reserve five half-vector coordinates for EOS, BOS, the input digit, and two observations. The raw half-vectors are $e_1$ at EOS, $e_2$ at BOS, and $(1+w_j)e_3/m_s$ at input bit $j$. All persistent program coordinates are initially zero. Add the common mode $c_i\mathbf1_{2p}$ with $c_i=-(i-1)\log B_s$. Choose $p$ large enough for this fixed layout and set the hidden width to $d=2p$. All vectors are column vectors. The coordinates are
\begin{equation}
P(r)=\begin{bmatrix}r\\-r\end{bmatrix},\qquad
r=\begin{bmatrix}e\\b\\v\\u_N\\u_B\\\xi\end{bmatrix}\in\mathbb R^p.\label{eq:B.1}
\end{equation}
The first five coordinates are the EOS marker, BOS marker, input digit, and two read coordinates (or slots). They supply temporary inputs to initialization. Program coordinates hold the data that must persist after loading. The vector $\xi$ collects the program coordinates in the following fixed order.
\[
\xi=\begin{bmatrix}h\\L_s\\R_s\\\chi\\\tau_{\rm phase}\\a_{\rm acc}\\\omega\end{bmatrix},\qquad
\chi=\begin{bmatrix}\chi_{q_0}\\\chi_{q_1}\\\vdots\\\chi_{q_{m_q-1}}\end{bmatrix},\qquad
\tau_{\rm phase}=\begin{bmatrix}\tau_{\rm INIT}\\\tau_{\rm RUN}\\\tau_{\rm aux}\end{bmatrix}.
\]
The machine control $\chi$ uses $m_q$ coordinates and $\tau_{\rm phase}$ uses $m_\tau$ program-phase coordinates. The acceptance bit $a_{\rm acc}$ is separate, and $\omega\in\mathbb R^{m_w}$ contains the compiler work slots and padding. The block $\tau_{\rm aux}\in\mathbb R^{m_\tau-2}$ collects the remaining phases and is empty when $m_\tau=2$. Thus $p=9+m_q+m_\tau+m_w$. The geometric construction may take $m_\tau=2$ when it needs only INIT and RUN. Any additional finite set of phases is fixed before choosing the width. Coordinate indices start at one in the positive half.
\begin{longtable}{L{0.22\textwidth}L{0.37\textwidth}L{0.33\textwidth}}
\toprule Coordinate(s)&Indices&Initial logical meaning\\\midrule\endfirsthead
\toprule Coordinate(s)&Indices&Initial logical meaning\\\midrule\endhead

$e,b,v,u_N,u_B$&$1,2,3,4,5$&Raw markers, digit, observations\\
$h,L_s,R_s$&$6,7,8$&Carrier, left stack, right stack\\
$\chi$&$9,\ldots,8+m_q$&First entry is the initial state $q_0$\\
$\tau_{\rm phase}$&$9+m_q,\ldots,8+m_q+m_\tau$&First two entries are INIT and RUN\\
$a_{\rm acc}$&$9+m_q+m_\tau$&ACCEPT\\
$\omega$&$10+m_q+m_\tau,\ldots,p$&Work slots and padding\\\bottomrule
\end{longtable}
Below, $e_h,e_{R_s},e_{\chi_{q_0}},e_{\tau_{\rm INIT}},e_{\rm ACCEPT}$ denote the corresponding standard basis vectors. Each positive coordinate $r$ is paired with negative coordinate $p+r$. Appendix~\ref{sec:C} specifies a separate NoPE layout with its own indexing convention.

\paragraph{Embeddings and positional encoding.} Let $e_1,\ldots,e_p$ be the standard basis for the half-vector space, $m_s$ the size of the fixed tape alphabet, and $B_s=2m_s+2$. Assign digits $1,2$ to input symbols $0,1$, respectively. With embedding columns ordered as BOS, $0$, $1$, EOS, take
\begin{equation}
E_{\rm tok}=\begin{bmatrix}R_{\rm tok}\\-R_{\rm tok}\end{bmatrix},\qquad
R_{\rm tok}=\begin{bmatrix}
0&0&0&1\\1&0&0&0\\0&1/m_s&2/m_s&0\\0&0&0&0\\0&0&0&0\\\multicolumn{4}{c}{0_{(p-5)\times4}}
\end{bmatrix}.\label{eq:B.2}
\end{equation}
Thus $\operatorname{emb}(\mathrm{BOS})=P(e_2)$, $\operatorname{emb}(0)=P(e_3)/m_s$, $\operatorname{emb}(1)=2P(e_3)/m_s$, and $\operatorname{emb}(\mathrm{EOS})=P(e_1)$. All raw read and program slots, including the carrier, are zero. Write the four token half-vectors as $r_t^{\rm tok}$ to distinguish them from the position-indexed $r_i$ below,
\[
r_{\rm BOS}^{\rm tok}=\begin{bmatrix}0\\1\\0\\0\\0\\0_{p-5}\end{bmatrix},\quad
r_0^{\rm tok}=\begin{bmatrix}0\\0\\1/m_s\\0\\0\\0_{p-5}\end{bmatrix},\quad
r_1^{\rm tok}=\begin{bmatrix}0\\0\\2/m_s\\0\\0\\0_{p-5}\end{bmatrix},\quad
r_{\rm EOS}^{\rm tok}=\begin{bmatrix}1\\0\\0\\0\\0\\0_{p-5}\end{bmatrix}.
\]
The full embeddings are
\[
\operatorname{emb}(t)=\begin{bmatrix}r_t^{\rm tok}\\-r_t^{\rm tok}\end{bmatrix}
\quad(t\in\{\mathrm{BOS},0,1,\mathrm{EOS}\}),\qquad
\xi_{\rm raw}=\begin{bmatrix}0\\0\\0\\0_{m_q}\\0_{m_\tau}\\0\\0_{m_w}\end{bmatrix}.
\]
In particular, the raw carrier has $h=0$, and the machine control and program phase are zero. The EOS FFN will initialize them.

For $w=w_1\cdots w_n$, let $N=n+2$. The raw base inputs are $z_i=P(r_i)$, where
\[
r_1=e_2,\qquad r_{j+1}=\frac{1+w_j}{m_s}e_3\ (1\le j\le n),\qquad r_N=e_1.
\]
Generated positions use the full hidden-state feedback rule $z_i=y_{i-1}$. If $y_{i-1}=\kappa P(s)$, then $r_i=\kappa s$. Appendix~\ref{sec:B.2} ensures that its first five coordinates are zero. At both raw and generated positions, adding the positional encoding gives
\begin{equation}
c_i=-(i-1)\log B_s,\qquad h_i^{(0)}=P(r_i)+c_i\mathbf1_{2p}
=\begin{bmatrix}r_i+c_i\mathbf1_p\\-r_i+c_i\mathbf1_p\end{bmatrix}.\label{eq:B.3}
\end{equation}
\paragraph{Attention parameters.} Let $r_i$ denote the base half-vector at position $i$. Write $b_1,\ldots,b_p$ for the standard basis of the head space $\mathbb R^p$ to distinguish it from the half-vector basis $e_1,\ldots,e_p$. The first head has constant query $q_i=r_hb_1$, key $k_j=c_jb_1$, and value $v_j=(r_j)_3b_1+(r_j)_2b_2$. The key is obtained by projecting onto the mean, and the value by taking paired differences. These matrices are rational. A query bias compensates for the head-width factor. The corresponding
affine projections, with $q_i=W_Q^{(1)}h_i^{(0)}+b_Q^{(1)}$, are
\begin{equation}W_Q^{(1)}=0_{p\times2p},\qquad b_Q^{(1)}=r_hb_1,\label{eq:B.4}\end{equation}
\begin{equation}W_K^{(1)}=\frac1{2p}\begin{bmatrix}\mathbf1_p^T&\mathbf1_p^T\\0_{(p-1)\times p}&0_{(p-1)\times p}\end{bmatrix},\qquad b_K^{(1)}=0_p,\label{eq:B.5}\end{equation}
\begin{equation}W_V^{(1)}=\frac12\begin{bmatrix}e_3^T&-e_3^T\\e_2^T&-e_2^T\\0_{(p-2)\times p}&0_{(p-2)\times p}\end{bmatrix},\qquad b_V^{(1)}=0_p.\label{eq:B.6}\end{equation}
All three projection matrices have shape $p\times2p$. The $Q,K,V$ projections and biases of the second head are zero, so $o_i^{(2)}=0$. Concatenate the outputs in the order $\operatorname{Concat}(o_i^{(1)},o_i^{(2)})$ and take
\begin{equation}
T=[\,e_4\ e_5\ 0_{p\times(p-2)}\,],\qquad W_O=\begin{bmatrix}T&0_{p\times p}\\-T&0_{p\times p}\end{bmatrix}\in\mathbb Q^{2p\times2p}.\label{eq:B.7}
\end{equation}
The output bias is zero. Equation~\eqref{eq:B.7} writes the two active components of the first head into slots 4 and 5 and their negative counterparts. For any source position $\ell$ in \eqref{eq:B.3}, the mean and difference projections give
\[
\frac1{2p}[\,\mathbf1_p^T\ \mathbf1_p^T\,]h_\ell^{(0)}=c_\ell,\qquad
\frac12[\,I_p\ {-I_p}\,]h_\ell^{(0)}=r_\ell.
\]
Substitution into \eqref{eq:B.4}--\eqref{eq:B.6} gives the physical query, key, and value,
\begin{equation}q_i=r_hb_1,\qquad k_\ell=c_\ell b_1,\qquad v_\ell^{\rm head}=(r_\ell)_3b_1+(r_\ell)_2b_2.\label{eq:B.8}\end{equation}
Since $\sqrt p=r_h$, the causal mask that includes the current position gives
\begin{equation}
\frac{q_i^Tk_\ell}{\sqrt p}=c_\ell,\qquad
\alpha_{i\ell}=\frac{B_s^{-(\ell-1)}}{Z_i},\qquad
Z_i=\sum_{r=0}^{i-1}B_s^{-r}\quad(\ell\le i).\label{eq:B.9}
\end{equation}
The rational bias $b_Q^{(1)}$ compensates exactly for the square-root head-width factor. All entries of the embeddings, projections, and biases are fixed rationals. The term $\log B_s$ occurs only in the external position function.

\paragraph{Observations and residual.} Input bit $j$ is at position $j+1$, and BOS is at position one. The raw first-layer keys and values are cached before cleanup. Generated positions have zero digit and BOS slots. Thus, for every $i\ge1$, the first head outputs
\begin{equation}o_i^{(1)}=u_N^{(i)}b_1+u_B^{(i)}b_2,\label{eq:B.10}\end{equation}
\begin{equation}
u_N^{(i)}=\frac1{m_sZ_i}\sum_{j=1}^{\min\{n,i-1\}}(1+w_j)B_s^{-j},\qquad u_B^{(i)}=\frac1{Z_i}.\label{eq:B.11}
\end{equation}
The empty sum is zero. The observation vector used in Section~\ref{sec:4} is $a_i=u_N^{(i)}e_4+u_B^{(i)}e_5$. Equations~\eqref{eq:B.7} and~\eqref{eq:B.10} give the attention output and residual,
\begin{equation}W_O\operatorname{Concat}(o_i^{(1)},o_i^{(2)})=P(a_i),\label{eq:B.12}\end{equation}
\begin{equation}x_i:=h_i^{(0)}+W_O\operatorname{Concat}(o_i^{(1)},o_i^{(2)})=P(r_i+a_i)+c_i\mathbf1_{2p}.\label{eq:B.13}\end{equation}
Equation~\eqref{eq:B.13} is the residual used in Appendix~\ref{sec:B.2}. At a generated position, $r_i$ already includes the feedback scale, while $a_i$ comes from historical keys and values that are never overwritten.
The two terms are added directly. At EOS, write $u_N=u_N^{(N)}$ and $u_B=u_B^{(N)}$ and define the input-stack encoding by
\begin{equation}
S_w=\sum_{j=1}^n(1+w_j)B_s^{-j},\qquad u_N=\frac{S_w}{m_sZ_N},\qquad u_B=\frac1{Z_N}.\label{eq:B.14}
\end{equation}
The geometric-series bound and the range of the values imply
\begin{equation}
0\le u_N\le1,\qquad b_*:=\frac{B_s-1}{B_s}\le u_B\le1,\qquad \frac{m_su_N}{u_B}=S_w.\label{eq:B.15}
\end{equation}
Taking $u_B$ as the carrier and $m_su_N$ as the right stack represents $S_w$ at a common scale. The ratio interprets the encoding, and the network itself performs no division. Encoding input $0$ by the nonzero digit $1$ distinguishes the empty input from inputs with leading zeros.
\subsection{Common-mode cancellation and EOS initialization}
\label{sec:B.2}
The shared positional offset has already determined the attention scores. Since it has the same value in every coordinate, mean subtraction in LayerNorm cancels it exactly. It remains to enable the initialization assignments only at EOS and to scale the control bits with the same anchor as the stack and carrier.

\paragraph{Running example.} For input $110$, we have $N=5$, $m_s=3$, $B_s=8$, and $S_w=145/512$. At EOS, $u_N=(145/512)/(3Z_5)$ and $u_B=1/Z_5$. Writing $3u_N$ into the right stack and $u_B$ into the carrier gives the logical ratio $145/512$. The carrier, $q_0$, INIT, and the initial acceptance bit all use the same anchor.

By \eqref{eq:B.13} and the pairing identities $\mathbf1_{2p}^TP(r)=0$ and $\|P(r)\|_2^2=2\|r\|_2^2$, we have
\begin{equation}
\overline x_i=c_i,\qquad x_i-\overline x_i\mathbf1_{2p}=P(r_i+a_i),\qquad
\frac{\|x_i-\overline x_i\mathbf1_{2p}\|_2^2}{2p}=\frac{\|r_i+a_i\|_2^2}{p}.\label{eq:B.16}
\end{equation}
The first LayerNorm therefore outputs
\begin{equation}
\widehat h_i=\operatorname{LN}_{\varepsilon}(x_i)=\lambda_iP(r_i+a_i),\qquad
\lambda_i=\left(\frac{\|r_i+a_i\|_2^2}{p}+\varepsilon\right)^{-1/2}>0.\label{eq:B.17}
\end{equation}
The common-mode positional value first enters the key through $W_K^{(1)}$. Centering then removes it exactly, so its magnitude makes no contribution to the variance in \eqref{eq:B.17}. The following gate enforces the EOS condition. Its two legal cases are a zero EOS marker, which suppresses initialization, and a positive marker large enough to pass the bounded observation. Define the ReLU gate
\begin{equation}
G(x,e)=\rho(x)-\rho(x-e),\qquad\rho(t)=\max\{t,0\}.\label{eq:B.18}
\end{equation}
For $0\le x\le e$ we have $G(x,e)=x$, and for every $x$ we have $G(x,0)=0$. Also, $G(\lambda x,\lambda e)=\lambda G(x,e)$ for $\lambda>0$. At EOS the FFN receives the marker and observations $\lambda_N,\lambda_Nu_N,\lambda_Nu_B$, so \eqref{eq:B.15} gives gate outputs $\lambda_Nu_N$ and $\lambda_Nu_B$. The EOS marker is zero at the other raw positions and all generated positions, disabling initialization there.

Let $\Pi=\operatorname{diag}(0,0,0,0,0,I_{p-5})$. Write $e_h,e_{R_s},e_{\chi_{q_0}},e_{\tau_{\rm INIT}},e_{\rm ACCEPT}$ for the basis vectors of the carrier, right stack, initial machine control, initial program phase, and acceptance coordinate, respectively. Set $a_0=1$ if and only if the initial machine state is accepting, and define
\[
t_0=e_h+e_{\chi_{q_0}}+e_{\tau_{\rm INIT}}+a_0e_{\rm ACCEPT}.
\]

The coordinate table above locates every program slot, giving
\[
t_0=e_6+e_9+e_{9+m_q}+a_0e_{9+m_q+m_\tau}
=\begin{bmatrix}0_5\\1\\0\\0\\1\\0_{m_q-1}\\1\\0_{m_\tau-1}\\a_0\\0_{m_w}\end{bmatrix}.
\]
Here $a_0$ records whether the initial state itself is accepting, independently of any subsequent acceptance on the input. The first FFN requires the half-vector map
\begin{equation}
H(x)=\Pi x+G(x_5,x_1)t_0+m_sG(x_4,x_1)e_{R_s}.\label{eq:B.19}
\end{equation}
The projection $\Pi$ preserves the program coordinates and clears the first five slots. The remaining terms initialize the carrier, right stack, and control only at EOS. The left stack and the other work slots remain zero.

A standard FFN with one hidden layer realizes this map. Set
\begin{equation}
C=\begin{bmatrix}e_5^T\\(e_5-e_1)^T\\e_4^T\\(e_4-e_1)^T\end{bmatrix},\qquad
D=[\,t_0\ {-t_0}\ m_se_{R_s}\ {-m_se_{R_s}}\,].\label{eq:B.20}
\end{equation}
All four columns of $D$ use the same coordinate table. The only possibly nonzero rows are
\[
\begin{array}{c|rrrr}
\text{row}&D_{r1}&D_{r2}&D_{r3}&D_{r4}\\\hline
6&1&-1&0&0\\8&0&0&m_s&-m_s\\9&1&-1&0&0\\9+m_q&1&-1&0&0\\9+m_q+m_\tau&a_0&-a_0&0&0
\end{array}
\]
All other rows vanish, as does the acceptance row if $a_0=0$. Thus $H(x)=\Pi x+D\rho(Cx)$. For a fixed positive rational gain $K$, choose
\begin{equation}\begin{gathered}
W_1=\begin{bmatrix}I_p&0_{p\times p}\\-I_p&0_{p\times p}\\C&0_{4\times p}\end{bmatrix},\qquad b_1=0_{2p+4},\\
W_2=\begin{bmatrix}K\Pi-I_p&I_p-K\Pi&KD\\I_p-K\Pi&K\Pi-I_p&-KD\end{bmatrix},\qquad b_2=0_{2p}.
\end{gathered}\label{eq:B.21}\end{equation}
Here $W_1\in\mathbb Q^{(2p+4)\times2p}$ and $W_2\in\mathbb Q^{2p\times(2p+4)}$. The identity $\rho(x)-\rho(-x)=x$ gives the standard FFN residual
\begin{equation}
P(x)+W_2\rho(W_1P(x))=KP(H(x)).\label{eq:B.22}
\end{equation}

Let $s_{\rm init}^{\rm INIT}=t_0+S_we_{R_s}$. Its program coordinates have the following initial logical values,
\[
s_{\rm init}^{\rm INIT}=\begin{bmatrix}0_5\\\xi_{\rm init}^{\rm INIT}\end{bmatrix},\qquad
\xi_{\rm init}^{\rm INIT}=\begin{bmatrix}1\\0\\S_w\\1\\0_{m_q-1}\\1\\0_{m_\tau-1}\\a_0\\0_{m_w}\end{bmatrix}.
\]
At EOS, $r_N=e_1$, and \eqref{eq:B.14} gives $H(r_N+a_N)=u_Bs_{\rm init}^{\rm INIT}$. The first LayerNorm has already made the physical FFN input $\lambda_NP(r_N+a_N)$, where
\[
\lambda_N=\bigl((1+u_N^2+u_B^2)/p+\varepsilon\bigr)^{-1/2}.
\]
Positive homogeneity of $H$ gives $H(\lambda_N(r_N+a_N))=\lambda_Nu_Bs_{\rm init}^{\rm INIT}$. The first FFN residual and the output of the second LayerNorm are therefore, respectively,
\begin{equation}
\lambda_NKu_BP(s_{\rm init}^{\rm INIT}),\qquad\kappa_{N,\rm load}P(s_{\rm init}^{\rm INIT}),\label{eq:B.23}
\end{equation}
\begin{equation}
\kappa_{N,\rm load}=\frac{\lambda_NKu_B}{\sqrt{(\lambda_NKu_B)^2\|s_{\rm init}^{\rm INIT}\|_2^2/p+\varepsilon}}>0.\label{eq:B.24}
\end{equation}
The physical program coordinates are $\kappa_{N,\rm load}\xi_{\rm init}^{\rm INIT}$ and the physical carrier is $\kappa_{N,\rm load}$. Removing the common scale gives the logical carrier value $1$. Initialization uses only operations within the block. At raw positions other than EOS the program coordinates and both gates in \eqref{eq:B.19} are zero, so the read block and all subsequent homogeneous computations output zero.

The commit on the EOS pass changes INIT to RUN while preserving the newly loaded $\chi,L_s,R_s,a_{\rm acc}$. To execute the first machine transition on precisely the next pass, include the old RUN flag in the control and stack-top tests of Appendix~\ref{sec:A.2},
\[
 T_{a,u,v}^{\rm RUN}=\rho(\tau_{\rm RUN}+\chi_a+E_u(L_s)+E_v(R_s)-3h),\qquad
 \chi^+=\chi+\sum_{a,u,v}T_{a,u,v}^{\rm RUN}
 \bigl(e_{\delta_{\rm state}(a,\operatorname{read}(v))}-e_a\bigr).
\]
This uses selection by the old control and simultaneous writeback as in Appendix~\ref{sec:A.4}. Lemma~\ref{result:lem:D.control} also uses these two row rules. For PE, the BOS anchor of this section establishes the carrier, and the guards use the INIT/RUN flags defined here.
In INIT all $T^{\rm RUN}$ vanish, so $a_{\rm acc}=a_0$ also holds for empty inputs and for accepting initial states.
In RUN, the stack changes use $G_{B_g+U_s}(Y_L-L_s,T^{\rm RUN})$ and its right-stack counterpart. The bound $B_g+U_s$ covers the change. The next target control in the same commit determines the acceptance bit, and a halted configuration retains its acceptance bit. The commit also clears the work wires. Thus the first feedback position executes the first target transition, and all five reserved leading slots are zero in the committed state.

\subsection{A scale lower bound with the full history retained}
\label{sec:B.3}
The logical configuration is correct, but a physical acceptance coordinate representing one must also stay separated from zero. Normalization must account for fresh reads of the retained history. At generated positions $i>N$, the original keys and values remain in the cache and the newly generated value vectors are zero. Zero new values still leave contributions from the old input and BOS in subsequent attention reads. Equation~\eqref{eq:B.11} continues to give
\begin{equation}
u_N^{(i)}=\frac{S_w}{m_sZ_i},\qquad u_B^{(i)}=\frac1{Z_i},\qquad 1\le Z_i\le\frac{B_s}{B_s-1}.\label{eq:B.25}
\end{equation}
Equation~\eqref{eq:B.19} clears these observations and preserves the logical state. They nevertheless enter the first LayerNorm and affect the scale. For the full commit, use the fixed units of Appendix~\ref{sec:A}, including unit scale for the Boolean acceptance coordinate, so that every legal half-vector $s$ at a block boundary satisfies $\|s\|_2^2/p\le1$. The acceptance output reuses an allocated row and adds no wires. All other intermediate bounds remain valid. Choose the perfect square $p$ for this layout before selecting $K$ below. Set $\eta=\kappa^{-2}$ and fix a rational $C_{\rm raw}\ge\|r_N+a_N\|_2^2/p$. For example, $C_{\rm raw}=3/p$ suffices. Equation~\eqref{eq:B.24} gives
\begin{equation}
\eta_{\rm EOS}=\frac{\|s_{\rm init}^{\rm INIT}\|_2^2}{p}
+\frac{\varepsilon(\|r_N+a_N\|_2^2/p+\varepsilon)}{K^2u_B^2}
\le1+\frac{\varepsilon(C_{\rm raw}+\varepsilon)}{K^2b_*^2}.\label{eq:B.26}
\end{equation}
At a generated position, $r_i=\kappa s$ and $a_i$ have disjoint supports, and $\|a_i\|_2^2\le2$. Since initialization is disabled, the half-vector of the first FFN residual is $K\lambda_i\kappa s$. Substitution into the two LayerNorm formulas gives the exact read-block recurrence
\begin{equation}
\eta'=\frac{\|s\|_2^2}{p}+\frac{\varepsilon}{K^2}\left[\frac{\|s\|_2^2}{p}+\left(\frac{\|a_i\|_2^2}{p}+\varepsilon\right)\eta\right].\label{eq:B.27}
\end{equation}
A pure-computation block updating $s$ to $H(s)$ satisfies
\[
\eta'=\frac{\|H(s)\|_2^2}{p}+\frac{\varepsilon}{K^2}\left(\frac{\|s\|_2^2}{p}+\varepsilon\eta\right).
\]
Choose a fixed positive integer gain $K$ such that
\begin{equation}
K^2\ge\max\left\{\frac{\varepsilon(C_{\rm raw}+\varepsilon)}{b_*^2},\ 4\varepsilon,\ 4\varepsilon(2/p+\varepsilon),\ \varepsilon[2+16(1+\varepsilon)]\right\}.\label{eq:B.28}
\end{equation}
Then $\eta_{\rm EOS}\le2$, and every subsequent block satisfies $\eta'\le5/4+\eta/4$. This recurrence preserves an upper bound of two on the inverse squared scale, yielding a positive lower bound on the physical scale uniform over time. Induction gives
\begin{equation}\frac1{\sqrt2}\le\kappa\le\sqrt p.\label{eq:B.29}\end{equation}
The upper bound follows from the norm bound for full-vector normalization and the logical carrier value $1$. The logical acceptance bit is $0$ or $1$, so its physical value is zero or at least $1/\sqrt2$, respectively. The rational thresholds $0$ and $1/2$ give the reference gap. Section~\ref{sec:B.standard-run} and Appendix~\ref{sec:K.run} treat the carrier and the acceptance thresholds of the actual rounded run.
\subsection{The geometric decoder under coordinatewise rounding}
\label{sec:B.standard-run}

Use the native geometric positional encoding and the coordinatewise
evaluator of Appendices~\ref{sec:J} and~\ref{sec:J.6}. At every position
the first head uses its projected, stored keys and values. The geometric
weights in~\eqref{eq:B.9} describe the exact reference run used to
analyze prefill. The numerical head evaluates its softmax by the same
rule as every other head.

Use the buffered target detectors and the empty-pop candidates of
Section~\ref{sec:A.robust-run} in the three target computation blocks.
After their commit append one pure computation block realizing the
cleaning map $H$ of that section with its full-input residual. This
is a fixed increase in depth and does not add a feedback position.
On the reference prompt, a non-EOS row has zero program output and
is fixed by $H$. At EOS the target commit has already changed INIT
to RUN and has written $q_0$, its acceptance bit and the exact right
stack $S_w$. The cleaning map fixes this half-vector. The two additional
normalizations only change the carrier, by~\eqref{eq:A.4}. The scale
bounds of Section~\ref{sec:B.3} therefore still hold on the reference
prompt and target states.

\paragraph{Accuracy at EOS.}
For $N=n+2$ use the finite-window estimate of
Appendices~\ref{sec:H.4} and~\ref{sec:J.6} on this fixed decoder.
Through EOS the maximum row error is bounded by
$N K_N^N 2^{-\min_{i\le N}q_i}$ for a fixed polynomial upper bound
on $K_N$. The same estimate, with a larger fixed polynomial factor,
holds at entry to the last FFN, by the layerwise estimates in
Appendix~\ref{sec:J.6}. The reference carrier has a fixed positive
lower bound. Hence the numerical EOS row enters the cleaning plateaus,
and its two positive stack ratios can be made as close as
$\eta B_s^{-n}$ to $0$ and $S_w$, respectively, for any prescribed
fixed $\eta>0$. Indeed the logarithm of the required reciprocal error
is $O_T(n+(n+1)\log(n+2)+\log(2+1/\eta))$.
One fixed polynomial base-precision schedule of Appendix~\ref{sec:J}
meets this condition simultaneously for all input lengths. This argument
includes the empty input.

\paragraph{A target row with the actual frozen cache.}
For the comparison at a generated row $i$, keep the stored earlier keys
and values from the numerical run. Clean only the incoming feedback
vector, retaining its actual positive carrier and its two positive
stack ratios as in Section~\ref{sec:A.robust-run}. The first head writes
into the two observation slots by~\eqref{eq:B.12}, for every choice
of its attention weights. At each raw row the value projection takes
half-differences and hence cancels the common positional offset, including
the common numerical approximation to that offset. Its values in the two
active channels are in $[0,1]$ and the KV write rounds on a coordinate
grid. At a generated row following a cleaned commit, both halves of each
raw flag and digit slot are exactly zero. Their value projections are
therefore zero even after adding the common positional offset. These facts
bound the two readings in $[0,1]$ for every actual prefix admitted by
the target induction. In particular their squared half-norm is at most
two, independently of the absolute position and of the frozen key errors.

In the clean comparison the incoming EOS flag is zero, so both
initialization gates in~\eqref{eq:B.19} vanish, and the observation
slots are projected away. The read block preserves the two input stack
ratios exactly. Its carrier obeys~\eqref{eq:B.27} with the actual
bounded read increment. The remaining blocks have zero attention output.
Thus the clean target map acts by the selected stack candidates and its
carrier has the margin proved in Section~\ref{sec:A.robust-run}.
For the numerical row, the one-position approximation budget is
$2^{-q_i}$. With the same old cache the active query is constant.
In~\eqref{eq:I.6} the term involving the key norm times the query
perturbation vanishes, and the value bound just proved is independent
of the position. New key and value changes are bounded by fixed
projection norms times the change in the incoming feedback vector.
Thus Appendix~\ref{sec:I.2} gives the sharper bound $C_T\|e\|_2$ for
the change in the exact row output when the incoming feedback changes
by $e$. The same row-independent bound applies to each fixed prefix
of the blocks entering the last FFN. Appendix~\ref{sec:J.6} allocates
working precision for the numerical geometric operations at this row.
Appendix~\ref{sec:K.run} uses these one-row estimates to follow every
subsequent target transition under the fixed online precision schedule.

\subsection{Size of the geometric PE decoder}
\label{sec:B.size}

Fix $\varepsilon\in\mathbb Q_{>0}$. Let $\TM$ have $m_q$ states and
$m_s$ tape symbols, and put $C=m_q(m_s+1)^2$. We count all entries
of the dense parameter matrices, including zeros.

\paragraph{Parameter count.}
The three target blocks of Section~\ref{sec:B.standard-run} can be
organized as follows. The first computes the top-symbol indicators
of Section~\ref{sec:A.robust-run} for both stacks, using $O(m_s)$
ReLU units. The second computes one RUN-guarded indicator $T_{a,u,v}$
for each old state $a$ and pair of top symbols $u,v$, including the
empty-stack marker. There are exactly $C$ such indicators. The third
uses two ReLUs for each of the two gated stack increments per branch
and sums the increments in its output rows. The same $T_{a,u,v}$
writes the control increment $e_{q^+}-e_a$ and determines the
acceptance bit, as in Section~\ref{sec:B.2}. Thus the target blocks
use $O(C)$ work coordinates. The top-symbol and branch indicators
stored between blocks use unit scale, since they are Boolean on
legal target configurations.

Choose the half-width $p$ to be the smallest perfect square
accommodating this layout. Then $p=O(C)$ and $d=2p=O(C)$.
The read and initialization block has FFN width $2p+4$
by~\eqref{eq:B.21}. The target blocks have FFN width $O(C)$ by
Lemma~\ref{result:lem:A.2}, and the final cleaning block of
Section~\ref{sec:A.robust-run} uses $O(p)$ ReLU units.
The five blocks therefore have $O(C^2)$ dense matrix entries in
total. Their biases and the four token embeddings add $O(C)$ entries.

\paragraph{Bit length of each parameter.}
Write $m=m_s$ and $B=B_s=2m+2$. In the buffered top-symbol tests,
$U=m/(2m+1)$ and $\alpha=(1-U)/4$, so
\[
  \frac{1}{1-U-2\alpha}=\frac{2(2m+1)}{m+1}.
\]
Substitution in the formula for $H_k^*$ shows that all its affine
coefficients have denominators dividing $2(m+1)$, uniformly in $k$.
The stack increments in Section~\ref{sec:A.2} have denominators
dividing $B^2$. On the enlarged stack interval of
Section~\ref{sec:A.robust-run}, $|z|<1$ and $|Bz-d|\le B+m$ for
every candidate digit $d$. Hence the integer $4(B+m+1)$ bounds
the magnitude of every candidate stack increment and can be used
in every selection gate.

The read block introduces the factors $1/m$, $1/(2p)$ and the integer
$\sqrt p$. The cleaning block uses only fixed dyadic coefficients
before applying the gain $K$. In~\eqref{eq:B.28} we may take
$C_{\rm raw}=3/p$ and $b_*=(B-1)/B\ge1/2$, so an integer
$K=O_\varepsilon(1)$ suffices. Consequently a common denominator
for all parameter entries is $16mpB^2(m+1)$. Each entry has
polynomial magnitude in $C$ for fixed $\varepsilon$, since the
output rows sum at most $O(C)$ terms of polynomial magnitude.
Both the numerator and denominator of each parameter thus have
$O_\varepsilon(\log(2+C))$ bits.

\section{Reading, initialization, and the NoPE input-loading interface}
\label{sec:C}
The raw prompt consists of BOS, the input bits, and EOS, for a total length of $N$. We first show how the NoPE network extracts from each visible prefix a number that depends only on the position. The length search uses the reading at EOS. The reading at each input position determines a cached key for attention queries once the length is known. Throughout, $\operatorname{PE}(i)=0$, and feedback copies the full output of the preceding position. The loading interfaces below describe the reference trajectory. Appendix~\ref{sec:K.run} establishes the corresponding handoff accuracy for the finite run.

\subsection{A position feature from two readings of BOS}
\label{sec:C.1}
At prompt position $i$, causal attention sees exactly $i$ tokens, precisely one of which is BOS. If two heads assign BOS the value one and all other tokens the value zero, each head outputs its attention weight on BOS. The first head gives every visible position the same score and reads $1/i$. The second gives BOS a score of one and all other positions a score of zero, and reads $\mathrm e/(i+\mathrm e-1)$. Subtracting the first reading from the second gives
\[
 f_i=\frac{\mathrm e}{i+\mathrm e-1}-\frac1i .
\]
The formula depends only on the visible prefix length and applies to either input bit.

For example, in $\mathrm{BOS},1,1,0,\mathrm{EOS}$, positions $2$ and $3$ both contain $1$ and receive the same token embedding. The former sees two tokens and the latter three, giving $f_2\approx0.231$ and $f_3\approx0.243$, respectively. At EOS, the first block likewise writes $f_N$, which the initializer saves as $U$. Section~\ref{sec:C.4} shows how to recover $N$ from $U$. At each input position, the next block forms a key directly from the position coordinate output by the first block and caches it with the token value for repeated reads during feedback.

\paragraph{The six coordinates of the first block.}
We use the paired representation of Appendix~\ref{sec:A}. Choose the half-width $p=r_h^2$, with $r_h$ a positive integer, large enough for the complete layout below. The full width is $d=2p$, and both heads have width $p$. Let $e_r$ denote the $r$th standard basis vector of the half-vector space and $b_r$ the $r$th standard basis vector of the head space. We use
\[
 J=[I_p\ 0],\qquad
 P_{\rm mat}=\begin{bmatrix}I_p\\-I_p\end{bmatrix},\qquad
 P(x)=P_{\rm mat}x
\]
to extract the positive half or to write into both halves with opposite signs, so $JP(x)=x$. The query, key, and value projections have size $p\times2p$, and the output projection has size $2p\times2p$. All unspecified biases are zero.

The first coordinate of the half-vector is the logical carrier $h$. Coordinates $2$ through $5$ hold the four flags $R_{\rm BOS},R_0,R_1,R_{\rm EOS}$, in that order. Coordinate $6$, denoted by $u$, holds the position feature. For prompt token $t$ the half-embedding is $r_t=e_1+e_{R_t}$, setting the carrier and the flag for that token to one. In the order BOS, $0$, $1$, EOS, the four half-embeddings and their physical embeddings are, respectively,
\[
 R_{\rm tok}=
 \begin{bmatrix}1&1&1&1\\1&0&0&0\\0&1&0&0\\0&0&1&0\\0&0&0&1\\
 \multicolumn{4}{c}{0_{(p-5)\times4}}\end{bmatrix},
 \qquad E_{\rm tok}=P_{\rm mat}R_{\rm tok}.
\]
Each prompt half-embedding thus has squared norm $2$. At entry to the first block, $u=0$ and the other work fields are zero. A generated position receives the full output at the preceding position, with the four raw flags and $u$ already cleared before feedback. The blocks below share an FFN gain $K$. We choose its fixed integer value in the scale estimate below.

\Statement{Lemma}{C.2}{Position-feature interface of the first read block}{result:lem:C.read-one}
A raw input consists of the token embedding above with zero work fields. A generated input is a valid paired representation at positive scale, with the raw flags and $u$ zero and all other fields in their prescribed ranges. At raw position $i$ the fixed block below outputs $\kappa_iP(e_1+e_{R_t}+f_ie_6)$, where $f_i=e/(i+e-1)-1/i\in[0,1/4)$. At an initialized generated position its attention contribution is exactly zero and it preserves every logical field. This is the native read interface required by hypothesis (4) of A.U. Its computational part satisfies hypotheses (1)--(3).
\prooftext The sum of the four raw flags controls the score increment in the second head. At a prompt position the sum is one, raising the BOS score by one. At a generated position the sum is zero, and both heads read the same average.
Set $r_{\rm raw}=e_2+e_3+e_4+e_5$ and order the heads with the uniform head first and the boosted head second. Use the query, key, and value projections
\[
\begin{aligned}
W_Q^{(1,0)}&=0,&W_Q^{(1,+)}&=r_hb_1r_{\rm raw}^TJ,\\
W_K^{(1,0)}&=W_K^{(1,+)}=b_1e_2^TJ,&
W_V^{(1,0)}&=W_V^{(1,+)}=b_1e_2^TJ.
\end{aligned}
\]
The output projection writes the difference between the heads only into the positive and negative coordinates of $u$. Take
\[
W_O^{(1)}=P_{\rm mat}[\,-e_6b_1^T\quad e_6b_1^T\,].
\]

For the physical positive half $x_i=Jh_i^{(0)}$ and $r_i^{\rm raw}=(x_i)_2+\cdots+(x_i)_5$, the projections give
\[
q_i^{(1,0)}=0,\qquad q_i^{(1,+)}=r_hr_i^{\rm raw}b_1,\qquad
k_j^{(1)}=(x_j)_2b_1,\qquad v_j^{(1)}=(x_j)_2b_1.
\]
Since $\sqrt p=r_h$, the boosted head assigns the score $r_i^{\rm raw}(x_j)_2$. At a raw position, $r_i^{\rm raw}=1$, and only BOS has $(x_j)_2=1$. Thus at prompt position $i$ the two heads output
\[
o_i^{(1,0)}=\frac1i b_1,\qquad o_i^{(1,+)}=\frac{\mathrm e}{i+\mathrm e-1}b_1.
\]
Applying $W_O^{(1)}$ to these outputs and adding the input yields
\[
h_i^{(0)}+W_O^{(1)}\operatorname{Concat}(o_i^{(1,0)},o_i^{(1,+)})=P(e_1+e_{R_t}+f_ie_6).
\]
All projection coefficients are rational. The factor $\mathrm e$ in the attention weight comes from exponentiating the score $1$ in softmax. At generated positions the raw flags have been cleared and both queries are zero. The heads compute the same average over the same cache, including the current position, so their difference contributes zero.

\paragraph{The position feature after normalization.}
Taking $A=I_p$ in~\eqref{eq:A.3} with $C,D$ empty gives a fixed zero-bias FFN whose residual update maps $P(x)$ to $KP(x)$. At a prompt position, passing the attention residual through the first normalization, this FFN with its residual connection, and the second normalization gives
\[
 h_i^{(1)}=\kappa_iP(e_1+e_{R_t}+f_ie_6),\qquad
 \kappa_i=\frac K{\sqrt{((K^2+\varepsilon)/p)(2+f_i^2)+\varepsilon^2}}.
\]
Thus the second block receives $\kappa_i f_i$ in its sixth physical coordinate and has scalar key $k_i=\kappa_i f_i/p$. At a generated position the attention contribution of the first block cancels. Its identity update preserves the logical data through both normalizations, including the four zero flags and the zero value of $u$.

Putting the feature formula over a common denominator gives $f_i=a_e(i-1)/[i(i+a_e)]$, where $a_e=\mathrm e-1\in(0,7/4)$. Hence $f_i\ge0$. The inequality $f_i<1/4$ is equivalent to
\[
 i^2-3a_ei+4a_e=(i-3a_e/2)^2+a_e(4-9a_e/4)>0 .
\]
Choose a positive integer gain $K$ satisfying
\[
 K^2\ge\max\{4\varepsilon(9+\varepsilon),8\varepsilon,8\varepsilon^2,2,\varepsilon[2+16(1+\varepsilon)]\}.
\]
Since $p\ge4$ and $f_i^2<1/16$, the squared denominator in the scale formula is at most $(33/64)(K^2+\varepsilon)+\varepsilon^2$. By $\varepsilon,\varepsilon^2\le K^2/8$ this upper bound is less than $K^2$. The squared denominator is also at least $2K^2/p$, so
\[
 1<\kappa_i\le\sqrt{p/2},\qquad
 0\le k_i\le\frac1{4\sqrt p}\le\frac18 .
\]
At BOS, $f_1=k_1=0$. The logical value of the new observation $u$ is always less than $1/4$. The identity candidate of the FFN changes the old logical value by zero, and its positive and negative ReLU wires stay within fixed coordinate bounds. This establishes the output bounds of the first block. Section~\ref{sec:C.2} describes how the second block caches the keys and values.\hfill$\square$

\paragraph{Complete coordinate layout.}
The carrier, raw flags, and position feature occupy the first six coordinates. We give the addresses of the entire loader for reference in the constructions below. The initialization flag $a$ records that the program has started, and ACCEPT is the acceptance bit of the target machine. The carrier $h$ supplies the unit for the common scale. The BOS anchor used in measurements has a separate readout slot. The wait clock is $\tau_{\rm clk}$. Appendix~\ref{sec:B} gives the INIT/RUN phase vector for the geometric PE construction.
\begin{longtable}{r L{0.27\textwidth} L{0.54\textwidth}}
\toprule Index&Variable&Role\\\midrule\endfirsthead
\toprule Index&Variable&Role\\\midrule\endhead

1&$h$&Common-scale carrier\\
2--5&$R_{\rm BOS},R_0,R_1,R_{\rm EOS}$&Four raw token flags\\
6&$u$&Position feature from the first block\\
7,8&$a,U$&Initialization flag and saved length feature\\
9--12&$Q,C,I,\tau_{\rm clk}$&Query, capture flag, wait flag, and clock\\
13--15&$z_1,z_2,v$&Intermediate clock values\\
16,17&$A_f,B_f$&Buffers for the current attention readings\\
18,19&$A_{\rm new},B_{\rm new}$&Saved results of the current read\\
20,21&$A,B$&Readings returned to the caller\\
22&$\mathrm{ACCEPT}$&Target acceptance bit\\
23,24&$L_s,R_s$&Left and right target stacks\\\bottomrule
\end{longtable}
These are followed, in order, by the target control $\chi\in\mathbb R^{m_q}$, program control $\pi\in\mathbb R^{m_c}$, digital work stacks $D\in\mathbb R^{m_d}$, backup $Y\in\mathbb R^{d_c}$, analog work slots $\Omega\in\mathbb R^{m_o}$, and compiler wires $w\in\mathbb R^{m_w}$. Their starting indices are
\[
\begin{aligned}
b_\chi&=25,&b_\pi&=25+m_q,&b_D&=25+m_q+m_c,\\
b_Y&=b_D+m_d,&b_\Omega&=b_Y+d_c,&b_w&=b_\Omega+m_o.
\end{aligned}
\]
The global index of local coordinate $j$ is the starting index of its block plus $j-1$. Choose a sufficiently large square $p$ and pad $w$ so that $p=b_w+m_w-1$. The initial machine state is the first entry of $\chi$. The first eight program-control offsets are
\[
\begin{array}{c|cccccccc}
r&0&1&2&3&4&5&6&7\\\hline
\text{State}&\mathrm{BOOT}&\mathrm{LENGTH}&\mathrm{CAPTURE}&\mathrm{RETURN}&\mathrm{DISPATCH}&\mathrm{CALL}&\mathrm{PREP}&\mathrm{READY}
\end{array}
\]
The remaining source states start at offset 8 in the order of the fixed transition table. LENGTH is the entry state. Parsing, threshold preparation, amplification, sampling, and the internal states of digital arithmetic all occupy separate coordinates of the same one-hot vector $\pi$. Thus $m_c\ge8$ is independent of the input. The control indices are $b_C=b_\pi+2$, $b_R=b_\pi+3$, $b_{\rm DISPATCH}=b_\pi+4$, and $b_P=b_\pi+6$. We reserve $b_D$ for the starting index of the digital stack block.

The number of stacks is fixed, although their encoded strings may grow. The caller is the loading routine that requests a query. Its saved data consist of the logical fields it needs after the query returns. The backup holds a copy of these fields, including the complete stack encodings. The KV history, the backup itself, and the query's private workspace are excluded. The query protocol retains the copy while preparing and reading the requested measurement. We fix the layout, static controller, and wires before choosing $p,K$. The first slot of $D$ is $D_{\rm const}$, which stores fixed parameters and program data. The next, at $b_D+1$, holds the return metadata $D_{\rm ret}$. The third is the request stack $D_{\rm req}$ at $b_D+2$, with the query request at its top before a call. The fixed global tapes, short-address tapes, and query-private tapes each have a predetermined two-stack representation. The remaining digital work stacks start at $b_D+3$. Section~\ref{sec:E.1} lists the stacks preserved across a call, and calibration uses the query-private tapes of Section~\ref{sec:G.1}. All digital slots except the constant stack are initially empty. Constants of different lengths use the same stack coordinate, with the corresponding rational initial value.

\paragraph{Arithmetic storage.} The table lists the $40$ coordinates used by the arithmetic routines in $\Omega$, with offset $r$ corresponding to $b_\Omega+r$. These coordinates are distinct, and $m_o\ge40$. We call the coordinates that receive inputs or return results arithmetic ports. For example, $X,Y$ hold inputs, and $Z$ holds the result of a square or product. The program uses $R_{\rm acc}$ to carry the partial sum from one round to the next. In this table $Y$ denotes an arithmetic input coordinate. In the description of the caller's saved data, $Y$ refers to the entire block of backup coordinates above.

\begingroup\small
\begin{longtable}{r l L{0.25\textwidth} r l L{0.25\textwidth}}
\toprule Offset&Name&Role&Offset&Name&Role\\\midrule\endfirsthead
\toprule Offset&Name&Role&Offset&Name&Role\\\midrule\endhead

0&$v_{\rm len}$&Length comparison&20&$X_d$&New square in division\\
1&$X$&Arithmetic input&21&$Y_d$&New product in division\\
2&$Y$&Arithmetic input&22&$R_{\rm acc}$&Scaled accumulator\\
3&$Z$&Square or product&23&$Z_{\rm code}$&Encoding remainder\\
4&$H_d$&Signed Horner output&24&$b_{\rm read}$&Exactly decoded bit\\
5&$G_d$&Horner gate&25&$c_{\rm code}$&Base-four constant\\
6&$b_d$&Current digit&26&$q_{\rm prep}$&Prepared query\\
7&$s_d$&Sign of digital operand&27&$\mathrm{seed}_{\rm prep}$&Prepared clock seed\\
8&$a_s$&Squaring grid scale&28&$\mathrm{absY}$&Backup absolute value\\
9&$h_s$&Tent term for squaring&29&$\mathrm{sqY}$&Lower bound on square\\
10&$f_s$&Interpolant for squaring&30&$z_{\rm norm}$&Scaled norm lower bound\\
11&$u_+$&Positive combination&31&$J_0$&Root input preparation\\
12&$u_-$&Negative combination&32&$J_-$&Lower bound on clipped value\\
13&$F_+$&Protected square&33&$x_-$&Lower bound on root input\\
14&$F_-$&Protected square&34&$r_{\rm root}$&Base of root series\\
15&$P_*$&Difference for product&35&$P_{\rm root}$&Current power\\
16&$\eta_d$&Product safety offset&36&$S_{\rm root}$&Series accumulator\\
17&$x_d$&Old square in division&37&$\Theta_{\rm root}$&Root safety offset\\
18&$y_d$&Old quotient in division&38&$R_{\rm root}$&Lower bound on root\\
19&$v_d$&Bounded multiplier&39&$\mathrm{multmp}$&Calibration product\\\bottomrule
\end{longtable}
\endgroup
For example, $e_{H_d}=e_{b_\Omega+4}$ and $e_{R_{\rm acc}}=e_{b_\Omega+22}$. The compiler uses a separate set of coordinates $w$ for intermediate results within a step. At the end of the step, the network commits the values needed in the next step to the program state and clears $w$. Section~\ref{sec:E.1} specifies the data retained during a query, and Section~\ref{sec:E.4} specifies the private slots used during preparation.

\paragraph{Entry conditions for ordinary computation.}
\phantomsection\label{sec:C.call-contract}
Let $\mathcal P$ denote the conditions at the start of each ordinary computation pass. The current position is an initialized generated position. Its physical input is $\kappa P(s)$ at positive scale, with logical carrier $h=1$, initialization flag $a=h$, and the four raw flags and $u$ zero. The loading control $\pi$ is one-hot. The target control $\chi$ and ACCEPT are zero. All digital stacks have valid encodings, and all persistent fields lie in the specified common rational box. The query, clock, and work wires satisfy
\[
 Q=C=I=\tau_{\rm clk}=0,\qquad z_1=z_2=v=0,\qquad w=0 .
\]
Here $v$ is a temporary clock slot. Length comparison has its own slot $v_{\rm len}$. The zero conditions above are checked at the boundaries of complete passes. Under the \hyperref[sec:A.workspace]{workspace convention} of Appendix~\ref{sec:A}, each ordinary routine specifies its inputs, write set, and outputs, and explains how the commit establishes the entry conditions for the next pass. The elementary operations of Section~\ref{sec:A.operations} can be called directly. For example, Section~\ref{sec:C.4} prepares a comparison threshold from a trial integer and the required precision.

Prefill, initialization, waiting, capture, and target simulation have their own entry conditions. Using these conditions, the next section verifies which keys and values the second block caches at prompt positions and how it obtains the two measurement channels at feedback positions. Corollary~\ref{result:cor:C.pure} then gives the read behavior during ordinary computation. Appendix~\ref{sec:G} checks the position budget and each capture along the actual run.

\subsection{The second read block, its physical query, and its history-dependent denominator}
\label{sec:C.2}
The second block must read two quantities with exactly the same attention factor so that their ratio cancels it. The block uses two heads with identical values. On the capture pass, when the requested measurement is taken, the scores of the two heads differ only at EOS, whose value is zero. The heads therefore have the same numerator and different denominators. Subtracting their outputs multiplies the bit channel and the BOS anchor channel by the same factor. Outside capture the heads agree and their difference is zero.

\Statement{Lemma}{C.3}{Two-channel capture in the second read block}{result:lem:C.read-two}
This lemma uses the special entry conditions for a read at a generated position. The wait or capture fields may take the values specified by the protocol, and $\mathcal P$ need not hold. At a valid generated input $\kappa P(s)$, assume $a=h$, zero raw flags and zero $u$, clear compiler wires, and $1/2\le\kappa\le\sqrt p$. If $C=0$, the attention contribution is zero. If $C=1$, $A_f=B_f=0$, and the physical query satisfies $\lambda=\kappa s_Q\in[-1/4,0]$, the block produces simultaneous observations $A_f,B_f$ satisfying
\[
0\le A_f\le1,\quad 0<B_f\le1,\quad
B_f\ge(48p^3i^2)^{-1},\quad
\frac{A_f}{nB_f}=\frac1n\sum_{j=2}^{n+1}\omega_jb_j e^{\lambda k_j}
\]
where the last expression applies when $n\ge1$. The block preserves the old logical fields and control outside the designated ports. Later computation blocks in the same pass can use the new port values. This native attention interface supplies hypothesis (4) of A.U. Neither softmax nor division of the readings is a ReLU arithmetic instruction.
\prooftext
At each prompt position, the second block computes a key and a value from the position coordinate and token flags delivered by the first block and appends them to the cache. At this point $Q=C=0$, so the head outputs cancel. The FFN then initializes the position, leaving its key and value in the cache for later reads.

At the generated position where capture takes place, the position coordinate and raw flags are zero, so this position appends a zero key and value. Both heads read the entire cache through the current position. The old $Q$ sets the query, and the old $C=1$ raises the EOS score in the second head. The difference of the two outputs supplies the two readings for the subsequent computation.

Let $x_i=Jh_i^{(1)}$ be the physical input half-vector, and order the heads with the unboosted head first and the EOS-boosted head second. Take
\[
\begin{aligned}
W_Q^{(2,0)}&=r_hb_1e_9^TJ,&W_Q^{(2,+)}&=r_h(b_1e_9^T+b_2e_{10}^T)J,\\
W_K^{(2,0)}&=W_K^{(2,+)}=\frac1p(b_1e_6^T+b_2e_5^T)J,\\
W_V^{(2,0)}&=W_V^{(2,+)}=\left(\frac1{2p}b_1e_4^T+\frac1pb_2e_2^T\right)J.
\end{aligned}
\]
The output projection taking the difference of the heads is
\[
T_f=e_{16}b_1^T+e_{17}b_2^T,\qquad W_O^{(2)}=P_{\rm mat}[\,T_f\ {-T_f}\,]
\]
It writes the two channels of the unboosted output minus the boosted output into $A_f,B_f$. The physical projections give
\[
\begin{aligned}
q_i^{(2,0)}&=r_h(x_i)_9b_1,&q_i^{(2,+)}&=r_h\bigl((x_i)_9b_1+(x_i)_{10}b_2\bigr),\\
k_j^{(2)}&=\frac{(x_j)_6}{p}b_1+\frac{(x_j)_5}{p}b_2,&
v_j^{(2)}&=\frac{(x_j)_4}{2p}b_1+\frac{(x_j)_2}{p}b_2,
\end{aligned}
\]
where $(x_i)_9=Q_{\rm phys}$ and $(x_i)_{10}=C_{\rm phys}$. For an input $\kappa P(s)$, we have $Q_{\rm phys}=\kappa s_Q$. Define the physical scalar query by
\[
\lambda:=Q_{\rm phys}=\kappa s_Q.
\]
Writing the logical value $s_Q=-1/16$ generally produces a different physical query from $\lambda=-1/16$. Appendix~\ref{sec:E} accounts for this difference. The cached keys and values are given below, with bit $b_j=w_{j-1}$ at positions $j=2,\ldots,n+1$.
\begin{center}\begin{tabular}{lll}\toprule
Source&$k_j^{(2)}$&$v_j^{(2)}$\\\midrule
BOS, $j=1$&$0$&$(\kappa_1/p)b_2$\\
Input, $2\le j\le n+1$&$k_jb_1$&$(\kappa_jb_j/(2p))b_1$\\
EOS, $j=N$&$k_Nb_1+(\kappa_N/p)b_2$&$0$\\
Generated position, $j>N$&$0$&$0$\\\bottomrule
\end{tabular}\end{center}

At generated positions the keys and values vanish because the raw flags and $u$ have been cleared and the first block preserves these zeros. The other program coordinates lie outside the support of $W_K,W_V$, and subsequent blocks preserve the five zeros. Ordinarily $C=0$ and the two heads cancel. During capture, the logical flag $C=1$ gives the physical value $C_{\rm phys}=\kappa$, and the slots for new readings are initially zero. Here $\kappa$ is the scale at entry to the second block, including both LNs of the first block in this pass. A subsequent commit to $Q,C$ drives attention only in the next pass, whereas later blocks in this pass can process the new $A_f,B_f$. For $\lambda\in[-1/4,0]$ the two scaled scores are
\[
s_{ij}^{(2,0)}=\lambda k_j,\qquad
s_{ij}^{(2,+)}=\lambda k_j+d_E\mathbf1_{\{j=N\}},\qquad
d_E=\frac{\kappa\kappa_N}{p}\in[1/(4p),1].
\]
For a generated source take $k_j=0$. Set
\[
Z=\sum_{j\le i}\mathrm e^{\lambda k_j},\qquad
\Delta=\mathrm e^{\lambda k_N}(\mathrm e^{d_E}-1),\qquad
\gamma=\frac1Z-\frac1{Z+\Delta}=\frac\Delta{Z(Z+\Delta)}.
\]
Only EOS receives the score increment, and its value is zero, so the nonzero numerators agree. Let
\[
V_A=\frac1{2p}\sum_{j=2}^{n+1}\kappa_jb_j\mathrm e^{\lambda k_j},\qquad V_B=\frac{\kappa_1}{p}.
\]
The full head outputs and the values written are
\[
\begin{aligned}
o_i^{(2,0)}&=\frac{V_Ab_1+V_Bb_2}{Z},&o_i^{(2,+)}&=\frac{V_Ab_1+V_Bb_2}{Z+\Delta},\\
W_O^{(2)}\operatorname{Concat}(o_i^{(2,0)},o_i^{(2,+)})&=P(A_{\rm phys}e_{16}+B_{\rm phys}e_{17}),\\
A_{\rm phys}&=\gamma V_A,&B_{\rm phys}&=\gamma V_B.
\end{aligned}
\]
The attention residual is therefore
\[
P\bigl(\kappa s+A_{\rm phys}e_{16}+B_{\rm phys}e_{17}\bigr).
\]
The logical readings are $A_f=A_{\rm phys}/\kappa$ and $B_f=B_{\rm phys}/\kappa$. Subsequent LNs scale both readings together with the carrier. For a nonempty input,
\[
t(\lambda):=\frac{A_f}{nB_f}=\frac1n\sum_{j=2}^{n+1}\omega_jb_j\mathrm e^{\lambda k_j},\qquad
\omega_j=\frac{\kappa_j}{2\kappa_1}\in[1/3,1/2].
\]
\paragraph{Weights, query error, and the anchor.} To determine the weight of each bit in the measurement, set $A_0=(K^2+\varepsilon)/p$ and $D_0=2A_0+\varepsilon^2$ in the scale formula of Lemma~\ref{result:lem:C.read-one}. At BOS, $f_1=0$, so
\[
 \frac{\kappa_j}{\kappa_1}
 =\left(1+\frac{A_0 f_j^2}{D_0}\right)^{-1/2}
 \in[\sqrt{32/33},1],
\]
using $D_0\ge2A_0$ and $f_j\le1/4$. Dividing by two gives the asserted range $\omega_j\in[1/3,1/2]$.
For the requested $\lambda\in[-1/4,0]$ we have $\exp(\lambda k_j)\le1$ for each term. Termwise differentiation introduces a factor $k_j\in[0,1/8]$, so $0\le t(\lambda)\le1/2$ and $|t'(\lambda)|\le1/16$. Two queries in this interval that differ by $\xi$ give measurements differing by at most $\xi/16$.

Lemma~\ref{result:lem:F.ratio} computes the ratio of the two port values. The precision needed depends on how small the denominator can be. Every generated source has zero value, but its zero key contributes a term to the normalizing sum $Z$. Over all $i$ sources, including the current position, $Z\le i$. Since only EOS is boosted, $Z+\Delta\le (i-1)+\mathrm e\le3i$. Combining this with $\Delta\ge1/(8p)$ gives
\begin{equation}
B_f\ge\frac1{24p^{5/2}i^2}\ge\frac1{48p^3i^2}.\label{eq:C.1}
\end{equation}
Indeed, $\mathrm e^{\lambda k_N}\ge\mathrm e^{-1/32}>1/2$ and $\mathrm e^{d_E}-1\ge d_E$ imply $\Delta\ge1/(8p)$, and $\kappa_1>1$ and $\kappa\le\sqrt p$ give the first bound. Here $i$ is the actual prefix length, including the current position. The input scale $\kappa\ge1/2$ and the respective channel bounds $1/(2\sqrt p),1/\sqrt p$ also give $0\le A_f\le1/\sqrt p$ and $0\le B_f\le2/\sqrt p\le1$. These estimates bound the new observations. Appendix~\ref{sec:C.5} bounds the scale at entry to the next block.

At an initialized position, the second block's FFN preserves the new port values (Lemma~\ref{result:lem:C.initialize}). Later blocks in this pass thus receive the old control together with the current readings $A_f,B_f$. Lemma~\ref{result:lem:E.capture} saves both before clearing the ports. Lemma~\ref{result:lem:E.1} prepares the physical query used during capture.\hfill$\square$

\Statement{Corollary}{C.U}{Common interface for pure computation}{result:cor:C.pure}
Consider a pass through the complete network with entry conditions $\mathcal P$. Suppose an elementary update has fixed read and write sets and satisfies the finite-circuit and all-candidate bounds of A.U. Assume that the selected update preserves valid digital stacks, the ranges of the persistent fields, the one-hot loading control, and $Q=C=I=\tau_{\rm clk}=z_1=z_2=v=0$. It leaves the carrier, initialization flag, zero raw flags, target control, and acceptance bit unchanged and respects the \hyperref[sec:A.workspace]{workspace ownership convention}. When the global guard selects this update, the two read blocks and the initializer preserve its logical inputs, the computation suffix executes the update exactly, and the next complete pass again satisfies $\mathcal P$. Logical fields outside the write set are preserved.

\prooftext Follow the blocks in execution order. Since the raw flags are zero, the two heads of the first block read the same value. Since $C=0$, so do the heads of the second block. Subtraction in each block preserves the original data. Next, $a=h$ and $u=R_t=0$ make the initialization matrix below act as the identity. All old fields required by the update are therefore available at entry to the computation suffix, and the compiler work slots are still clear.

The suffix commits the selected increment according to~\eqref{eq:A.uniform-selection} and clears the compiler wires. By hypothesis, the update preserves the validity of the stacks, the ordinary computation mode, and the coordinate ranges. Its increment is zero outside the write set. By Section~\ref{sec:A.5}, the physical representation at each block output differs from the prescribed logical representation only by its common positive scale. Thus the next pass again satisfies $\mathcal P$. This read behavior applies to every ordinary program step below.\hfill$\square$

\subsection{Initialization and constant data}
\label{sec:C.3}
At each prompt position the FFN of the second read block loads the fixed parameters and saves the position feature computed by the first block. Only the EOS output is fed back on the first pass, so the program starts with the EOS feature. The FFN reads the seventh coordinate $a$, with $a=0$ at a prompt input and $a=h$ at an initialized feedback input.

\paragraph{Static control and constant data.} The BOOT state of the fixed source controller occupies the first program-control coordinate, $b_\pi=25+m_q$. The finite states and transition edges of the loading program are determined before compilation and implemented by fixed matrices. The digital stack contains no instruction stream to be interpreted. The sole contents of $D_{\rm const}$ are finite encodings of the following six numerical parameters. A fixed parser reads them at startup for subsequent use as operands in digital arithmetic. A longer field increases the number of parsing steps without adding states for its individual bits. Write $G$ for the fixed number of dependency groups in Appendix~\ref{sec:E.2}, so that the full depth is $G+5$, and write $\varepsilon=u_\varepsilon/v_\varepsilon$ in lowest terms. For a nonnegative integer $z$, let $\operatorname{bin}(z)$ be its binary representation, using the single digit 0 for zero. Define
\[
\operatorname{sd}(z)=1^{|\operatorname{bin}(z)|}0\operatorname{bin}(z),
\]
\[
\sigma_{\rm const}=\operatorname{sd}(p)\operatorname{sd}(K)\operatorname{sd}(G)\operatorname{sd}(u_\varepsilon)\operatorname{sd}(v_\varepsilon)\operatorname{sd}(\sigma).
\]
The field order is part of the fixed protocol, with no further program identifier. Using the fixed digital stack symbol indices $d(0),d(1)$ and base $B_D$ of Appendix~\ref{sec:A.1}, we have
\[
c_{\rm const}=\sum_{r=1}^{|\sigma_{\rm const}|}d(\sigma_{{\rm const},r})B_D^{-r}\in\mathbb Q\cap(0,1/2),\qquad
c_{\rm BOOT}=e_{b_\pi}+c_{\rm const}e_{b_D}.
\]
As specified in Appendix~\ref{sec:G.2}, we fix the program and layout before choosing $G,p,K$ and, last, the budget parameter $\sigma$. Replacing the sixth field changes only an existing initializer entry. The parser reads a copy of the constant stack, and the actual data transfers count toward initialization. The target stacks, other digital stacks, target control, observations, backup, and private work slots start at zero. The source program computes the length, precisions, and coefficients.

\Statement{Lemma}{C.4}{Initialization and the BOOT transition}{result:lem:C.initialize}
A raw input consists of the stipulated token embedding and zero work fields. It reaches the initializer after acquiring its position feature in the first read block and does not yet satisfy $\mathcal P$. The fixed initializer stores the position feature as $U=f_j$ and establishes a valid BOOT configuration. The final source commit in the same pass changes only BOOT to LENGTH. The EOS output thus enters the first feedback pass with $U=f_N$ and LENGTH control satisfying $\mathcal P$. At a valid initialized feedback input, only $a=h$, zero raw flags and zero $u$, and the prescribed field ranges are needed. The initializer preserves all persistent logical fields and any new observations from the current pass, including at the special query-protocol inputs.

\prooftext When a raw token reaches the second block, the first block has written $f_j$ into $u$ and the old $a,U,D_{\rm const}$ are all zero. The program uses $h-a=1$ to initialize once. It saves $u$ in $U$, writes BOOT and the constants, sets $a$ to one, and clears the raw flags. On subsequent feedback passes, $h-a=0$ and $u=R_t=0$, so the same rows preserve the running program.

\paragraph{Update.}
The second FFN implements the simultaneous assignments
\[
\begin{aligned}
U^+&=U+u,&a^+&=h,&\pi_{\rm BOOT}^+&=\pi_{\rm BOOT}+h-a,\\
D_{\rm const}^+&=D_{\rm const}+c_{\rm const}(h-a),&u^+&=0,&R_t^+&=0.
\end{aligned}
\]
All other coordinates, including the new $A_f,B_f$, are preserved. The matrix is
\[
H_{\rm init}(x)=M_{\rm init}x,\qquad
M_{\rm init}=I_p-\sum_{r=2}^{7}e_re_r^T+e_8e_6^T+e_7e_1^T+c_{\rm BOOT}(e_1^T-e_7^T).
\]
Taking $A=M_{\rm init}$ in~\eqref{eq:A.3} with $C,D$ empty gives the standard FFN for this update. It preserves $A_f,B_f$, so these two rows can also be used in subsequent captures.

Initialization establishes BOOT. The suffix of the current pass uses $g_B=\rho(\pi_{\rm BOOT}-I)$ to select the BOOT rule, which simultaneously subtracts $g_B$ from $\pi_{\rm BOOT}$ and adds $g_B$ to $\pi_{\rm LENGTH}$. At a raw input $g_B=1$, so LENGTH is the unique active state at the end of the pass. The parser reads this control on the next pass.

The matrices also bound the values in each stage. Before initialization, $h=1$, $a,\pi_q,R_t\in[0,1]$, $U,u\in[0,1/4]$, and $0\le D_{\rm const}<1/2$. Thus $U+u\le1/2$, $\pi_{\rm BOOT}+h-a\le2$, and $D_{\rm const}+c_{\rm const}(h-a)<1$, and all three quantities are nonnegative. At an actual raw input the update writes exactly $U=f_j$, a valid constant stack, and BOOT as the unique state. At an actual feedback input it preserves the old values. The suffix therefore starts in the valid control box, with $\pi_{\rm BOOT}-I\in[-1,1]$ and both control increments of magnitude at most one.

\paragraph{Scale of the raw input and feedback.}
At a raw input, $a=U=0$ and $Q=C=0$, so attention contributes zero in the second block. If the half-vector after the first LN is $\nu_j(e_1+e_{R_t}+f_je_6)$, then
\[
H_{\rm init}\bigl(\nu_j(e_1+e_{R_t}+f_je_6)\bigr)
=\nu_j\underbrace{(e_1+e_7+f_je_8+c_{\rm BOOT})}_{s_{\rm BOOT}(j)}.
\]

where
\[
\nu_j=\frac{\kappa_j}{\sqrt{\kappa_j^2(2+f_j^2)/p+\varepsilon}}.
\]
The second LN changes only the common scale, giving
\[
\kappa_{j,\rm BOOT}=\frac{K\nu_j}{\sqrt{(K\nu_j)^2(3+f_j^2+c_{\rm const}^2)/p+\varepsilon}},\qquad
h_j^{(2)}=\kappa_{j,\rm BOOT}P(s_{\rm BOOT}(j)).
\]

Only the full EOS output enters the first feedback pass, so on the next step the parser receives $U=f_N$, the fixed constant stack, and LENGTH control together.\hfill$\square$

\Statement{Lemma}{C.5}{Parsing the six constant fields}{result:lem:C.parse}
Suppose the entry satisfies $\mathcal P$ with the post-initialization control LENGTH, $D_{\rm const}$ contains a valid six-field encoding, and the parser's work tapes are available for writing. In finitely many steps the fixed parser recovers the six digital fields $p,K,G,u_\varepsilon,v_\varepsilon,\sigma$, preserves $U$ and the original constant stack, and enters length comparison with $\mathcal P$ and the decoded fields ready for use. The number of fields is fixed, although their bit lengths may grow.
\prooftext
LENGTH receives the string written by BOOT, containing the fields $p,K,G,u_\varepsilon,v_\varepsilon,\sigma$ in that order. A field with value $z_j$ is encoded as $1^{\ell_j}0\operatorname{bin}(z_j)$. For example, the field for $4$ is $1110\,100$. Count the three leading $1$s, skip the $0$, and read the three bits $100$. This determines the field's right boundary. The next bit belongs to the next field.

The parser copies $D_{\rm const}$ into the right stack $R$ of its input tape and pops bits from this copy, preserving the original stack and $U$. For each $1$ in the length prefix it pushes one marker onto the counting stack $T$. It then pops one marker for each payload bit until $T$ is empty. The bits read so far are held in reverse order on the left stack $L_j$ of output tape $j$. Moving them one at a time back to the right stack $R_j$, with a plus sign and terminator at the respective ends, yields
\[
 L_j=0,\qquad R_j=\operatorname{enc}\bigl(+\operatorname{bin}(z_j)\#\bigr).
\]
Here $\operatorname{enc}$ is the base-$B_D$ stack encoding of Section~\ref{sec:A.1}, with symbol indices $d(\cdot)$. The input copy, counter, and six outputs occupy eight reserved tapes. The left stacks of the input-copy tape and the counting tape remain empty throughout.

\paragraph{Fixed control table.}
For each $j\in\{1,\ldots,6\}$ introduce three control states
$\mathrm{LEN}_j,\mathrm{BIT}_j,\mathrm{REV}_j$,
for reading the length prefix, reading the payload, and restoring the bit order, respectively.
There is also the entry state LENGTH and a fixed exit $q_{\rm out}$.
These are distinct coordinates of the same one-hot vector $\pi$.
There are only six possible field indices, regardless of the bit lengths of the fields.
Lemma~\ref{result:lem:C.initialize} ensures that the work tapes are empty on the first call.
If an existing workspace is reused,
the common workspace convention and Lemma~\ref{result:lem:G.digital} require a scan of the old span,
followed by clearing and resetting the tapes. The actual steps are charged separately.
At the cleared LENGTH entry, a single candidate transition performs
\[
R\leftarrow D_{\rm const},\qquad T\leftarrow0,\qquad
L_j,R_j\leftarrow0\ (1\le j\le6),\qquad
\pi\leftarrow e_{\mathrm{LEN}_1}.
\]
This copies a fixed number of coordinates in one step, irrespective of the length of the constant string.

Write
\[
\operatorname{push}_d(S)=\frac{dh+S}{B_D},\qquad
\operatorname{pop}_d(S)=B_DS-dh,
\qquad
q_{j+1}=
\begin{cases}
\mathrm{LEN}_{j+1},&j<6,\\
q_{\rm out},&j=6.
\end{cases}
\]
In the table, $b\in\{0,1\}$ denotes two fixed branches,
and $\varnothing$ denotes an empty stack.
All stack-top tests use $E_{d(b)}$ or $E_0$.
Unlisted coordinates are preserved. All right-hand sides in a row read the same old state.

\begin{center}
\small
\begin{tabular}{L{.29\linewidth}L{.49\linewidth}L{.12\linewidth}}
\toprule
Old control and stack-top tests & Candidate stack updates & Next control\\
\midrule
$\mathrm{LEN}_j$, top of $R$ is $1$
& $R\leftarrow\operatorname{pop}_{d(1)}(R)$,\newline
  $T\leftarrow\operatorname{push}_{d(1)}(T)$
& $\mathrm{LEN}_j$\\

$\mathrm{LEN}_j$, top of $R$ is $0$
& $R\leftarrow\operatorname{pop}_{d(0)}(R)$
& $\mathrm{BIT}_j$\\

$\mathrm{BIT}_j$, top of $T$ is $1$, top of $R$ is $b$
& $R\leftarrow\operatorname{pop}_{d(b)}(R)$,\newline
  $T\leftarrow\operatorname{pop}_{d(1)}(T)$,\newline
  $L_j\leftarrow\operatorname{push}_{d(b)}(L_j)$
& $\mathrm{BIT}_j$\\

$\mathrm{BIT}_j$, $T=\varnothing$
& $R_j\leftarrow\operatorname{push}_{d(\#)}(0)$
& $\mathrm{REV}_j$\\

$\mathrm{REV}_j$, top of $L_j$ is $b$
& $L_j\leftarrow\operatorname{pop}_{d(b)}(L_j)$,\newline
  $R_j\leftarrow\operatorname{push}_{d(b)}(R_j)$
& $\mathrm{REV}_j$\\

$\mathrm{REV}_j$, $L_j=\varnothing$
& $R_j\leftarrow\operatorname{push}_{d(+)}(R_j)$
& $q_{j+1}$\\
\bottomrule
\end{tabular}
\end{center}

In $\mathrm{LEN}_j$, the number of markers on $T$ equals the length of the prefix already read. On entry to $\mathrm{BIT}_j$ there are $\ell_j$ markers. After reading $k$ bits, $\ell_j-k$ markers remain and $L_j$ holds exactly those $k$ bits in reverse order. The $\mathrm{REV}_j$ transitions move them in the opposite direction, one at a time, onto $R_j$, which already contains the terminator. When $L_j$ is empty, adding the plus sign completes the record. Each step examines only the old stack tops, and a valid input selects exactly one row. In particular, the empty stack is detected on the pass following the pop of the last bit.

Each field takes $3\ell_j+3$ transitions in the table. After all six fields, $R=T=0$, each $L_j=0$, all six tape heads are on the plus sign, and the control is $q_{\rm out}$. The cost also includes the initial copy and the clearing of previously used tapes. The program writes back only the stacks and controls listed in the table. Even when a candidate symbol differs from the actual stack top, $\operatorname{pop}_d(S)-S=(B_D-1)S-d\in[-d,m_D-d]$. Pushing, copying, and clearing have increments of magnitude at most $U_D$. Thus $m_D+1$ suffices as a fixed selection bound, and the parser can pass $U$ and the original constant string to the length search along with its outputs.\hfill$\square$

\subsection{Length recovery and quantitative separation}
\label{sec:C.4}

\paragraph{Recovering the length from one position feature.}
With $n$ input bits, BOS and EOS bring the total prompt length to $N=n+2\ge2$ positions.
By Lemma~\ref{result:lem:C.read-one} the feature at position $i$ is
\[
 f_i=\frac{\mathrm e}{i+\mathrm e-1}-\frac1i
     =\frac{(\mathrm e-1)(i-1)}{i(i+\mathrm e-1)}.
\]
This feature depends only on position $i$, regardless of the bit there.
Lemma~\ref{result:lem:C.initialize} saves the feature at EOS as $U=f_N$.
Length recovery must therefore determine the integer $N$ from the saved value $U$.

These features distinguish all lengths, but the two smallest possible lengths require separate treatment.
We have $f_2$ approximately $0.231$, $f_3$ approximately $0.243$, and $f_4<0.226$.
Starting at $i=4$, the sequence $f_i$ is strictly decreasing.
Comparing $U$ with two fixed rationals therefore distinguishes the following three cases.
\[
\begin{array}{c|c}
 \text{Range of }U & \text{Value of }N\\ \hline
 U<23/100 & N\ge4\\
 23/100<U<47/200 & N=2\\
 U>47/200 & N=3
\end{array}
\]
The separation estimates below also show that $U$ never equals either threshold.

In the remaining case $N\ge4$, given a trial integer $t\ge4$,
place the threshold halfway between $f_t$ and $f_{t+1}$,
\[
 \theta_t=\frac{f_t+f_{t+1}}2.
\]
Since the feature is strictly decreasing on this range, $U>\theta_t$ implies $N\le t$,
and $U<\theta_t$ implies $N>t$.
Testing $4,8,16,\ldots$ in succession gives an integer interval containing $N$.
Bisection then reduces the interval to a single possible integer.

Each fixed threshold can be subtracted directly from $U$. Given a trial integer $t$, the program first computes a dyadic approximation to the midpoint $\theta_t$ and subtracts that approximation from $U$.
Both comparisons then use the same loop, repeatedly doubling the difference and clipping it to $[-1,1]$. The final value, $+1$ or $-1$, in the comparison slot determines the Boolean result.
Lemma~\ref{result:lem:C.compare} implements a single comparison,
and Lemma~\ref{result:lem:C.length-search} uses the results to complete the length search.
We then transfer the separation of the position features to the nodes used for interpolation.
\paragraph{Data available at the start of length recovery.}
When the EOS output first enters a feedback pass, the only nonzero logical fields are
\[
 h=a=1,\qquad \pi_{\rm LENGTH}=1,\qquad U=f_N,\qquad D_{\rm const}=c_{\rm const}.
\]
Here $h$ supplies the numerical unit, $a$ records initialization, and LENGTH starts the parser on the next step. Lemma~\ref{result:lem:C.parse}
reads $p,K,G,u_\varepsilon,v_\varepsilon,\sigma$ from a copy of the constant stack, placing each field on its own output tape. Length recovery preserves these data and returns the tape heads to the beginning of their records.
At this point the control is at the parser exit $q_{\rm out}$, $U$ and the original constant stack are available, and the temporary work slots for length recovery are empty.
The program first tests $U$ against the fixed thresholds. It writes the first trial value $t$ only on the $N\ge4$ branch.

\Statement{Lemma}{C.6}{Comparison at separated thresholds and Boolean sampling}{result:lem:C.compare}
Suppose the network is in the ordinary computation state $\mathcal P$, with the logical EOS reading $U=f_N$ saved.
The comparison routine has digital work tapes and analog work slots. Each digital work tape is represented by two digital stacks.
The program counts and computes thresholds on its digital tapes, and stores and amplifies the difference in the analog work slot $v_{\rm len}$.
The same fixed routine handles two requests.
\begin{enumerate}[label=(\arabic*)]
  \item \textbf{Fixed-threshold comparison.}
        Given $\theta\in\{23/100,47/200\}$, determine whether $U>\theta$.
  \item \textbf{Length comparison.}
        Suppose $N\ge 4$ and the caller has written the trial integer $t\ge 4$
        on a work tape. Determine whether $N\le t$.
\end{enumerate}

Every valid call returns in finitely many steps.
The return state is $\mathrm{LENRET}_1$ if the requested inequality holds
and $\mathrm{LENRET}_0$ otherwise.
On return the network satisfies $\mathcal P$, the comparison slot $v_{\rm len}$ is zero,
and both stacks of each private digital work tape of the comparator are empty.
The routine preserves $U$ and the data still needed by the caller.

\prooftext
Before each call the comparison slot $v_{\rm len}$ and the comparator's private digital work tapes are clear.
Let $v_0\in[-1,1]$ be the initial difference written to the comparison slot, and let $b$ be the positive integer number of amplification rounds.
In logical units with $h=1$, each round performs the update
\begin{equation}
 v_{\rm len}\leftarrow\operatorname{clip}_{[-1,1]}(2v_{\rm len})
 =-h+\rho(2v_{\rm len}+h)-\rho(2v_{\rm len}-h).
 \label{eq:C.length-amplify}
\end{equation}
Writing $v_j$ for the value of the comparison slot after round $j$, induction gives
\[
 v_j=\operatorname{sgn}(v_0)\min\{1,2^j|v_0|\}.
\]
If $|v_0|\ge2^{-b}$, then
\[
 v_b=\operatorname{sgn}(v_0)\in\{-1,1\},\qquad
 \frac{v_b+1}{2}=\mathbf1_{\{v_0>0\}}.
\]
The initial difference and the number of amplification rounds are chosen as follows for the two requests.

\paragraph{Case (1). Fixed threshold $\theta\in\{23/100,47/200\}$.}
A rational affine row writes $U-\theta h$ to the comparison slot, giving $v_0=U-\theta$. Hence $v_0>0$ if and only if $U>\theta$.
By $2.718<\mathrm e<2.719$ and the monotonicity of $f_i$ as a function of $\mathrm e$,
\[
 0.231<f_2<0.232,\qquad 0.242<f_3<0.243,\qquad f_4<0.226.
\]
The sequence $f_i$ decreases from $i=4$ onward by~\eqref{eq:C.length-gap}. Thus for $N\ge4$ we have $U\le f_4<0.226$, at distance greater than $0.004$ from both thresholds.
Together with the displayed intervals for $N=2,3$, this gives, for every valid $N$,
\[
 |v_0|=|U-\theta|>10^{-3}>2^{-10}.
\]
Thus $b=10$ rounds suffice to amplify the difference to unit magnitude.

\paragraph{Case (2). Length $N\ge4$ and trial integer $t\ge4$.}
\phantomsection\label{sec:C.threshold-preparation}
Set $\theta_t=(f_t+f_{t+1})/2$. The difference between consecutive features satisfies
\begin{equation}
 f_t-f_{t+1}=\frac{(\mathrm e-1)[t(t-1)-\mathrm e]}
 {t(t+\mathrm e-1)(t+1)(t+\mathrm e)}
 >\frac1{8t(t+1)}\ge\frac1{8(t+1)^2}.
 \label{eq:C.length-gap}
\end{equation}
where the inequality follows from $t(t-1)-\mathrm e\ge t^2/2$, $\mathrm e-1>1$, and $t+\mathrm e<2t$.
Since $f_i$ is strictly decreasing for $i\ge4$, we have $U\ge f_t>\theta_t$ if $N\le t$, and $U\le f_{t+1}<\theta_t$ if $N>t$.
Consequently $|U-\theta_t|\ge(f_t-f_{t+1})/2$.

Scanning a copy of the binary record of $t$ gives its bit length $\ell_t=\lceil\log_2(t+1)\rceil$. Use $b=2\ell_t+8$ amplification rounds and evaluation precision $r_t=b+12=2\ell_t+20$.
At this precision, Lemma~\ref{result:lem:G.certified-eval} returns a dyadic approximation $\widehat\theta_t\in[0,1]$.
By~\eqref{eq:C.length-gap}, the bound $t+1\le 2^{\ell_t}$, and the error estimate of that lemma,
\begin{equation}
 \begin{aligned}
 |U-\theta_t|&\ge \tfrac12(f_t-f_{t+1})
   >\frac1{16(t+1)^2}\ge 16\cdot 2^{-b},\\
 |\widehat\theta_t-\theta_t|&\le \tfrac52\cdot 2^{-r_t}<2^{-b}.
 \end{aligned}
 \label{eq:C.length-threshold-error}
\end{equation}
Thus $U-\widehat\theta_t$ and $U-\theta_t$ have the same sign, and $|U-\widehat\theta_t|>15\cdot2^{-b}$.
Copy $h=1$ into $X$. Since $\widehat\theta_t$ has a finite binary expansion and lies in $[0,1]$, Lemma~\ref{result:lem:D.horner} returns $\widehat\theta_t X=\widehat\theta_t$ exactly at port $H_d$.
The next step writes $v_{\rm len}\leftarrow U-H_d$, giving the initial difference $v_0=U-\widehat\theta_t$, with $v_0>0$ if and only if $N\le t$.

\paragraph{Sampling and return.}
The counter $c$ starts at $b$. After each application of the doubling and clipping update~\eqref{eq:C.length-amplify}, decrement $c$ by one.
When $c=0$, exactly $b$ rounds have elapsed. Then $v_{\rm len}=1$ if the requested inequality holds and $v_{\rm len}=-1$ otherwise.
Select the branch using $r=(v_{\rm len}+h)/2$ (Lemma~\ref{result:lem:D.control}). Both branches first clear the comparison slot and both stacks of every private digital tape. The routine then returns $\mathrm{LENRET}_1$ for $r=1$ and $\mathrm{LENRET}_0$ for $r=0$.
The return state satisfies $\mathcal P$.

The thresholds actually used in both comparisons lie in $[0,1]$. Since $U\in[0,1/4]$, the initial difference $v_0$ lies in $[-1,1]$, and each clipping round preserves this range. Thus $r=(v_{\rm len}+h)/2$ always lies in $[0,1]$.

The writeback formula of Lemma D.W requires a constant \(B\) such that the candidate new value differs from the old slot value by at most \(B\) in absolute value. When the initial difference is written, the old value $v_{\rm len}$ is replaced by $U-\theta$ or $U-H_d$, an increment of magnitude at most $1/4+1+1=9/4$.
At every subsequent clipped doubling, the old and new values both lie in $[-1,1]$, so the increment has magnitude at most $2$.
Thus $B=3$ suffices for both writebacks in Lemma~\ref{result:lem:D.control}.\hfill$\square$

\Statement{Lemma}{C.7}{Length recovery by doubling and integer bisection}{result:lem:C.length-search}
From the outputs of Lemma~\ref{result:lem:C.parse}, use the saved feature $U=f_N$.
In finitely many steps a fixed program returns the exact digital records $N$ and $n=N-2$, preserving $U$, the parameters needed subsequently, and $\mathcal P$.
Length recovery takes $\operatorname{poly}(\log(N+1))$ forward passes.

\prooftext
The program first compares the saved EOS reading \(U=f_N\) with fixed thresholds to determine whether \(N\) equals \(2\) or \(3\). If \(N\ge4\), it starts testing trial lengths. At each test the search retains the current endpoints \(L,R\) and the trial value \(t\), and passes a copy of \(t\) to Lemma C.6. The comparator uses \(U\) to decide whether \(N\le t\). The search chooses its trials and updates its endpoints as follows.

\begin{enumerate}[label=(\arabic*)]
\item \emph{Test whether $N$ equals $2$ or $3$.}
Apply Lemma~\ref{result:lem:C.compare} to test $U>23/100$. If the test fails, then $N\ge4$ and the program proceeds to step (2).
If it succeeds, $N$ is either $2$ or $3$. Test $U>47/200$. If this test succeeds, write $N=3,n=1$. Otherwise write $N=2,n=0$. The search ends in either case.
\item \emph{Find an upper bound on $N$ by successive doubling.}
We now know that $N\ge4$. Use Lemma~\ref{result:lem:G.digital} to write $L=3,R=4$.
At each iteration copy $R$ to the trial value $t$ and use Lemma~\ref{result:lem:C.compare} to test $N\le t$.
If $N>t$, the current $R$ is smaller than $N$. Save it as $L$, double $R$, and repeat.
This tests $4,8,16,\ldots$ in succession until the first time $N\le R$ holds. At this point $L<N\le R$.
If the first trial succeeds, then $N=4$. Otherwise $L$ is the preceding trial value, so $R=2L<2N$. In both cases $R<2N$.
\item \emph{Determine $N$ by bisection in $(L,R]$.}
While $R-L>1$, divide $L+R$ by two and round down to obtain the midpoint $t=\lfloor(L+R)/2\rfloor$.
Then $L<t<R$ and $t\ge4$, so Lemma~\ref{result:lem:C.compare} applies.
If $N\le t$, then $N\in(L,t]$ and we set $R=t$. If $N>t$, then $N\in(t,R]$ and we set $L=t$.
Each update thus preserves $L<N\le R$, and the new interval width is at most half the old width, rounded up.
When $R-L=1$, the only integer in the interval is $R$. Write $N=R$ and $n=R-2$.
For example, when $N=7$, testing $4$ gives $N>4$ and testing $8$ gives $N\le8$. Bisection starts from $(4,8]$.
Testing $6$ reduces the interval to $(6,8]$, and testing $7$ reduces it to $(6,7]$, yielding $N=7,n=5$.
\end{enumerate}

Once the search ends, the program writes $N$ and $n=N-2$ to their fixed output locations and clears all temporary tapes and slots used in the search.

If $n\ge1$, the next task is to recover the $n$ input bits. From $n$ the loader determines the grid for subsequent queries and computes the upper bound $V=2^\sigma(n+2)^9$ on the sequence position at the end of loading. This bound determines the precision required for later numerical computations, as detailed in Appendix~\ref{sec:G.3}.

If $n=0$, the input is empty and the program can prepare the handoff immediately. It empties the two target-machine stacks ($L_s=R_s=0$), preserves $\chi=\mathrm{ACCEPT}=0$, clears the spent constant copy, the six parsed fields, and the length records, and enters the handoff state of Lemma~\ref{result:lem:F.handoff}.

\paragraph{Cost of the search.}
We count forward passes for the entire length search, including all steps of each comparator call.
Set $L_{\rm len}=1+\lceil\log_2(N+1)\rceil$. Each doubling multiplies the upper endpoint by two, and each bisection reduces the width $w$ to at most $\lceil w/2\rceil$. The two phases together use $O(L_{\rm len})$ comparisons.

For the cost of one comparison, observe that all trial values $t$ are smaller than $2N$ and have bit length $O(L_{\rm len})$.
By Lemma~\ref{result:lem:C.compare}, both the number of precision bits for threshold evaluation and the number of amplification rounds are $O(L_{\rm len})$.
By the estimate in Appendix~\ref{sec:G.4.5}, a comparison and the associated endpoint update together require $O(L_{\rm len}^4)$ forward passes.
Thus the number of forward passes for the entire length search is
\[
 O(L_{\rm len})\cdot O(L_{\rm len}^4)=O(L_{\rm len}^5). \tag*{$\square$}
\]

\paragraph{From separation of length features to separation of interpolation nodes.}
Once the length is known, on the nonempty branch set
\[
 q=2^{\lceil\log_2n\rceil},\qquad
 \lambda_r=-\frac r{8q}\quad(0\le r<n),\qquad
 x_j=\exp\!\left(-\frac{k_j}{8q}\right)\quad(1\le j\le N).
\]
Here $q$ denotes $q_{\rm grid}$ in the main text.
Then $t(\lambda_r)=n^{-1}\sum_{j=2}^{n+1}\omega_jb_jx_j^r$
is a power moment of the input bits.
The next lemma gives an explicit lower bound on the spacing of these known, pairwise distinct nodes.
This bound determines the precision used in subsequent digital evaluation and interpolation.

\Statement{Lemma}{C.1}{Minimum spacing of the interpolation nodes}{result:lem:C.1}
Suppose $n\ge1$. At any two distinct raw positions $j,\ell\in\{1,\ldots,N\}$, the position features, position keys, and interpolation nodes satisfy, respectively,
\begin{equation}
 |f_j-f_\ell|\ge\frac{20}{363N^4},\qquad
 |k_j-k_\ell|\ge\frac1{20pN^4},\qquad
 |x_j-x_\ell|\ge\delta:=\frac1{640pN^5}.
 \label{eq:C.2}
\end{equation}

\prooftext
The interpolation formula below has denominator $x_j-x_\ell$. To bound its magnitude, we first separate the position features $f_j,f_\ell$ and then estimate how much separation remains when we pass to the corresponding position keys and interpolation nodes.

\begin{enumerate}[label=(\arabic*)]
\item \emph{Position-feature spacing.}
Putting $f_j=\mathrm e/(j+\mathrm e-1)-1/j$ over a common denominator gives
\[
 f_j-f_\ell=
 \frac{(\mathrm e-1)(\ell-j)\bigl((j-1)(\ell-1)-\mathrm e\bigr)}
 {j(j+\mathrm e-1)\ell(\ell+\mathrm e-1)}.
\]
In the numerator, $|\ell-j|\ge1$. Also, $(j-1)(\ell-1)$ is an integer, and $8/3<\mathrm e<11/4$, so the distance from this integer to $\mathrm e$ is at least $1/4$.
Using $\mathrm e-1>5/3$, the magnitude of the numerator is at least $(5/3)(1/4)$. The denominator is at most $(11/4)^2N^4$, since $j+\mathrm e-1\le11j/4$ and the same bound holds with $\ell$ in place of $j$. Thus
\[
 |f_j-f_\ell|
 \ge\frac{(5/3)(1/4)}{(11/4)^2N^4}
 =\frac{20}{363N^4}.
\]

\item \emph{Position-key spacing.}
The position key is $k(f)=\kappa(f)f/p$. Since the scale $\kappa(f)$ also varies with $f$, we bound the derivative of the full function $k(f)$.
Set $A_0=(K^2+\varepsilon)/p$ and $D_0=2A_0+\varepsilon^2$. Then
\[
 \kappa(f)=\frac K{\sqrt{D_0+A_0f^2}},
 \qquad k'(f)=\frac{\kappa(f)}{p\bigl(1+A_0f^2/D_0\bigr)}.
\]
On $0\le f\le1/4$, the parameter estimates of Lemma~\ref{result:lem:C.read-one} give $\kappa(f)\ge1$.
Since $D_0\ge2A_0$, we also have $A_0f^2/D_0\le1/32$ and hence $k'(f)\ge32/(33p)$.
By the mean value theorem,
\[
 |k_j-k_\ell|
 \ge\frac{32}{33p}\,|f_j-f_\ell|
 \ge\frac1{20pN^4}.
\]

\item \emph{Interpolation-node spacing.}
The node map is $x(k)=\exp(-k/(8q))$. For $0\le k\le1/8$ and $q\ge1$ we have $x(k)\ge1/2$, so $|x'(k)|=x(k)/(8q)\ge1/(16q)$.
Applying the mean value theorem again and substituting $q=2^{\lceil\log_2 n\rceil}\le2N$ yields
\[
 |x_j-x_\ell|
 \ge\frac{|k_j-k_\ell|}{16q}
 \ge\frac1{320pqN^4}
 \ge\frac1{640pN^5}=\delta.
\]
\end{enumerate}
Therefore, if each node is approximated with error at most $\delta/4$, two approximate nodes are still separated by at least $\delta-2(\delta/4)=\delta/2$.
Lemma~\ref{result:lem:F.coefficients} can thus use $\delta/2$ as a lower bound on the magnitude $|\widetilde x_j-\widetilde x_\ell|$ of an approximate denominator.\hfill$\square$

\subsection{Input and output scales of each Transformer block}
\label{sec:C.5}
In the paired representation $\kappa P(s)$ the logical carrier satisfies $s_h=1$, and its physical value is the common scale $\kappa$. We show that throughout input loading and target simulation the input and output scales of every block satisfy
\[
\frac12\le\kappa\le\sqrt p.
\]
The raw embedding has scale $1$. We show, block by block in execution order, that whenever the program state meets the conditions of the current step, a block whose input scale lies in the stated interval also has output scale in that interval.

\paragraph{(1) Bounds on attention writes.}
At raw position $i$ the first read block $L_1$ writes the position feature $f_i$. Since $0\le f_i<1/4$, the norm of this paired write is less than $\sqrt2/4$. At feedback positions the two heads cancel and the attention increment is zero. The second read block $L_2$ also has zero attention increment when $C=0$. It remains to bound the two readings written during capture.

Let $o_0$ be the output of the unboosted head and $Z$ its softmax denominator. The boosted head raises the score of EOS, whose value vector is zero, so the numerators agree and the new denominator is $Z+\Delta$. Writing $o_+$ for the output of the boosted head, the difference is
\[
o_0-o_+=\frac{\Delta}{Z+\Delta}\,o_0,
\qquad 0\le\frac{\Delta}{Z+\Delta}\le1.
\]
The unboosted output is a convex combination of all value vectors through the current position. By the table in Lemma~\ref{result:lem:C.read-two}, each has norm at most $1/\sqrt{2p}$, so $\|o_0-o_+\|_2\le\|o_0\|_2\le1/\sqrt{2p}$. The output projection writes the two channels into the positive and negative paired coordinates, multiplying the norm by $\sqrt2$. Thus the norm of the attention increment is at most $\sqrt2/\sqrt{2p}=1/\sqrt p$.
Only input bits contribute to the first channel, and only BOS contributes to the second. The respective physical increments are at most $1/(2\sqrt p)$ and $1/\sqrt p$. Both $A_f,B_f$ are zero before capture. Dividing the increments by the block's input scale $\kappa\ge1/2$ gives
\[
0\le A_f\le\frac1{\sqrt p},\qquad
0\le B_f\le\frac2{\sqrt p}\le1.
\]
These upper bounds hold for any finite physical query and therefore apply even before query calibration is complete.

\paragraph{(2) Scale after the first LN.}
Let $u$ be the physical input to the current block and $d$ its attention increment. Both the raw embedding and the preceding block's LN output satisfy $\|u\|_2\le\sqrt{2p}$. By the bounds above, each read block has $\|d\|_2\le\sqrt2$, and each pure computation block has $d=0$. Thus the paired vector $u+d$ entering the first LN has mean zero and variance bounded by
\[
\operatorname{Var}(u+d)
=\frac{\|u+d\|_2^2}{2p}
\le\frac{(\sqrt{2p}+\sqrt2)^2}{2p}\le9.
\]
Attention preserves the carrier coordinate, so the first LN rescales the carrier from $\kappa$ to
\[
\nu=\frac{\kappa}{\sqrt{\operatorname{Var}(u+d)+\varepsilon}}
\ge\frac1{2\sqrt{9+\varepsilon}}.
\]

\paragraph{(3) Scale after the second LN.}
Let $y$ be the logical half-vector after the block's FFN and residual update, expressed in the fixed storage units. At raw positions the first read block preserves the new feature $f_i$, and at feedback positions it preserves the old fields. The second read block initializes raw positions by Lemma~\ref{result:lem:C.initialize}. At feedback positions it preserves the old fields and the readings from the current pass. Part (1) bounds the new $A_f,B_f$ during capture.

The two read blocks are followed, in order, by the clock blocks $T_{12},T_v$, the ordinary computation blocks $G_1,\ldots,G_G$, and the final writeback block $F_{\rm end}$. The clock blocks have zero intermediate values during ordinary steps and values in $[0,1]$ during an actual wait (Lemma~\ref{result:lem:E.wait}). The ordinary computation blocks store intermediate results in the units of Appendix A.4, so each coordinate has absolute value at most \(1\). The final writeback commits the updated state and data. These meet the range requirements of the next step and, in their own storage units, have absolute value at most \(1\) as well.

The first 24 interface coordinates use the units of Section~\ref{sec:C.1}, and the remaining persistent coordinates use the storage units chosen in Appendix~\ref{sec:A.4}. Consequently, for every type of block the logical half-vector $y$ satisfies $|y_r|\le1$ for $1\le r\le p$, and its carrier coordinate satisfies $y_h=1$. Thus
\[
1\le\|y\|_2^2\le p.
\]
The second LN receives $K\nu P(y)$ and outputs $\kappa_{\rm next}P(y)$. By the normalization formula,
\[
\kappa_{\rm next}^{-2}
=\frac{\|y\|_2^2}{p}+\frac{\varepsilon}{K^2\nu^2}.
\]
Substituting the bounds on $\|y\|_2^2$ and $\nu$ and using the choice of gain $K$ in Section~\ref{sec:C.1} gives
\[
\frac1p\le\kappa_{\rm next}^{-2}
\le1+\frac{4\varepsilon(9+\varepsilon)}{K^2}<4.
\]
Hence $1/2\le\kappa_{\rm next}\le\sqrt p$, exactly the entry condition for the next block.

Within a forward pass, the output of each block is the input to the next. At a feedback position, the final output of the preceding pass is the input to the current pass. Induction over the blocks starting from the raw scale $\kappa=1$ proves the asserted bounds. Section~\ref{sec:G.5} shows that the actual loading process satisfies the validity conditions used here up to and including handoff.

\paragraph{A target row with the same stored history.}
The two heads within each read block have identical key and value
projections. Appendix~\ref{sec:J} writes both on the same coordinate
grid at a given layer and position. Their earlier key and value
records therefore agree entry by entry, including the records written
during numerical loading. In a clean target comparison retain all
these stored records and use the actual positive carrier and stack
ratios. Set the raw flags and the capture flag to their exact target
values of zero. In the first block the two current queries both vanish;
in the second they agree because $C=0$. The respective pairs of
head outputs agree on this cache, including the current rows.
There is consequently no attention increment in the clean target row.
The initializer preserves the target fields and the computed target
update uses the stack tests of Section~\ref{sec:A.robust-run}.
The numerical row differs from the exact update on its own incoming
record by at most $2^{-q_i}$, by Appendix~\ref{sec:J}.
The one-row Lipschitz estimate of Appendix~\ref{sec:I.2} bounds the
effect of changing just the incoming feedback vector, uniformly in
the length of this shared cache. The same layerwise argument applies
at entry to the final FFN. These estimates and the target scale
margin of Section~\ref{sec:A.robust-run} are used in
Appendix~\ref{sec:K.run}.

\subsection{Computation, queries, and handoff in the NoPE loading program}
\label{sec:C.6}
\paragraph{Ordinary computation.}
Theorem~\ref{result:thm:fixed-control} compiles the loading program's update rules into a single set of fixed matrices. Each forward pass uses the control state at the beginning of the pass and the guard of each rule to select one update, then commits the new data and control state simultaneously in the last block. By Corollary~\ref{result:cor:C.pure}, in ordinary computation the two read blocks and the initializer preserve the data needed by the current step. Subsequent computation blocks can therefore execute the selected update directly, for example copying a binary integer or updating a real register.

\paragraph{Queries.}
The second read block uses the query $Q$ and capture flag $C$ present at the start of the pass. During a wait, $C=0$, the ordinary computation gates output zero, and the wait clock continues to update. The pass that ends the wait sets $C$ to $1$ at its end. The second read block of the next pass then uses $Q$ to obtain the two readings $A_f,B_f$. Later computation blocks in that same pass save them in $A_{\rm new},B_{\rm new}$, respectively. On the following pass the program restores the caller's saved data and writes the two readings into the result coordinates $A,B$. Appendix~\ref{sec:E} gives the construction.

\paragraph{Handoff.}
When loading is complete, the program clears the loading control, sets the target control to the target machine's initial state, and simultaneously writes the acceptance bit of that state (Lemma~\ref{result:lem:F.handoff}). The first transition of the target machine is executed on the next forward pass. Appendix~\ref{sec:G} proves that the loader reaches handoff within the prescribed position budget and bounds the number of forward passes needed for loading.

\section{Elementary operations of the loading program and their composition}
\label{sec:D}
Appendix~\ref{sec:A.operations} lists the elementary operations available to the loading program. Here we implement them on a single fixed network and show how the program reuses them in loops and subroutine calls. At a step satisfying the \hyperref[sec:C.call-contract]{entry condition $\mathcal P$ for ordinary computation} of Appendix~\ref{sec:C}, the single-step compiler of Appendix~\ref{sec:A} selects a program branch from the current control state and the data read, writes the result to the designated coordinates, and updates the control state simultaneously. Using this construction, we implement read and write operations and integer arithmetic on digital work tapes. We also approximate exponentials, square roots, and the squares and products of analog values, giving error and step bounds for the approximations.

To compose these operations, each call site must \hyperref[sec:A.workspace]{specify where its inputs reside, where the results are written, and which old values are needed after return}. For example, two successive calls to the squaring routine write their results to the same coordinate. If the first result is needed later, it must be copied to another coordinate before the second call. We finally show that when the control graph is fixed, the call depth is bounded by a constant, and every call and loop iteration satisfies these interface conditions, the number of work coordinates is independent of the input length and the number of iterations.

\subsection{Coordinates, tapes, and control}
\label{sec:D.operations}
We first show how the branch selected by the old control state writes its results to designated coordinates. We then describe reading, writing, and arithmetic on the digital tapes.

\Statement{Lemma}{D.W}{Writing to designated coordinates and conditional transitions}{result:lem:D.control}
Suppose that the old control state, the digital stacks, and the bounded analog inputs are available at an ordinary computation step. For each program-state branch, suppose that update expressions built from rational affine operations and ReLUs specify new values for finitely many target coordinates. In particular, assigning a fixed rational constant \(c\), the old value \(x_j\) of another coordinate, or \(0\) implements constant assignment, copying, or clearing, respectively. The network can simultaneously write the new target values and successor control specified by the branch selected by the old state, preserving all other persistent coordinates. If a step uses an analog value \(r\) to choose between two successors, we require that \(r\) remain in \([0,1]\) throughout the run and equal exactly \(0\) or \(1\) when the test is made.

\prooftext\ Let $x$ denote the old values used in this step. Consider one branch and one target coordinate. If its old value is $y$ and the prescribed new value is $F(x)$, the required increment is $\Delta=F(x)-y$. Each input coordinate has a prescribed range. Propagating bounds through the affine and ReLU operations in $F$ gives a rational $B$ such that $|\Delta|\le B$ throughout the input range. Let $g$ be the branch selection bit. By the construction of Appendix~\ref{sec:A.4}, using the logical coordinate $h=1$, this branch updates $y$ by
\[
 y^+=y+\rho\!\bigl(\Delta+B(g-h)\bigr)-\rho\!\bigl(-\Delta+B(g-h)\bigr).
\]
On the selected branch, $g=1$, so the difference of the two terms is $\rho(\Delta)-\rho(-\Delta)=\Delta$ and hence $y^+=F(x)$. On an unselected branch, $g=0$, and $|\Delta|\le B$ makes both ReLU terms vanish.

If several branches can update $y$, add their respective increments to the old value $y$. Exactly one branch is selected at each step, so only this branch can change $y$. Coordinates it does not specify take their old values. The same formula updates each coordinate of the successor control. All expressions use values from the beginning of the step. For example, a step may copy $X$ into $F_+$ and clear $X$ simultaneously. The value written to $F_+$ is the value of $X$ before clearing.

To assign a constant $c$, copy a coordinate $x_j$, or clear a coordinate, take $F(x)=ch$, $F(x)=x_j$, or $F(x)=0$, respectively. To clip $z$ to a fixed interval $[l,u]$, take
\[
 F(x)=lh+\rho(z-lh)-\rho(z-uh).
\]

Finally, consider a successor test on an analog value $r$. Let $g$ indicate whether the old control state and the required top symbols enable this test. The selection bits for the successors corresponding to $r=1$ and $r=0$ are, respectively,
\[
 g_1=\rho(g+r-h),\qquad g_0=\rho(g-r).
\]
When $g=0$, the bound $0\le r\le1$ gives $g_1=g_0=0$. When $g=1$, we have $(g_1,g_0)=(r,1-r)$. By hypothesis, $r$ then equals exactly $0$ or $1$, so precisely one successor is selected. Substituting its selection bit in the write formula updates the target coordinates and the successor control simultaneously.\hfill$\square$

\subsubsection{Records and operations on digital work tapes}
\label{sec:D.digital}
Each digital work tape is represented by a left and a right stack. Integers and rational numbers are stored as binary records, with delimiters between fields. To read field $j$, the program scans from the beginning of the table to the appropriate delimiter and reads the field one bit at a time.

\Statement{Lemma}{D.1}{Field access and bitwise integer arithmetic}{result:lem:G.digital}
Suppose the program satisfies the ordinary computation entry condition $\mathcal P$ and the input fields contain integers or rational numbers in the prescribed format. Given the input fields and an output location, the fixed network can read, copy, and rewrite a specified field. It can add, subtract, multiply, compare, and shift binary integers using bitwise operations. For integer division with divisor $d\ne0$, it returns the quotient $q=\lfloor a/d\rfloor$ and the remainder $a-qd$.

At the end of a call, the program leaves the exact result at the specified location, clears the rest of the workspace used by the call, and moves each head to the position specified by the caller. Condition $\mathcal P$ still holds, and fields outside the write region retain their values.

For a given call, choose $S\ge 2$ so that, on each work tape, all record accesses, head movements, and erasures of temporary data take place within a contiguous span of at most $S$ cells. For a record awaiting erasure, the span extends through its end marker. Let $b$ be the largest binary bit length among the operands, intermediate integers, results, and counters used by the call. The number of elementary transitions is bounded by
\begin{equation}
T_{\mathrm{macro}}\le C\bigl\{S\log_2(S+2)+b^2+1\bigr\}.\label{eq:G.2}
\end{equation}
Here $S$ and $b$ may depend on the data of the call and the constant $C$ depends only on the fixed program.

\prooftext\ \textbf{Record representation and a single read/write step.}
Two stacks represent each digital work tape. The left stack holds the symbols to the left of the head. The right stack begins at the current cell. For example, to store $R=4$ on an empty right stack, push $\#$, $0$, $0$, $1$, and $+$ in that order. Reading from the top gives the record $\mathtt{+100\#}$.

Suppose there are $k_D$ work tapes, with $2k_D$ stacks encoded by $s_1,\ldots,s_{2k_D}$. By Appendix~\ref{sec:A.1}, if the top symbol has index $d$, then $E_d(s)=1$ and all other symbol detectors return zero. The empty stack has index $0$. For a rule requiring control state $q$ and respective stack-top indices $d_1,\ldots,d_{2k_D}$, the selection bit is
\[
 g_e=\rho\!\left(\pi_q+\sum_{\nu=1}^{2k_D}E_{d_\nu}(s_\nu)-2k_D-I\right).
\]
In ordinary computation the wait symbol satisfies $I=0$. The argument in parentheses equals $1$ when the state and all stack tops match. Any mismatch makes it at most $0$. Thus exactly one branch is selected at each step.

For example, suppose the current tape has stacks $L,R$ and the old top of the right stack has index $v$. If the selected branch writes symbol $d$ and moves one cell to the right, it pushes $d$ onto the left stack and pops $v$ from the right stack, giving
\[
 L^+=\frac{d+L}{B_D},\qquad R^+=B_DR-v.
\]
Appendix~\ref{sec:A.2} gives the corresponding formulas for a left move and for rewriting in place. An empty stack reads as a blank. To leave a tape untouched, retain both of its stack encodings. Lemma~\ref{result:lem:D.control} writes these stack values and the successor control state at the end of the same pass. The next pass executes the next rule in the new state.

\paragraph{Reading and rewriting fields.}
To read field $j$, scan from the beginning of the table, incrementing a counter after each field. Once $j-1$ fields have been passed, the head is at the start of the desired field. Copying its bits through the end marker retrieves the entire record. For example, the assignment $t=R$ copies the record for $R$ to the location designated for $t$. The same procedure copies arithmetic operands to work tapes, on which subsequent iterations operate directly.

A replacement field can have a different length. The program clears a designated spare tape and writes the rebuilt table to it, copying the unchanged prefix, the replacement field, the unchanged suffix, and the table end marker in order. A temporary marker bit on each tape's first table cell survives erasure of that cell's data. The program erases the original table through its old end marker, rewinds both heads to their marks, and copies the rebuilt table back to the original tape. Finally it clears the spare through its end marker, removes the temporary marks, and restores the prescribed head positions. The caller thus finds the updated table on the same tape, with the other fields in their original order.

\paragraph{Comparison, addition, and subtraction.}
To compare two integers, first inspect their signs. For equal signs, compare their magnitudes. After redundant leading zeros have been removed, a longer magnitude is larger. For equal lengths, read from the most significant bit downward. The first unequal pair determines the ordering, and the numbers are equal if no pair differs.

Signed addition and subtraction now reduce to adding magnitudes or subtracting the smaller magnitude from the larger. For current bits $u,v$, put $t=u+v+c_{\rm in}$ for addition and $z=u-v-d_{\rm in}$ for subtraction, and compute respectively
\[
\begin{aligned}
 c_{\rm out}&=\rho(t-1)-\rho(t-2),& y&=t-2c_{\rm out},\\
 d_{\rm out}&=\rho(-z)-\rho(-z-1),& y'&=z+2d_{\rm out}.
\end{aligned}
\]
A carry occurs when $t\ge2$ and a borrow when $z<0$. Start at the least significant bit with zero incoming carry or borrow. Each bit satisfies $t=y+2c_{\rm out}$ or $z=y'-2d_{\rm out}$. Summing with the appropriate bit weights cancels the carries or borrows passed between adjacent positions, giving the full sum or difference. In addition, write any final carry as the most significant bit. Remove redundant leading zeros and use positive zero as the unique encoding of zero.

\paragraph{Shifts, multiplication, and division.}
For a nonnegative integer, a left shift by $k$ bits appends $k$ zeros at the low end, and a right shift by $k$ bits discards the lowest $k$ bits. A left shift of zero returns zero directly, as does a right shift that removes all significant bits.

Multiplication uses shifts and additions. Let $A,B$ be the magnitudes of the inputs. Starting at $Z_0=0$, read the bits of $B$ from low to high. At position $i$ with bit $b_i$, add $A2^i$ to the accumulator if $b_i=1$. If another bit remains, shift the addend left by one. After processing the lowest $i$ bits,
\[
 Z_i=A(B\bmod 2^i).
\]
Each iteration adds precisely the current bit's contribution to the product. After the last bit, the accumulator holds $AB$. Write the result with the sign prescribed by the inputs, using positive zero for a zero product.

Long division reads the dividend from high to low. Let $D>0$ be the magnitude of the divisor, and initialize the quotient and remainder to $J=U=0$. Suppose the prefix read so far is $P=DJ+U$ with $0\le U<D$. When the next bit $\alpha$ is read, the new prefix is
\[
 2P+\alpha=D(2J)+V,\qquad V=2U+\alpha<2D.
\]
One comparison suffices. If $V\ge D$, the new quotient and remainder are $2J+1$ and $V-D$. Otherwise they are $2J$ and $V$. Both updates keep the remainder in $[0,D)$. After the last bit, $J,U$ are therefore the quotient and remainder of the magnitudes.

For signed $a,d$, first apply the signs to obtain the quotient truncated toward zero. If the signs differ and the magnitude remainder is nonzero, subtract one from the quotient to obtain $q=\lfloor a/d\rfloor$. The corresponding remainder is $a-qd$. Thus for a positive denominator $d$ this quotient gives the floor directly, and the ceiling is $-\lfloor(-a)/d\rfloor$.

\paragraph{Numerical ranges for the fixed network.}
The network also evaluates candidate values for unselected rules, so these require uniform bounds. If the tape alphabet has $m_D$ symbols, take $B_D=2m_D+2$ and $U_D=m_D/(B_D-1)$. Every stack encoding $s$ lies in $[0,U_D]$. For any candidate index $0\le d\le m_D$, even one that disagrees with the actual top,
\[
 \left|\frac{d+s}{B_D}\right|\le U_D,\qquad
 |B_Ds-d|\le B_DU_D+m_D.
\]
The quantities $t$ and $z$ in bitwise addition and subtraction lie in $[0,3]$ and $[-2,1]$, respectively. Propagate these bounds layer by layer through stack-top tests, head movements, and bit operations. Bound an affine expression by the sum of the absolute values of its terms, and retain this bound after ReLU. All rules and formulas are fixed before compilation. Hence all intermediate magnitudes and the absolute differences between candidate and old values have fixed rational upper bounds, as required for the writes in Lemma~\ref{result:lem:D.control}. These bounds are independent of record length.

\paragraph{Termination and step count.}
Consider field access first. Each call locates a fixed number of operand and result fields. Locating one field takes at most $S$ tape cells. At each delimiter, the program updates and compares a field index of bit length $O(\log(S+2))$. Each pass to copy a table, erase it through its end marker, or rewind a head traverses at most $S$ cells. The fixed number of such passes costs $O(S)$ in total, including the copy back to the original tape and erasure of the old tail when the new table is shorter. The total field-access cost is $O(S\log(S+2))$ steps.

For the arithmetic cost, each multiplication iteration processes one multiplier bit and each long-division iteration processes one dividend bit. Both therefore take at most $b$ iterations. Each iteration makes a fixed number of scans of records of length $O(b)$ and takes $O(b)$ steps including head movements. Addition, subtraction, comparison, and shifts also fit within the total bound $O(b^2)$. Any bits introduced by shifting a nonzero integer left already count toward the result length. Combining these costs gives
\[
 T_{\mathrm{macro}}\le C\bigl\{S\log_2(S+2)+b^2+1\bigr\},
\]
which is~\eqref{eq:G.2}, with $C$ depending only on the fixed program.

All scans and bitwise loops terminate on finite records. On return, the specified fields hold the exact results, temporary records have been cleared, and all heads are in their agreed positions. Each elementary step preserves valid stack encodings and the ordinary computation condition $\mathcal P$, and fields outside the write region retain their values. The routine therefore meets the local implementation conditions of Theorem~\ref{result:thm:fixed-control}.\hfill$\square$

\subsection{Interval enclosures and arithmetic on register values}
\label{sec:D.arithmetic}
We compute bounds for exponentials and square roots on finite digital work tapes and use them to evaluate nodes, weights and thresholds. A register can also hold a finite rational logical value. We give an exact logical update for multiplying this value by a known finite binary fraction, followed by approximations to the square and product of register values. Their error estimates use the corresponding mathematical functions as references.
\subsubsection{Enclosing the exponential with digital records}
\label{sec:D.exp}
\Statement{Lemma}{D.2}{Upper and lower bounds for the exponential}{result:lem:G.exp}
Suppose the program satisfies the ordinary computation entry condition $\mathcal P$ and the digital work tapes contain a dyadic rational $z\in[-1,1]$ and an integer $r\ge0$. A fixed program writes dyadic rationals $L_r(z)$ and $U_r(z)$ in two designated output fields such that
\[
 L_r(z)\le e^z\le U_r(z),\qquad U_r(z)-L_r(z)<2^{-r}.
\]
On return, $\mathcal P$ still holds, and the inputs and all fields protected by the caller retain their values.

\prooftext\ Set $y=z/2$. Approximate $e^y$ by a Taylor polynomial, then use $e^z=(e^y)^2$ to obtain the desired upper and lower bounds. Take the polynomial degree to be $K_e=r+8$ and evaluate from the highest degree downward. Set
\[
 h_{K_e}=1,\qquad h_{k-1}=1+\frac{y}{k}h_k,\qquad k=K_e,\ldots,1.
\]
Expanding the recursion gives
\[
 h_0=1+y+\frac{y^2}{2!}+\cdots+\frac{y^{K_e}}{K_e!}.
\]
Only the current $h_k$ need be retained in each iteration. The choice $y=z/2$ ensures $|y|/k\le1/2$, so each iteration propagates at most half of the preceding error.

\paragraph{Computation on the digital work tapes.}
Write $y$ as $Y/2^R$ with $Y$ an integer and $R\ge1$. Use $P_e=r+8$ fractional bits, with $T_e=2^{P_e}$ and $\delta_e=1/T_e$. The work tape stores the integer $H_k$, so that $H_k/T_e$ approximates $h_k$. Initially write $H_{K_e}=T_e$. Round down after each iteration to a grid of spacing $\delta_e$. The corresponding integer operation is
\[
 H_{k-1}=T_e+\left\lfloor\frac{YH_k}{k2^R}\right\rfloor,
 \qquad k=K_e,\ldots,1.
\]
Since $k2^R$ is positive and $Y$ may have either sign, the integer multiplication and floor division of Lemma~\ref{result:lem:G.digital} apply directly. If $0\le H_k\le2T_e$, then $|y|/k\le1/2$ gives
\[
 0\le T_e+\frac{y}{k}H_k\le2T_e.
\]
Both bounds are integers, so taking the floor preserves the range. Starting from $H_{K_e}=T_e$, we therefore have $0\le H_k\le2T_e$ at every iteration.

\paragraph{Error and returned interval.}
Write $E_k=|H_k/T_e-h_k|$. The new rounding error in each iteration is less than $\delta_e$, so
\[
 E_{K_e}=0,\qquad E_{k-1}\le\tfrac12 E_k+\delta_e,\qquad E_0\le\delta_e\sum_{j=0}^{K_e-1}2^{-j}<2\delta_e.
\]
Moreover, since $|y|\le1/2$, the truncation error of the Taylor polynomial satisfies
\[
 |h_0-e^y|\le\sum_{j>K_e}\frac{|y|^j}{j!}
 \le\sum_{j>K_e}2^{-j}=2^{-K_e}=\delta_e.
\]
Thus $H_0/T_e$ and $e^y$ differ by less than $3\delta_e$. Both belong to $[0,2]$, so their squares differ by at most four times that amount. The program squares $H_0/T_e$ and rounds down once more, obtaining
\[
 q_e=\frac{1}{T_e}\left\lfloor\frac{H_0^2}{T_e}\right\rfloor,
 \qquad |q_e-e^z|<12\delta_e+\delta_e=13\delta_e.
\]
The program therefore returns
\begin{equation}
 I_r(z)=[L_r(z),U_r(z)]=[q_e-16\delta_e,\ q_e+16\delta_e].
 \label{eq:G.3}
\end{equation}
This interval contains $e^z$ and has width $32\delta_e=2^{-(r+3)}<2^{-r}$, so each endpoint also lies within $2^{-r}$ of the true value. In particular, setting $z=1$ gives the bounds on $e$ used in Lemma~\ref{result:lem:G.certified-eval} to compute the length threshold.

The loop executes $K_e$ iterations, each using a fixed number of integer operations. From $|Y|\le2^{R-1}$, $H_k\le2T_e$, and $k\le K_e$, we obtain
\[
 |YH_k|\le 2^{R+P_e},\qquad k2^R\le K_e2^R,\qquad H_0^2\le 2^{2P_e+2}.
\]
Thus the intermediate integers have bit length $O(R+P_e+\log(K_e+1))$. Each temporary field is assigned before it is read in this call. On return, the program retains the two endpoints under the \hyperref[sec:A.workspace]{shared workspace convention}, clears the work tapes it used, and restores the head positions by Lemma~\ref{result:lem:G.digital}. It therefore satisfies the local implementation conditions of Theorem~\ref{result:thm:fixed-control}.\hfill$\square$

\paragraph{Interval inputs.}
Suppose $z\in[a,b]\subseteq[-1,1]$ is known and $a,b$ are dyadic rationals. Apply the lemma at $a$ and save the lower endpoint $L_r(a)$. Apply it again at $b$ and take the upper endpoint $U_r(b)$. Monotonicity of the exponential gives
\[
 e^z\in[L_r(a),U_r(b)].
\]
Since the derivative of $e^x$ on $[-1,1]$ is less than $3$, we have $e^b-e^a\le3(b-a)$. Including the endpoint errors, each less than $2^{-r}$, gives an interval of width less than $3(b-a)+2^{1-r}$.

\subsubsection{Interval arithmetic and digital square roots}
\label{sec:D.certified}
The length search compares the saved position feature $U$ with the threshold $\theta_t=(f_t+f_{t+1})/2$, for which it needs a finite binary fraction $\widehat\theta_t$ that can be loaded into an analog slot. Input recovery requires the nodes and weights at the individual positions. The nodes must be written as $X_j/2^s$ with a common denominator so that the program can construct a polynomial with integer coefficients.

\Statement{Lemma}{D.3}{Computing length thresholds, interpolation nodes, and weights}{result:lem:G.certified-eval}
Suppose the ordinary computation condition $\mathcal P$ holds at entry and the inputs are on the digital work tapes. A fixed program performs the following two computations.
\begin{enumerate}[label=(\arabic*)]
\item Given an integer $t\ge4$ and an integer precision $r\ge1$, it returns a dyadic interval containing $\theta_t$ and its lower endpoint $\widehat\theta_t\in[0,1]$. Both the interval width and the error $\theta_t-\widehat\theta_t$ are at most $(5/2)2^{-r}$. For a given positive rational tolerance $\eta$, it suffices to choose $r\ge1$ satisfying $(5/2)2^{-r}\le\eta$.
\item Fix the parameters $p,K,\varepsilon$ selected in Appendix~\ref{sec:C.1}. Given $n\ge1$, $N=n+2$, a position $1\le j\le N$, and positive rational tolerances $\zeta,\tau_\omega$, the program returns dyadic intervals containing the node $x_j$ and weight $\omega_j$, of widths at most $\zeta$ and $\tau_\omega$, respectively. Taking the lower endpoints as approximations gives
\[
 \widetilde x_j\in[1/2,1],\quad 0\le x_j-\widetilde x_j\le\zeta,\qquad
 \widetilde\omega_j\in[1/4,1/2],\quad 0\le\omega_j-\widetilde\omega_j\le\tau_\omega .
\]
After evaluating several positions, the node approximations can be written exactly as $\widetilde x_j=X_j/2^s$ with a common denominator.
\end{enumerate}
Both computations take place on the digital work tapes. On return, $\mathcal P$ still holds, and the inputs and all fields protected by the caller retain their values.

\prooftext\ \textbf{Length thresholds.} Put $\delta=2^{-r}$. Apply Lemma~\ref{result:lem:G.exp} at $z=1$ and intersect the returned interval with $[2,3]$. The resulting interval $[E_-,E_+]$ contains $\mathrm e$ and has width less than $\delta$. Write
\[
 F_i(x)=\frac{x}{i+x-1}-\frac1i,\qquad
 M_t(x)=\frac{F_t(x)+F_{t+1}(x)}2 .
\]
Since $f_i=F_i(\mathrm e)$, we have $\theta_t=M_t(\mathrm e)$. For $i\ge4$ and $x\in[2,3]$, we have $0<F_i'(x)=(i-1)/(i+x-1)^2\le1/i\le1/4$. Thus $M_t$ is increasing, and the interval $[M_t(E_-),M_t(E_+)]$ contains $\theta_t$ and has width less than $\delta/4$.

The program evaluates $M_t$ exactly at $E_-$ and $E_+$. At either endpoint $A/B$, with $B>0$, the integer operations of Lemma~\ref{result:lem:G.digital} give
\[
 F_i(A/B)=\frac{(i-1)(A-B)}{i((i-1)B+A)} .
\]
Taking $i=t,t+1$ and averaging the two rational numbers over a common denominator gives $M_t$ at the endpoint. \phantomsection\label{sec:D.rounding}Only now does the program round the resulting interval $[a,b]$ outward to a grid of spacing $\delta$, obtaining
\[
 [\,\delta\lfloor a/\delta\rfloor,\ \delta\lceil b/\delta\rceil\,].
\]
Each rounding increases the width by less than $\delta$. Intersecting with $[0,1]$ and taking the lower endpoint gives the value $\widehat\theta_t$ used in Lemma~\ref{result:lem:C.compare}. Its error is at most the returned interval width, which is less than $\delta/4+2\delta=9\delta/4<5\delta/2$. Apart from enclosing $\mathrm e$, each endpoint requires a fixed number of integer operations. The intermediate integers, including the shifted numerators used in the final rounding, occupy $O(r+\log(t+1))$ bits.

\paragraph{Computing nodes and weights from positions.}
First use $n$ to determine $q_{\rm grid}=2^{\lceil\log_2 n\rceil}$. Write $A_0=(K^2+\varepsilon)/p$ and $D_0=2A_0+\varepsilon^2$. For a given $j$, use $f_j=F_j(\mathrm e)$ to obtain $u_j$, then compute
\[
 u_j=\sqrt{D_0+A_0 f_j^2},\qquad
 k_j=\frac{K f_j}{p u_j},\qquad
 \omega_j=\frac{u_1}{2u_j},\qquad
 x_j=\exp\!\left(-\frac{k_j}{8q_{\rm grid}}\right).
\]
These formulas follow from the scale $\kappa_j=K/u_j$ in Lemma~\ref{result:lem:C.read-one}. The weight uses $u_1=\sqrt{D_0}$ from the BOS position because $f_1=0$. The subsequent interpolation uses the nodes and weights at the input positions $j=2,\ldots,n+1$.

\phantomsection\label{sec:D.digital-root}Integer comparisons suffice to enclose a square root. Given a rational $v=A/B\ge0$ with $B>0$ and working precision $r$, return $[0,0]$ if $A=0$. Otherwise find the largest nonnegative integer $m$ satisfying
\[
 Bm^2\le 2^{2r}A .
\]
Starting from $1$, double the trial integer until the inequality first fails, then bisect between $0$ and that trial value. Since $m\le 2^r\sqrt v<m+1$, the returned interval $[m2^{-r},(m+1)2^{-r}]$ contains $\sqrt v$ and has width $2^{-r}$. For an interval radicand, use the lower square-root bound at its left endpoint and the upper bound at its right endpoint.

Start the evaluation at $r=1$ and put $\delta=2^{-r}$ in each round. As in the threshold calculation, first obtain $[E_-,E_+]$ containing $\mathrm e$. For all $j\ge1$, we have $0\le F'_j\le1$ on $[2,3]$. Evaluate $F_j$ at both endpoints, round outward, and intersect with $[0,1/4]$. The resulting interval for $f_j$ has width at most $3\delta$. For additions in the formulas above, add corresponding interval endpoints. For multiplications, take the minimum and maximum of the four endpoint products. After each multiplication or addition, round outward to the $\delta$ grid.

Before taking a square root, intersect the interval for $D_0+A_0 f_j^2$ with $[D_0,D_0+A_0/16]$, then use integer bisection as above to enclose $u_j$. Since $u_j\ge\sqrt{D_0}\ge c:=\min\{1,D_0\}>0$, if $u_j$ lies in $[a,b]$, take $a'=\max\{a,c\}$ before division. Then $u_j\in[a',b]$. Multiply the reciprocal interval $[1/b,1/a']$ by the numerator interval and round the quotient outward. The denominator is thus strictly positive even at the initial precision.

By $0\le k_j\le1/8$ and $q_{\rm grid}\ge1$, the argument of the exponential belongs to $[-1/32,0]$. Round the interval for $-k_j/(8q_{\rm grid})$ outward and intersect it with this range, calling the resulting dyadic endpoints $\alpha,\beta$. Apply Lemma~\ref{result:lem:G.exp} at $\alpha$ and $\beta$ and take $[L_r(\alpha),U_r(\beta)]$ as the interval for $x_j$. Finally, using the true-value ranges in Lemmas~\ref{result:lem:C.1} and~\ref{result:lem:C.read-two}, intersect the node and weight intervals with $[1/2,1]$ and $[1/4,1/2]$, respectively. If their widths are at most $\zeta$ and $\tau_\omega$, respectively, take the lower endpoint of each. Otherwise double $r$ and recompute.

\paragraph{Precision and cost.}
The width test eventually succeeds. If $D_0\le a\le b$, then $\sqrt b-\sqrt a=(b-a)/(\sqrt b+\sqrt a)\le(b-a)/(2c)$, and approximating the square roots at the two endpoints adds at most $2\delta$ to the width. For an interval with lower endpoint at least $c$, taking reciprocals increases the width by a factor of at most $1/c^2$. The exponential enclosure has width less than $3(\beta-\alpha)+2\delta$. The first term accounts for the width of the argument interval and the second for the two endpoint evaluations in Lemma~\ref{result:lem:G.exp}. The remaining multiplications and additions have operands bounded in terms of the fixed parameters alone, and division by $8q_{\rm grid}$ further decreases the width. Each outward rounding adds at most $2\delta$, and intersection with a known range can only shorten the interval. Since the number of operations in the expression is fixed, both output widths are at most $C2^{-r}$ for a constant $C$ depending only on $p,K,\varepsilon$.

Set $\eta=\min\{\zeta,\tau_\omega\}$. The precision $r_*$ in the final round is therefore $O_{p,K,\varepsilon}(1+\max\{0,\log_2(1/\eta)\})$. At a given position and precision $r$, the radicands have a fixed upper bound. Finding an upper bound and bisecting require $O(r+1)$ comparisons in total, and the exponential recurrence uses $O(r+1)$ digital arithmetic operations. As the precision doubles in successive rounds, the total is $O(r_*+1)$ digital arithmetic operations. Endpoints rounded to a dyadic grid use only $O(r_*+1)$ fractional bits. The rational constants used to intersect the intervals have fixed bit length. The position $j$ and the integer $q_{\rm grid}$ each occupy $O(\log(N+1))$ bits, so intermediate integers in the numerical evaluation occupy $O(r_*+\log(N+1))$ bits. Comparisons with the tolerances must also account for the actual bit lengths of their numerators and denominators. Tape access and cleanup are charged as in Lemma~\ref{result:lem:G.digital} and Section~\ref{sec:G.4}.

Finally, if the nodes obtained at the different positions have the form $\widetilde x_j=m_j/2^{s_j}$, take $s=\max_j s_j$ and shift each numerator left by $s-s_j$ bits, giving
\[
 X_j=m_j2^{s-s_j},\qquad X_j/2^s=m_j/2^{s_j}=\widetilde x_j .
\]
This conversion to a common denominator is exact, so the nodes retain the verified error bounds. The program writes the endpoints, approximations, and grid fields at the designated locations, then clears temporary records and restores the heads according to the \hyperref[sec:A.workspace]{shared workspace convention}. All steps use the fixed programs in Lemmas~\ref{result:lem:G.digital} and~\ref{result:lem:G.exp} and the digital control described above, satisfying the local implementation conditions of Theorem~\ref{result:thm:fixed-control}.\hfill$\square$

\subsubsection{Multiplication of a real number by a known dyadic coefficient}
\label{sec:D.1}
\Statement{Lemma}{D.4}{Exact multiplication of an analog value by a dyadic coefficient}{result:lem:D.horner}
Suppose that the entry satisfies the ordinary computation condition $\mathcal P$. A digital tape holds a signed dyadic fraction $d\in[-1,1]$, and analog slot $X$ holds a real number $X_0\in[-1,1]$. A fixed program, independent of the number of coefficient bits, writes the exact product $dX_0$ to analog slot $H_d$. On return, $G_d=0$, and the input slot $X$, the original coefficient string, and the caller's protected fields retain their values. The ordinary computation condition $\mathcal P$ still holds. In particular, taking $X_0=1$ writes the digital value $d$ exactly to $H_d$.

\prooftext\ The program first clears $H_d,G_d,b_d,s_d$, reads the sign and magnitude from a copy of the coefficient record, and sets the sign bit $s_d$ to $\mathbf1_{\{d<0\}}$. If $d=0$, it returns immediately. If $|d|=1$, it copies $X$ to $H_d$ and proceeds to the final sign adjustment.

Suppose $0<|d|<1$ and write $|d|=(0.b_1b_2\cdots b_t)_2$. If the magnitude is given as $m/2^t$, pad the binary digits of $m$ with leading zeros until the fractional part has $t$ bits. The program reads from the least significant bit $b_t$ through $b_1$. Each iteration prepends $b_i$ to the suffix already read, which requires the update $H_d\leftarrow(H_d+b_iX_0)/2$.
Before reading $b_i$, the program has processed the low-order suffix $b_{i+1}\cdots b_t$. If $H_d=X_0(0.b_{i+1}\cdots b_t)_2$ at this point, the update gives
\[
 H_d=X_0\frac{b_i+(0.b_{i+1}\cdots b_t)_2}{2}
     =X_0(0.b_i b_{i+1}\cdots b_t)_2.
\]
Initially the suffix is empty and $H_d=0$. Thus, after reading $b_1$, we have $H_d=|d|X_0$.

To implement the update, the program first writes the bit $b_i$ to $b_d$. With the logical carrier $h=1$ it uses the selection gate
\[
 G_1(X,b_d;h)=\rho(X+b_d-h)-\rho(-X+b_d-h).
\]
Since $|X|\le1$, both terms vanish when $b_i=0$. When $b_i=1$, their difference is $\rho(X)-\rho(-X)=X$. The program executes two elementary transitions in sequence.
\begin{equation}
 \begin{aligned}
 G_d&\leftarrow G_1(X,b_d;h),\\
 (H_d,G_d)&\leftarrow\bigl((H_d+G_d)/2,\,0\bigr).
 \end{aligned}
 \label{eq:D.1}
\end{equation}
The first transition temporarily stores $b_iX_0$ in $G_d$. The second reads that value, updates $H_d$ to $(H_d+b_iX_0)/2$, and simultaneously clears $G_d$.

For every nonzero coefficient, the program finally writes $G_d\leftarrow G_1(H_d,s_d;h)$ and then performs the simultaneous assignment $(H_d,G_d)\leftarrow(H_d-2G_d,0)$. The sign gate yields $0$ for a positive coefficient and the old $H_d$ for a negative coefficient, so the returned value is exactly $dX_0$. For example, when $d=-(0.011)_2$, the bits are read in the order $1,1,0$. The successive accumulated values are $X_0/2,\ 3X_0/4,\ 3X_0/8$, and the final sign adjustment gives $-3X_0/8$.

If $0<|d|<1$ and the fractional part has $t$ bits, processing its magnitude takes exactly $t$ bitwise iterations, reusing the same four analog slots. Locating and copying digital records and moving tape heads are charged according to Lemma~\ref{result:lem:G.digital}. The suffix formula gives $|H_d|\le|X_0|\le1$ throughout the bitwise updates. Over the full ranges $X,H_d,G_d\in[-1,1]$ and $b_d,s_d\in[0,1]$, both the selection gate and the candidate average have magnitude at most $1$. The sign adjustment changes $H_d$ to $H_d-2G_d$, an increment of $-2G_d$ of magnitude at most $2$. These elementary transitions therefore satisfy the candidate bounds of Theorem~\ref{result:thm:fixed-control} and admit the uniform selection bound $4$ used throughout this section.\hfill$\square$

\subsubsection{Approximation of squares and products of real numbers}
\label{sec:D.2}
\Statement{Lemma}{D.5}{Approximating the square by piecewise linear interpolation}{result:lem:D.square}
Suppose that the entry satisfies the ordinary computation condition $\mathcal P$, analog slot $X$ holds $X_0\in[0,1]$, and a digital tape holds an integer $k\ge0$. Let $I_k$ be the piecewise linear interpolant of $x\mapsto x^2$ on the grid $\{i2^{-k}:i=0,\ldots,2^k\}$. Assume that the call may overwrite $Z,a_s,h_s,f_s$ and the designated digital work tapes. A fixed program satisfying the local implementation conditions of Theorem~\ref{result:thm:fixed-control} reuses three analog work slots $a_s,h_s,f_s$ in each iteration. After $k$ iterations it writes $I_k(X_0)$ to $Z$, with
\begin{equation}
0\le I_k(X_0)-X_0^2\le 4^{-k}/4.
\label{eq:D.3}
\end{equation}
On return, $f_s=Z$ and $a_s=4^{-k}$. The program preserves the input $X$, the digital precision request $k$, the caller's protected fields, and $\mathcal P$.

\prooftext\ Consider one grid refinement. Let $[u,v]$ be a level-$j$ grid interval of length $2^{-j}$ and midpoint $m=(u+v)/2$. The old interpolant $I_j$ joins $(u,u^2)$ and $(v,v^2)$ by a straight line. At the midpoint the line exceeds the square by
\[
 I_j(m)-m^2=\frac{u^2+v^2}{2}-\left(\frac{u+v}{2}\right)^2
            =\frac{(v-u)^2}{4}=4^{-(j+1)}.
\]
The refined interpolant $I_{j+1}$ agrees with the square at $u,m,v$. Hence $I_j-I_{j+1}$ vanishes at both endpoints, equals $4^{-(j+1)}$ at the midpoint, and is linear on each half-interval. The value of this piecewise linear function at $X_0$ is the correction that the program subtracts from the current interpolant in each iteration.

The program initializes $(a_s,h_s,f_s)$ to $(1,X_0,X_0)$, taking the constant $1$ from the logical carrier $h$. Slot $a_s$ records the squared grid spacing and slot $f_s$ the current interpolant. To see how $h_s$ provides the next correction, let $H_j(x)$ denote its value on input $x$ after $j$ iterations, and put $a_j=4^{-j}$. Initially, $H_0(x)=x$ increases linearly from $0$ to $a_0=1$ on the single interval $[0,1]$, and $f_s=I_0(X_0)=X_0$.

Suppose that after $j$ iterations, $a_s=a_j$ and $f_s=I_j(X_0)$, and that on each current grid interval $H_j$ either increases linearly from $0$ to $a_j$ or decreases linearly from $a_j$ to $0$. Set
\[
 H_{j+1}(x)=\tfrac12\min\{H_j(x),\,a_j-H_j(x)\}.
\]
On each old interval, $H_{j+1}$ vanishes at both endpoints. At its midpoint $m$, the identity $H_j(m)=a_j/2$ gives $H_{j+1}(m)=a_j/4=a_{j+1}$. Since $H_{j+1}$ is linear on each half-interval, its three values establish $H_{j+1}=I_j-I_{j+1}$. On each new interval, $H_{j+1}$ again increases linearly from $0$ to $a_{j+1}$ or decreases linearly to $0$ in the reverse direction. Thus the program need only evaluate $q=H_{j+1}(X_0)$ at the given $X_0$ and perform the simultaneous assignment
\begin{equation}
 (a_s,h_s,f_s)\leftarrow (a_s/4,\,q,\,f_s-q).
 \label{eq:D.2}
\end{equation}
All right-hand sides use the old values. The updated $f_s$ equals $I_{j+1}(X_0)$, and the three slots satisfy the induction hypothesis for the next iteration.

Using Lemma~\ref{result:lem:G.digital}, the program copies $k$ to a digital work tape as the number of remaining iterations. While the counter is positive, it executes~\eqref{eq:D.2} and decrements the counter. At zero, it writes $Z\leftarrow f_s$ and returns. If $k=0$, it returns the initial value $X_0$ immediately. On the level-$k$ grid interval $[u,v]$ containing $X_0$, linear interpolation gives
\[
 I_k(X_0)-X_0^2=(X_0-u)(v-X_0)\in\bigl[0,(v-u)^2/4\bigr].
\]
This proves~\eqref{eq:D.3}. Lemma~\ref{result:lem:D.square-lower} uses the two retained values to compute $\rho(f_s-a_s/4)$, a nonnegative lower bound for $X_0^2$.

To implement~\eqref{eq:D.2} in the network, two parallel ReLUs act on the old values to give
\[
 g_1=\rho(h_s-a_s/2),\qquad g_2=\rho(h_s-a_s),\qquad
 q=\tfrac12 h_s-g_1+\tfrac12 g_2.
\]
During the squaring iteration, $0\le h_s\le a_s$. If $h_s\le a_s/2$, then $q=h_s/2$. If $a_s/2\le h_s\le a_s$, then $q=(a_s-h_s)/2$. Both cases yield the required value $H_{j+1}(X_0)$. Substituting $q$ into the three assignments gives the candidate matrices for this step,
\[
\begin{aligned}
M_{\rm sq}&=I_p-\tfrac34e_{a_s}e_{a_s}^{T}-\tfrac12e_{h_s}e_{h_s}^{T}-\tfrac12e_{f_s}e_{h_s}^{T},\\
C_{\rm sq}&=\begin{bmatrix}e_{h_s}^{T}-\tfrac12e_{a_s}^{T}\\e_{h_s}^{T}-e_{a_s}^{T}\end{bmatrix},\\
D_{\rm sq}&=\begin{bmatrix}-e_{h_s}+e_{f_s}&\tfrac12e_{h_s}-\tfrac12e_{f_s}\end{bmatrix}.
\end{aligned}
\]
Substituting these three matrices into~\eqref{eq:A.3} gives zero biases and weights $W_1\in\Q^{(2p+2)\times2p}$ and $W_2\in\Q^{2p\times(2p+2)}$. The old control of this step selects and commits the candidate in the full network, after which the temporary wires are cleared.

The candidate values must also be bounded when the squaring branch is inactive. When $a_s,h_s,f_s$ vary independently over $[0,1]$, the case $h_s>a_s$ can arise, in which the two gates give $q$ equal to zero. Thus $0\le q\le a_s/4$ throughout the box, and the change to each of the three slots in~\eqref{eq:D.2} has magnitude at most $1$. Initialization and return use the shared ports $X,Z\in[-1,1]$, for which the corresponding changes have magnitude at most $2$. The uniform selection bound $4$ therefore suffices. On the selected squaring branch, $a_s,h_s\in[0,1]$, and $f_s$, as a linear interpolant between adjacent square values, also lies in $[0,1]$. Digital operations preserve valid stacks, and fields outside the write set retain their values. Corollary~\ref{result:cor:C.pure} thus ensures $\mathcal P$ on return.\hfill$\square$

\Statement{Lemma}{D.6}{Approximating a product by two squarings}{result:lem:D.multiply}
Suppose that the entry satisfies the ordinary computation condition $\mathcal P$, analog slots $X,Y$ hold $X_0,Y_0\in[-1,1]$ respectively, and a digital tape holds an integer $k\ge0$. Let $I_k$ be the interpolant of the square from Lemma~\ref{result:lem:D.square}. Set
\[
 u_+=\frac{|X_0+Y_0|}{2},\qquad u_-=\frac{|X_0-Y_0|}{2}.
\]
A fixed program can return the following value simultaneously in $Z$ and $P_*$,
\begin{equation}
 \operatorname{Mul}_k(X_0,Y_0)=I_k(u_+)-I_k(u_-),\qquad
 \bigl|\operatorname{Mul}_k(X_0,Y_0)-X_0Y_0\bigr|\le\frac{4^{-k}}4.
\label{eq:D.4}
\end{equation}
The program uses $X$ successively for the inputs to the two squarings, preserves $Y$ and the digital precision request $k$, and satisfies $\mathcal P$ on return.

\prooftext\ The difference-of-squares identity gives
\[
 u_+^2-u_-^2=\frac{(X_0+Y_0)^2-(X_0-Y_0)^2}{4}=X_0Y_0.
\]
Taking absolute values preserves the squares and places both $u_+,u_-$ in the input interval $[0,1]$ of Lemma~\ref{result:lem:D.square}. Write $\varepsilon_k=4^{-k}/4$. By that lemma, the two interpolated values satisfy
\[
 I_k(u_+)=u_+^2+e_+,\qquad I_k(u_-)=u_-^2+e_-,
 \qquad 0\le e_+,e_-\le\varepsilon_k.
\]
Hence the exact difference between the approximate and true products is $e_+-e_-$. Both errors lie in the same interval of length $\varepsilon_k$, so $|e_+-e_-|\le\varepsilon_k$.

The program simultaneously computes $u_+,u_-$ from the original inputs $X,Y$, implementing absolute value by $|t|=\rho(t)+\rho(-t)$. It writes $u_+$ to $X$, calls Lemma~\ref{result:lem:D.square} at precision $k$, and saves the result returned in $Z$ to $F_+$. It then writes $u_-$ to $X$, calls the squaring routine at the same precision $k$, and saves its result to $F_-$. Since $F_+$ holds the first result, the second call can reuse the output slot $Z$. Finally, the program writes $P_*\leftarrow F_+-F_-$ followed by $Z\leftarrow P_*$.

Together the calls execute $2k$ squaring iterations. Since $F_+,F_-\in[0,1]$, their returned difference lies in $[-1,1]$. Even when slots vary independently over their prescribed ranges, every additional assignment in this lemma changes its target by at most $2$ in magnitude. The internal squaring steps retain the bounds of Lemma~\ref{result:lem:D.square}.\hfill$\square$

\Statement{Lemma}{D.7}{A nonnegative lower approximation to a product}{result:lem:D.mul-lower}
Suppose the entry satisfies $\mathcal P$, analog slots $X,Y$ hold $X_0,Y_0\in[0,1]$ respectively, and a digital tape holds a dyadic fraction $0<\mu\le1$. A fixed program can return in $Z$ a value $\operatorname{MulLower}(X_0,Y_0;\mu)$ satisfying
\[
 \max\{0,X_0Y_0-\mu\}\le\operatorname{MulLower}(X_0,Y_0;\mu)\le X_0Y_0.
\]
The program uses the shared input slot $X$, preserves $Y$ and the digital tolerance request $\mu$, and satisfies $\mathcal P$ on return.

\prooftext\ Write $u=X_0Y_0$. First approximate the product with error at most $\mu/2$. If $P_*$ is the resulting approximation, then
\[
 u-\frac{\mu}{2}\le P_*\le u+\frac{\mu}{2},
 \qquad\text{and hence}\qquad u-\mu\le P_*-\frac{\mu}{2}\le u.
\]
Since $u\ge0$, taking the maximum of $P_*-\mu/2$ and zero gives the required nonnegative lower bound.

On a digital tape the program initializes $k=0,\ q=1$. While $q>\mu$, it sets $q\leftarrow q/4$ and $k\leftarrow k+1$. Since $q=4^{-k}$ tends to zero, the loop terminates after finitely many iterations with $4^{-k}\le\mu$. Calling Lemma~\ref{result:lem:D.multiply} with this $k$ gives $P_*$ with error at most $4^{-k}/4\le\mu/2$. For $\mu=2^{-t}$, the loop selects $k$ equal to $\lceil t/2\rceil$.

It remains to subtract the digital value $\mu/2$ from the analog value $P_*$. The program copies the logical constant $h=1$ to $X$ and calls Lemma~\ref{result:lem:D.horner} with coefficient $\mu/2$. The call returns $(\mu/2)\cdot1$ exactly in $H_d$ and preserves $P_*$. The program copies $H_d$ to $\eta_d$ and finally writes
\[
 Z\leftarrow\rho(P_*-\eta_d).
\]
For all $P_*\in[-1,1]$ and $\eta_d\in[0,1]$ the output lies in $[0,1]$ and differs from the old value $Z\in[-1,1]$ by at most $2$.\hfill$\square$

\Statement{Lemma}{D.8}{A nonnegative lower approximation to a square}{result:lem:D.square-lower}
Suppose the entry satisfies $\mathcal P$, analog slot $X$ holds $X_0\in[0,1]$, and a digital tape holds an integer $k\ge0$. After the squaring routine of Lemma~\ref{result:lem:D.square} returns, one further update gives in $Z$ a value $\operatorname{SqLower}_k(X_0)$ satisfying
\[
 \max\left\{0,X_0^2-\frac{4^{-k}}4\right\}
 \le\operatorname{SqLower}_k(X_0)\le X_0^2.
\]
The program preserves $X$ and the digital precision request $k$, and satisfies $\mathcal P$ on return.

\prooftext\ When the interpolation routine of Lemma~\ref{result:lem:D.square} returns (see~\cite{ref02} for the piecewise linear construction), two work slots already hold $f_s=I_k(X_0)$ and $a_s=4^{-k}$. The interpolation error satisfies $0\le f_s-X_0^2\le a_s/4$, so
\[
 X_0^2-\frac{a_s}{4}\le f_s-\frac{a_s}{4}\le X_0^2.
\]
Since the true square $X_0^2$ is nonnegative, the positive part of the middle expression is still at most $X_0^2$. Thus the single assignment
\[
 Z\leftarrow\rho(f_s-a_s/4)
\]
gives the stated lower bound. For all $f_s,a_s\in[0,1]$ the ReLU input lies in $[-1/4,1]$, its output lies in $[0,1]$, and the magnitude of the change from the old value $Z\in[-1,1]$ is at most $2$.\hfill$\square$

\paragraph{Writing arithmetic results to analog slots.}
Suppose a slot has old value $x$ and a branch proposes to write $c$. The proposed increment is $\Delta=c-x$. Over the prescribed slot ranges, every branch of the five routines above satisfies $|\Delta|\le4$, including branches inactive at the current step. All five routines can therefore use selection gate $G_4$ when writing to analog slots according to~\eqref{eq:A.uniform-selection}.

On the selected branch, the two ReLU inputs in the gate are $\Delta$ and $-\Delta$, so the difference of the outputs is exactly $\Delta$. Adding it to the old value gives $x+\Delta=c$. On an unselected branch, both inputs have $4$ subtracted from them. Both are then nonpositive, so the branch contributes zero increment. In either case, the two ReLU inputs lie in $[-8,4]$, their outputs in $[0,4]$, and their difference in $[-4,4]$.

\subsection{Calling conventions for arithmetic subroutines}
\label{sec:D.calling}
\label{sec:D.3}
The subroutines in Lemmas~\ref{result:lem:D.horner}--\ref{result:lem:D.square-lower} share the work coordinates $\Omega$ allocated in Section~\ref{sec:C.1}. Table~\ref{tab:D.ports} lists each subroutine's inputs, the coordinates it may overwrite, and the results available on return. If an old value is needed after a call that may overwrite its coordinate, copy it outside the write set before the call. The table includes coordinates that nested calls may overwrite.

{\small\renewcommand{\arraystretch}{1.14}
\begin{longtable}{@{}L{.215\linewidth}L{.187\linewidth}L{.235\linewidth}L{.28\linewidth}@{}}
\caption{Inputs, writable coordinates, and return values of the arithmetic subroutines}\label{tab:D.ports}\\
\toprule Subroutine & Inputs & Writable coordinates in $\Omega$ & Results on return\\\midrule\endfirsthead
\toprule Subroutine & Inputs & Writable coordinates in $\Omega$ & Results on return\\\midrule\endhead
Dyadic coefficient multiplication (\ref{result:lem:D.horner}) & $X$, digital coefficient $d$ & $H_d,G_d,b_d,s_d$ & $H_d=dX_0$, $G_d=0$\\
Square interpolation (\ref{result:lem:D.square}) & $X$, digital precision $k$ & $Z,a_s,h_s,f_s$ & $Z=f_s=I_k(X_0)$, $a_s=4^{-k}$\\
Approximate product (\ref{result:lem:D.multiply}) & $X,Y$, digital precision $k$ & Coordinates in~\ref{result:lem:D.square} and $X,u_\pm,F_\pm,P_*$ & $Z=P_*=\operatorname{Mul}_k(X_0,Y_0)$\\
Product lower approximation (\ref{result:lem:D.mul-lower}) & $X,Y$, digital tolerance $\mu$ & Coordinates in~\ref{result:lem:D.multiply} and~\ref{result:lem:D.horner}, and $\eta_d$ & $Z=\operatorname{MulLower}(X_0,Y_0;\mu)$\\
Square lower approximation (\ref{result:lem:D.square-lower}) & $X$, digital precision $k$ & As in~\ref{result:lem:D.square} & $Z=\operatorname{SqLower}_k(X_0)$\\\bottomrule
\end{longtable}}

For example, the routine in Lemma~\ref{result:lem:D.mul-lower} first calls Lemma~\ref{result:lem:D.multiply}, leaving the approximate product in $P_*$. It then calls Lemma~\ref{result:lem:D.horner} to transfer the digital value $\mu/2$ to $H_d$. By Table~\ref{tab:D.ports}, the latter call overwrites only $H_d,G_d,b_d,s_d$ in $\Omega$, so the approximate product remains in $P_*$. After return, the program copies $H_d$ to $\eta_d$ and can write $Z\leftarrow\rho(P_*-\eta_d)$ directly.

A loop must also preserve the data needed for its next iteration. In Lemma~\ref{result:lem:D.square}, for example, the program copies the digital request $k$ to a work tape as the number of iterations remaining. While the counter is positive, the old values of $a_s,h_s,f_s$ determine the three new values, which are written to the same slots before the counter is decremented. The next iteration starts from these updated values. At zero, the program writes $f_s$ to $Z$ and returns. Thus the squaring loop uses the same three analog work slots for every $k$. The tape operations for copying $k$, decrementing the counter, and testing it for zero are charged according to Lemma~\ref{result:lem:G.digital}.

\subsection{Verification of Lemma A.C for the elementary operations}
\label{sec:D.composition}
\Statement{Lemma}{D.C}{Composition of ordinary computation steps}{result:lem:D.compose}
Consider a segment of ordinary computation built from the elementary operations of this appendix according to a fixed control graph, with call depth at most $d_*$ including the outermost call. At entry, the segment satisfies the ordinary computation condition $\mathcal P$ and the input conditions of its first operation. Suppose the operations are connected as follows.
\begin{enumerate}[label=(\arabic*)]
\item \textbf{Sequential execution and calls.} In a sequence, the output of each step satisfies the input conditions of the next. A subroutine call places its arguments according to Section~\ref{sec:D.calling}, protects data needed after the return, and specifies a return address. The returned values and the preserved data together satisfy the input conditions of the subsequent step.
\item \textbf{Loops.} Each loop satisfies its invariant on entry. Each iteration reestablishes the invariant if the loop continues and delivers the specified result if it exits.
\item \textbf{Control transfers.} The elementary steps of Lemmas~\ref{result:lem:D.control} and~\ref{result:lem:G.digital} implement calls, returns, and loop tests. At each valid state, the step selects a unique successor and preserves stack validity, the prescribed coordinate ranges, and the ordinary-mode control fields. An analog quantity used for branching stays in $[0,1]$ at all times and equals exactly $0$ or $1$ when sampled.
\end{enumerate}
Then the segment meets the three requirements of Lemma~\ref{result:lem:A.compose} for ordinary computation. The operations share a fixed storage layout and coordinate ranges, each step establishes the entry conditions of its successor, and each network pass in ordinary read mode executes exactly one elementary transition. Thus, starting at the specified entry, the number of passes used by any finite execution prefix equals the number of elementary transitions actually taken, including those used for copying, head movements, counting, and cleanup.

\begingroup
\clubpenalty=10000
\prooftext\ \textbf{(i) Storage layout and ranges.} The control graph is fixed. Each subroutine uses a fixed number of work slots and digital tapes, with two stack coordinates per tape. Reserve a workspace at each of the at most $d_*$ call levels and include the shared state, backups, and wiring for a single step. The number of coordinates is independent of the input length, the requested precision, and the number of loop iterations. A given coordinate uses the same encoding and unit across calls. For each coordinate, take a rational interval containing its permissible values at every stage, including values in idle slots and protected data. This gives common coordinate ranges. Bounding each affine and ReLU operation along each branch on these ranges bounds every candidate update, including those on unselected branches.\par
\endgroup

\textbf{(ii) Passing data between steps.} Starting from the given entry, induct on the number of elementary transitions executed. In sequential execution, the previous step supplies the data required by the next. Upon return from a subroutine, the program finds the returned values and the preserved data at the specified location. At the end of a loop iteration, the invariant permits the next iteration to start if the loop continues, and the exit condition ensures that the result can be delivered if it terminates. In every case the successor's entry conditions hold, so the induction covers every finite execution prefix.

\textbf{(iii) Reads in ordinary mode.} By Corollary~\ref{result:cor:C.pure}, if $\mathcal P$ holds at the start of a pass, the two read blocks and the initializer preserve the inputs required by the current step. The computation suffix executes the selected elementary transition, and $\mathcal P$ still holds at the start of the next pass. Applying this conclusion pass by pass from entry gives the claimed step count. Section~\ref{sec:G.1} verifies the initial entry of the entire program and the read conditions for the ordinary, wait, and capture modes on the same final network with its full KV history.\hfill$\square$

\section{Implementing a prescribed attention query}
\label{sec:E}
\begingroup
\providecommand{\Epaperref}[2]{\ref{#1}}
\renewcommand{\proofname}{Proof}

The following calculations concern the exact reference trajectory used for
the loading analysis. Appendix~\Epaperref{sec:K.run}{K} transfers its finite
loading window to the coordinatewise run.

\subsection{Target queries and calling conventions}
\label{sec:E.1}

To compute a moment, Appendix~\Epaperref{sec:F}{F} must read the attention cache at a prescribed query $-\ell$. The loading program can write a query $Q=-q$ to a logical register. At the read block $L_2$, the hidden vector is $\kappa_{\rm read}P(s)$, where $P(s)=(s,-s)$, so the actual query is $\lambda_{\rm actual}=-\kappa_{\rm read}q$. The choice of $q$ must account both for LayerNorm in the preceding blocks and for the effect of $q$ itself on the read scale.

\Statement{Lemma}{E.1}{Attention query at prescribed precision}{result:lem:E.1} There is a fixed query subroutine with the following property. Suppose the loading program issues a request \((\ell,t)\) according to the conventions of this section, where \(\ell\in[0,1/8]\) is dyadic and \(t\ge0\) is an integer. The subroutine causes the second read block \(L_2\) to perform one two-channel read with an actual query \(\lambda_{\rm actual}\) satisfying
\[
-\ell\leq\lambda_{\rm actual}\leq 0,\qquad
|\lambda_{\rm actual}+\ell|<2^{-t}.
\]
The values \(A,B\) returned to the caller are precisely the two readings that \(L_2\) produces in this read. The proof appears in \hyperref[proof:E.1]{Section~\ref*{sec:E.5}}.

\paragraph{The query call.}
To issue a query, the caller writes the target magnitude $\ell$ and precision exponent $t$ to the request stack $D_{\rm req}$. To resume execution at a location specified by the caller, the compiler assigns a distinct stack symbol $d(\eta)$ to every possible return location $\eta$. If execution is to resume at $\eta$, the caller pushes $d(\eta)$ onto the return stack $D_{\rm ret}$ and enters the query subroutine. Each return location $\eta$ is a program control state. After the query, $\mathrm{DISPATCH}$ selects the branch for the top symbol. If that symbol is $d(\eta)$, the branch pops it and sets the control vector to $e_\eta$. The next pass thus starts in state $\eta$ and executes its instruction. Appendix~\ref{sec:A.1} gives the top-symbol detectors and stack pop operation. Lemma~\ref{result:lem:E.capture} describes the return from this call.
Suppose the ordinary computation condition $\mathcal P$ of Appendix~\Epaperref{sec:C.1}{C.1} holds at entry, the query workspace is idle, and the backup area and the two pairs of readout slots $(A_f,B_f)$ and $(A_{\rm new},B_{\rm new})$ are zero.

\begin{enumerate}
\item \textbf{Save the data and prepare the query.}
Entering the wait clears the caller's active coordinates, so the program first saves all data needed after return, including the constant stack, the return stack, the left and right stacks representing the caller's tapes, and the current accumulator. Denote the coordinates to be saved by $c_1,\ldots,c_{d_c}$, with $\lvert s_{c_j}\rvert\leq 1$. By Lemma~\Epaperref{result:lem:D.control}{D.W}, $\mathrm{CALL}$ can copy each $s_{c_j}$ in the same pass to a backup slot $Y_j$ with the same storage unit as the original coordinate. Next $\mathrm{PREP}$ reads $(\ell,t)$ from the request stack and uses the saved data to compute the query magnitude $q$ and the initial value of the wait clock.

\item \textbf{Wait and read the cache.}
At the end of the $\mathrm{READY}$ pass, the program clears the caller's active coordinates, writes $-q$ to the query register $Q$, and initializes the clock to the computed value. On the last wait pass the capture flag $C$ is still zero when the program reaches the read block $L_2$. The program sets $C$ to $1$ at the end of this pass, so $L_2$ reads the cache on the following pass. The input-bit channel writes its reading to $A_f$, and the $\mathrm{BOS}$ channel writes its reading to $B_f$. At the end of the read pass the program saves the two values in $A_{\rm new}$ and $B_{\rm new}$, respectively, for return to the caller.

\item \textbf{Return the readings and resume execution.}
On the first pass after the read, $\mathrm{RETURN}$ writes each $Y_j$ back to its original coordinate and places the two readings in output slots $A$ and $B$. If the caller needs the old values of $A,B$, it must save them separately before issuing the query. On the following pass, $\mathrm{DISPATCH}$ pops the return address from the return stack, and execution resumes there. In the moment computation, for example, the caller uses the new $A,B$ to compute the current moment and update the accumulator.
\end{enumerate}

It remains to determine how $\mathrm{PREP}$ chooses $q$. Read block $L_2$ uses the actual query $-\kappa_{\rm read}q$, whose entry scale $\kappa_{\rm read}$ itself depends on $q$. We first fix $q$ and the number $m$ of clock-doubling passes and follow the clock to derive the dependence of $\kappa_{\rm read}$ on $q$. We then choose $q$ so that the actual query meets the precision requirement of Lemma~E.1.
\subsection{How the wait clock determines the cache read time}
\label{sec:E.2}

Each forward pass traverses, in order,
\[
  L_1,\ L_2,\ T_{12},\ T_v,\ G_1,\ldots,G_G,\ F_{\rm end},
\]
a total of $D_{\rm blk}=G+5$ blocks. Read block $L_2$ uses the capture flag $C$ to determine whether to acquire the readings for this query. The two clock blocks $T_{12},T_v$ follow $L_2$ and determine when the wait should end. If the wait ends, the final block $F_{\rm end}$ sets $C$ to $1$. Since $L_2$ has already run, the update first affects the read on the next forward pass.

\Statement{Lemma}{E.2}{Timing of the cache read}{result:lem:E.wait}
Suppose the program enters $\mathrm{READY}$ under the ordinary computation condition $\mathcal P$. The caller's data needed after return have been saved in $Y$, and all subroutines called during preparation have returned. Suppose that the prepared query magnitude is $q_{\rm prep}=q\in[0,1/4]$ and the clock seed is $\mathrm{seed}_{\rm prep}=2^{-(m+2)}$ for an integer $m\geq0$.

Counting forward passes after $\mathrm{READY}$ has completed, pass $m+2$ is the only pass of this call satisfying $C=1$ on entry to $L_2$. Specifically, each of the first $m$ passes doubles the clock, bringing it to $1/4$. At the end of pass $m+1$ the program releases the wait and sets the capture flag $C$ to $1$. At the beginning of pass $m+2$ we therefore have
\[
  \pi_{\rm CAPTURE}=1,\qquad
  (Q,I,C,\tau_{\rm clk})=(-q,0,1,0),\qquad
  A_f=B_f=A_{\rm new}=B_{\rm new}=0.
\]
At this point $h=a=1$, $Y$ still holds the caller's saved data, and the temporary clock and compiler work coordinates are zero. This is the only pass of the call that starts with $C=1$.

\begin{proof}
\textbf{Clock initialization.}
When $\mathrm{READY}$ executes, the program writes $-q_{\rm prep}$ to the query register $Q$, writes $\mathrm{seed}_{\rm prep}$ to the clock, and sets
\[
  (\pi_{\rm CAPTURE},I,C)=(1,1,0).
\]
Here $I=1$ indicates that the program is waiting, and $C=0$ means that the outputs of the two attention heads in $L_2$ cancel. Although $\pi_{\rm CAPTURE}$ has already been set to $1$, the capture branch selector $\rho(\pi_{\rm CAPTURE}-I)$ is still zero, where $\rho(x)=\max\{x,0\}$.

The program preserves $h,a,Y$ and clears all coordinates other than those assigned or preserved above, including the two preparation slots and the caller's old active coordinates. By Lemma~\Epaperref{result:lem:D.control}{D.W} these operations can occur in one step because every assignment uses the values before the update. Over the unit box each coordinate changes by at most $2$ in magnitude.

\medskip
\noindent\textbf{Termination of the wait.}
Write $\tau$ for the clock at the start of a forward pass. A superscript $+$ denotes a value at the end of that pass. During the wait, $(I,C)=(1,0)$. After $L_2$ runs, the two clock blocks compute, in succession,
\[
  T_{12}:\quad z_1=\rho(8\tau-I),\qquad z_2=\rho(8\tau-2I),
  \qquad
  T_v:\quad v=\rho(2\tau-z_1+z_2).
\]
Put $d_W=z_1-z_2$. The old clock value $\tau$ is retained until the final block. During the wait, ordinary loading instructions contribute zero increments, as shown below. The final block's updates to the wait flag, capture flag, and clock then reduce to
\[
  I^+=I-d_W,\qquad C^+=C+d_W,\qquad \tau^+=v.
\]
Starting from the prescribed clock seed, only two cases arise.
\[
\begin{array}{c|c|c|c}
  \text{Initial clock} & (z_1,z_2,v) & d_W
      & \text{Final }(I^+,C^+,\tau^+)\\ \hline
  0<\tau\leq 1/8 & (0,0,2\tau) & 0 & (1,0,2\tau)\\
  \tau=1/4       & (1,0,0)     & 1 & (0,1,0)
\end{array}
\]
Let $\tau_j$ be the clock after $j$ doublings, starting at $\tau_0=2^{-(m+2)}$. Induction using the first row gives $\tau_j=2^{j-(m+2)}$ for $0\le j\le m$. When $j<m$, we have $\tau_j\le 1/8$ and the next update doubles the clock again. When $j=m$, we have $\tau_m=1/4$ and the next update ends the wait by the second row. Thus pass $m+1$ still begins with $C=0$, and $C^+=1$ holds only at its end. This also covers $m=0$. In that case the clock already starts at $1/4$, the first pass ends the wait, and the second reads the cache.

Throughout the wait, $h,a,Y,Q,\pi_{\rm CAPTURE}$ retain their logical values and the four readout slots remain zero. The final block clears $z_1,z_2,v$ and the compiler work coordinates after each update. At the start of pass $m+2$ the coordinates therefore satisfy the stated identities. Now $C=1$, block $L_2$ acquires both channel readings, and $\rho(\pi_{\rm CAPTURE}-I)=1$. At the end of this pass the capture branch clears $C$. The subsequent return steps preserve $C=0$ (Section~\ref{sec:E.5}), so the call performs only one read.

\medskip
\noindent\textbf{Outputs of the ordinary computation blocks during the wait.}
We show that the ordinary computation blocks $G_1,\ldots,G_G$ preserve program data during the wait and write zero intermediate results to their work coordinates. These coordinates therefore contribute zero to the blockwise squared norms of the logical vector in Section~\ref{sec:E.3}.

For each ordinary gate $\rho(\ell_\alpha^\top x)$, choose a rational $M_\alpha\geq\sum_j|\ell_{\alpha j}|$ in its storage units and replace its output by
\[
  \rho(\ell_\alpha^\top x-M_\alpha I).
\]
Since $|x_j|\leq1$, when $I=1$ the gate input is nonpositive and its output is zero. When $I=0$ the gate performs its original computation. For an affine term $L$, first write it as $\rho(L)-\rho(-L)$ and apply the same modification to both gates. Each computation block overwrites the corresponding work coordinates with its gate outputs. If several gates write to the same coordinate, their values are summed with weights determined by the storage units. Thus both the intermediate wires and the final increments of the ordinary computation blocks vanish during the wait. The gate groups and wiring are fixed before $p,K$ are chosen (Section~\Epaperref{sec:G.2}{G.2}).

\medskip
\noindent\textbf{Implementation and bounds for the final block.}
Write $\Delta_r$ for the increment computed by the blocks $G_1,\ldots,G_G$ for coordinate $r$. Using the clock outputs $d_W$ and $v$, the final block simultaneously applies the following updates to the wait flag, capture flag, and clock.
\[
  I^+=I+\Delta_{11}-d_W,\qquad
  C^+=C+\Delta_{10}+d_W,\qquad
  \tau^+=v+\Delta_{12}.
\]
When $\mathrm{READY}$ executes, the old values of $I$ and $\tau$ are zero. Hence $d_W=v=0$, and $\Delta_{12}$ sets the initial clock. Once the wait begins, all $\Delta_r$ vanish, giving the two updates in the table. The other writable persistent coordinates are updated to $s_r+\Delta_r$. The acceptance bit uses the acceptance row of Appendix~\Epaperref{sec:A}{A}, which sums the accepting components of the new target control,
\[
  (M_{\rm end})_{22,:}
  =\sum_{\eta\in Q_{\rm acc}}(M_{\rm end})_{\chi_\eta,:}.
\]
During loading, these control components and their increments are zero. At handoff, the acceptance bit and the target control are updated simultaneously.

We now bound these computations over the entire input box. For $I\in[0,1]$ and $\tau\in[0,1/4]$, the two clock gate inputs belong to $[-1,2]$ and $[-2,2]$, respectively, so $z_1,z_2\in[0,2]$. Even if $z_1,z_2$ are treated as independent inputs, we still have
\[
  -2\leq 2\tau-z_1+z_2\leq 5/2,\qquad |z_1-z_2|\leq2.
\]
For the two gate outputs actually computed from the same pair $(I,\tau)$, monotonicity and the $1$-Lipschitz property of $\rho$ also give $0\leq d_W\leq I$. Thus fixed rational affine operations and ReLUs implement the clock computation and the final update, with fixed rational bounds on their inputs and outputs throughout the common input box.
\end{proof}

\subsubsection{The final write under coordinatewise rounding}
\label{sec:E.robust-commit}
The clock rows above, the rows $s_r+\Delta_r$, the acceptance row and
the clearing rows together form a linear half-vector map $w=M_{\rm end}v$.
All gated increments and both clock gate values have already been
computed by preceding blocks. Compose this map with $H$ from
Section~\ref{sec:A.robust-run}. If $H(w)=A_*w+D_*\rho(C_*w)$, use
$A=A_*M_{\rm end}$ and $C=C_*M_{\rm end}$ in the full-input residual
construction of that section. The comparison with the target-control
plateaus and all clearing rows are realized in the existing final FFN.
This replaces no ordinary dependency group and adds no LayerNorm.
At every reference loading commit strictly before handoff $\chi=0$,
so the half-vector before the second LayerNorm is the original one
at the same scale. In particular all logical vectors, both boundary
norms of each waiting block, and the block count in the following
calibration calculation are preserved. At handoff the committed fields
are those of Lemma~\Epaperref{result:lem:F.handoff}{F.9};
the cleaning map fixes this vector as well.

\subsection{Computing the read scale from the wait clock}
\label{sec:E.3}

From the commit of \(\mathrm{READY}\) to the entry of \(L_2\) on the capture pass, the logical query remains \(-q\) and the saved logical values remain \(Y_j\). If the hidden vector at a block entrance is \(\kappa P(s)\), the corresponding physical components are \(-\kappa q\) and \(\kappa Y_j\). To find \(\kappa\) at the read, it suffices to track the logical squared norms in~(\Epaperref{eq:A.4}{A.5}) block by block. When $\mathrm{READY}$ executes, it preserves $h,a,Y$, writes $Q,\pi_{\rm CAPTURE},I,C,\tau_{\rm clk}$, and clears the other coordinates. During each subsequent wait pass, $L_1,L_2$ preserve the logical vector and the two clock blocks write only $z_1,z_2,v$. Since $I=1$, all ordinary computation blocks write zero to their work coordinates. The final block updates $I,C,\tau_{\rm clk}$ and clears the temporary clock and compiler work coordinates. By induction over blocks, all logical coordinates other than those specified remain zero. This holds through the entry of $L_2$ on the capture pass, since only $L_1$, which preserves the logical vector, has run on that pass. Each of \(h,a,\pi_{\rm CAPTURE}\) and the flag in \(I,C\) that is set contributes \(1\). Thus
\[
 S=4+\sum_{j=1}^{d_c}Y_j^2,\qquad X=S+q^2,\qquad
 \|s\|_2^2=X+d,\qquad d=\tau_{\rm clk}^2+z_1^2+z_2^2+v^2 .
\]
The value of \(X\) is constant across these blocks, and the clock of Lemma~\ref{result:lem:E.wait} determines \(d\) at both ends of each block. The coefficient of \(X\) in the read-scale formula can therefore be computed before \(q\) is chosen.

\Statement{Lemma}{E.3}{Dependence of the read scale on query magnitude}{result:lem:E.profile}
Suppose the network parameters $p,K,G,\varepsilon$ satisfy the layout conditions, and let $m\geq 0$ be the number of clock doublings. Let $\kappa_{\rm commit}$ be the scale at the end of $\mathrm{READY}$, and let $\kappa_{\rm read}$ be the scale on entry to $L_2$ when the present query reads the cache. Then there are rational numbers $\alpha_m,\gamma_m$ determined solely by $p,K,G,\varepsilon,m$ such that
\[
  \kappa_{\rm read}^{-2}
  =\alpha_m(S+q^2)+\gamma_m+R .
\]
A fixed program can compute $\alpha_m$ and $\gamma_m$ exactly on its digital work tapes before choosing the query magnitude $q$. From the end of $\mathrm{READY}$ to the entry of $L_2$ at the read, the network traverses $L=(m+1)(G+5)+1$ blocks. Writing $\beta=\varepsilon^2/K^2$, the remainder in the preceding equation is
\[
  R=\beta^L\kappa_{\rm commit}^{-2}.
\]
For a valid call with $\kappa_{\rm commit}\geq 1/2$, the bounds $0<\beta<1$ and $L\geq m$ give $0\leq R\leq 4\beta^L\leq 4\beta^m$. Moreover, writing $H=\alpha_m S+\gamma_m$, we have
\[
  \frac{1}{p}\leq\alpha_m\leq\frac{2}{p},
  \qquad
  \frac{1}{p}\leq H\leq 2 .
\]

\begin{proof}
\textbf{Scale change across one block.}
Number the blocks following the completion of $\mathrm{READY}$ in execution order, stopping at the entry of $L_2$ for the read. Put $c_0=\kappa_{\rm commit}^{-2}$ and let $c_j$ denote the reciprocal squared scale at the output of block $j$. Let $d_{j-1},d_j$ be the sums of squares of the four clock coordinates $\tau_{\rm clk},z_1,z_2,v$ at the input and output of the block, respectively. By the analysis preceding the lemma, the logical squared norms at these boundaries are
\[
  X+d_{j-1},\qquad X+d_j,\qquad X=S+q^2.
\]

Put $b=\varepsilon/K^2$. Substituting the two squared norms in the scale formula~\eqref{eq:A.4} for the two LayerNorm operations gives
\begin{equation}\label{eq:E.1}
\begin{aligned}
  c_j
  &=\frac{X+d_j}{p}
    +b\left(\frac{X+d_{j-1}}{p}+\varepsilon c_{j-1}\right)\\
  &=\beta c_{j-1}
    +\frac{1+b}{p}\,X
    +\frac{d_j+b\,d_{j-1}}{p}.
\end{aligned}
\end{equation}
Each block therefore multiplies the contribution of earlier blocks by $\beta$ and adds two terms. The first is $(1+b)X/p$, the same for every block. The second depends on the clock values at the block boundaries.

\medskip
\medskip
\noindent\textbf{Contribution of the clock coordinates to the squared norm.}
To apply~\eqref{eq:E.1}, we need the sum of squares of the clock coordinates before and after every block,
\[
  d=\tau_{\rm clk}^2+z_1^2+z_2^2+v^2.
\]
During a wait pass, the read blocks $L_1,L_2$ and the ordinary computation blocks $G_1,\ldots,G_G$ preserve all four coordinates. It suffices to consider the two clock blocks $T_{12},T_v$ and the final block $F_{\rm end}$.

First consider a doubling pass. Suppose the clock starts at $\tau\leq 1/8$ with its three temporary coordinates zero, so $d=\tau^2$. By Lemma~\ref{result:lem:E.wait}, block $T_{12}$ computes $z_1=z_2=0$ and hence preserves $d$. Next, $T_v$ stores the doubled value $2\tau$ in $v$. The clock register still holds the old value $\tau$, so
\[
  d=\tau^2+(2\tau)^2=5\tau^2.
\]
Only after $F_{\rm end}$ writes $2\tau$ to the clock register and clears $v$ does the sum of squares become $d=(2\tau)^2=4\tau^2$.

Now consider the pass that ends the wait. It begins with $\tau_{\rm clk}=1/4$, so initially $d=1/16$. Block $T_{12}$ computes $z_1=1,z_2=0$, giving $d=(1/4)^2+1^2=17/16$. Block $T_v$ then computes $v=0$, and the ordinary computation blocks preserve these values. Finally, $F_{\rm end}$ ends the wait and clears the clock and its three temporary coordinates, so $d=0$.

The wait takes $m+1$ complete forward passes, each containing $G+5$ blocks. The network must also traverse $L_1$ on the next pass before reaching the entrance of $L_2$ for the cache read. This block $L_1$ has $d=0$ at both boundaries, but it applies LayerNorm twice and so contributes to the scale recurrence. The total block count is
\[
  L=(m+1)(G+5)+1,
  \qquad c_L=\kappa_{\rm read}^{-2}.
\]
For $m=0$ the program proceeds directly to the pass that ends the wait, and the same count holds.

\medskip
\noindent\textbf{Accumulating the block contributions.}
Expand~\eqref{eq:E.1} from block $1$ to block $L$. Each term introduced by block $j$ passes through $L-j$ further blocks and consequently has final weight $\beta^{L-j}$. Hence
\[
\begin{aligned}
  c_L
  &=\beta^L c_0
    +\left(\frac{1+b}{p}\sum_{j=1}^{L}\beta^{L-j}\right)X\\
  &\quad
    +\frac{1}{p}\sum_{j=1}^{L}
       \beta^{L-j}(d_j+b\,d_{j-1}).
\end{aligned}
\]
We therefore set
\[
  \alpha_m=\frac{1+b}{p}\sum_{j=1}^{L}\beta^{L-j},
  \qquad
  \gamma_m=\frac{1}{p}\sum_{j=1}^{L}
        \beta^{L-j}(d_j+b\,d_{j-1}).
\]
Given $m$, the clock seed is $2^{-(m+2)}$, which determines the value of $\tau$ for each doubling in the table. Every term in the two finite sums is thus a known rational, independent of the choice of $q$, the saved values $Y$, and the initial scale $\kappa_{\rm commit}$. Section~\Epaperref{sec:G.4.3}{G.4.3} gives the digital work-tape algorithm for computing the two coefficients exactly and bounds its cost.

The initial scale contributes to $c_L$ the term
\[
  R=\beta^L c_0=\beta^L\kappa_{\rm commit}^{-2}.
\]
By Section~\Epaperref{sec:C.5}{C.5}, valid calls satisfy $\kappa_{\rm commit}\geq 1/2$. Since $0<\beta<1$ and $L\geq m$, we have $0\leq R\leq 4\beta^L\leq 4\beta^m$.

\medskip
\noindent\textbf{Bounds on the coefficients.}
The parameter choices ensure $b,\beta\leq 1/4$. By the geometric sum for $\alpha_m$,
\[
  \frac{1}{p}\leq\alpha_m
  \leq\frac{1+b}{p(1-\beta)}
  \leq\frac{5}{3p}\leq\frac{2}{p}.
\]
Since $S\geq4$ and $\gamma_m\geq0$, we have $H=\alpha_m S+\gamma_m\geq1/p$.

To bound $H$ from above, combine the two coefficient formulas to obtain
\[
  H=\sum_{j=1}^{L}\beta^{L-j}
       \frac{(S+d_j)+b(S+d_{j-1})}{p}.
\]
Here $S+d_j$ is the squared output norm of block $j$ with the contribution $q^2$ of the query coordinate removed. The logical vector has $p$ coordinates, each of absolute value at most $1$ at these block boundaries, so $S+d_j\leq p$ and likewise $S+d_{j-1}\leq p$. The factor multiplying $\beta^{L-j}$ in each term of the sum is therefore at most $1+b$, giving
\[
  H\leq (1+b)\sum_{j=1}^{L}\beta^{L-j}
    \leq\frac{1+b}{1-\beta}
    \leq\frac53<2 .
\]
\end{proof}

\subsection{Choosing the query magnitude and clock seed}
\label{sec:E.4}

On receiving the request $(\ell,t)$, $\mathrm{PREP}$ uses the requested precision $\xi=2^{-t}$ to determine the number $m$ of clock-doubling passes and the local arithmetic precision $\theta_q$. Set
\[
 a_p=\lceil\log_2p\rceil,\quad m=t+a_p+4,\quad
 T_{\mathrm{loc}}=t+12+2a_p,\quad
 \theta_q=2^{-T_{\mathrm{loc}}}\le\frac{\xi}{4096p^2}.
\]
On the positive-magnitude branch, Lemma~\ref{result:lem:E.profile} then computes $\alpha_m,\gamma_m$ on the digital tape before the program writes to $Q$. Suppose $\ell>0$. If the read-scale remainder $R$ were zero, the magnitude $q_*$ that produces the target query $-\ell$ would satisfy
\[
 \frac{q_*}{\sqrt{H+\alpha_m q_*^2}}=\ell,\qquad
 D_q=1-\alpha_m\ell^2,\qquad x=\frac{H}{4D_q},\qquad q_*=2\ell\sqrt{x}.
\]
The bounds $p\ge4$, $\alpha_m\le2/p$, $H\le2$, and $\ell\le1/8$ imply $D_q\ge127/128$, $x\le1$, and $q_*^2\le4/127<1/16$. The actual remainder $R\ge0$ reduces the query magnitude. To make the arithmetic approximation approach the target from the same side, we start from a lower bound on $S/p$ and derive successive lower bounds on $x$ and $\sqrt{x}$.

The coefficients $\alpha_m,\gamma_m,D_q$ are rational numbers on the digital tape, whereas $S=4+\sum_jY_j^2$ contains analog data from this call. The computations below run under the ordinary computation condition $\mathcal P$, using work slots at offsets $26$ through $39$ in Appendix~\Epaperref{sec:C.1}{C.1}. For each call the program first places the arguments in the input slots of the corresponding subroutine in Appendix~\Epaperref{sec:D.3}{D.3} and then copies results needed across calls into the work slots used here. The backup $Y=(Y_j)$ is read-only throughout.

\Statement{Lemma}{E.4}{Computing the normalized sum of squares of the saved data}{result:lem:E.saved-norm}
To compute a lower bound for $S/p=(4+\sum_{j=1}^{d_c}Y_j^2)/p$, the program first writes $4/p$ to the work coordinate $z_{\rm norm}$. For each $j=1,\ldots,d_c$ it then computes a lower bound $\widehat s_j$ for $Y_j^2$ and adds $\widehat s_j/p$ to $z_{\rm norm}$. The final value in that coordinate is
\[
  z_-=\frac{4+\sum_{j=1}^{d_c}\widehat s_j}{p},
\]
and satisfies
\[
  0\leq z_-\leq S/p\leq 1,\qquad S/p-z_-\leq\theta_q.
\]

\begin{proof}
By $S=4+\sum_{j=1}^{d_c}Y_j^2$, initialize the accumulator $z_{\rm norm}$ with the constant term $4/p$. Process $Y_1,\ldots,Y_{d_c}$ in order. For each $Y_j$, first place its absolute value in the temporary coordinate $\mathrm{absY}$. Since $|Y_j|\in[0,1]$ and $|Y_j|^2=Y_j^2$, we may use $|Y_j|$ as the input to the squaring routine of Lemma~\Epaperref{result:lem:D.square-lower}{D.8}, with $T_{\rm loc}$ iterations. Copy the lower approximation $\widehat s_j$ from the output coordinate $Z$ to $\mathrm{sqY}$, then add $\widehat s_j/p$ to $z_{\rm norm}$. Since $0\le\widehat s_j\le Y_j^2$ and $Y_j^2-\widehat s_j\le4^{-T_{\mathrm{loc}}}/4\le\theta_q$, after processing the first $j$ terms the partial sum is $(4+\sum_{i=1}^j\widehat s_i)/p$ and underestimates the corresponding exact partial sum by at most $j\theta_q/p$. Moreover, $4+d_c\le p$ and $|Y_j|\le1$, so every partial sum is bounded by $S/p\le1$, and the final error is at most $\theta_q$. The three private slots remain in $[0,1]$. Even when the slots vary independently, the candidate sum is at most $1+1/p$.
\end{proof}

\Statement{Lemma}{E.5}{Preparing a radicand with a positive lower bound}{result:lem:E.root-input}
From $z_-$ and the digital coefficients $\alpha_m,\gamma_m,D_q$, the program can obtain an approximation satisfying
\[
 \frac1{8p}\le x_-\le x\le1,\qquad x-x_-\le4\theta_q .
\]

\begin{proof}
Put $z=S/p$. Lemma~\ref{result:lem:E.saved-norm} provides a lower bound $z_-$ for $z$ with $0\leq z_-\leq z\leq1$ and $z-z_-\leq\theta_q$. We first use $z_-$ to estimate $H/2$ and then use $x=(H/2)/(2D_q)$ to obtain a lower bound for $x$.

\textbf{Step 1. Bounding $H/2$ from below.}
Since $H=\alpha_m S+\gamma_m$ and $S=pz$, we have
\[
  \frac H2=a_0z+b_0,\qquad
  a_0=\frac{p\alpha_m}{2},\qquad b_0=\frac{\gamma_m}{2}.
\]
Here $a_0\leq1$ follows from $\alpha_m\leq2/p$, and $0\leq b_0\leq H/2\leq1$. By Lemma~\Epaperref{result:lem:G.digital}{D.1}, truncating $a_0,b_0$ downward on the digital tape to $T_{\rm loc}$ fractional binary digits gives $a_-,b_-$. The truncation error in each coefficient is at most $\theta_q=2^{-T_{\rm loc}}$.

Use these coefficients and the available lower bound $z_-$ to compute
\[
  J_0=a_-z_-+b_- .
\]
All quantities are nonnegative, so $J_0\leq H/2$. The errors from substituting $z_-$ for $z$, $a_-$ for $a_0$, and $b_-$ for $b_0$ give the three terms in
\[
  0\leq \frac H2-J_0
  =a_0(z-z_-)+(a_0-a_-)z_-+(b_0-b_-)
  \leq 3\theta_q .
\]
The last inequality uses $a_0,z_-\leq1$.

To give the radicand in the next step an explicit positive lower bound, set
\[
  J_-=\max\left\{J_0,\frac1{4p}\right\}.
\]
By Lemma~\ref{result:lem:E.profile}, $H/2\geq1/(2p)$, so neither $J_0$ nor $1/(4p)$ exceeds $H/2$. Taking the maximum gives
\[
  \frac1{4p}\leq J_-\leq\frac H2,\qquad
  0\leq\frac H2-J_-\leq 3\theta_q .
\]

\medskip
\noindent\textbf{Step 2. Constructing $x_-$ from $J_-$.}
Define $e_0=1/(2D_q)$, so $x=e_0(H/2)$. Since $127/128\leq D_q\leq1$, we have $1/2\leq e_0\leq1$. Truncate $e_0$ downward to $T_{\rm loc}$ fractional binary digits, and denote the resulting coefficient by $e_-$. As $1/2$ itself belongs to this dyadic grid, truncation preserves the bounds
\[
  \frac12\leq e_-\leq e_0,\qquad e_0-e_-\leq\theta_q .
\]
Now set $x_-=e_-J_-$. The bounds on the two factors immediately give
\[
  \frac1{8p}\leq x_-\leq e_0\frac H2=x\leq1 .
\]
Finally, $J_-$ underestimates $H/2$ by at most $3\theta_q$, and the coefficient $e_-$ underestimates $e_0$ by at most $\theta_q$. Since $e_0,J_-\leq1$, the total error satisfies
\[
  0\leq x-x_-
  =e_0\left(\frac H2-J_-\right)+(e_0-e_-)J_-
  \leq 3\theta_q+\theta_q=4\theta_q .
\]

In this construction $a_-,b_-,e_-$ are dyadic fractions. Consequently the Horner routine of Lemma~\Epaperref{result:lem:D.horner}{D.4} computes $a_-z_-$, $b_-h$, and $e_-J_-$ exactly, with $h=1$. Whenever the shared output $H_d$ is needed across another call, copy it to the temporary coordinate $\mathrm{multmp}$ first. The maximum is implemented by
\[
  J_-=\frac{h}{4p}+\rho\!\left(J_0-\frac{h}{4p}\right)
\]
on the logical coordinates. On a valid run, all private coordinates used in this lemma lie in $[0,1]$. Even for independent values $J_0\in[0,1]$ and $H_d\in[-1,1]$, the candidate sum $J_0+H_d$ lies in $[-1,2]$. Hence the magnitude of every assignment increment is bounded by $3$.
\end{proof}

\Statement{Lemma}{E.6}{A one-sided square-root approximation}{result:lem:E.root-lower}
Given analog input $x_0=x_-\in[1/(8p),1]$ and digital precision $\theta_q$, a fixed program returns $0\le R_{\mathrm{root}}\le\sqrt{x_0}$ with $\sqrt{x_0}-R_{\mathrm{root}}\le\theta_q/2$.

\begin{proof}
Put $r=1-x_0$. Since $1/(8p)\leq x_0\leq1$, we have $0\leq r\leq1-1/(8p)<1$ and may use the binomial expansion
\[
  \sqrt{x_0}=\sqrt{1-r}
  =1-\sum_{k=1}^{\infty}c_kr^k,\qquad
  c_k=\frac{\binom{2k}{k}}{(2k-1)4^k},\qquad 0<c_k\leq1.
\]
The program computes only the first $M$ terms. For term $k$ it uses $\widehat c_k$ and $P_k$ to approximate $c_k$ and $r^k$ from below, respectively, and accumulates their products to obtain
\[
  S_M=\sum_{k=1}^{M}\widehat c_k P_k.
\]
The resulting $1-S_M$ is an upper bound for $\sqrt{x_0}$. Their difference is
\[
  (1-S_M)-\sqrt{x_0}
  =\sum_{k=1}^{M}\bigl(c_kr^k-\widehat c_kP_k\bigr)
   +\sum_{k>M}c_kr^k.
\]
We first choose the truncation order $M$ to control the tail, then choose the arithmetic precision to bound the error in the finite sum.

\medskip
\noindent\textbf{Step 1. Choosing the truncation order.}
Write $\theta_q=2^{-T_{\rm loc}}$ and $a_p=\lceil\log_2p\rceil$. Since $c_k\leq1$ and $1-r=x_0\geq1/(8p)$,
\[
  \sum_{k>M}c_kr^k
  \leq\frac{r^{M+1}}{1-r}
  \leq 8p\,r^{M+1}.
\]
Also, $r^{8p}\leq(1-1/(8p))^{8p}\leq \mathrm e^{-1}<1/2$, so increasing the exponent by $8p$ reduces the power by at least a factor of two. Take
\[
  M=8p(T_{\rm loc}+a_p+5).
\]
Since $p\leq2^{a_p}$, we obtain
\[
  \sum_{k>M}c_kr^k
  \leq 8p\,2^{-(T_{\rm loc}+a_p+5)}
  \leq\frac{\theta_q}{4}.
\]

\medskip
\noindent\textbf{Step 2. Lower approximations to the first $M$ terms.}
Let $\mu=2^{-u}$ be the allowed error for each multiplication. The program stores $r$ in $r_{\rm root}$, the current approximate power in $P_{\rm root}$, and the sum of the terms computed so far in $S_{\rm root}$, starting from $P_0=1$ and $S_0=0$. At iteration $k$, it first uses Lemma~\Epaperref{result:lem:D.mul-lower}{D.7} to obtain a nonnegative lower approximation $P_k$ to $rP_{k-1}$ such that
\[
  0\leq P_k\leq rP_{k-1},\qquad
  0\leq rP_{k-1}-P_k\leq\mu.
\]
The internal squaring iteration uses $\lceil u/2\rceil$ rounds. On return the program copies $P_k$ from output coordinate $Z$ to $P_{\rm root}$. It truncates $c_k$ downward to $u$ fractional binary digits to obtain $\widehat c_k$. The Horner routine of Lemma~\Epaperref{result:lem:D.horner}{D.4} computes $\widehat c_kP_k$ exactly. Storing the product temporarily in $\mathrm{multmp}$ and adding it to the previous partial sum gives
\[
  S_k=S_{k-1}+\widehat c_kP_k.
\]

We first bound the error in the powers. Since $P_0=1$ and $0\leq r\leq1$, induction on $k$ gives $0\leq P_k\leq r^k\leq1$ and
\[
  0\leq r^k-P_k
  =r(r^{k-1}-P_{k-1})+(rP_{k-1}-P_k)
  \leq k\mu.
\]
Including the coefficient truncation error $0\leq c_k-\widehat c_k\leq\mu$, the underestimate for term $k$ satisfies
\[
  0\leq c_kr^k-\widehat c_kP_k
  =c_k(r^k-P_k)+(c_k-\widehat c_k)P_k
  \leq(k+1)\mu.
\]
The accumulated error for the first $M$ terms is therefore at most $(M+1)^2\mu$. To keep it below or equal to $\theta_q/8$, take
\[
  j_{\rm root}=\lceil\log_2(M+1)\rceil,\qquad
  u=T_{\rm loc}+3+2j_{\rm root}.
\]
Now $M+1\leq2^{j_{\rm root}}$, so $(M+1)^2\,2^{-u}\leq \theta_q/8$.

The program can generate the coefficients exactly on the digital tape before truncating them. In detail,
\[
  c_k=\frac{A_k}{2^{2k-1}},\qquad
  A_1=1,\qquad A_{k+1}=\frac{2(2k-1)A_k}{k+1}.
\]
Here $A_k=\binom{2k-2}{k-1}/k$ is the Catalan number of index $k-1$, so the division in the recurrence is exact integer division.

\medskip
\noindent\textbf{Step 3. Converting the upper bound into a lower bound.}
Combining the two preceding estimates gives
\[
  0\leq (1-S_M)-\sqrt{x_0}
  \leq\frac{\theta_q}{8}+\frac{\theta_q}{4}
  =\frac{3\theta_q}{8}.
\]
Subtracting $\theta_q/2$ from $1-S_M$ therefore gives
\[
  \sqrt{x_0}-\frac{\theta_q}{2}
  \leq 1-S_M-\frac{\theta_q}{2}
  \leq \sqrt{x_0}.
\]
Since $\sqrt{x_0}\geq0$, taking the maximum of the middle expression and zero preserves these bounds. The program uses the Horner routine to write $(\theta_q/2)h$ to $\Theta_{\rm root}$, with $h=1$, and then sets
\[
  R_{\rm root}=\rho(h-S_M-\Theta_{\rm root}).
\]
Thus $0\leq R_{\rm root}\leq\sqrt{x_0}$ and $\sqrt{x_0}-R_{\rm root}\leq\theta_q/2$.

Finally, consider the ranges of the work coordinates. Each partial sum satisfies $0\leq S_k\leq\sum_{i\geq1}c_ir^i=1-\sqrt{x_0}\leq1$, and both $P_k$ and the temporary product lie in $[0,1]$ at every iteration. All six work coordinates of the square-root routine therefore lie in $[0,1]$ during a valid computation. Even when the partial sum and the product to be added vary independently, their sum lies in $[0,2]$, and the final ReLU output is at most $1$. Including copies to and from shared ports, $3$ uniformly bounds the magnitudes of the additional analog coordinate increments in this lemma.
\end{proof}

\Statement{Lemma}{E.7}{Outputs of the preparation stage}{result:lem:E.query-seed}
For every valid request $(\ell,t)$, $\mathrm{PREP}$ produces a query magnitude in $q_{\mathrm{prep}}$ and a clock seed in $\mathrm{seed}_{\mathrm{prep}}$ satisfying
\[
 0\le q\le q_*\le1/4,\qquad q_*-q\le3p\theta_q,\qquad
 \mathrm{seed}_{\mathrm{prep}}=2^{-(m+2)} .
\]
For $\ell=0$ take $q_*=q=0$. At entry to $\mathrm{READY}$, the backup $Y$ is intact and $Q=0$.

\begin{proof}
For a positive-magnitude request, use the Horner routine to compute $q=2\ell R_{\mathrm{root}}$. By Lemma~\ref{result:lem:E.root-input},
\[
 \sqrt{x}-\sqrt{x_-}=\frac{x-x_-}{\sqrt{x}+\sqrt{x_-}}
 \le\frac{4\theta_q}{2\sqrt{1/(8p)}}\le8p\theta_q .
\]
Applying Lemma~\ref{result:lem:E.root-lower} gives $0\le q_*-q\le2\ell(8p\theta_q+\theta_q/2)\le3p\theta_q$.
Store $q$ from $H_d$ into $q_{\mathrm{prep}}$. This copy changes the target by at most $5/4$ even for independent slot values. A zero-magnitude request directly sets $q_{\mathrm{prep}}=0$ and skips the preceding arithmetic. For either request, initialize $\mathrm{seed}_{\mathrm{prep}}$ to $h=1$ and halve it $m+2$ times to obtain the required clock seed. Once all nested calls have returned, clear the remaining preparation workspace and enter $\mathrm{READY}$.
\end{proof}

\subsection{Error in the actual query and return of the readings}
\label{sec:E.5}

On the capture pass, \(L_2\) uses \(\lambda_{\rm actual}=-\kappa_{\rm read}q\). If \(\ell=0\), the program sets \(q=0\) directly, and the actual query is zero. Suppose henceforth that \(\ell>0\). By Lemma~\ref{result:lem:E.profile}, writing \(D=H+\alpha_mq^2\ge1/p\) gives
\[
 |\lambda_{\rm actual}|=\frac{q}{\sqrt{D+R}},\qquad
 g(u):=\frac{u}{\sqrt{H+\alpha_mu^2}},\qquad g(q_*)=\ell .
\]
There are two sources of error. First, the program writes \(q\le q_*\). For \(u\ge0\), we have \(0<g'(u)=H/(H+\alpha_m u^2)^{3/2}\le\sqrt p\le p\), whence \(0\le g(q_*)-g(q)\le p(q_*-q)\). Second, the scale inherited at the start of the wait contributes a remainder \(R\ge0\). Since \(g(q)\le\ell\le1/8\) and \(1-(1+z)^{-1/2}\le z/2\) for \(z\ge0\), we obtain
\[
 0\le g(q)-|\lambda_{\rm actual}|
 =g(q)\bigl[1-(1+R/D)^{-1/2}\bigr]\le pR/16 .
\]
Lemma~\ref{result:lem:E.query-seed} gives \(q_*-q\le3p\theta_q\) with \(\theta_q\le2^{-t}/(4096p^2)\). The choice \(m=t+\lceil\log_2p\rceil+4\) and the bound \(\beta\le1/4\) imply \(R\le4\beta^m\le2^{-t}/(64p)\). Adding the two errors gives
\begin{equation}\label{eq:E.2}
 0\le\ell-|\lambda_{\rm actual}|
 \le p(q_*-q)+pR/16
 \le\left(\frac{3}{4096}+\frac1{1024}\right)2^{-t}<2^{-t}.
\end{equation}
Since \(\lambda_{\rm actual}\le0\), the actual query lies in \([-\ell,0]\subseteq[-1/4,0]\), meeting the read condition for \(L_2\).

\Statement{Lemma}{E.8}{Returning both readings from the same query}{result:lem:E.capture}
Consider a query in a valid run of the loading program. Let $m$ be the number of clock doublings during the wait. Suppose $\mathrm{READY}$ uses the query magnitude $q$ and clock seed $2^{-(m+2)}$ prepared by Lemma~\ref{result:lem:E.query-seed}. By Lemma~\ref{result:lem:E.wait}, when forward pass $m+2$ enters $L_2$, the capture flag has value $C=1$ and both readout slots are zero. For $\ell=0$, the actual query is zero. For $\ell>0$, equation~\eqref{eq:E.2} gives $\lambda_{\rm actual}\in[-\ell,0]$. Hence by Lemma~\ref{result:lem:C.read-two}, block $L_2$ simultaneously acquires the input-bit and $\mathrm{BOS}$ channel readings on this pass.

The query subroutine writes the two values from this read to output coordinates $A$ and $B$, respectively, and restores the caller's saved data, returning each of its tape heads to its pre-call position. The program then pops the encoded location from the return stack and resumes execution at that location.
\begin{proof}
At the start of the capture pass, $C=1$, $I=0$, and $Q=-q$, and both the current readout slots and the temporary storage slots are empty. The two heads in $L_1$ cancel at the feedback position. On entry to $L_2$, Appendix~\Epaperref{sec:C.5}{C.5} gives the required scale bounds and~\eqref{eq:E.2} gives $\lambda_{\rm actual}\in[-1/4,0]$. By Lemma~\Epaperref{result:lem:C.read-two}{C.3}, block $L_2$ reads the full prefix through the current position $i$, including the positions appended during the wait, and writes readings satisfying
\[
 0\le A_f\le1,\qquad (48p^3i^2)^{-1}\le B_f\le1 .
\]
Subsequent LayerNorm operations scale the readings and the carrier together, preserving both logical values. On the capture pass $I=0$, so the computation blocks following $L_2$ can process the readings using the fixed write rows of Lemma~\Epaperref{result:lem:D.control}{D.W}.

\emph{End of the capture pass.} The control still points to $\mathrm{CAPTURE}$ and the guard satisfies $\rho(\pi_{\rm CAPTURE}-I)=1$. The program copies $(A_f,B_f)$ to $(A_{\rm new},B_{\rm new})$, preserves $h,a,Y$, and clears $Q,C$ and the current readout slots. The next pass enters $\mathrm{RETURN}$ under the ordinary computation condition $\mathcal P$. In every other pass of this call, $C$ is zero on entry to $L_2$, so only this pair of readings is acquired.

\emph{Next pass.} $\mathrm{RETURN}$ writes $s_{c_j}\leftarrow Y_j$ and $(A,B)\leftarrow(A_{\rm new},B_{\rm new})$ simultaneously and clears the backup and temporary storage slots. The targets $A,B$ are outside the set of coordinates to be restored. All copies use the values before writeback. Restoring the left and right stack codes of the tapes along with the return stack restores the original tape-head positions. Over the unit box these copies change the target values by at most $2$.

\emph{Following pass.} $\mathrm{DISPATCH}$ detects the symbol $d(\eta)$ at the top of the valid return stack, pops it, and transfers control to location $\eta$. Exactly one of the finitely many continuation locations matches the top symbol. Lemma~\Epaperref{result:lem:G.digital}{D.1} gives the top-symbol test, the pop operation, and their candidate bounds over the full input box. This step preserves $A,B$, and execution resumes at $\eta$ on the next pass.
\end{proof}

\begin{proof}[\textbf{\hyperref[result:lem:E.1]{Proof of Lemma~\ref*{result:lem:E.1}}}]
\leavevmode\phantomsection\label{proof:E.1}%
For every valid request, all arithmetic loops of $\mathrm{PREP}$ have finite bounds on their iteration counts, and the wait ends after the prescribed $m$ doublings and one terminating pass. Equation~\eqref{eq:E.2} gives the required one-sided precision, and Lemma~\ref{result:lem:E.capture} ensures that the values returned are the pair acquired using this query. The precision and waiting time affect only the number of loop passes. The program's control locations, work slots, and network weights are fixed.
\end{proof}

Appendix~\Epaperref{sec:G.4}{G.4} accounts for the digital operations, waiting, and cleanup in a call, charging the request according to its actual binary length. For the magnitude $\ell=r/(8q_{\rm grid})$ used in Appendix~\Epaperref{sec:F}{F}, where $0\le r<n$ and $q_{\rm grid}=2^{\lceil\log_2 n\rceil}$, the magnitude occupies only $O(\log(n+1))$ bits. Section~\Epaperref{sec:G.5}{G.5} gives the position budget for the full loading process.
\endgroup

\section{Exact input recovery from exponential moments}
\label{sec:F}
This appendix analyzes the reference loading program. The moment identities use the reference cache and unrounded attention readings. The reference program itself approximates coefficients, queries and ratios to the tolerances specified below. Appendix~\ref{sec:G.5} proves that its captures meet the position budget, and Appendix~\ref{sec:K.run} compares the stored trajectory under Appendix~\ref{sec:J} with this reference through handoff.
The query procedure in Appendix~\ref{sec:E} returns two readings $A,B$ per call. Their ratio $A/(nB)$ is a weighted sum of the input bits, which we call an exponential moment. The weight at each position depends on the query parameter. Once loading is complete, the right stack must contain $w_1,\ldots,w_n$ from top to bottom, so the loader must push $w_n,\ldots,w_1$ in that order. We therefore recover the base-four fraction $T_{\rm code}=(0.w_n\cdots w_1)_4$.

We use interpolation to choose a linear combination of $n$ exponential moments in which the coefficient of $w_n$ is $1/4$, that of $w_{n-1}$ is $1/4^2$, and so on down to $1/4^n$ for $w_1$. This linear combination equals $T_{\rm code}$. An absolute error below $4^{-n}/64$ in the computed code suffices to recover every bit in the order in which it must be pushed.
\subsection{Expressing the input code in terms of exponential moments}
\label{sec:F.1}
Let $n\ge1$ and $N=n+2$. The input occupies positions $J_{\rm in}=\{2,\ldots,n+1\}$, with bit $b_j=w_{j-1}$ at position $j$. Setting $v_j=4^{-(n+2-j)}$ places the last bit $w_n$ first in the base-four expansion and gives
\[
 T_{\rm code}=\sum_{j\in J_{\rm in}}v_jb_j
              =\sum_{i=1}^n w_{n+1-i}4^{-i}.
\]
To separate the two values during decoding, represent bits $0,1$ by digits $1,2$, respectively. The decoder then reads
\[
 S_{\rm in}=c_n+T_{\rm code},\qquad c_n=\sum_{i=1}^n4^{-i}.
\]
For example, the input $110$ gives $T_{\rm code}=5/64$. Adding $c_3=21/64$ gives $S_{\rm in}=26/64=(0.122)_4$. Reading the digits $1,2,2$ from left to right pushes bits $0,1,1$ in order, leaving $1,1,0$ from top to bottom. If the target stack uses $B_s=8$, its value is $(0.221)_8$.

Set $q_{\rm grid}=2^{\lceil\log_2 n\rceil}$. The $r$th target query is $\lambda_r=-r/(8q_{\rm grid})$, for $0\le r<n$. Write $k_j$ for the key at position $j$ and set $x_j=\exp(-k_j/(8q_{\rm grid}))$. Substituting $\exp(\lambda_rk_j)=x_j^r$ into the readout formula of Lemma~\ref{result:lem:C.read-two} gives the ideal moment at the target query,
\[
 m_r=t(\lambda_r)=\frac1n\sum_{j\in J_{\rm in}}\omega_j b_j x_j^r .
\]
If a query returns readings $A,B$ in a reference capture, then $A/(nB)$ is the moment at the query actually issued. We first derive $T_{\rm code}$ from the ideal moments, assuming that the queries attain $\lambda_r$ exactly.

\Statement{Lemma}{F.1}{Recovering the input from $n$ queries and loading it onto the right stack}{result:lem:F.1}
Fix the target machine $M$ and the model parameter $\varepsilon$. For each length $n\ge1$, there are coefficients $a_0,\ldots,a_{n-1}$, independent of the input bits, such that the ideal exponential moments of every input $w_1\cdots w_n$ satisfy
\[
 \sum_{r=0}^{n-1}a_rm_r
 =T_{\rm code}
 =\sum_{i=1}^{n}w_{n+1-i}4^{-i}.
\]

A single loading program issues one query for each target $\lambda_0,\ldots,\lambda_{n-1}$. From the readings it computes an approximation to $T_{\rm code}$ with absolute error below $4^{-n}/64$. It recovers $w_n,\ldots,w_1$ in order from this approximation, pushing each bit onto the right stack as soon as it is recovered. The final stack contains $w_1,\ldots,w_n$ from top to bottom. On the empty input the right stack is empty.

The numbers of analog registers and digital stacks used by the program are independent of $n$. On every input of length $n$, it completes loading and sets the target machine to its initial state within $O_{M,\varepsilon}((n+1)^9)$ forward passes.
\prooftext 
Suppose first that $n\ge1$. Fix an input position $j$ and seek a linear combination of moments that isolates $b_j$. Lemma~\ref{result:lem:C.1} gives distinct nodes $x_k$, so we may define
\begin{equation}
 L_j(x)=\prod_{\substack{k\in J_{\rm in}\\k\ne j}}
        \frac{x-x_k}{x_j-x_k}
       =\sum_{r=0}^{n-1}c_{j,r}x^r,
 \qquad d_{j,r}=\frac{nc_{j,r}}{\omega_j}.
 \label{eq:F.2}
\end{equation}
By construction, $L_j(x_j)=1$ and $L_j(x_k)=0$ for every $k\ne j$. Substituting the definition of $m_r$ and interchanging the sums gives
\[
 \sum_{r=0}^{n-1}d_{j,r}m_r
 =\frac{1}{\omega_j}\sum_{k\in J_{\rm in}}\omega_kb_k
   \underbrace{\sum_{r=0}^{n-1}c_{j,r}x_k^r}_{L_j(x_k)}
 =b_j.
\]

Multiply the identity at each position by its coefficient $v_j$ in the code and sum over $j$. Collecting the terms for each moment $m_r$ gives
\begin{equation}
 \begin{aligned}
 T_{\rm code}
 &=\sum_{j\in J_{\rm in}}v_jb_j
  =\sum_{r=0}^{n-1}
    \left(\sum_{j\in J_{\rm in}}v_jd_{j,r}\right)m_r
  =\sum_{r=0}^{n-1}a_rm_r,\\
 a_r&=\sum_{j\in J_{\rm in}}v_jd_{j,r}.
 \end{aligned}
 \label{eq:F.4}
\end{equation}
In particular, $a_r$ is independent of the input bits.

To determine the precision required of each moment, let $t_r$ approximate $m_r$. The contribution of the moment errors alone satisfies
\[
 \left|\sum_{r=0}^{n-1}a_r(t_r-m_r)\right|
 \le \left(\sum_{r=0}^{n-1}|a_r|\right)
     \max_{0\le r<n}|t_r-m_r|.
\]
We thus need an upper bound on $\sum_r|a_r|$. By Lemma~\ref{result:lem:C.1}, the nodes $x_k$ lie in $[1/2,1]$ and any two distinct nodes are at least $\delta=(640pN^5)^{-1}$ apart. The sum of the absolute values of the two coefficients of each linear factor in $L_j$ is therefore bounded by
\[
 \frac{1+|x_k|}{|x_j-x_k|}\le\frac{2}{\delta}.
\]
Apply the triangle inequality to the product of the $n-1$ factors, then use $\omega_j\ge1/3$ from Lemma~\ref{result:lem:C.read-two} and $\sum_jv_j=c_n<1/3$ to obtain
\begin{equation}
 \begin{gathered}
 B_V=(2/\delta)^{n-1},\qquad C_V=3nB_V,\\
 \sum_r|c_{j,r}|\le B_V,\qquad
 \sum_r|d_{j,r}|\le C_V,\\
 \sum_r|a_r|\le\sum_j v_j\sum_r|d_{j,r}|
              \le c_nC_V\le C_V.
 \end{gathered}
 \label{eq:F.3}
\end{equation}
For fixed $p$, $\log_2(C_V+1)=O(n\log(N+1))$. When $n=1$, $L_2=1$, and the formula reduces to $T_{\rm code}=m_0/(4\omega_2)$, which requires only one query.

We now describe how the program obtains the exact right stack. It chooses its working precision using an upper bound $V$ on the absolute positions at which query readings are taken. In round $r$ it computes an approximation $\widehat a_r$ to $a_r$, issues one query with target $\lambda_r$, and obtains an approximation $t_r$ to $m_r$ from the two readings. It scales $\widehat a_rt_r$ down by a common factor and adds the result to the accumulator. If all $n$ readings occur at positions at most $V$, Lemma~\ref{result:lem:F.accumulate} accounts for both coefficient and moment errors and gives
\[
 \left|\sum_{r=0}^{n-1}\widehat a_rt_r-T_{\rm code}\right|
 <\delta_{\rm code},\qquad \delta_{\rm code}=4^{-n}/64.
\]
By Lemmas~\ref{result:lem:F.rescale} and~\ref{result:lem:F.code-init}, the program restores the accumulated result to the scale of the code, clips it to $[0,1]$, and adds $c_n$. This gives an approximation to $S_{\rm in}$ whose error is still below $\delta_{\rm code}$. Lemma~\ref{result:lem:F.decode} then recovers $w_n,\ldots,w_1$ in order, pushing each bit onto the right stack. The final contents from top to bottom are $w_1,\ldots,w_n$.

On the empty input, Lemma~\ref{result:lem:C.length-search} sets both stacks to empty directly. In either case, Lemma~\ref{result:lem:F.handoff} sets the target machine to its initial state. The numbers of analog registers and digital stacks are independent of $n$ (Section~\ref{sec:G.1}). Section~\ref{sec:G.5} uses the step bound of Lemma~\ref{result:lem:2} to select $V$ and proves that the actual run completes the handoff by that position. Thus every query satisfies the position condition above, and loading takes $O_{M,\varepsilon}((n+1)^9)$ forward passes on all inputs.\hfill$\square$
\subsection{Computing a moment coefficient before the query}
\label{sec:F.2}

The coefficient $a_r$ depends on the position nodes $x_j$, the weights $\omega_j$, and the length $n$. On its digital tapes, the program first uses Lemma~\ref{result:lem:G.certified-eval} to compute approximations $\widetilde x_j=X_j/A_s$ and $\widetilde\omega_j$, with a common denominator $A_s=2^s$ for all nodes. Lemma~\ref{result:lem:F.polynomial} multiplies the factors $A_sx-X_k$ and stores the coefficients of the product in a table. At position $j$, division by $A_sx-X_j$ gives a polynomial whose zeros are precisely the remaining nodes. Dividing it by its value at $\widetilde x_j$ gives the basis polynomial that takes value $1$ there. Lemma~\ref{result:lem:F.coefficients} extracts its coefficient of $x^r$ and sums the contributions of the positions as above to obtain an approximation $\widehat a_r$ to $a_r$.

All coefficient computations, the accumulation after a query returns, and digit-by-digit decoding take place in the ordinary computation mode $\mathcal P$ of Section~\ref{sec:C.1}. The program uses Lemma~\ref{result:lem:G.digital} to read and write its digital work tapes and perform integer arithmetic.
\Statement{Lemma}{F.2}{Computing the integer coefficients of the product polynomial}{result:lem:F.polynomial}
Let $n\ge1$ and $s\ge0$ be integers, and set $A_s=2^s$. The digital work tape contains $n$ distinct integers $X_2,\ldots,X_{n+1}$, where $0\le X_j\le A_s$, representing the approximate nodes $X_j/A_s$. The program retains this node table and expands the product
\[
 P(x)=\prod_{j=2}^{n+1}(A_sx-X_j)
\]
as $P_0+P_1x+\cdots+P_nx^n$. It writes the integer coefficients $P_0,P_1,\ldots,P_n$ to a separate table in increasing order of degree. Constructing the table takes $O(n^2)$ calls to the integer record and arithmetic operations listed in Section~\ref{sec:A.operations}. Every coefficient and intermediate integer fits in $O(n(s+1)+1)$ bits. Each call runs bit by bit on the digital work tapes with the step bound of Lemma~\ref{result:lem:G.digital}.

\prooftext Start with the constant polynomial $1$ and multiply by one factor per round. Write $\sum_{h=0}^{k-1}p_hx^h$ for the product of the first $k-1$ factors. On multiplying by $A_sx-X_{k+1}$ in round $k$, the $x^h$ term receives two contributions. Multiplication of the old $x^{h-1}$ term by $A_sx$ contributes $A_sp_{h-1}$, and multiplication of the old $x^h$ term by $-X_{k+1}$ contributes $-X_{k+1}p_h$. The new coefficient is therefore
\[
 p_h^{\mathrm{new}}=A_sp_{h-1}-X_{k+1}p_h,
 \qquad 0\le h\le k,
\]
where the old coefficients $p_{-1}$ and $p_k$ are taken to be zero.

The program writes back to the same table in the order $h=k,k-1,\ldots,0$. When it updates entry $h$, only entries of higher degree have changed, so both old coefficients on the right-hand side are still available. After all $n$ factors, the table holds $P_0,\ldots,P_n$ in order.

Round $k$ writes $k+1$ coefficients, each at the cost of a constant number of integer operations and field accesses. This gives $O(n^2)$ calls to the basic operations of Section~A.6. To bound the bit length, let $S_k$ be the sum of the absolute values of the coefficients after the first $k$ factors. The update and the triangle inequality give
\[
 S_0=1,\qquad
 S_k\le(A_s+X_{k+1})S_{k-1}\le 2A_sS_{k-1}.
\]
Hence $S_k\le(2A_s)^k=2^{k(s+1)}$. The two products in the update are individually bounded in absolute value by the same bound, so every intermediate integer in the computation fits in $O(n(s+1)+1)$ bits.
\hfill$\square$

\Statement{Lemma}{F.3}{Computing $a_r$ before the $r$th query}{result:lem:F.coefficients}
Fix $r\in\{0,\ldots,n-1\}$. By Lemma~\ref{result:lem:F.1}, the coefficient of the $r$th moment is
\[
 a_r=\sum_{j=2}^{n+1}v_j\,\frac{n c_{j,r}}{\omega_j},
 \qquad v_j=4^{-(n+2-j)},
\]
where $c_{j,r}$ is the coefficient of $x^r$ in the Lagrange basis polynomial for position $j$.

Suppose we are given the node table $X_2,\ldots,X_{n+1}$ and the product coefficient table $P_0,\ldots,P_n$ of Lemma~\ref{result:lem:F.polynomial}, together with the dyadic weight approximations $\widetilde\omega_j\in[1/4,1/2]$ returned by Lemma~D.3. Let the tolerance $0<\theta\le1$ also be dyadic. If the nodes and weights meet the precision requirements below, the program computes, before issuing the query, a signed dyadic number $\widehat a_r$ satisfying
\[
 |\widehat a_r-a_r|<\theta.
\]
The program retains both input tables and processes the positions in order. It uses one temporary work tape for the current position and an integer accumulator for the sum of the terms already processed.

Specifically, write $\widetilde x_j=X_j/A_s$ and suppose that $|\widetilde x_j-x_j|\le\zeta$ and $|\widetilde\omega_j-\omega_j|\le\tau_\omega$ for each $j$.
Let $\delta$ be the lower bound on node separation and $B_V$ the coefficient bound from Lemma~\ref{result:lem:F.1}. The following precision suffices:
\begin{equation}
 \begin{aligned}
 \tau_\omega
 &\le \frac{\theta}{192n(B_V+1)}
 &&(n\ge1),\\
 \zeta
 &\le \min\!\left\{\frac{\delta}{4},
        \frac{\theta}{640n^2(4/\delta)^{n+1}}\right\}
 &&(n\ge2).
 \end{aligned}
 \label{eq:F.coefficient-requests}
\end{equation}
When $n=1$, the only basis polynomial is the constant $1$, so only the weight precision is required.

\prooftext \emph{Extracting the coefficient of $x^r$ at position $j$.} Lemma~\ref{result:lem:F.polynomial} gives the product $P(x)$ of all the factors. Remove the factor for position $j$ and write
\[
 Q_j(x)=\frac{P(x)}{A_sx-X_j}
       =\prod_{k\ne j}(A_sx-X_k)
       =\sum_{h=0}^{n-1}q_{j,h}x^h .
\]
The polynomial $Q_j$ vanishes at every other approximate node $\widetilde x_k$. At $\widetilde x_j=X_j/A_s$ its value is
\[
 D_j=Q_j(\widetilde x_j)=\prod_{k\ne j}(X_j-X_k)\ne0.
\]
Thus $Q_j/D_j$ equals $1$ at its own node and $0$ at every other node. This is the Lagrange basis polynomial for the approximate nodes, and its coefficient of $x^r$ is $\widetilde c_{j,r}=q_{j,r}/D_j$.

To obtain $q_{j,r}$, equate coefficients of like powers in $P(x)=(A_sx-X_j)Q_j(x)$. Starting with the leading term, compute
\[
 q_{j,n-1}=\frac{P_n}{A_s},\qquad
 q_{j,h-1}=\frac{P_h+X_jq_{j,h}}{A_s}
 \quad(h=n-1,\ldots,r+1).
\]
The recurrence stops upon reaching $q_{j,r}$. Since $Q_j$ has integer coefficients, each numerator is divisible by $A_s=2^s$, and a binary shift gives the exact quotient.

\emph{Summing over positions.} Substitute $\widetilde c_{j,r}$ and $\widetilde\omega_j$ for $c_{j,r}$ and $\omega_j$ in the formula for $a_r$. Take $\ell=\lceil\log_2(8/\theta)\rceil$ and round $n\widetilde c_{j,r}/\widetilde\omega_j$ down to $\ell$ fractional bits. This requires only the integer
\[
 T_j=\left\lfloor
       \frac{2^\ell n q_{j,r}}{D_j\widetilde\omega_j}
     \right\rfloor .
\]
The program first clears the dyadic denominator of $\widetilde\omega_j$, then rounds down using signed integer division from Lemma~\ref{result:lem:G.digital}. Multiplying the rounded value $2^{-\ell}T_j$ by $v_j$ gives the contribution
\[
 v_j\,2^{-\ell}T_j
 =\frac{2^{2(j-2)}T_j}{2^{\ell+2n}}.
\]
All terms have the same denominator. Starting with $H=0$, the program adds the integer $2^{2(j-2)}T_j$ to $H$ for each position $j$. Finally, it rounds $H/2^{\ell+2n}$ down to $\ell$ fractional bits and returns
\[
 \widehat a_r=2^{-\ell}
              \left\lfloor\frac{H}{2^{2n}}\right\rfloor .
\]

\emph{Why the error is less than $\theta$.} We first bound the effect of node errors on $c_{j,r}$. Write $\|F\|_1$ for the sum of the absolute values of the coefficients of a polynomial $F$. Suppose $n\ge2$. Exact nodes are separated by at least $\delta$, and each node error is at most $\zeta\le\delta/4$, so the approximate nodes are separated by at least $\delta/2$. For $k\ne j$, set $d=x_j-x_k$ and $\widetilde d=\widetilde x_j-\widetilde x_k$. Since $|d-\widetilde d|\le2\zeta$ and $|x_k|\le1$, the change in one Lagrange factor satisfies
\[
 \left\|\frac{x-\widetilde x_k}{\widetilde d}
            -\frac{x-x_k}{d}\right\|_1
 \le \frac{\zeta}{|\widetilde d|}
      +\frac{(1+|x_k|)|d-\widetilde d|}{|d\widetilde d|}
 \le \frac{10\zeta}{\delta^2}.
\]
Replace the $n-1$ exact factors by their approximations one at a time. At each replacement, each of the other $n-2$ factors has norm at most $4/\delta$. By~\eqref{eq:F.coefficient-requests},
\[
 |\widetilde c_{j,r}-c_{j,r}|
 \le (n-1)(4/\delta)^{n-2}\frac{10\zeta}{\delta^2}
 \le 10n\zeta(4/\delta)^{n+1}
 \le \frac{\theta}{64n}.
\]
When $n=1$, $Q_2=D_2=1$ and this error is zero.

For the weight error, $\omega_j\ge1/3$ and $\widetilde\omega_j\ge1/4$ imply $|1/\widetilde\omega_j-1/\omega_j|\le12\tau_\omega$. Using $|c_{j,r}|\le B_V$, we obtain, before rounding,
\[
 \left|
 \frac{n\widetilde c_{j,r}}{\widetilde\omega_j}
 -\frac{nc_{j,r}}{\omega_j}
 \right|
 \le 4n|\widetilde c_{j,r}-c_{j,r}|+12nB_V\tau_\omega
 \le \frac{\theta}{8}.
\]
Rounding down at each position adds at most $2^{-\ell}$ to the error there. Each error enters the sum with weight $v_j$, and $\sum_jv_j=c_n<1/3$. Rounding the total adds at most another $2^{-\ell}$. Since $2^{-\ell}\le\theta/8$, we obtain
\[
 |\widehat a_r-a_r|
 \le c_n\bigl(\theta/8+2^{-\ell}\bigr)+2^{-\ell}
 \le \frac{5\theta}{24}<\theta .
\]

\emph{Operation count.} At a single position $j$, computing $q_{j,r}$ takes at most $n-1$ recurrence steps, and computing $D_j$ takes at most $n-1$ multiplications. Computing one $\widehat a_r$ over all $n$ positions therefore takes $O(n^2)$ integer arithmetic and record access operations. Both $\|Q_j\|_1$ and $|D_j|$ are at most $(2A_s)^{n-1}$, so each quotient coefficient and denominator fits in $O(n(s+1)+1)$ bits. Let $b_\omega,b_\theta$ bound the bit lengths of the weight and tolerance records. Accounting for the $\ell$ rounding bits, the shifts to align denominators, and the addition of $n$ terms gives the following bit length for any one intermediate integer:
\[
 b_{\rm row}
 =O\!\left(n(s+1)+b_\omega+b_\theta+\ell+\log(n+1)+1\right).
\]
For fixed $p$, $O(n\log(N+1)+\log(1/\theta)+1)$ fractional bits suffice for~\eqref{eq:F.coefficient-requests}. Section~\ref{sec:G.4.1} bounds the number of steps these integer operations take on the digital work tapes.
\hfill$\square$
\subsection{Computing and accumulating moments from pairs of readings}
\label{sec:F.3}

Round $r$ requires the moment $m_r=t(\lambda_r)$ at the ideal query $\lambda_r=-r/(8q_{\rm grid})$. The program computes $\widehat a_r$ before issuing the query. Lemma~\ref{result:lem:E.1} guarantees the precision of the actual query. Lemma~\ref{result:lem:E.capture} gives the caller the pair $A,B$ from the same read and restores the index, coefficient, partial sum, and tape heads. For the unrounded readings on the reference cache, the common attention factor cancels by Lemma~\ref{result:lem:C.read-two}, so $A/(nB)=t(\lambda_{\rm actual})$. We first approximate this ratio by $t_r$, then bound its deviation from $m_r$.

\Statement{Lemma}{F.4}{Computing a ratio from a single pair of readings}{result:lem:F.ratio}
Suppose the program is in ordinary computation mode $\mathcal P$ and has saved the readings $A,B\in[0,1]$ from the second read block. Let $n\ge1$ and $b_{\rm anchor},t_0\ge0$ be integers. If $B\ge2^{-b_{\rm anchor}}$ and $0\le A/(nB)\le1/2$, the fixed program writes a value $t_r\in[0,1]$ to register $y_d$ with $|t_r-A/(nB)|<\epsilon_0=2^{-t_0}$. Mode $\mathcal P$ still holds on return.

\prooftext Write $y_*=A/(nB)$. To compute $y_*$ using bounded multiplication, start at $y_0=A/n=y_* B$ and iterate
\begin{equation}\label{eq:F.1}
 x_0=1-B,\qquad y_0=A/n,\qquad
 (x_{\ell+1},y_{\ell+1})=(x_\ell^2,\,y_\ell(1+x_\ell)).
\end{equation}
Using $(1-x)(1+x)=1-x^2$, induction gives $x_\ell=(1-B)^{2^\ell}$ and $y_\ell=y_*(1-x_\ell)$. Take
\[
 L=b_{\rm anchor}+\lceil\log_2(t_0+2)\rceil,\qquad
 u=t_0+2L+\lceil\log_2 n\rceil+6,\qquad\eta=2^{-u}.
\]
Since $B2^L\ge t_0+2$, the error of the exact iteration satisfies $y_*-y_L\le \tfrac12 e^{-B2^L}<\epsilon_0/2$.

The implemented iteration starts from $x_d=h-B$. For $n=1$, set $y_d=A$ directly. For $n>1$, truncate $1/n$ downward to $u$ fractional bits, multiply it exactly by $A$ using Lemma~\ref{result:lem:D.horner}, and store the result in $y_d$. The initial error is at most $\eta$. At the beginning of each round retain the current $x_d,y_d$. First approximate $x_d^2$ by Lemma~\ref{result:lem:D.square}, taking the precision parameter to be the smallest nonnegative integer $k$ satisfying $4^{-k}/4\le\eta$. Copy the result from $Z$ to $X_d$, so that
\[
 |X_d-x_d^2|\le\eta .
\]

Next compute $v_d=(h+x_d)/2$ from the value of $x_d$ at the start of the round. Since $h=1$ and $x_d\in[0,1]$, we have $v_d\in[0,1]$. Approximate $y_dv_d$ using Lemma~\ref{result:lem:D.multiply}, this time taking the smallest nonnegative $k$ such that $4^{-k}/4\le\eta/2$. Copy the multiplication result from $Z$ to $Y_d$. Then
\[
 |Y_d-y_dv_d|\le\eta/2,\qquad |2Y_d-y_d(1+x_d)|\le\eta .
\]

Once both results are saved, clip $X_d$ and $2Y_d$ to $[0,1]$ and write them back to $x_d$ and $y_d$ for the next round:
\[
 (x_d,y_d)\leftarrow
 \bigl(\clip_{[0,1]}(X_d),\,\clip_{[0,1]}(2Y_d)\bigr).
\]
Clipping uses $\rho(z)-\rho(z-h)$. Even for independently varying $X_d\in[0,1]$ and $Y_d\in[-1,1]$, the four gate inputs lie in $[0,1],[-1,0],[-2,2],[-3,1]$, respectively. Each round clears $v_d,X_d,Y_d$. The absolute increments for copying and clearing are at most $2$.

Let $e_\ell$ be the maximum absolute error in the two coordinates relative to the exact iteration. On $[0,1]^2$, the squaring map and $y(1+x)$ have Lipschitz constants at most $2$ and $3$, respectively, in the maximum norm. The exact iterates stay in $[0,1]^2$, and clipping cannot increase the error. Thus $e_0\le\eta$ and $e_{\ell+1}\le3e_\ell+\eta$. The choice of $u$ gives $e_L\le(3^{L+1}-1)\eta/2<\epsilon_0/2$. Adding the error of the exact iteration proves the claim. Write $R_0=1+t_0+b_{\rm anchor}+\lceil\log_2(n+1)\rceil$. Squaring and multiplication each take $O(u+1)$ updates per round, and $L+u=O(R_0)$. Including initialization and loop counting, the program makes $O(R_0^2)$ calls to the field access or integer arithmetic routines of Lemma~\ref{result:lem:G.digital} and performs $O(R_0^2)$ analog register updates. Section~\ref{sec:G.4.4} gives the step count per call.\hfill$\square$

\Statement{Lemma}{F.5}{Approximating the input code by accumulating the moments}{result:lem:F.accumulate}
Let $n\ge1$ be the input length and $V$ the budget on capture positions. The input code to be computed is
\[
  T_{\rm code}=\sum_{j=0}^{n-1}a_jm_j .
\]
The program initializes the accumulator $R_{\rm acc}$ to zero. In round $j$, it computes an approximation $\widehat a_j$ to $a_j$, issues one query, and uses the two readings from this query to obtain an approximation $t_j$ to $m_j$. It adds $\widehat a_jt_j/E_{\rm acc}$ to the accumulator, where $E_{\rm acc}$ controls the size of the partial sums.

The loop starts in ordinary computation mode $\mathcal P$, with $L_s=R_s=b_{\rm read}=0$, an empty query backup, and three empty pairs of reading slots. The workspaces for queries, coefficient computations, and arithmetic, as well as the stacks used by the call, are available.

Let $\delta_{\rm code}=4^{-n}/64$ be the code tolerance, and let $C_V$ be the coefficient bound from Section~\ref{sec:F.1}, so that $\sum_{j=0}^{n-1}|a_j|\le C_V$. Use a common value $\epsilon_0$ for the query precision $\xi$ and ratio precision $\nu$, and write $\theta$ for the coefficient precision. Choose the parameters to satisfy
\[
  \underbrace{\xi=\nu=\epsilon_0\le
    \frac{\delta_{\rm code}}{8(C_V+1)}}_{\text{query and ratio precision}},
  \qquad
  \underbrace{\theta\le
    \frac{\delta_{\rm code}}{4n}}_{\text{coefficient precision}},
  \qquad
  \underbrace{E_{\rm acc}=2^k\ge
    4n(C_V+1)}_{\text{accumulator scale factor}} .
\]
Each precision is the largest integer power of $2$ at most its upper bound. The scale factor is the smallest integer power of $2$ at least its lower bound.

Fix $0\le r\le n$. Suppose each query $j=0,\ldots,r-1$ starts according to Section~\ref{sec:E.1} and each capture occurs at an absolute position at most $V$. After these $r$ rounds, the accumulator contains the exact scaled sum of the first $r$ terms,
\[
  R_{\rm acc}=\frac{1}{E_{\rm acc}}
    \sum_{j=0}^{r-1}\widehat a_jt_j,
  \qquad
  |R_{\rm acc}|\le\frac14 .
\]
For $r=0$ the empty sum is zero. If all $n$ rounds meet these conditions, the program makes exactly $n$ captures and the final accumulator satisfies
\[
  \bigl|E_{\rm acc}R_{\rm acc}-T_{\rm code}\bigr|
  <\delta_{\rm code}.
\]

\prooftext Set $R_{\rm acc}$ and $r$ to zero. Round $r$ first computes $\widehat a_r$ by Lemma~\ref{result:lem:F.coefficients}. The program writes the query magnitude and precision exponent $(r/(8q_{\rm grid}),t_0)$ to the request stack $D_{\rm req}$ and pushes the encoded return address onto $D_{\rm ret}$ so that execution resumes at the ratio instruction after the query. At this point $Q=C=I=0$ and the backup and reading slots are empty, as required to initiate the query in Section~\ref{sec:E.1}. If the capture position $i\le V$, Lemma~\ref{result:lem:C.read-two} gives $B\ge(48p^3V^2)^{-1}$. Taking $b_{\rm anchor}=\lceil\log_2(48p^3V^2)\rceil$ therefore permits the use of Lemma~\ref{result:lem:F.ratio}. The query error is less than $\xi$, and the moment function satisfies $|t'|\le1/16$, so
\[
 |t_r-m_r|\le |t_r-t(\lambda_{\rm actual})|+
 |t(\lambda_{\rm actual})-t(\lambda_r)|\le\nu+\xi/16 .
\]

Since $|\widehat a_r|\le C_V+1$, the dyadic coefficient $\widehat a_r/E_{\rm acc}$ obtained by shifting lies in $[-1,1]$. Lemma~\ref{result:lem:D.horner} multiplies it exactly by $t_r$, writing the result to $H_d$. The update $(R_{\rm acc},H_d)\leftarrow(R_{\rm acc}+H_d,0)$ adds this round's term. The scaled sum of the first $r+1$ terms has magnitude at most $(r+1)(C_V+1)/E_{\rm acc}\le1/4$. Even for independently varying $R_{\rm acc},H_d\in[-1,1]$, their sum lies in $[-2,2]$ and the accumulator increment is exactly $H_d$. The query has already popped the return address and cleared the backup slots. The program clears this round's readings and arithmetic ports, then increments $r$. This leaves the partial sum for the next round in place and makes the query workspace available again, proving the induction claim.

The error in each term is $a_r(t_r-m_r)+(\widehat a_r-a_r)t_r$. Using $\sum_r|a_r|\le C_V$ and $0\le t_r\le1$ gives
\begin{equation}\label{eq:F.5}
 |E_{\rm acc}R_{\rm acc}-T_{\rm code}|
 \le C_V(\nu+\xi/16)+n\theta
 \le\tfrac{49}{128}\delta_{\rm code}<\delta_{\rm code}.
\end{equation}
At this point $L_s=R_s=b_{\rm read}=0$, the query backup and all three pairs of reading slots are empty, and the arithmetic workspace is available to subsequent routines. Lemma~\ref{result:lem:F.rescale} scales the accumulator up by $2^k$ and clips the result to $[0,1]$ for decoding in the next section. The preceding conclusions hold for completed rounds whose captures occur by position $V$. Section~\ref{sec:G.4} counts the steps required, and Section~\ref{sec:G.5} proves that every actual capture meets the position condition.\hfill$\square$

\subsection{Obtaining the exact right stack from the approximate code}
\label{sec:F.4}

We now recover $w_n,\ldots,w_1$ from the accumulated result and push them onto the right stack in that order. First scale the accumulator up by $2^k$ and add $c_n$, so that base-four digits $1,2$ represent bits $0,1$, respectively. Codes with first digit $1$ and those with first digit $2$ then occupy disjoint intervals, allowing the first digit to be determined by a threshold.

\Statement{Lemma}{F.6}{Restoring the accumulated result to the scale of the code}{result:lem:F.rescale}
Suppose the digital tape supplies an integer $k\ge1$, and the accumulator contains $2^{-k}T$ with $|2^{-k}T|\le1/4$. Using only the accumulator and the counter tape, the program obtains $R_{\rm acc}=\clip_{[0,1]}(T)$. If $|T-T_{\rm code}|<\delta_{\rm code}$, then $|R_{\rm acc}-T_{\rm code}|<\delta_{\rm code}$.

\prooftext At each step replace the accumulator value $z$ by $\clip_{[0,1]}(2z)=\rho(2z)-\rho(2z-h)$, where $h=1$. The identity $\clip_{[0,1]}(2\clip_{[0,1]}(z))=\clip_{[0,1]}(2z)$ shows that $k$ steps give $\clip_{[0,1]}(T)$. Since $T_{\rm code}\in[0,1]$, clipping cannot increase the distance to the true code. Throughout the working range $|z|\le1$, the two ReLU inputs lie in $[-2,2]$ and $[-3,1]$, respectively, and the absolute accumulator increment is at most $2$.\hfill$\square$

\Statement{Lemma}{F.7}{Initializing the base-four decoder}{result:lem:F.code-init}
Suppose the digital tape supplies an integer $n\ge1$, $L_s=R_s=b_{\rm read}=0$, and $R_{\rm acc}\in[0,1]$ satisfies $|R_{\rm acc}-T_{\rm code}|<\delta_{\rm code}$. Using $c_{\rm code},Z_{\rm code}$ and the counter tape, the program writes to $Z_{\rm code}$ an approximation $z_0$ to $S_{\rm in}$ with the same error bound. The accumulator, both stacks, and the bit-reading coordinate retain their values.

\prooftext The routine first sets $c_{\rm code}\leftarrow0$ in one elementary transition. It then performs $n$ updates $c_{\rm code}\leftarrow(h+c_{\rm code})/4$. After $j$ updates, $c_{\rm code}=\sum_{i=1}^j4^{-i}$, so after the last update this slot holds $c_n$ exactly. Set $z_0=c_n+R_{\rm acc}$. Then $z_0-S_{\rm in}=R_{\rm acc}-T_{\rm code}$. Since $1/4\le S_{\rm in}\le2/3$ and $\delta_{\rm code}\le1/256$, we have $|z_0|\le1$. Even if $c_{\rm code}\in[0,1/3]$ and $|Z_{\rm code}|,|R_{\rm acc}|\le1$ vary independently, the two assignments take new values in $[1/4,1/3]$ and $[-1,4/3]$, respectively, with absolute increments at most $7/3$.\hfill$\square$

\Statement{Lemma}{F.8}{Decoding and pushing one bit at a time}{result:lem:F.decode}
Suppose $\mathcal P$ holds, the integer $n\ge1$ is known, $Z_{\rm code}=z_0$ satisfies $|z_0-S_{\rm in}|<4^{-n}/64$, and $L_s=R_s=b_{\rm read}=0$. After $n$ bit reads and pushes,
\[
 R_s=\sum_{j=2}^{n+1}d(b_j)B_s^{-(j-1)},\qquad d(b)=1+b,\qquad L_s=0 .
\]
Decoding uses only $Z_{\rm code},b_{\rm read},R_s$ and the counter tape. On completion the program clears $Z_{\rm code},b_{\rm read}$ and releases the counter tape. The target control and acceptance coordinates are still zero.

\prooftext Consider the leading digit of the base-four remainder. It is $1$ when the next bit is $0$ and $2$ when the next bit is $1$. The tail contributes at most $\sum_{i\ge2}2\cdot4^{-i}=1/6$, so the two remainders lie in $[1/4,5/12]$ and $[1/2,2/3]$, respectively. Use the bit-reading function
\[
 \mathcal B(z)=32\rho(z-7h/16)-32\rho(z-15h/32).
\]
It equals $0$ for $z\le7/16$ and $1$ for $z\ge15/32$. The two remainder intervals are separated from the intervening transition region by at least $1/48$ and $1/32$, respectively.

For each bit, three successive forward passes execute $\mathrm{READ}$, $\mathrm{SAMPLE}$, and $\mathrm{UPDATE}$. The first writes $\mathcal B(Z_{\rm code})$ to $b_{\rm read}$. The second reads the stored bit and selects the corresponding branch. The third uses the same bit to remove the leading base-four digit and push the corresponding symbol onto the right stack via
\begin{equation}
 Z_{\rm code}\leftarrow\clip_{[-1,1]}(4Z_{\rm code}-h-b_{\rm read}),\qquad
 R_s\leftarrow(R_s+h+b_{\rm read})/B_s .
 \label{eq:F.6}
\end{equation}
The program then clears $b_{\rm read}$ and increments the number of bits read. If any bits remain, it returns to $\mathrm{READ}$. Section~\ref{sec:G.4.5} counts the additional steps for counting and loop control.

Let $S_j$ be the true remainder after the first $j$ digits have been removed and $z_j$ the value held by the program. Initially $S_0=S_{\rm in}$. Suppose inductively that the first $j$ bits have been pushed correctly and $z_j-S_j=4^j(z_0-S_{\rm in})$. For $j<n$,
\[
 |z_j-S_j|<4^{j-n}/64\le1/256<\min\{1/48,1/32\}.
\]
Thus $\mathcal B(z_j)$ equals the required bit $b$ exactly. On update, the true remainder becomes $S_{j+1}=4S_j-(1+b)$. Before clipping, the error is $4(z_j-S_j)$ and has magnitude less than $1/64$. Since $S_{j+1}\in[0,2/3]$, the computed value already lies in $[-1/64,2/3+1/64]\subset[-1,1]$, giving $z_{j+1}-S_{j+1}=4(z_j-S_j)$. Equation~\eqref{eq:F.6} also pushes $d(b)$ exactly onto the right stack. This completes the induction. The push order $w_n,\ldots,w_1$ leaves $w_1,\ldots,w_n$ from top to bottom.

Finally, check the ranges for the read and push instructions. Allow $|Z_{\rm code}|\le1$, $b_{\rm read}\in[0,1]$, and $R_s\in[0,U_s]$ to vary independently. The two ReLU inputs in the bit-reading function lie in $[-23/16,9/16]$ and $[-47/32,17/32]$, respectively, and $\mathcal B$ always takes values in $[0,1]$. For $y=4Z_{\rm code}-h-b_{\rm read}$ we have $y\in[-6,3]$, so the clipping arguments $y+1,y-1$ lie in $[-5,4]$ and $[-7,2]$, respectively. The new stack value belongs to $[0,(U_s+2)/B_s]\subseteq[0,U_s]$. Every absolute coordinate increment is at most $2$. After $n$ bits the program clears the remainder, the bit-reading coordinate, and the counter tape. The caller clears the remaining loading records and resets the tape heads. Section~\ref{sec:G.4.5} bounds the cost of decoding and cleanup.\hfill$\square$

\subsection{Starting the target machine on the recovered input}
\label{sec:F.5}
\Statement{Lemma}{F.9}{Setting the target initial state and acceptance bit}{result:lem:F.handoff}
Suppose that in mode $\mathcal P$ the program has reached the handoff state, all subcalls have returned, the work records have been cleared, and the tape heads have been reset. The left stack is empty, the right stack holds the input as in Lemma~\ref{result:lem:F.decode}, and $\chi=a_{\rm acc}=0$. On the empty input the right stack is empty as well. In one forward pass the program preserves both stacks, sets the initial state $q_0$, and sets the flag indicating whether $q_0$ is accepting. The target machine begins executing on the next forward pass.

\prooftext On a nonempty input, Lemma~\ref{result:lem:F.decode} gives the required right stack. On the empty input, Lemma~\ref{result:lem:C.length-search} empties both stacks. After cleanup, both cases use the same update:
\[
 R_s^+=R_s,\qquad L_s^+=0,\qquad \pi^+=0,\qquad
 \chi^+=he_{q_0},\qquad a_{\rm acc}^+=h\mathbf1_{\{q_0\in Q_{\rm acc}\}} .
\]
Retain $h=1$ and the initialization flag $a$, and clear the remaining loading coordinates. The old loader control $\pi$ selects this instruction. The target transition still reads the old value $\chi=0$, so the first target transition occurs on the next forward pass. If $q_0$ is accepting, the update already sets $a_{\rm acc}=1$. For independently varying coordinates in the unit box, the assignments have magnitude at most $1$, the increments have magnitude at most $2$, and the pre-ReLU inputs of the corresponding selection gates have magnitude at most $4$.

Thus the reference physical acceptance coordinate is $0$ in a nonaccepting state and at least $1/2$ in an accepting state. We may therefore take the fixed thresholds $\ell_0=0$ and $h_0=1/2$.\hfill$\square$

\paragraph{Loading time on all inputs.}
For a nonempty input, Lemma~\ref{result:lem:F.accumulate} proves round by round that if the first $r$ reads occur by position $V$, the accumulator holds their scaled sum. Lemma~\ref{result:lem:2} bounds the steps taken up to the current position, including the executed part of the current stage. Section~\ref{sec:G.5} uses this bound to choose $V$ and proves that loading completes by that position, so that all $n$ reads meet the position condition. Including the fixed number of steps for the empty input, the loading time on every input is at most $\overline F_{M,\varepsilon}(n)=C_{M,\varepsilon}(n+1)^9$.

For a machine with polynomial time bound $T_M(n)$, take $H(n)=\overline F_{M,\varepsilon}(n)+T_M(n)$. The reference acceptance bit is zero before handoff and agrees with the target state from handoff onward, including when the initial state accepts. The reference readout is therefore zero throughout the window on negative inputs and reaches at least $1/2$ on positive inputs. Appendix~\ref{sec:K.run} establishes the gap for the stored coordinate under the common evaluation rule.

\ifdefined\Statement
  \newcommand{\Gextref}[2]{\ref{#1}}
  \newcommand{\Gexteq}[2]{\eqref{#1}}
  \let\Gfinishappendix\relax
\else
  \documentclass[11pt,a4paper]{article}
  \usepackage[left=21mm,right=21mm,top=21mm,bottom=22mm]{geometry}
  \usepackage{amsmath,amssymb,mathtools,array,booktabs,longtable,enumitem}
  \usepackage{color}
  \usepackage[unicode,hidelinks]{hyperref}
  \usepackage{bookmark}
  \hypersetup{pdftitle={Appendix G. Fixed Implementation and Position Budget of the NoPE Loader},pdflang={en}}
  \newcolumntype{L}[1]{>{\raggedright\arraybackslash}p{#1}}
  \newcommand{\Gextref}[2]{#2}
  \newcommand{\Gexteq}[2]{\textup{(#2)}}
  \def\Gfinishappendix{\end{document}}
  \linespread{1.12}
  \setlength{\parindent}{2em}
  \setlength{\parskip}{.25em}
  \setlist{nosep,topsep=.4em}
  \emergencystretch=2em
  \allowdisplaybreaks[2]
  \setcounter{secnumdepth}{3}
  \numberwithin{equation}{section}
  \begin{document}
  \pagestyle{plain}
  \appendix
  \setcounter{section}{6}
\fi

\section{Fixed implementation and position budget of the NoPE loader}
\label{sec:G}
This appendix counts positions and proves the handoff bound for the exact
reference trajectory of this fixed architecture. Appendix~\Gextref{sec:K.run}{K}
applies the coordinatewise finite-window estimate through that handoff.
Let the input $w$ have length $n$. Counting from BOS, the raw prompt occupies $N=n+2$ positions. On a nonempty input, Appendix~\Gextref{sec:F}{F} recovers the input from $n$ queries, each of which requires the ratio $A/(nB)$ of readings $A,B$ captured in the same pass. For a capture at absolute position $i$, Lemma~\Gextref{result:lem:C.read-two}{C.3} gives $B\ge(48p^3i^2)^{-1}$. A later capture gives a smaller lower bound. Attaining the same ratio error may then require more iterations, whose feedback positions in turn delay the next capture. After recovering the length, the program therefore chooses the division iteration count and internal precision from a candidate position budget $V=2^\sigma N^9$. To prove that loading reaches handoff by position $V$, we must bound the number of positions occupied by any executed prefix, including one ending in an unfinished round. Section~\ref{sec:G.4} establishes a prefix bound uniform over candidate integers $\sigma\ge0$. Section~\ref{sec:G.5} uses it to choose $\sigma$ independently of the input and includes the empty input in the uniform bound. The quantity $\tau_{M,\varepsilon}(w)$ in Theorem~\Gextref{result:thm:3}{3} counts only the feedback positions after the prompt, up to and including the handoff commit.

\subsection{From length recovery to handoff to the target machine}
\label{sec:G.1}
Fix the target machine $M$ and $\varepsilon\in\mathbb Q_{>0}$. The EOS pass leaves $U=f_N$ and the constant string for the loader. On a nonempty input the loader processes $r=0,\ldots,n-1$ in order. Each round computes the current coefficient, issues one query, and updates the partial sum upon receiving the readings. The table records what each stage returns and where the next stage resumes.

{\small
\begin{longtable}{@{}L{.21\linewidth}L{.74\linewidth}@{}}
\toprule
Stage & Data and conditions passed to the next stage\\\midrule\endfirsthead
\toprule
Stage & Data and conditions passed to the next stage (continued)\\\midrule\endhead
Recover the length
& Lemmas~\Gextref{result:lem:C.initialize}{C.4}, \Gextref{result:lem:C.parse}{C.5}, and~\Gextref{result:lem:C.length-search}{C.7} supply the six parameters, the exact integers $N,n$, and the ordinary computation state $\mathcal P$. If $n=0$, cleanup leads to handoff with both stacks empty. If $n\ge1$, write the budget, grid, and precision as in Section~\ref{sec:G.3} and set $r=R_{\rm acc}=0$. The target stacks, backup, and three pairs of reading slots are empty.\\
Prepare and issue a query
& Lemma~\Gextref{result:lem:F.coefficients}{F.3} supplies $\widehat a_r$ in round $r$. The caller writes the magnitude $\ell=r/(8q_{\rm grid})$ and the precision exponent to the request stack and pushes the return address onto the return stack. The query routine saves $r,\widehat a_r,R_{\rm acc}$ and the tapes still needed, then realizes the requested physical query by Lemma~\Gextref{result:lem:E.1}{E.1}.\\
Return the readings and accumulate
& Lemma~\Gextref{result:lem:E.capture}{E.8} returns $A,B$ from the same capture and restores the caller and the tape heads. Lemma~\Gextref{result:lem:C.read-two}{C.3} gives $A/(nB)=t(\lambda_{\rm actual})\in[0,1/2]$ and, if $i\le V$ at capture, $B\ge(48p^3V^2)^{-1}$. Lemmas~\Gextref{result:lem:F.ratio}{F.4} and~\Gextref{result:lem:F.accumulate}{F.5} then compute $t_r$, accumulate $\widehat a_rt_r/E_{\rm acc}$, clear the readings and work ports, and advance to the next round.\\
Decode and hand off
& If all $n$ captures meet the position bound, Lemmas~\Gextref{result:lem:F.rescale}{F.6}--\Gextref{result:lem:F.decode}{F.8} restore the accumulated value to the scale of the input code, add the offset $c_n$, and push $w_n,\ldots,w_1$ in order onto the right stack. After cleanup, Lemma~\Gextref{result:lem:F.handoff}{F.9} commits the target initial state and acceptance bit in the same pass. The next pass takes the first target transition from this configuration.\\
\bottomrule
\end{longtable}}

\phantomsection\label{sec:G.composition-verification}
\paragraph{Common storage layout.}
To check condition (i) of Lemma~\Gextref{result:lem:A.compose}{A.C}, all stages use the layout of Appendix~\Gextref{sec:C.1}{C.1}. The caller's digital tapes store the tables, coefficients, and budget. Separate short tapes hold addresses, search endpoints, and counters. The query's private tapes hold work records for the waiting scale, square root, and seed. The constant parser uses eight tapes, one for the input copy, one for a unary counter, and six for the outputs. Length comparison can therefore scan its short search tapes separately. Each digital tape is represented by a pair of stacks in base $B_D$, and the target stacks use base $B_s$. The call nesting depth is fixed. Operations whose counts grow with $n$ or with precision are repeated in loops. Since queries return in sequence, a single backup $Y$ suffices for the caller. Saving the full encodings of both stacks also saves the tape head position. The arithmetic subcalls access their shared ports as specified in Table~\Gextref{tab:D.ports}{9}.

For each field take a rational interval containing every value allowed at any stage, including values while idle or backed up. These intervals form a common box for the entire program. Stack encodings lie in $[0,U_D]$ or $[0,U_s]$, the three pairs of reading slots in $[0,1]$, and the query slot in $[-1/4,0]$. After $r$ valid rounds, Lemma~\Gextref{result:lem:F.accumulate}{F.5} gives
\[
R_{\rm acc}=E_{\rm acc}^{-1}\sum_{j=0}^{r-1}\widehat a_jt_j,\qquad |R_{\rm acc}|\le1/4.
\]
The program reserves $[-1,1]$ for the accumulator to accommodate its values during the final rescaling as well. Layerwise bounds on affine operations and ReLUs over the common box also bound every unselected candidate. For example, even if $d$ differs from the stack top, the pop candidate satisfies $|B_DS-d|\le B_DU_D+m_D$. For independently varying $R_{\rm acc},H_d\in[-1,1]$, the accumulation candidate has magnitude at most $2$. The next section uses these bounds to select storage units.
For the circuit bounds, enlarge the two target-stack intervals to
\[
  \mathcal I_s =
  \left[-\frac{1-U_s}{4B_s},\,U_s+\frac{1-U_s}{4B_s}\right],
\]
as in Section~\Gextref{sec:A.robust-run}{A.7}.
Use this enlarged box when choosing the selection-gate bounds $B_{e,r}$
and the intermediate-wire bounds for the NoPE loader. In particular,
$|c_{e,r}-x_r|\le B_{e,r}$ holds on this box for each loader rule,
including inactive rules. The legal reference stack encodings still
lie in $[0,U_s]$.
\paragraph{Control state on each pass.}
For condition (ii), Lemma~\Gextref{result:lem:D.compose}{D.C} applies directly to the ordinary computation stages. The table above specifies their handoffs. During loading, $\pi$ is one-hot and $\chi=0$. After handoff, $\pi=0$ and $\chi$ is one-hot. Halting states select the identity row. Only $(v_{\rm len}+1)/2$ and $b_{\rm read}$ are sampled as analog values. Both stay in $[0,1]$ throughout, and Lemmas~\Gextref{result:lem:C.compare}{C.6} and~\Gextref{result:lem:F.decode}{F.8}, respectively, guarantee that each already equals an exact Boolean value before sampling.

Waiting and capture share $\pi_{\rm CAPTURE}$. During the wait, $(I,C)=(1,0)$, the ordinary gates are inhibited by $I$, and the clock uniquely determines whether to double again or end the wait, by Lemma~\Gextref{result:lem:E.wait}{E.2}. Only the last block of the terminating pass commits $(I,C)=(0,1)$, so $L_2$ captures exactly once on the next pass. The end of that pass saves the new readings. The subsequent steps restore the caller and pop the return address before entering the ratio instruction. This accounts for every switch between ordinary computation, waiting, and capture.

\phantomsection\label{sec:G.dependencies}
\paragraph{Reads on the same network.}
Condition (iii) concerns the actual reads. Every pass first runs through $L_1,L_2$, and all historical keys and values remain frozen from the time they are written. During ordinary computation the two heads in each block cancel (Corollary~\Gextref{result:cor:C.pure}{C.U}). The zero keys and values appended at waiting positions still contribute to the softmax denominator of later reads. On the capture pass, $L_2$ writes the fresh readings to two empty slots. The initializer preserves them on that pass, and the computational suffix immediately copies them to protected temporary slots. After handoff $Q=C=I=0$, and the two blocks continue to preserve the target configuration.

Calibration and reading must also use the same full state. Section~\Gextref{sec:C.5}{C.5} proceeds by induction over blocks from the raw scale $\kappa=1$. When the current state satisfies the conditions of a step, the entry scale first bounds the new observations, and the block output then gives $1/2\le\kappa\le\sqrt p$ at the next entry. During a wait, the squared norm of the logical half-vector excluding the clock group is exactly $4+\|Y\|_2^2+q^2$. The $4$ comes from $h,a,\pi_{\rm CAPTURE}$ and the one nonzero unit entry among $I,C$. All ordinary intermediate wires are zero. The blockwise scale formula of Lemma~\Gextref{result:lem:E.profile}{E.3} therefore applies to the actual backup for this call. Preparation first computes the coefficients in that formula for the given clock trajectory, then uses $Y$ to select the magnitude $q$. The actual wait starts only after $q$ has been written. Lemma~\Gextref{result:lem:E.1}{E.1} thus gives the precision of this query. The position bound $i\le V$ needed to compute the ratio from the readings remains a condition at this point.

For a given $\sigma$, the complete control table therefore satisfies the composition requirements of Lemma~\Gextref{result:lem:A.compose}{A.C} on every executed prefix whose readings so far satisfy the respective entry conditions. Compiling the table as a whole by Theorem~\Gextref{result:thm:fixed-control}{A.U} executes one elementary transition per pass. We next fix the width, depth, and program uniformly across these implementations and bound their cost for arbitrary $\sigma$.

\paragraph{Handoffs between lemmas.}
\phantomsection\label{sec:G.interface-audit}
The following table records what each routine returns and how the next step uses it. The costs of moving tape heads, writing back, and cleaning up are included according to~\Gexteq{eq:G.2}{D.1}.

{\small
\begin{longtable}{@{}L{.12\linewidth}L{.81\linewidth}@{}}
\toprule Lemma & Use of the returned data\\\midrule\endfirsthead
\toprule Lemma & Use of the returned data (continued)\\\midrule\endhead
\Gextref{result:lem:C.read-one}{C.2} & The first block passes $f_i$ and the token markers at raw positions to the second block for key and value generation. The raw markers and $u$ vanish at feedback positions.\\
\Gextref{result:lem:C.read-two}{C.3} & On the capture pass, the second block writes both observations from the same read to the empty slots $A_f,B_f$. The computational suffix protects them immediately.\\
\Gextref{result:lem:C.initialize}{C.4} & EOS saves $U=f_N$ and the constant string. BOOT commits to LENGTH at the end of the pass, and the next pass starts the parser.\\
\Gextref{result:lem:C.parse}{C.5} & The parser returns six integers and preserves $U$. It stores $\sigma$ separately until the budget is written.\\
\Gextref{result:lem:C.compare}{C.6} & After sampling, the return control tells the search which endpoint to update. The answer survives the clearing of $v_{\rm len}$.\\
\Gextref{result:lem:C.length-search}{C.7} & $n=N-2$. The empty input goes directly to handoff after cleanup. On a nonempty input, $n$ determines the budget, grid, and precision.\\
\Gextref{result:lem:G.digital}{D.1} & The digital routine leaves the specified integer, quotient and remainder, or field copy at the stipulated head position for the next call to read.\\
\Gextref{result:lem:G.exp}{D.2} & The digital evaluation graph receives the rational enclosure of the exponential. Monotonicity at the endpoints gives an enclosure at the next node.\\
\Gextref{result:lem:G.certified-eval}{D.3} & Length comparison receives the digital threshold. Interpolation receives the nodes on a common grid and the approximate weights.\\
\Gextref{result:lem:D.horner}{D.4} & Returns $dX$ in $H_d$. The length routine uses it to form the threshold difference, and the moment routine uses it to update the accumulator.\\
\Gextref{result:lem:D.square}{D.5} & Returns $I_k(X_0)$ in $Z$ and leaves $a_s=4^{-k}$. Together they give a lower approximation to the square.\\
\Gextref{result:lem:D.multiply}{D.6} & Returns a product with an error bound in $Z,P_*$. The ratio routine uses the value to update $y$. One-sided multiplication also subtracts the error allowance.\\
\Gextref{result:lem:D.mul-lower}{D.7} & The square-root routine saves the lower bound on the product from $Z$ in $P_{\rm root}$ for use as the next power.\\
\Gextref{result:lem:D.square-lower}{D.8} & The saved-norm routine divides the current lower bound on the square by $p$ and adds it to the partial sum. The backup remains available for the next term.\\
\Gextref{result:lem:E.wait}{E.2} & The terminating pass commits $I=0,C=1$. The following pass captures with $Q=-q$ and $\tau_{\rm clk}=0$.\\
\Gextref{result:lem:E.profile}{E.3} & The digital coefficients $\alpha_m,\gamma_m$ and the saved norm enter the formula for the square-root input.\\
\Gextref{result:lem:E.saved-norm}{E.4} & The lower approximation $z_-$ to $S/p$ is saved in a separate slot for the square-root input calculation.\\
\Gextref{result:lem:E.root-input}{E.5} & The bounds $x_-\in[1/(8p),1]$ and $0\le x-x_-\le4\theta_q$ supply the input range for the analog square-root routine.\\
\Gextref{result:lem:E.root-lower}{E.6} & $R_{\rm root}$ is a lower approximation to $\sqrt{x_-}$. Multiplication by the digital coefficient $2\ell$ gives the query magnitude.\\
\Gextref{result:lem:E.query-seed}{E.7} & READY takes $q_{\rm prep}$ and the seed $2^{-(m+2)}$, initializes $Q$ and the clock from these values, and clears the preparation slots. A zero magnitude uses the same clock.\\
\Gextref{result:lem:E.capture}{E.8} & The capture pass buffers both readings. RETURN writes them to $A,B$ and restores the caller's data. DISPATCH pops the return code and resumes the moment loop.\\
\Gextref{result:lem:F.polynomial}{F.2} & Row-by-row synthetic division receives the shared integer polynomial $P$ and the same node table from which it was generated.\\
\Gextref{result:lem:F.coefficients}{F.3} & $\widehat a_r$ is ready before the query. CALL saves it with $r,R_{\rm acc}$, and all three remain available after the query returns.\\
\Gextref{result:lem:F.ratio}{F.4} & $y_d$ approximates $A/(nB)$ at the actual query. Multiplication by the restored digital coefficient gives the contribution of the current moment.\\
\Gextref{result:lem:F.accumulate}{F.5} & Each round leaves a scaled partial sum. After $n$ valid captures and accumulations, the rescaling routine receives the result.\\
\Gextref{result:lem:F.rescale}{F.6} & After rescaling and clipping, $R_{\rm acc}$ retains the code error bound for the subsequent offset addition.\\
\Gextref{result:lem:F.code-init}{F.7} & Writes $c_n+R_{\rm acc}$ to $Z_{\rm code}$. The target stacks are empty and the first bit can be read.\\
\Gextref{result:lem:F.decode}{F.8} & Reading all $n$ bits yields the target right stack. Preserve both stacks, clear the remaining loading records, and proceed to handoff.\\
\Gextref{result:lem:F.handoff}{F.9} & Commits the target initial state and its acceptance bit together. Starting on the next pass, the target machine runs from the exact stacks and control state.\\\bottomrule
\end{longtable}}

\subsection{Fixing the architecture before choosing the budget constant}
\label{sec:G.2}
Given $M,\varepsilon$, first specify the finite control table, the fixed number of work slots, and the gates for each elementary transition, including candidates for unselected branches and the final writeback rows. The acceptance row reuses the target control update and stays zero before handoff. Partition the ordinary computation into $G$ groups in gate dependency order. This fixes the number of coordinates and the connections at each gate. Gates whose coefficients include $1/p$ already have fixed locations.

The first $24$ interface slots use the units from Section~\Gextref{sec:C.1}{C.1}. For the remaining persistent slots and intermediate wires, choose units by Section~\Gextref{sec:A.4}{A.4} so that every stored coordinate has magnitude at most one. The rational bounds of the previous section apply uniformly, since $1/p$ and $1/(4p)$ admit fixed upper bounds for $p\ge4$ and the physical gain $K$ does not enter the logical updates. Choose a perfect square $p$ large enough to accommodate all coordinates, pad the unused coordinates with zeros, and then select the integer gain $K$ as in Section~\Gextref{sec:C.1}{C.1}. Each pass traverses two read blocks, two clock blocks, $G$ ordinary computation blocks, and a writeback block, giving depth $D_{\rm blk}=G+5$. Construct the FFNs by~\Gexteq{eq:A.3}{A.4} and pad their internal widths to a common fixed value. This fixes $b_\varepsilon=\varepsilon/K^2$ and $\beta=\varepsilon^2/K^2$. Choose a positive integer common denominator $q_d$ of $\beta,(1+b_\varepsilon)/p,1/p,b_\varepsilon/p$ for the exact waiting-scale computation in Section~\ref{sec:G.4.3}.

Write $\varepsilon=u_\varepsilon/v_\varepsilon$ in lowest terms. The initializer uses the encoding of Section~\Gextref{sec:C.3}{C.3} to store six integers,
\[
  (p,K,G,u_\varepsilon,v_\varepsilon,\sigma).
\]
The first five are now fixed. For any integer $\sigma\ge0$, the sixth occupies $O(\log(\sigma+2))$ symbols, and the resulting stack encoding $c_{\rm const}(\sigma)$ of all six is always rational and lies in $(0,1/2)$. To change $\sigma$, it suffices to write the corresponding rational scalar $c_{\rm const}(\sigma)$ into the existing initializer. The parser, tape count, network depth and width, and coordinate bounds have already been fixed uniformly. The cost of parsing the records and writing the budget must account for their actual lengths. If this field changes a backed-up stack encoding, query calibration uses the resulting actual $\|Y\|_2^2$. Section~\ref{sec:G.4} derives cost constants independent of $\sigma$. With these constants, Section~\ref{sec:G.5} selects the sixth field and thus obtains one fixed set of rational parameters for all inputs.

\subsection{Deriving the precision of each query from the decoding tolerance}
\label{sec:G.3}
Suppose the length search has obtained $n\ge1$. The program reads $\sigma$ from the constant tape and uses integer multiplication and shifting to write
\begin{equation}
 x=N=n+2,\qquad V=2^\sigma x^9 .
 \label{eq:G.1}
\end{equation}
We use $V$ as a budget on capture positions.
Section~\ref{sec:G.5} proves that all captures in the reference run
occur by absolute position $V$.

\paragraph{Decoding tolerance.}
Lemma~\Gextref{result:lem:F.decode}{F.8} requires the code error to be below $\delta_{\rm code}=4^{-n}/64$. Let $\theta$ bound the error in one coefficient, $\xi$ the deviation of the physical query from its grid point, and $\nu$ the error in computing the ratio from the two simultaneous observations. By~\Gexteq{eq:F.3}{F.3} and~\Gexteq{eq:F.5}{F.6}, the error in the unscaled sum is at most $C_V(\nu+\xi/16)+n\theta$. The factor $1/16$ bounds the derivative of the moment function with respect to the query. From the input length, the program computes
\[
 \delta=(640pN^5)^{-1},\qquad B_V=(2/\delta)^{n-1},\qquad C_V=3nB_V .
\]
The program chooses integer powers of two for the precisions and scale factor, with exponents
\[
\begin{aligned}
 t   &=\left\lceil\log_2\frac{8(C_V+1)}{\delta_{\rm code}}\right\rceil,
      &\xi=\nu&=2^{-t},\\
 t_a &=\left\lceil\log_2\frac{4n}{\delta_{\rm code}}\right\rceil,
      &\theta&=2^{-t_a},\\
 k   &=\left\lceil\log_2\!\bigl(4n(C_V+1)\bigr)\right\rceil,
      &E_{\rm acc}&=2^k .
\end{aligned}
\]
The first two choices bound the total error by $(49/128)\delta_{\rm code}$. The third ensures that every partial sum has magnitude at most $1/4$ after division of each term by $E_{\rm acc}$ (Lemma~\Gextref{result:lem:F.accumulate}{F.5}).

\paragraph{Parameters passed to the routines in round $r$.}
The program makes the following three calls in order.
\begin{enumerate}[label=(\arabic*)]
\item \emph{Compute the coefficient.} Given $\theta$, use the right-hand sides of~\Gexteq{eq:F.coefficient-requests}{F.4} for the node and weight tolerances $\zeta,\tau_\omega$. Lemma~\Gextref{result:lem:G.certified-eval}{D.3} takes the lower endpoints of the certified enclosures and rewrites the nodes exactly with a common dyadic denominator. Using these values, Lemma~\Gextref{result:lem:F.coefficients}{F.3} computes $\widehat a_r$ with $|\widehat a_r-a_r|<\theta$. When $n=1$, the only basis polynomial is $1$ and $a_0=1/(4\omega_2)$. To use the same evaluation routine, take $\zeta=\delta/4$ and use the weight tolerance in~\Gexteq{eq:F.coefficient-requests}{F.4}.
\item \emph{Obtain both readings from the same capture.} Set $q_{\rm grid}=2^{\lceil\log_2n\rceil}$ and pass the request $(\ell,t)$ to Lemma~\Gextref{result:lem:E.1}{E.1}, where $\ell=r/(8q_{\rm grid})$. Section~\Gextref{sec:E.4}{E.4} then sets $m=t+\lceil\log_2p\rceil+4$ clock doublings and chooses the square-root term count and multiplication precision by Lemma~\Gextref{result:lem:E.root-lower}{E.6}. The returned $A,B$ correspond to the same actual query, with $|\lambda_{\rm actual}+\ell|<2^{-t}$. In the first round $\ell=0$, so the logical query is set directly to zero. The wait, capture, and return still execute.
\item \emph{Compute the ratio of the readings.} Write $y_*=A/(nB)$ and let $y_h$ be the exact iterate after $h$ rounds in Lemma~\Gextref{result:lem:F.ratio}{F.4}. The explicit solution gives
\[
 y_*-y_h=y_*(1-B)^{2^h},\qquad h\ge0 .
\]
To choose in advance a round count sufficient for every capture at $i\le V$, the program needs a uniform lower bound on $B$. For this purpose it computes the integer
\[
 b_{\rm anchor}=\left\lceil\log_2(48p^3 V^2)\right\rceil .
\]
If this capture occurs at absolute position $i\le V$, Lemma~\Gextref{result:lem:C.read-two}{C.3} gives $B\ge(48p^3V^2)^{-1}\ge2^{-b_{\rm anchor}}$ and $0\le A/(nB)\le1/2$. Calling Lemma~\Gextref{result:lem:F.ratio}{F.4} with $n,b_{\rm anchor},t$ returns $t_r\in[0,1]$ with $|t_r-A/(nB)|<2^{-t}$. When $n=1$, $A$ directly supplies the initial iterate, after which the division by $B$ still requires the iteration.
\end{enumerate}
Thus, for every round captured by position $V$, Lemma~\Gextref{result:lem:F.accumulate}{F.5} can add $\widehat a_rt_r/E_{\rm acc}$ to the partial sum.

\paragraph{Bit lengths of the requests.}
Integer shifts and comparisons compute all the rounded logarithms above. With the layout fixed, $\log_2(C_V+1)=O(n\log(N+1))$. The largest power $(4/\delta)^{n+1}$ in~\Gexteq{eq:F.coefficient-requests}{F.4} also needs only $O(n\log(N+1))$ bits. Thus $t,t_a,k$ and the numbers of fractional bits for node and weight evaluation are all $O(n\log(N+1))$. By Section~\Gextref{sec:E.4}{E.4}, the waiting pass count, the number of square-root terms, and the precision in bits of the square-root multiplications are all $O(t+1)$. The first three exponents $t,t_a,k$ depend only on $n$ and the fixed parameters. The capture position budget enters the ratio iteration through $b_{\rm anchor}=O(1+\log V)$. The next section uses the iteration count and precision of Lemma~\Gextref{result:lem:F.ratio}{F.4} to convert this and all remaining work into full forward passes.

\subsection{Number of positions in a valid execution prefix}
\label{sec:G.4}
Fix any integer $\sigma\ge0$. Consider the run from the raw prompt to any position at or before handoff. Call such a prefix valid if every query that has taken place has attained the requested precision, every completed ratio satisfies Lemma~\Gextref{result:lem:F.ratio}{F.4}, and every routine currently executing was started at its specified entry. We bound the work already executed. One feedback position corresponds to one full forward pass. One digital tape operation can require many passes. Long division, for instance, generates the quotient bit by bit, writes it back, erases the old record, and resets the tape head. We call one such digital tape invocation a macro.

For a nonempty input write $W=n+2+\lceil\log_2 V\rceil$. Lemma~\Gextref{result:lem:G.digital}{D.1} uses two quantities to bound the cost of a macro. Let $S$ be the largest span actually visited by the call on any work tape, including cleanup of old records, and $b$ the maximum bit length of an operand, intermediate integer, result, or counter. The step bound in~\Gexteq{eq:G.2}{D.1} is $C\{S\log_2(S+2)+b^2+1\}$. The two most expensive parts of a moment round are listed below. Each arithmetic round in the table uses a fixed number of digital macros and analog register updates.

\begin{center}\small
\begin{tabular}{@{}L{.34\linewidth}L{.20\linewidth}L{.21\linewidth}L{.15\linewidth}@{}}
\toprule
Work in one moment round & Macros or rounds & Steps per macro or round & Total bound\\
\midrule
Build the polynomial table and compute the coefficient row by row & $O(W^2)$ & $O(W^6)$ & $O(W^8)$\\
Compute the scale coefficients and square root on private tapes & $O(W^4)$ & $O(W^4)$ & $O(W^8)$\\
\bottomrule
\end{tabular}
\end{center}

The first row accesses a long table of $n+1$ coefficients. The large loops in the second row access only the private query tapes. Let $S_C$ and $S_L$ bound the spans of these two tape groups, respectively. We derive $S_C=O(W^4)$ and $S_L=O(W^2)$ below and account for the cost of entering and leaving each group.

\subsubsection{Cost of computing one moment coefficient on the long table}
\label{sec:G.4.1}
Suppose the required nodes and weights have been prepared by Lemma~\Gextref{result:lem:G.certified-eval}{D.3}. The next subsection accounts for their evaluation. The dyadic nodes have a common denominator $2^s$, and Section~\ref{sec:G.3} gives $s=O(W^2)$. Fix $r$. Lemma~\Gextref{result:lem:F.polynomial}{F.2} constructs the product polynomial $P$ one factor at a time. Lemma~\Gextref{result:lem:F.coefficients}{F.3} reuses that table to perform synthetic division at each position, compute the row denominator, and round the contribution. Building the table takes $O(n^2)$ macros. The subsequent $n$ rows use $O(n)$ macros each, so the total for one $\widehat a_r$ is still $O(n^2)$ macros.

By these two lemmas each coefficient of $P$ takes $O(n(s+1)+1)$ bits. The intermediate integers in a row also depend on the bit lengths for weights, tolerances, rounding, and summation. Each of these additional terms is $O(W^2)$, so every integer occupies at most $O(W^3)$ bits. In addition to the polynomial table with $n+1$ entries, the program keeps $n$ node and weight records, each occupying only $O(W^2)$ bits. It rounds at the end of each row and reuses the row work tapes. Including a fixed number of writeback copies, temporary records, and old tails to be erased gives $S_C=O(W^4)$. Substituting $b=O(W^3)$ into the cost bound for a single macro gives
\[
 O(W^2)\,[\,O(W^4\log(W+2))+O(W^6)\,]=O(W^8)
\]
steps. This bound charges construction of the entire table to the current moment stage.

\subsubsection{Cost of evaluating the nodes and weights}
\label{sec:G.4.2}
For each input position $j$, Lemma~\Gextref{result:lem:G.certified-eval}{D.3} computes rational endpoints on an evaluation graph of fixed size, increasing the precision each round until the enclosures for the node and weight meet their respective width requests. If the last round uses $s_*$ fractional bits, then $s_*=O(W^2)$. Integer bisection computes the endpoints for each square root, and the recurrence of Lemma~\Gextref{result:lem:G.exp}{D.2} computes them for each exponential. Since the working precision doubles each round, all rounds together take $O(s_*+1)$ macros. The position index and grid scale each occupy $O(\log(N+1))$ bits, and the tolerance record has only $O(W^2)$ bits, so $b=O(W^2)$ suffices. A final shift puts every node over the common denominator, preserving its value and the error bound already attained. All $n$ positions together take at most $O(W^3)$ macros. Even charging every macro the long-table span $S_C$ gives only $O(W^7\log(W+2))$ steps.

\subsubsection{Computing the waiting-scale coefficients and the cost of a query}
\label{sec:G.4.3}
Lemma~\Gextref{result:lem:E.profile}{E.3} expresses the read scale in terms of the query magnitude $q$. For a positive-magnitude request, $\mathrm{PREP}$ must compute the two exact rational coefficients $\alpha_m,\gamma_m$ in that formula before choosing $q$. The instruction $\mathrm{CALL}$ has already saved the caller's data in $Y$. Moving the requested magnitude, precision, and required fixed parameters to the private query tapes takes at most $O(W^2)$ digital macros, including access and precision expansion. Charging this transfer the global span $S_C$ gives $O(W^6\log(W+2))$ steps. The digital loops that follow access only the private tapes.

\paragraph{Blockwise computation of the two rational coefficients.}
Set $b_\varepsilon=\varepsilon/K^2$ and $\beta=\varepsilon^2/K^2$. Let $d_{j-1},d_j$ be the sums of squares of the clock coordinates at entry to and exit from block $j$, respectively. The number $m$ of doubling passes determines the clock trajectory. With $S=4+\|Y\|_2^2$ as in Appendix~E, write~\Gexteq{eq:E.1}{E.1} in the form $c_j=\beta^j c_0+u_j(S+q^2)+w_j$, where $c_0=\kappa_{\rm commit}^{-2}$. This gives the following recurrences from $u_0=w_0=0$:
\[
 u_j=\beta u_{j-1}+\frac{1+b_\varepsilon}{p},
 \qquad
 w_j=\beta w_{j-1}+\frac{d_j+b_\varepsilon d_{j-1}}{p}.
\]
Lemma~\Gextref{result:lem:E.profile}{E.3} supplies the block order and the $d_j$, so neither $q$ nor the entry value $c_0$ is needed at this point.

To evaluate the recurrences with integer tape arithmetic, let $q_d$ be a fixed positive common denominator of $\beta,(1+b_\varepsilon)/p,1/p,b_\varepsilon/p$, and set $E_m=2^{2m+4}$. Each $E_m d_j$ is an integer. For example, after $s$ doublings the clock is $\tau=2^{s-m-2}$, giving $E_m\tau^2=2^{2s}$. During a doubling pass the squared norms are drawn from $\tau^2$, $5\tau^2$, and $4\tau^2$. During the terminating pass and before capture the only values are $1/16,17/16,0$. The program can therefore first write the integers
\[
 B_\beta=q_d\beta,\qquad
 C_u=E_m\frac{q_d(1+b_\varepsilon)}p,\qquad
 C_{w,j}=\frac{q_d}p(E_m d_j)+
          \frac{q_db_\varepsilon}p(E_m d_{j-1}).
\]
The program stores both coefficients over the same denominator $E_m h_j$. Starting from $h_0=1$ and $N^u_0=N^w_0=0$, it updates the three integers from the previous step for each block:
\[
 \begin{aligned}
 N^u_j&=B_\beta N^u_{j-1}+h_{j-1}C_u,\\
 N^w_j&=B_\beta N^w_{j-1}+h_{j-1}C_{w,j},\\
 h_j&=q_dh_{j-1}.
 \end{aligned}
\]
Dividing each of the first two lines by $E_mh_j$ recovers the preceding rational recurrences. Thus $u_j=N^u_j/(E_mh_j)$ and $w_j=N^w_j/(E_mh_j)$ hold exactly at every step.

This digital recurrence enumerates in advance the blocks the actual network will traverse after the $\mathrm{READY}$ commit. After $m$ doubling passes and one terminating pass, it must also process $L_1$ of the capture pass to reach the entry of $L_2$. The clock squared norm is zero at both ends of this last block, so $C_{w,j}=0$. The old $w$ is still multiplied by $\beta$, and $u$ is also updated. The total is $L=(m+1)D_{\rm blk}+1$ blocks, with outputs $\alpha_m=u_L,\ \gamma_m=w_L$. If $m=0$, the sequence starts with the terminating pass and still includes the final $L_1$.

\paragraph{Bit lengths and steps on the private tapes.}
Since $h_j=q_d^j$ and $j\le L=O(m+1)$, the common denominator has only $O(m+1)$ bits. The bounds $0\le d_j\le17/16$ and $\beta\le1/4$ give fixed geometric-sum bounds on $u_j,w_j$ in both recurrences. The two numerators and the intermediate multiply-add integers therefore also occupy only $O(m+1)$ bits. Each step overwrites the same records. Even if the program regenerates $E_m d_j$ from scratch with $O(m+1)$ single-bit shifts each time, all blocks together take at most $O((m+1)^2)=O(W^4)$ digital macros. The private tape span and arithmetic bit length are both $O(W^2)$. Including head movement and writeback, Lemma~\Gextref{result:lem:G.digital}{D.1} gives a cost of at most $O(W^4)$ steps per macro. The two coefficients thus take at most $O(W^8)$ steps.

Next, Lemma~\Gextref{result:lem:E.saved-norm}{E.4} computes one-sided squares for a fixed number of backup coordinates. Lemma~\Gextref{result:lem:E.root-input}{E.5} uses the resulting lower bound on $S/p$ and the two digital coefficients to prepare the square-root input. The squaring iterations and the computation and loading of the dyadic coefficients take $O(W^2)$ basic operations in all. The square-root loop of Lemma~\Gextref{result:lem:E.root-lower}{E.6} has $M=M_{\rm root}$ terms with precision $u=u_{\rm root}$, both $O(W^2)$. Its $k$th coefficient is $c_k=A_k/2^{2k-1}$, where $A_k$ is a Catalan number satisfying $A_k\le 2^{2k-2}$. By the integer recurrence in that lemma, a constant number of multiplications, divisions, and shifts per term gives $A_{k+1}$ from $A_k$ as well as the truncated numerator $\lfloor A_k2^{u-(2k-1)}\rfloor$ for Horner evaluation. The arithmetic bit length is at most $O(M+u+\log(M+1))=O(W^2)$. Each term takes $O(u+1)$ rounds for the one-sided multiplication of powers and the Horner multiplication by its dyadic coefficient. Only the current coefficient, approximate power, and partial sum are retained, so the private tape span is unchanged. Each of the $O(M(u+1))=O(W^4)$ rounds takes a constant number of basic operations, for a total of at most $O(W^8)$ steps.

\paragraph{The actual wait after preparation.}
The positive-magnitude branch computes $q$ by one Horner multiplication with dyadic coefficient $2\ell$. Its round count is determined by the $O(\log(n+1))$-bit length of this coefficient. The zero-magnitude branch sets $q=0$ directly. Both branches obtain the seed by halving $1$ a total of $m+2$ times, then clear the private workspace and reset the tape heads (Lemma~\Gextref{result:lem:E.query-seed}{E.7}). Seed generation, cleanup, and reset take at most $O(W^2)$ private tape macros and the same order of register updates, already included above. Only after the $\mathrm{READY}$ commit does the network execute the $m$ doubling passes, the terminating pass, and the capture pass, followed by one pass each for restoration and dispatch (Lemmas~\Gextref{result:lem:E.wait}{E.2} and~\Gextref{result:lem:E.capture}{E.8}). These full forward passes occupy a further $O(m+1)$ feedback positions, and each pass advances the absolute position of the next capture.

\subsubsection{From the returned measurements to the end of a round}
\label{sec:G.4.4}
Once the query returns, Lemma~\Gextref{result:lem:F.ratio}{F.4} computes $A/(nB)$ from the two readings taken on the same pass. The number of rounds is
$L_{\rm div}=b_{\rm anchor}+\lceil\log_2(t+2)\rceil=O(W)$,
with one squaring and one multiplication per round at local precision $u_{\rm div}=t+2L_{\rm div}+\lceil\log_2 n\rceil+6=O(W^2)$.
Each squaring or multiplication takes $O(u_{\rm div}+1)$ elementary arithmetic rounds. Including initialization, counter reads and writes, and loop tests,
the computation uses $O((L_{\rm div}+1)(u_{\rm div}+1))=O(W^3)$ macros and the same order of analog updates.
One further Horner multiplication multiplies the returned $t_r$ by the recovered dyadic coefficient $\widehat a_r/E_{\rm acc}$
and adds the result to $R_{\rm acc}$. Since $|\widehat a_r|\le C_V+1$, the integer part of the coefficient needs only $O(W^2)$ bits.
The output of Lemma~\Gextref{result:lem:F.coefficients}{F.3} has $\lceil\log_2(8/\theta)\rceil$ fractional bits. Shifting it right by another $\log_2 E_{\rm acc}$ bits leaves only $O(W^2)$ fractional bits.
This step therefore takes at most $O(W^2)$ additional rounds. Each macro here performs arithmetic on integers of $O(W^2)$ bits.
Even if every invocation moves a tape head across the full span $S_C$, the total cost is only $O(W^7\log(W+2))$ steps.

At the end of the round the program must also clear its readings and work slots, reset the tape heads, and erase the old tail when it writes back a shorter record.
Equation~\Gexteq{eq:G.2}{D.1} already accounts for the cleanup internal to each digital macro.
Each additional erasure or reset requires only a sequential scan to the end marker of the occupied record, with addresses of at most $O(\log(S_C+2))$ bits.
Even allowing for up to $O(W^2)$ such scans during outer-loop setup and cleanup, their total cost is only $O(W^6\log(W+2))$ steps.
Combining the preceding three subsections and using $\log_2(W+2)\le W$ for $W\ge3$, we obtain an effective constant $C_{\rm st}$ independent of $\sigma$ such that
\begin{equation}
 T_{\rm stage}\le C_{\rm st}W^8 .
 \label{eq:G.4}
\end{equation}
The cost per macro explains why the query routine uses private tapes.
Applying the scan bound $S_C=O(W^4)$ to every round of root finding would introduce an additional factor of $\log(W+2)$ in the preceding calculation.

\subsubsection{Length recovery, cleanup, and unfinished stages}
\label{sec:G.4.5}
\paragraph{Before the budget is written.}
Write $L_{\rm len}=1+\lceil\log_2(N+1)\rceil$.
Every trial value $t'$ in Lemma~\Gextref{result:lem:C.length-search}{C.7} is less than $2N$.
Lemma~\Gextref{result:lem:C.compare}{C.6} can therefore evaluate each threshold to $2\lceil\log_2(t'+1)\rceil+20=O(L_{\rm len})$ bits. Computing the exponential interval, evaluating both endpoints, loading the threshold, and amplifying the signal to a constant level that can be sampled
together require $O(L_{\rm len})$ macros and the same order of analog updates. By Lemma~\Gextref{result:lem:G.certified-eval}{D.3},
all intermediate integers, including the shifted numerator for the final rounding, have only $O(L_{\rm len})$ bits.
Each round overwrites the old length-search record, so the dedicated tapes need span only $O(L_{\rm len}^2)$ cells.
The parameter $\sigma$ is stored separately, and the search need not scan its digits. Equation~\Gexteq{eq:G.2}{D.1} gives the per-macro cost
$O(L_{\rm len}^2\log(L_{\rm len}+2)+L_{\rm len}^2)=O(L_{\rm len}^3)$.
Including endpoint updates and resets, one comparison takes $O(L_{\rm len}^4)$ steps.
Doubling and bisection together make $O(L_{\rm len})$ comparisons, giving $O(L_{\rm len}^5)$ steps for the entire search. When $N=2,3$, only fixed threshold tests are needed.

We also account for the work before and after the search. The raw prompt occupies $x=N$ positions. By Lemma~\Gextref{result:lem:C.parse}{C.5},
the number of steps needed to parse the six fields is bounded in terms of the length of the constant string. Only the length $O(\log(\sigma+2))$ of its sixth field depends on the candidate budget.
On nonempty input, a fixed number of integer multiplications gives $x^9$, and a left shift by $\sigma$ bits writes $V$.
Both the bit length and the span accessed are $O(\sigma+\log_2(x+1)+1)$, so the step count for this operation is at most quadratic in that quantity.
The total number of positions used for the prompt, parsing, length search, associated cleanup, and writing the budget thus satisfies
\[
 I(n,\sigma)\le C_{\rm init}(\sigma+1)^2x^6
\]
for a constant $C_{\rm init}$ obtained from the preceding bounds for the fixed program.

\paragraph{From writing the budget to handoff.}
The initial setup writes the precisions and the grid as in Section~\ref{sec:G.3}. Computing $B_V$ and the integer powers in the node tolerance takes only $O(n+1)$ multiplications.
Shifts and comparisons compute ceiling logarithms. Writing the precisions, powers of two, and counters uses a total of only $O(W^2)$ macros, with arithmetic on $O(W^2)$ bits.
The outer loop then schedules exactly $n$ moment stages, indexed by $0,\ldots,n-1$. Final amplification requires $\log_2 E_{\rm acc}=O(W^2)$ doublings.
Clearing $c_{\rm code}$ at entry to the base-four decoder takes one elementary transition.
Generating $c_n$ and decoding each take $n$ rounds, each comprising a fixed number of arithmetic or counter operations.
By the scan bound of the preceding subsection, the combined cost of setup, amplification, decoding, final cleanup, and handoff is at most a fixed multiple of the bound for one stage.

The same bounds apply to a prefix that ends partway through a stage. The bit length of the input bounds the number of long-division rounds, and the number of clock doublings bounds the number of waiting rounds.
For the precision-doubling loop in node evaluation, Lemma~\Gextref{result:lem:G.certified-eval}{D.3} gives a precision at which the loop must terminate.
Thus, once a call has started with its entry conditions satisfied, its elapsed steps are bounded by the allowance for a full call, even if its last round has not completed.
Charging an unfinished stage as one full stage still gives at most $\kappa_0x$ stage allowances.
Hence, for every candidate $\sigma$, the number of positions occupied by any valid prefix from the start of the prompt up to handoff is at most
\[
 I(n,\sigma)+\kappa_0 x C_{\rm st}W^8 .
\]
The constants $C_{\rm init},C_{\rm st},\kappa_0$ are computable from the program's loop bounds and fixed layout and are independent of $\sigma$.
This proves the conditional estimate required by Lemma~\Gextref{result:lem:2}{2}.

\subsection{Choosing the budget and proving that loading finishes within it}
\label{sec:G.5}
Section~\ref{sec:G.4} gives the same three cost constants for every
candidate $\sigma$. We use these constants to choose a single $\sigma$
such that, on every nonempty input, the reference run reaches handoff
by absolute position $V=2^\sigma(n+2)^9$.
Absolute positions count the initial $N=n+2$ prompt positions.

\paragraph{A single choice of $\sigma$ for all input lengths.}
Write $x=n+2$. The absolute position count from initialization to the end of any valid prefix is at most
\[
 I(n,\sigma)+\kappa_0 x C_{\rm st}W^8,\qquad
 W=x+\sigma+\lceil 9\log_2 x\rceil\le(\sigma+12)x .
\]
The first term includes the raw prompt. The second covers setup, at most $n$ rounds of moment computation, decoding, and handoff.
Using $I(n,\sigma)\le C_{\rm init}(\sigma+1)^2x^6$, choose an effective integer independent of $\sigma,n$,
$D\ge C_{\rm init}+\kappa_0C_{\rm st}+1$, so that the prefix length is at most $D(\sigma+12)^8x^9$.
When constructing the network, test successive integers starting at $\sigma=19$ until
\begin{equation}
 2^\sigma\ge4D(\sigma+12)^8 .
 \label{eq:G.5}
\end{equation}
The search terminates. For $\sigma\ge19$, each increment of $1$ in $\sigma$
multiplies the ratio $2^\sigma/(\sigma+12)^8$ by
$2(1-1/(\sigma+13))^8\ge 2(1-8/(\sigma+13))\ge3/2$.
Encoding the chosen $\sigma$ in the initialization scalar $c_{\rm const}(\sigma)$ of Section~\ref{sec:G.2}
gives a single network for all inputs.

\paragraph{Verifying the reference captures up to the cutoff.}
Fix an input of length $n\ge1$ and follow the reference run from EOS
until it reaches handoff or absolute position $V$, whichever comes first.
EOS initialization establishes the entry conditions for parsing the constants and searching for the length. If the prefix ends partway through initialization, $I(n,\sigma)$ bounds the positions used.
Upon entry to the moment loop, the program has recovered $n$ from $U=f_N$ and set $r=0$ and the partial sum to zero.
Suppose the first $r$ rounds have completed and the caller holds the partial sum specified in Lemma~\Gextref{result:lem:F.accumulate}{F.5}.
If another round starts, the coefficient routine computes $\widehat a_r$ from $n,r$ and the precision request.
The query routine calibrates the actual query using the backup for this invocation. If a capture occurs within the prefix under consideration, its position satisfies $i\le V$,
so $B\ge2^{-b_{\rm anchor}}$. This establishes the entry condition for the ratio routine in this round.
If the round also finishes within the prefix, Lemmas~\Gextref{result:lem:F.ratio}{F.4} and~\Gextref{result:lem:F.accumulate}{F.5}
give a value $t_r$ within the required tolerance and the partial sum of the first $r+1$ terms.
If all $n$ rounds have finished, the encoding error bound in \Gexteq{eq:F.5}{F.6} permits exact bit-by-bit decoding, followed by handoff as in Lemma~\Gextref{result:lem:F.handoff}{F.9}.

This induction also covers a prefix ending partway through a call. For example, if position $V$ falls during a wait,
we charge only a wait that has already begun. If it falls during a ratio iteration, the capture for this round has already taken place
and the lower bound on its anchor has been verified. In either case the entry conditions in Section~\ref{sec:G.4} for an unfinished stage hold,
and the executed portion can be charged against the allowance for one full stage.

\paragraph{Handoff follows from the prefix bound.}
Suppose the reference run has not reached handoff by the end of
position $V$. Its first $V$ positions then form a valid prefix by the
preceding induction, so the estimate of Section~\ref{sec:G.4} applies.
Hence
\[
 V\le I(n,\sigma)+\kappa_0x C_{\rm st}W^8
      \le D(\sigma+12)^8x^9\le V/4 ,
\]
a contradiction. Thus handoff occurs at some absolute position $i_{\rm hand}\le V$, and every earlier capture satisfies the precision conditions used above.
Theorem~\Gextref{result:thm:3}{3} counts the feedback positions from the end of the prompt through the pass that commits the handoff. Hence
\begin{equation}
 \tau_{M,\varepsilon}(w)=i_{\rm hand}-N
 <2^\sigma(n+2)^9,\qquad n=|w|\ge1 .
 \label{eq:G.6}
\end{equation}

On empty input the length search takes its empty-string branch, sets both stacks to empty, performs cleanup, and proceeds directly to handoff.
With the initialization scalar now fixed, parsing the six fields, testing for the empty string, cleanup, and handoff take a number of steps bounded by an effective integer $C_{\rm empty}$.
Since $n+2\le2(n+1)$, we may take
\[
 C_{M,\varepsilon}=2^{\sigma+9}+C_{\rm empty}+1,\qquad
 \tau_{M,\varepsilon}(w)\le C_{M,\varepsilon}(n+1)^9\quad(n\ge0).
\]
On both branches, the handoff pass preserves the two exact stacks and sets the target initial state and its acceptance bit simultaneously. The acceptance bit is zero before handoff.
Starting with the next pass, each full forward pass executes one target transition (Lemmas~\Gextref{result:lem:F.handoff}{F.9} and~\Gextref{result:lem:A.1}{A.1}).
By the scale lower bound in Section~\Gextref{sec:C.5}{C.5}, at handoff and thereafter the physical acceptance coordinate is zero in a nonaccepting state and at least $1/2$ in an accepting state.
The preceding argument bounds the length of the complete reference loading
trajectory, including the handoff commit. Under the coordinatewise rule of
Appendix~\Gextref{sec:J}{J}, the finite-window estimate of
Appendix~\Gextref{sec:H.2}{H.2} applies through this polynomially bounded
position. Appendix~\Gextref{sec:K.run}{K} chooses the initial precision to
place both numerical stack ratios within the required error at handoff
and follows subsequent target transitions without a deadline.
\subsection{Size of the NoPE decoder}
\label{sec:G.size}

Fix $\varepsilon\in\mathbb Q_{>0}$ and put $C=m_q(m_s+1)^2$.
We show that the decoder of Theorem~\Gextref{result:thm:3}{3} can be
chosen with $O(C^2)$ parameters, each representable in
$O_\varepsilon(\log(2+C))$ bits.

\paragraph{Parameter count.}
Use the same loading program, digital work-tape alphabet, and return
addresses for every target machine. During loading the target control
is zero. The bit decoder pushes onto the target stack using the base
$B_s=2m_s+2$, and handoff writes the initial state and its acceptance
bit. These assignments use the same instructions for every machine.
After handoff, the two stacks share $O(m_s)$ top-symbol tests, and the
target circuit uses one indicator per triple of old state and top
symbols. Each of the $C$ indicators selects two stack increments and
writes the next state and acceptance bit by the linear output rows of
Section~\Gextref{sec:A.2}{A.2}. These branches run in parallel.
The wait flag inhibits each ordinary gate in its existing group, and
the final cleaning map uses $O(p)$ gates in the writeback block
(Sections~\Gextref{sec:E.2}{E.2} and~\Gextref{sec:A.robust-run}{A.7}).
Thus the number $G$ of ordinary computation groups is bounded
independently of $C$. The loading program and the target circuit
together need $O(C)$ slots. Taking the smallest admissible square
half-width gives $p=O(C)$, hidden width $d=2p=O(C)$, and common
feedforward width $f=O(C)$. Each of the $G+5$ blocks has $4d^2$
attention and $2df$ feedforward matrix entries. Including the biases
and four token embeddings gives $O(C^2)$ parameters.

\paragraph{Bit length of the initialization parameter.}
Section~\Gextref{sec:C.3}{C.3} packs the six integers
$p,K,G,u_\varepsilon,v_\varepsilon,\sigma$ into one rational
$c_{\rm const}(\sigma)$. The gain $K$ can be chosen from
$\varepsilon$ alone by Section~\Gextref{sec:C.1}{C.1}.
We bound the last field by making explicit the dependence on $p$
in Section~\ref{sec:G.4}. Write $W=n+2+\lceil\log_2 V\rceil$.
A bound of the form $p^{O_\varepsilon(1)}W^j$ permits a polynomial
factor in $p$ while retaining the displayed exponent of $W$.

In Section~\ref{sec:G.3}, the reciprocal node spacing is
$640p(n+2)^5$, so its logarithm is
$O(\log(p+2)+\log(n+2))$. The requested coefficient, node and query
precisions are thus at most $p^{O_\varepsilon(1)}W^2$ bits, and
$b_{\rm anchor}=\lceil\log_2(48p^3V^2)\rceil$ is at most
$p^{O_\varepsilon(1)}W$. In the node evaluator of
Lemma~\Gextref{result:lem:G.certified-eval}{D.3}, the radicand is
bounded below by $D_0\ge\varepsilon^2$. With $K$ fixed and $1/p\le1$,
the interval operations have uniformly bounded error amplification
for fixed $\varepsilon$. The parameter records add $O_\varepsilon(\log(p+2))$
bits. The coefficient-table spans and arithmetic costs in
Sections~\ref{sec:G.4.1}--\ref{sec:G.4.2} therefore retain their powers
of $W$ with polynomial factors in $p$.

For the query calculation in Section~\ref{sec:G.4.3}, the common
denominator $q_d$ can be taken to be $p$ times a constant depending
only on $\varepsilon$ and $K$. Across $L=(m+1)(G+5)+1$ blocks the
factor $q_d^L$ uses $O_\varepsilon(L\log(p+2))$ bits. There are at
most $p$ saved coordinates to process. The square-root routine uses
$8p(T_{\rm loc}+\lceil\log_2 p\rceil+5)$ terms, with working
precision $T_{\rm loc}+O(\log(2+M_{\rm root}))$ for this term count
$M_{\rm root}$. Thus both its term count and working precision are
at most $p^{O_\varepsilon(1)}W^2$. The division and accumulation
loops in Section~\ref{sec:G.4.4} use the precision and anchor bounds
above. In all these loops the tape alphabet and arithmetic routines
are fixed. Substituting the bounds into the same macro counts and
the tape cost $O(S\log(S+2)+b^2+1)$ gives at most
$p^{O_\varepsilon(1)}W^8$ steps per stage: a polynomial increase in
the span $S$ contributes only an additive $O_\varepsilon(\log(p+2))$
inside its logarithm. In Section~\ref{sec:G.4.5}, parsing the six
fields costs polynomial time in their total length, and the parser
of Lemma~\Gextref{result:lem:C.parse}{C.5} scans the fields in
linear time on initially empty tapes. Hence its dependence on $p$
is also polynomial, with the same bound in $\sigma$ as in that section.

It follows that the constant $D$ of Section~\ref{sec:G.5} may be
chosen at most $A_\varepsilon(p+1)^b$ for fixed $A_\varepsilon,b$.
An integer $\sigma=O_\varepsilon(\log(p+2))$ then suffices for
$2^\sigma\ge4D(\sigma+12)^8$, by taking a sufficiently large
multiple of $\lceil\log_2(p+2)\rceil$. Each packed field for an integer
$z$ uses $2|\operatorname{bin}(z)|+1$ symbols. The entire string
therefore has $O_\varepsilon(\log(p+2))$ symbols in the fixed digital
base $B_D$. Its encoding has denominator dividing $B_D$ raised to
the length of this string, so $c_{\rm const}(\sigma)$ has
$O_\varepsilon(\log(2+C))$ bits.

\paragraph{Remaining weights.}
The fixed loading instructions use rational constants and the read
and calibration factors $1/p$, $1/(4p)$ and $\sqrt p$.
The target-stack coefficients have a common denominator dividing
$2(m_s+1)B_s^2$, by the buffered detector and update formulas of
Sections~\Gextref{sec:A.robust-run}{A.7} and~\Gextref{sec:A.2}{A.2}.
Their magnitudes are polynomial in $C$. At each of the bounded
number of dependency levels, each affine row sums $O(C)$ terms.
Consequently bounds on wire magnitudes and on the selection and
wait-inhibition gates can be taken to be powers of two of polynomial
magnitude in $C$. Choose reciprocal powers of two as the work-slot
units. They have a common dyadic denominator of polynomial magnitude.
Together with the fixed loader denominators, the target denominators,
$p$ and the denominator of $c_{\rm const}(\sigma)$, this gives a
common denominator of polynomial magnitude at each level: linear
combinations preserve a common denominator and only a bounded number
of levels are composed. The FFN and writeback matrices therefore
have numerators and denominators bounded by $(2+C)^{O_\varepsilon(1)}$,
as required.

\Gfinishappendix

\section{Accuracy and bit cost over a finite observation window}
\label{sec:H}
This appendix considers a standard finite-precision rule that can be applied to any fixed rational transformer with the architecture of Section~\ref{sec:2.1}. Appendix~\ref{sec:J} specifies the rule. We bound its execution cost and the difference between its stored outputs and the reference formulas over a finite observation window. These estimates give the polynomial-time characterization in Appendix~\ref{sec:H.standard}.

\subsection{The recognizer, the full record, and the local update}
\label{sec:H.1}
Fix a NoPE network $T$ as in Section~\ref{sec:2}, a positive rational $\varepsilon$, and rational thresholds $\ell_0<h_0$. In this appendix we allow a fixed rational affine readout $r(y)=a^\top y+b$. For the acceptance coordinate $j$ specified in the main text, take $a=e_j$ and $b=0$. Then $r(y)=y_j$, and we may take $C_a=1$ below.

Let $N=n+2$ and $J=N+H$. As in Section~\ref{sec:2.2}, let $g=h_0-\ell_0$ be the gap between
the two thresholds for the designated coordinate of the stored output
$y_i$. In the auxiliary comparison of Section~\ref{sec:H.2}, the
precision is chosen so that each readout differs from its reference
value by at most $g/8$. If two reference readouts differ by at least
$g$, their finite counterparts are then at least $3g/4$ apart.
The exact replay in Section~\ref{sec:H.3} compares the stored
coordinate directly with $h_0$ and requires no separation assumption
on the reference readouts. In this appendix $S_i$ denotes the reference record and $\widetilde S_i$ the finite record. The fixed readout $r$ is applied to the corresponding final-layer vector.

After position $k$, the full record $S_k$ consists of the entire key--value (KV) cache of every head in every layer and the latest final-layer hidden vector. It contains $O(k+1)$ vectors of fixed dimension. We measure the distance between two records by the maximum $\|\cdot\|_{\max}$ of the Euclidean distances between corresponding vectors. The mode $\mu$ at the next position specifies either a raw token or a feedback marker. The exact update $F_{k,\mu}$ starts from the token embedding or the previous hidden vector, copies the old cache, appends the new keys and values, and returns the new hidden vector.

The algorithm holds a rational record $\widetilde S_k$. Comparing the rational algorithm with the exact formula on the same $\widetilde S_k$ measures the evaluation error introduced at this step. Comparing $F_{k,\mu}(\widetilde S_k)$ with $F_{k,\mu}(S_k)$ measures the contribution of earlier errors. The following guarantees apply to every input in the record domain $\mathcal B_k$, including numerical records that depart from the paired representation or from Boolean endpoints.

\Statement{Lemma}{H.1}{Numerical update and stability at a single position}{result:lem:H.1}
For every fixed NoPE network there exist a single deterministic numerical algorithm $A$, a polynomial $P$, a fixed integer $c_{\mathrm{store}}$, an effectively computable rational constant $\Lambda\ge1$, and bounded domains $\mathcal B_k$ of full records specified by fixed vector radii, with the following properties.
\begin{enumerate}[label=\arabic*.]
\item For every rational record $S\in\mathcal B_k$, mode $\mu$, and unary precision input $1^q$ with $q\ge1$, if the numerator and positive denominator of every input number have bit length at most $b_{\mathrm{in}}$, then
\[
\|A(k,\mu,S,1^q)-F_{k,\mu}(S)\|_{\max}\le2^{-q},\qquad
\operatorname{Time}_A\le P(k+1,b_{\mathrm{in}}+1,q+1).
\]
The new KV vectors and the new final-layer hidden vector are stored with $q+c_{\mathrm{store}}$ binary fractional bits. Old KV vectors retain their original encodings without further rounding.
\item For records $S,S'$ of matching shape in the corresponding bounded domain and for the same mode,
\[
\|F_{k,\mu}(S)-F_{k,\mu}(S')\|_{\max}\le\Lambda\|S-S'\|_{\max}.
\]
The constant $\Lambda$ is independent of the history length. Both the exact and the numerical updates map $\mathcal B_k$ into $\mathcal B_{k+1}$.
\end{enumerate}

\prooftext Section~\ref{sec:I.1} constructs $\mathcal B_k$ from the fixed embeddings, the norm bound for normalization, and the projection matrices. The old cache carries over unchanged into $\mathcal B_{k+1}$. The bounds for the new keys and values and for the final-layer hidden vector each include a margin for writing the vector.

First apply the exact update to two different input records. For each head, \eqref{eq:I.6} bounds the output difference in terms of the maximum changes in its query, keys, and values. Section~\ref{sec:I.2} propagates this bound through the layers to the final hidden vector. Taking the maximum over this bound, the projection errors of the new keys and values, and the differences carried over with the old cache gives $\Lambda$ in part~2. Section~\ref{sec:I.5} shows how to compute this rational constant.

Now fix a rational input record. Section~\ref{sec:I.4} allocates the tolerance $\eta=2^{-q}$ among KV writes, head outputs, and the two normalizations. In each block, the algorithm of Section~\ref{sec:J.5} writes the new KV vectors, scans the cache including the current KV vectors, and performs both residual updates and normalizations. It then returns the full record. Each numerical operation attains its allocated precision by Sections~\ref{sec:J.1}--\ref{sec:J.4}, so the maximum error in the new record is at most $\eta$, and every write stays within its prescribed margin. Section~\ref{sec:J.5} uses the write budget to choose the fixed integer $c_{\rm store}$. The cache scan length and the bit lengths of the input encodings and temporary integers give the time bound in part~1.\hfill$\square$

\subsection{Error over a full run and effective choice of precision}
\label{sec:H.2}
For a finite-window accuracy estimate take a common base precision $q\ge1$ and set $\eta=2^{-q}$. The second recursion below describes an auxiliary evaluation at this fixed budget. On a standard run its argument $1^q$ is replaced at row $i$ by $1^{q_i}$. The same upper estimates apply whenever every $q_i\ge q$, since the local errors are then bounded by the same $\eta$. Start both recursions with the empty cache:
\[
 S_i=F_{i-1,\mu_i}(S_{i-1}),\qquad
 \widetilde S_i=A(i-1,\mu_i,\widetilde S_{i-1},1^q).
\]
Consider first the error during the prompt. Section~\ref{sec:I.3} starts with zero embedding error, takes the maximum over all prompt positions in each layer, and iterates over the fixed number of layers. At EOS, the errors in both the old KV vectors and the final-layer hidden vector are therefore at most $C_{\rm pre}\eta$, where $C_{\rm pre}$ is independent of $N$.

Once feedback begins, write $E_h=\|\widetilde S_{N+h}-S_{N+h}\|_{\max}$. For the same feedback marker, insert $F(\widetilde S)$ between the two outputs. Part~1 of Lemma~\ref{result:lem:H.1} bounds the first distance and part~2 bounds the second:
\begin{equation}
\begin{aligned}
\|A(\widetilde S,1^q)-F(S)\|_{\max}
&\le\|A(\widetilde S,1^q)-F(\widetilde S)\|_{\max}\\
&\quad+\|F(\widetilde S)-F(S)\|_{\max}
\le\eta+\Lambda E_h .
\end{aligned}
\label{eq:H.1}
\end{equation}
Thus $E_0\le C_{\rm pre}\eta$. Each feedback position multiplies the accumulated error by at most $\Lambda$ and adds at most $\eta$. Iterating $h$ times gives
\begin{equation}
 E_h\le\left(\Lambda^h C_{\rm pre}+\sum_{j=0}^{h-1}\Lambda^j\right)\eta
       \le(C_{\rm pre}+h)\Lambda^h\eta .
 \label{eq:H.2}
\end{equation}
Every forward pass counts as one step, including waits, returns, and the handoff. The full record includes the KV vectors actually used in every read and write.

We now choose the precision from the acceptance gap. Choose a rational $C_a\ge\max\{1,\|a\|_2\}$ and set $r_*=\min\{1/4,g/(8C_a)\}$. Whenever the record error is at most $r_*$, the readout error is at most $g/8$. The algorithm computes the following bound and tests the indicated inequalities:
\begin{equation}
 D_H=\frac{(C_{\rm pre}+H)\Lambda^H}{r_*},\qquad q\ge1,\qquad 2^q\ge D_H .
 \label{eq:H.3}
\end{equation}
Since $\Lambda$ is a fixed rational, the $H$-th powers of its numerator and denominator each have only $O_T(H+1)$ bits. Integer multiplication computes the powers. Successive binary shifts and comparisons, starting at $q=1$, then find the least admissible $q$ in time polynomial in $H+1$. With $\eta=2^{-q}$, equation~\eqref{eq:H.2} gives $E_h\le r_*$ for every $h$ in the window.

For the least common base precision satisfying~\eqref{eq:H.3}, the following fractional precisions suffice to attain the finite-window accuracy target. They describe the auxiliary budget; the actual standard schedule $q_i$ may be larger. The head computation adds logarithmic guard bits because it sums over at most $J$ sources (Appendices~\ref{sec:J.3} and~\ref{sec:J.5}).
\begin{equation}
 \begin{aligned}
 q_{\rm store}&=q+O_T(1)=O_T\bigl(H+\log(2+1/g)+1\bigr),\\
 q_{\rm work}&=q_{\rm store}+O_T\bigl(\log(n+H+3)\bigr).
 \end{aligned}\label{eq:H.4}
\end{equation}
When $\Lambda=1$, the sum in \eqref{eq:H.2} equals $h$, and the precision includes the term $\log(C_{\rm pre}+H)$. When $\Lambda>1$, one can also use the geometric sum $(\Lambda^h-1)/(\Lambda-1)$ directly. If $H=0$, only the prefill constant and the gap determine the storage precision, although the number of working guard bits still grows with the prompt length.

\subsection{Bit cost of replaying the standard NoPE update}
\label{sec:H.3}
For a given $H\ge0$, put $J=n+2+H$ and $Q=\max_{i\le J}q_i$. A polynomial-deadline recognizer computes $H=H(n)$ before this replay.
The bit machine starts at BOS with empty caches, uses the actual
$q_i$ at each row, and passes the whole stored output from one feedback
step to the next. At EOS and afterwards it compares the designated
stored coordinate with the fixed rational upper threshold. Every
comparison is exact, including equality at the threshold.

For this fixed NoPE network the hidden and cached coordinates have
bounded integer parts and use at most $Q+c_{\rm store}$ fractional
bits. The bit length of every persistent operand is therefore at
most $C_T(Q+1)$. A monotone polynomial $P_*$ bounding the one-row
cost of Appendix~\ref{sec:J.5} gives
\begin{equation}
 \sum_{i=1}^J \operatorname{Time}(i)
 \le J P_*(J+1,C_T(Q+1),Q+1).
 \label{eq:H.5}
\end{equation}
Here $Q\le a(2J+2)^{k_0}$ for this recognizer. Computing the schedule,
reading old rows, evaluating the arithmetic, and comparing the
outputs all take polynomial time in $J$. The cache occupies
$O_T(J(Q+1))$ bits.

\subsection{Geometric common-mode positional encoding}
\label{sec:H.4}
Appendix~\ref{sec:J.6} extends the full-run argument to any fixed rational network of Section~\ref{sec:2.1} with geometric common-mode positional encoding $-(i-1)\log B\,\mathbf1$, where $B>1$ is a fixed rational. The positional vector grows linearly and is added once at the network input.

That appendix bounds first-layer growth and derives the full-record factor $K_J$, a certified evaluation of $\log B$ with an error bound for each use, and budgets for the integer and fractional parts of stored numbers. Together they give
\begin{equation}
q=O_T\bigl(J\log(J+2)+\log(2+1/g)+1\bigr).\label{eq:H.6}
\end{equation}
Local evaluation and fractional storage require $O_T(\log(J+1)+1)$ additional guard bits. The first-layer KV vectors require $O_T(\log(J+1)+1)$ integer bits. The NoPE prefill constant does not apply to these growing first-layer caches.

For the actual standard run, substitute $q_i$ at row $i$, using $i$ as the position bound in Appendix~\ref{sec:J.6}. Through position $J$, all stored words have $O_T(Q+\log(J+1)+1)$ bits, where $Q=\max_{i\le J}q_i$. The bit costs for evaluating $\log B$, computing a row and scanning the cache in Appendices~\ref{sec:J.5}--\ref{sec:J.6} are polynomial in $J$ and $Q$. Since $Q\le a(2J+2)^{k_0}$, a bit machine can execute the entire run in time polynomial in $J$.

\subsection{Polynomial-time recognition with the standard rule}
\label{sec:H.standard}
For any fixed decoder the direct replay in Appendices~\ref{sec:H.3}--\ref{sec:H.4} decides acceptance through a polynomial deadline in polynomial bit time. For the converse take a deterministic Turing decider with a polynomial upper bound $p_M(n)$ on its transitions, using an integer polynomial majorant if necessary. Use the decoder constructed for this machine and the fixed precision schedule of Appendix~\ref{sec:K.run}. In the geometric case the handoff is at EOS, so take $H(n)=p_M(n)$. In the NoPE case take $H(n)=C(n+1)^9+p_M(n)$, with the effective integer loading bound of Appendix~\ref{sec:G.5}. These deadlines are polynomial-time computable. The handoff itself is observed, and each subsequent feedback pass takes one target transition. The invariant of Appendix~\ref{sec:K.run} gives the fixed separation on all the required observations. This gives the deadlines used in the proofs of Theorems~\ref{result:thm:2} and~\ref{result:thm:nope-P}.

\section{Error propagation and numerical precision for a decoder without positional encoding}
\label{sec:I}
Consider the standard finite NoPE update of Appendix~\ref{sec:J}. Its record contains the latest stored output and every cached key and value. The reference formulas give a map on a record with the same shape. This appendix bounds the change in that map when its inputs vary and the error made when a finite update evaluates it. Both estimates are needed because feedback and attention reuse previously stored values.

We first use the fixed network parameters to bound the norms of the hidden vectors, queries, keys, and values. These bounds determine how errors propagate. Suppose the error in the previous record is at most $E$. Even an exact evaluation of the next step propagates part of this error, contributing at most $\Lambda E$, where $\Lambda$ depends only on the network parameters. Given a tolerance $\eta$ for the new error at this step, we determine how accurately the simulator must write keys and values, evaluate attention, and perform layer normalization. Under these tolerances the error in the next record is at most $\Lambda E+\eta$.

The computation on the original prompt determines the initial error for feedback. We show that after the end-of-sequence token EOS has been processed, the record error is at most $C_{\rm pre}\eta$, where $C_{\rm pre}$ is independent of the prompt length. This provides the initial error bound for the first feedback step. Appendix~\ref{sec:J.6} gives the corresponding estimates for geometric common-mode positional encoding.

\subsection{Norms and a uniformly bounded domain}
\label{sec:I.1}
We use the Euclidean norm for each vector and compare two records by the maximum Euclidean distance over all positions, layers, heads, and KV entries. Let $\mathcal A_\ell$ be the set of heads in layer $\ell$, for $\ell=1,\dots,L$. From the fixed matrices we obtain rational upper bounds $a_Q,a_K,a_V$ for the spectral norms of the projections, upper bounds $b_Q,b_K,b_V$ for the bias norms (suppressing layer and head indices), and the following bounds and head scale:
\[
 o_\ell\ge\|W_{O,\ell}\|_2,\quad w_{1,\ell}\ge\|W_{1,\ell}\|_2,\quad
 w_{2,\ell}\ge\|W_{2,\ell}\|_2,\qquad \sigma_a=1/\sqrt{d_a}.
\]
Throughout, the combined error of a normalization and the storage of its output is at most one. Normalization gives
\begin{equation}
\|\operatorname{LN}_\varepsilon(x)\|_2^2
=\frac{\|x-\operatorname{mean}(x)\mathbf1\|_2^2}{\|x-\operatorname{mean}(x)\mathbf1\|_2^2/d+\varepsilon}\le d.\label{eq:I.1}
\end{equation}
Raw-token positions start from bounded embeddings. Feedback positions and higher-layer blocks start from previously normalized outputs. Choose a common rational radius $R_{\rm LN}\ge\sqrt d+1$ for the final-layer hidden vector and each higher-layer block input, then choose $R_0\ge\max\{\max_t\|\operatorname{Emb}(t)\|_2+1,R_{\rm LN}\}$ for the first block input. Any previous hidden vector in the record domain can then serve as the next feedback input. Write $R=R_{\ell-1}$, with $R_{\ell-1}=R_{\rm LN}$ for $\ell>1$. Allowing a storage margin of one for each current key and value, define
\begin{equation}
\begin{aligned}
Q&=a_QR+b_Q,&K&=a_KR+b_K+1,&V&=a_VR+b_V+1,\\
f_\ell&=(1+w_{2,\ell}w_{1,\ell})/\varepsilon.
\end{aligned}\label{eq:I.2}
\end{equation}
The exact query has norm at most $Q$, and the cached keys and values have norms at most $K,V$, respectively. Using the same radius for every past position of the same type gives $\mathcal B_k$ as a product of these balls. For any $S\in\mathcal B_k$, an exact head output has norm at most $V$ because it is a convex combination of the values read. The algorithm in Section~\ref{sec:J.3} uses nonnegative rational weights and normalizes them exactly, so its head output satisfies the same bound before rounding. Reserving a fixed margin for head-output rounding, we bound the remaining intermediate quantities in each layer successively through its fixed affine maps, residual additions, ReLU, and normalizations.

The old cache is copied, the new keys and values lie within the projection bounds above, and the last normalization returns the hidden vector to its prescribed range. Every update within the specified local margins thus maps $\mathcal B_k$ into $\mathcal B_{k+1}$. Section~\ref{sec:I.4} derives finer operation budgets from these ranges and checks that they respect the margins. This allows Lemma~\ref{result:lem:H.1} to apply the same comparison at every position.

\subsection{Finite-difference stability and the full-record bound}
\label{sec:I.2}
\paragraph{Error propagation through the two normalizations.} Let $\Pi_0=I-\mathbf1\mathbf1^\top/d$, $u=\Pi_0x$, and $\sigma=(\|u\|_2^2/d+\varepsilon)^{1/2}$. Differentiation along $x+tv$ gives $u'(0)=\Pi_0v$ and $\sigma'(0)=u^\top v/(d\sigma)$, since $\Pi_0u=u$. Applying the quotient rule to $u/\sigma$ gives
\begin{equation}
\begin{aligned}
D\operatorname{LN}_\varepsilon(x)&=\frac{\Pi_0}{\sigma}-\frac{uu^\top}{d\sigma^3},\\
D\operatorname{LN}_\varepsilon(x)v&=\frac{\Pi_0v}{\sigma}-\frac{u(u^\top v)}{d\sigma^3},\\
\|D\operatorname{LN}_\varepsilon(x)\|_{2\to2}&\le\varepsilon^{-1/2}.
\end{aligned}\label{eq:I.3}
\end{equation}
The derivative is zero in the common-mode direction. On the orthogonal complement of the span of $\mathbf1,u$, it acts by multiplication by $1/\sigma$. When $u\ne0$, the factor along $u$ is $\varepsilon/\sigma^3$, since $\|u\|_2^2=d(\sigma^2-\varepsilon)$. These three mutually orthogonal components give the stated norm bound. When $u=0$, the derivative is simply $\Pi_0/\sqrt\varepsilon$. Integration along the segment joining $x,x'$ gives
\begin{equation}
\|\operatorname{LN}_\varepsilon(x')-\operatorname{LN}_\varepsilon(x)\|_2
\le\varepsilon^{-1/2}\|x'-x\|_2.\label{eq:I.4}
\end{equation}
Apply this estimate after the attention residual. ReLU and the FFN residual then amplify the error by at most $1+w_{2,\ell}w_{1,\ell}$. Applying the normalization bound once more yields the factor $f_\ell$ in \eqref{eq:I.2}.

\paragraph{Effect of the query, keys, and values on a head output.} If $\alpha=\operatorname{softmax}(s)$, the componentwise formula for its derivative in direction $z$ is $\alpha_j(z_j-\sum_r\alpha_rz_r)$. Summing absolute values gives at most $2\|z\|_\infty$ because $\alpha$ is nonnegative and sums to one. Integration along the segment joining two score vectors gives
\begin{equation}
\|\operatorname{softmax}(s)-\operatorname{softmax}(s')\|_1
\le2\|s-s'\|_\infty.\label{eq:I.5}
\end{equation}
Suppose the query, key, and value norms of two inputs to a head are bounded by $Q,K,V$, respectively, and their maximum differences are $\delta_q,\delta_k,\delta_v$. Expanding the difference of dot products as $(q-q')^\top k_j+q'^\top(k_j-k'_j)$ bounds the maximum difference of scaled scores by $\sigma_a(K\delta_q+Q\delta_k)$. Replacing the values first and then the weights gives
\begin{equation}
\begin{aligned}
\|o-o'\|_2
&=\left\|\sum_j\alpha_jv_j-\sum_j\alpha'_jv'_j\right\|_2\\
&\le\left\|\sum_j\alpha_j(v_j-v'_j)\right\|_2
+\left\|\sum_j(\alpha_j-\alpha'_j)v'_j\right\|_2\\
&\le\delta_v+V\|\alpha-\alpha'\|_1\\
&\le\delta_v+2V\sigma_a(K\delta_q+Q\delta_k).
\end{aligned}\label{eq:I.6}
\end{equation}

\paragraph{From layerwise bounds to the full record.} Suppose the initial records differ by at most $E$. The difference in each old cache entry remains at most $E$. If the hidden inputs to the current block differ by at most $cE$, the projected queries, keys, and values differ by at most $a_QcE,a_KcE,a_VcE$, respectively. Taking the maximum over old sources and the current source in \eqref{eq:I.6} gives the head bound $z_{\ell a}(c)E$ below. Concatenating the heads combines these bounds by the square root of the sum of their squares. The output projection, residual updates, and two normalizations then give the bound $c_\ell E$ for the next hidden vectors. Starting from $c_0=1$, compute
\begin{equation}
\begin{aligned}
z_{\ell a}(c)&=\max\{1,a_Vc\}+2V\sigma_a\bigl(Ka_Qc+Q\max\{1,a_Kc\}\bigr),\\
c_\ell&=f_\ell\left[c_{\ell-1}+o_\ell\left(\sum_{a\in\mathcal A_\ell}z_{\ell a}(c_{\ell-1})^2\right)^{1/2}\right].
\end{aligned}\label{eq:I.7}
\end{equation}
The returned record contains the final-layer hidden vector, the new KV vectors, and the old KV vectors copied unchanged. Choose a rational constant covering all three:
\begin{equation}
\mathbb Q\ni\Lambda\ge\max\left\{1,c_L,\max_{\ell,a}a_{K,\ell a}c_{\ell-1},\max_{\ell,a}a_{V,\ell a}c_{\ell-1}\right\}.\label{eq:I.8}
\end{equation}
This bounds the difference between the exact updates of two inputs in Appendix~H.1. The number of sources affects only how many entries are compared. The constant in \eqref{eq:I.5} and the maximum-norm estimate above hold for every history length.

For the geometric input head of Appendix~\ref{sec:B.standard-run}, the query is constant and the value projection takes paired differences. Thus the positional contribution to each value is zero. The raw embeddings and all stored hidden vectors have bounded norm before the positional vector is added. On reachable records the old and new values therefore have a common bound $V$, with a margin for the coordinatewise write. In~\eqref{eq:I.6} the term $K\delta_q$ vanishes. The resulting bound $\delta_v+2V\sigma_a Q\delta_k$ is independent of the position, even though the norms of the old keys can grow. All subsequent blocks have bounded inputs and fixed parameters. Applying~\eqref{eq:I.4} and the argument of~\eqref{eq:I.7}--\eqref{eq:I.8} gives a row-independent Lipschitz bound for this particular decoder on the corresponding record domains. The bound also applies when two records share every old cache entry and their bounded last hidden vectors differ.

\subsection{Layer dependencies in the raw prompt and a length-independent prefill constant}
\label{sec:I.3}
Each prompt position starts from its own exact embedding. Although the bit machine processes positions sequentially, the proof can first compare the first-layer outputs at all prompt positions, then the second-layer outputs, and so on. Indeed, every key or value read at position $i$ in layer $\ell$ comes from the layer-$\ell-1$ hidden vector at some position $j\le i$. Write $u_\ell$ for the maximum hidden-vector error over all raw-token positions in layer $\ell$. Then $u_0=0$.

Fix a position $i$. Between the numerical block and the true block, insert an intermediate exact block that takes the numerical input and old cache, projects the current position exactly, and computes attention exactly. Given these identical inputs, the numerical block differs from the intermediate block by at most $\eta$ in each of its hidden output and its new KV vectors, by the joint block estimate in the next section. Now compare the intermediate block with the true block. Their queries differ by at most $a_Qu_{\ell-1}$. For $j<i$, the old keys and values differ by at most $a_Ku_{\ell-1}+\eta$ and $a_Vu_{\ell-1}+\eta$, respectively, where $\eta$ covers the error at the time of writing. For $j=i$, the intermediate block computes the current projection exactly, so the same two bounds apply.

Substituting the three bounds into \eqref{eq:I.6} gives a difference of at most $D_{\ell a}u_{\ell-1}+G_{\ell a}\eta$ for each head. Concatenate the heads, propagate the result through the residual updates and normalizations, and add $\eta$ for the numerical evaluation of this block. We obtain $u_\ell\le A_\ell u_{\ell-1}+B_\ell\eta$, where
\begin{equation}
\begin{aligned}
D_{\ell a}&=a_V+2V\sigma_a(Ka_Q+Qa_K),&G_{\ell a}&=1+2V\sigma_aQ,\\
A_\ell&=f_\ell\left[1+o_\ell\left(\sum_aD_{\ell a}^2\right)^{1/2}\right],&
B_\ell&=1+f_\ell o_\ell\left(\sum_aG_{\ell a}^2\right)^{1/2}.
\end{aligned}\label{eq:I.9}
\end{equation}
Starting from $v_0=0$, iterate $v_\ell=A_\ell v_{\ell-1}+B_\ell$. Then $u_\ell\le v_\ell\eta$. The cached keys and values in each layer each incur one further write error. Hence the full-record error at EOS is at most $C_{\rm pre}\eta$, with
\[
 C_{\mathrm{pre}}=\max\left\{1,v_L,\max_{\ell,a}(a_{K,\ell a}v_{\ell-1}+1),\max_{\ell,a}(a_{V,\ell a}v_{\ell-1}+1)\right\}.
\]
This recurrence runs over only the fixed number $L$ of layers. The feedback analysis in Appendix~H.2 starts from this error bound, which is independent of the prompt length.

\subsection{Contribution of new key and value write errors to the full record}
\label{sec:I.4}
At position $i$ in layer $\ell$, head $a$ computes the query $q_i$, key $k_i$, and value $v_i$ from the current hidden vector $h$. The simulator writes the new key and value to the cache before the head reads positions $1,\ldots,i$. A single rounding operation therefore affects two outputs. The cache retains the rounded vectors for future positions, and the head immediately reads them in the same pass to compute the hidden vector for the next layer. Fix the same $h$ and old cache, and compare the simulator with the exact block operation by operation.

\paragraph{Attention after writing the current key and value.}
Rational projection gives $q_i,k_i,v_i$ exactly. At the layer's vector tolerance $\zeta_\ell$, round $k_i,v_i$ to $\widehat k_i,\widehat v_i$ and append them to the cache. The new key and value each have error at most $\zeta_\ell$, and the old cache is preserved. This gives the error bound for the block's \emph{cache output}.

Compare two exact evaluations of the same head, one using $k_i,v_i$ and the other using the newly stored $\widehat k_i,\widehat v_i$. They share the same query $q_i$ and identical keys and values at all earlier positions. Changing the current value directly changes the weighted sum by at most $\zeta_\ell$. Changing the current key changes only the current source's score, but normalization can then change every source's weight. Applying \eqref{eq:I.6} with $\delta_q=0$ and $\delta_k,\delta_v\le\zeta_\ell$ gives
\begin{equation}
 \|o_a^{\rm cache}-o_a^{\rm exact}\|_2
 \le \zeta_\ell+2V\sigma_a Q\,\zeta_\ell
 =G_{\ell a}\zeta_\ell .
 \label{eq:I.10}
\end{equation}
Here $o_a^{\rm cache}$ is the exact attention output on the cache as written. The simulator must also compute the scaled scores and their exponentials on this cache, normalize the weights, and round the head output. Assigning a further tolerance of $\zeta_\ell$ to the algorithm in Section~\ref{sec:J.3} accounts for both the effect of the cache write on the current read and the evaluation error of the head itself.

\paragraph{Combining errors that affect the same hidden output.}
The head outputs are concatenated along their coordinates. Thus the concatenated error from \eqref{eq:I.10} is at most $(\sum_a G_{\ell a}^2)^{1/2}\zeta_\ell$. The separate errors from evaluating the heads combine to at most $\sqrt{h_\ell}\,\zeta_\ell$, where $h_\ell=|\mathcal A_\ell|$. Both terms propagate through the output projection and the computations following the residual addition, acquiring a factor of $o_\ell f_\ell$ by Section~\ref{sec:I.2}.

Each of the two normalizations and the final storage of the hidden vector receives a budget of $\zeta_\ell$. The first normalization error passes through the feed-forward residual and the second normalization, so its contribution at the block output is at most $\varepsilon^{-1/2}(1+w_{2,\ell}w_{1,\ell})\zeta_\ell$. The second normalization and final storage contribute at most $2\zeta_\ell$ together. Rational affine maps, residual additions, and ReLU are evaluated exactly. Adding these contributions to the \emph{same hidden output} gives an error of at most $(M_\ell-1)\zeta_\ell$, with $M_\ell$ defined below. The write errors for the new key and value are each at most $\zeta_\ell$. They occupy different entries of the record from the hidden output, so the record norm takes the maximum of their errors. To bring both the hidden output and the new KV vectors within tolerance $\xi$, take
\begin{equation}
\begin{aligned}
 M_\ell&=3+f_\ell o_\ell
    \left(\sqrt{\textstyle\sum_aG_{\ell a}^2}+\sqrt{h_\ell}\right)
    +\varepsilon^{-1/2}(1+w_{2,\ell}w_{1,\ell}),\\
 \zeta_\ell&=\xi/M_\ell .
\end{aligned}\label{eq:I.11}
\end{equation}
The hidden vector and the new KV vectors returned by the block now all have error at most $\xi$. This is the same-input estimate used in the prefill induction of Section~\ref{sec:I.3}.

\paragraph{Combining the layers within a single position.}
Lemma~\ref{result:lem:H.1} requires an error of at most $\eta=2^{-q}$ for the full position. Starting from the same position input, the first layer has hidden-input error $e_0=0$. In layer $\ell$, first compare the numerical and exact blocks on the numerical input. Their hidden outputs differ by at most $\xi$, as just shown. Next replace the input to this exact block by the true layer input, keeping the old cache fixed. By \eqref{eq:I.9} the incoming hidden difference $e_{\ell-1}$ is amplified by at most $A_\ell$. Thus
\[
 e_\ell\le A_\ell e_{\ell-1}+\xi,\qquad
 r_0=0,\quad r_\ell=A_\ell r_{\ell-1}+1,\quad e_\ell\le r_\ell\xi .
\]
In layer $\ell$ the new key likewise has error at most $a_{K,\ell a}e_{\ell-1}+\xi$, and the new value has error at most $a_{V,\ell a}e_{\ell-1}+\xi$. The final-layer hidden vector and the new KV vectors from every layer are returned together, while the cache before position $i$ is copied in full. Taking the maximum over these record entries determines the block tolerance:
\[
 C_{\rm ev}=\max\left\{1,r_L,\max_{\ell,a}(a_{K,\ell a}r_{\ell-1}+1),
                   \max_{\ell,a}(a_{V,\ell a}r_{\ell-1}+1)\right\},\qquad
 \xi=\eta/C_{\rm ev}.
\]
The error in the full record is therefore at most $\eta$. Before execution, Section~\ref{sec:I.5} replaces the constants by rational upper bounds. Section~\ref{sec:J.5} uses them to allocate precision to cache writes, head evaluations, and normalizations. Since $q\ge1,C_{\rm ev}\ge1,M_\ell\ge3$, we have $\zeta_\ell\le1/6$. The combined error of a normalization and the adjacent storage operation is less than one, within the margin reserved in Section~\ref{sec:I.1}.

\subsection{Computing rational constants from the network matrices}
\label{sec:I.5}
Before running the simulator, replace the analytic bounds by integer or rational upper bounds. Bound each matrix or vector norm by the sum of the absolute values of its entries, and bound $\sqrt d$ by an integer. The head scale satisfies $\sigma_a\le1$. The Euclidean norm of a vector of head coefficients is at most the sum of their absolute values, and $\varepsilon^{-1/2}\le\max\{1,\varepsilon^{-1}\}$. Substituting these bounds into \eqref{eq:I.7}--\eqref{eq:I.11} and bounding the quantities successively layer by layer leaves only finitely many rational additions, multiplications, and maxima. Increasing any upper bound can only tighten the tolerances allocated to the underlying operations.

The simulator supplies $\Lambda,C_{\rm pre}$ to Appendix~H.2 to control the errors from the old record and the prompt. It supplies $C_{\rm ev},M_\ell$ and the radii of the various vector types to Appendix~J.5 to choose the precision for each evaluation and bound the storage bit lengths. All these constants are determined once for the fixed network.

\section{Finite evaluation of one position and its bit cost}
\label{sec:J}
The standard finite-precision rule used in Appendix~\ref{sec:H.standard} applies to all fixed rational networks with the architecture of Section~\ref{sec:2.1}. Each recognizer fixes two positive integers $a,k_0$ before receiving an input. For a prompt containing $n$ input bits, the base precision at absolute position $i\ge1$ is $q_i=a(n+i+2)^{k_0}$. Start at BOS with an empty cache. At row $i$, apply the algorithm of Appendix~\ref{sec:J.5} with base precision $q_i$, including the geometric PE operations of Appendix~\ref{sec:J.6} when applicable. Use $i$ as the position bound for this call. Fix one deterministic implementation of the effective bounds in Appendices~\ref{sec:I}--\ref{sec:J} for all networks, using the indicated endpoint and the first integer precision or truncation order meeting each prescribed sufficient bound.

On row $i=k+1$ the update reads a finite record $S$, the raw token or feedback mode $\mu$, and the unary base precision $1^q$. At feedback it takes the full stored output as input. The new keys and values participate in the current read, and earlier cache entries retain their original encodings. On the same incoming record, $F_{k,\mu}(S)$ denotes the value of the reference formulas. With $q=q_i$, the update stores each new key, value and final-layer vector within Euclidean distance $2^{-q_i}$ of its reference value.

We first consider a fixed decoder without positional encoding. Assume the vectors in $S$ satisfy the norm bounds in Appendix~\ref{sec:I.1}, so that $S\in\mathcal B_k$. We give rational algorithms for rounding, approximating exponentials, evaluating attention, and performing layer normalization. Section~\ref{sec:J.5} combines them into a complete update at one position. At the specified tolerance, the number of bit operations is polynomial in the number of positions $k+1$, the precision parameter $q$, and the maximum bit length of the input rationals. Section~\ref{sec:J.6} describes the changes in precision and storage required for geometric common-mode positional encoding.

\subsection{Finite encodings and rounding}
\label{sec:J.1}
The bit machine represents every rational on its tape by a signed numerator and a positive denominator. It uses the exact rational encodings of the matrices, biases, and raw-token embeddings. It performs addition and subtraction, shift-and-add multiplication, long division with remainder, and comparisons by cross-multiplication on finite strings of bits. For example, if $b$ bounds the bit lengths of the operands, intermediate integers, and result, ordinary bitwise multiplication and division take $O(b^2)$ steps. Below we also account for cache scans, temporary integers, and copying.

Projections and rational affine operations can return exact rational values. To write to a fixed binary grid, apply the following rule coordinatewise:
\begin{equation}
\operatorname{Round}_s(x)=2^{-s}\lfloor2^sx\rfloor,\qquad
|\operatorname{Round}_s(x)-x|<2^{-s}.\label{eq:J.1}
\end{equation}
Writing a vector of dimension $d'$ incurs Euclidean error at most $\sqrt{d'}\,2^{-s}$. On a rational input the sign test evaluates ReLU exactly. Its global $1$-Lipschitz bound applies even when the numerical and exact trajectories give different signs. The rational algorithms below approximate the head score scale, the exponentials, and the positive square root used in normalization. The final rounding of an output also uses \eqref{eq:J.1}.

\subsection{Truncating the exponential, bounding the remainder, and temporary bit lengths}
\label{sec:J.2}
A head first subtracts the maximum from its rational scores, so the exponential routine receives a rational argument $x\le0$. Given $b\ge1$, the routine must return a nonnegative rational $\widehat e_b$ satisfying $|\widehat e_b-e^x|\le2^{-b}$.
\begin{enumerate}[label=(\arabic*)]
 \item If $x=0$, return the exact value $1$. If $x<-b$, return $0$, since $e^{-b}<2^{-b}$.
 \item In the remaining case $-b\le x<0$, set $R=6b+3$, compute $P_R(x)=\sum_{j=0}^{R-1}x^j/j!$ exactly, and clip the result to $[0,1]$.
\end{enumerate}
In the second case, the Taylor remainder is at most $b^R/R!$. Using $\log(R!)\ge\int_1^R\log t\,dt=R\log R-R+1$, $e<3$, and $R\ge6b$ gives
\begin{equation}
|e^x-P_R(x)|\le(eb/R)^R\le2^{-R}\le2^{-b}.\label{eq:J.2}
\end{equation}
Since the true value lies in $[0,1]$, clipping preserves the error bound. The input $b$ determines the number of terms in advance, so the routine returns after evaluating a finite sum.

Write $x=u/v$ and suppose that the numerator and denominator each have bit length at most $\lambda$. Accumulate the terms over the common denominator
\begin{equation}
D=v^{R-1}(R-1)!,\qquad
\operatorname{bits}(D)=O\bigl(R\lambda+R\log(R+1)\bigr).\label{eq:J.3}
\end{equation}
The integer numerator of term $j$ is $u^jv^{R-1-j}(R-1)!/j!$, and its bit length obeys the same upper bound as that of $D$. Adding $R$ terms costs at most $O(\log R)$ additional bits. The time for integer multiplication, summation, comparison, and clipping is polynomial in $\lambda+1,b+1$. Appendix~J.3 determines the precision $b$ requested by each head.

\subsection{A joint local budget for softmax, head scaling, and attention}
\label{sec:J.3}
The simulator has a query $q_i$, the key and value $(k_j,v_j)$ of each source, and a vector tolerance $\tau$ for the head. It divides this tolerance among three operations: computing scaled scores, approximating the exponential weights by rationals, and rounding the weighted vector before the output projection.

Compute the rational dot products $q_i^\top k_j$ exactly and take a rational $D_0\ge\max_j|q_i^\top k_j|$. For a per-score tolerance $\lambda_s$, use Section~\ref{sec:J.4} to compute a rational scale $\widehat\gamma$ satisfying
\[
 |\widehat\gamma-1/\sqrt{d_h}|\le\lambda_s/\max\{1,D_0\}.
\]
Each resulting score $\widehat s_j=\widehat\gamma q_i^\top k_j$ differs by at most $\lambda_s$ from the exact score on these inputs. By \eqref{eq:I.5} this changes the weighted vector by at most $2V\lambda_s$, where $V$ bounds the value norms of this head.

Find the maximum $M$ of the rational scores. For every source, form $x_j=\widehat s_j-M$ and call the routine in Section~\ref{sec:J.2}. Write $e_j=e^{x_j}$, let $\widehat e_j$ denote the returned value, and put $Z=\sum_j e_j$, $\widehat Z=\sum_j\widehat e_j$, and $\Delta=\sum_j|\widehat e_j-e_j|\le m2^{-b}$, where $m=k+1$ counts the current source as well. Subtracting a common constant preserves the softmax weights. At least one source has $x_j=0$ and returns exactly one, so $Z,\widehat Z\ge1$. Thus
\begin{equation}
\begin{aligned}
\sum_j\left|\frac{\widehat e_j}{\widehat Z}-\frac{e_j}{Z}\right|
&\le\sum_j\widehat e_j\left|\frac1{\widehat Z}-\frac1Z\right|
+\frac1Z\sum_j|\widehat e_j-e_j|\\
&=\frac{|Z-\widehat Z|+\Delta}{Z}\le2\Delta\le2m2^{-b}.
\end{aligned}\label{eq:J.4}
\end{equation}
Multiplying the weight error by the value norm bound gives a second contribution of at most $2Vm2^{-b}$ to the head output error. The algorithm forms the rational vector
\begin{equation}
\widehat o=\frac{\sum_j\widehat e_jv_j}{\widehat Z}\label{eq:J.5}
\end{equation}
and rounds each coordinate once, after summation and division. For $0<\tau\le1$, choose
\begin{equation}
\lambda_s\le\frac{\tau}{8\max\{1,V\}},\qquad
2^{-b}\le\frac{\tau}{8m\max\{1,V\}},\qquad
\text{final rounding error}\le\tau/2.\label{eq:J.6}
\end{equation}
The three contributions sum to at most $\tau$. The simulator chooses $b$ by comparing successively smaller binary units against the right-hand side in \eqref{eq:J.6} using rational arithmetic. Since the NoPE value range is fixed, $b=\log_2(1/\tau)+O_T(\log(m+1)+1)$. Scanning more sources increases the operation count and the number of guard bits per exponential. The amplification bound between two exact head evaluations still follows from \eqref{eq:I.6}.

\subsection{Square-root bisection, division, and normalization}
\label{sec:J.4}
Normalization receives the rational residual vector $x$ from the preceding step. Compute the centered vector $u=x-\operatorname{mean}(x)\mathbf1$ and the rational $A=\|u\|_2^2/d+\varepsilon$ exactly. Since $A\ge\varepsilon>0$, the fixed range gives rational endpoints $0<L<U$ with $L^2\le\varepsilon$ and $A\le U^2$. They can be found by comparing squares of integer powers of two.

Maintain an interval containing $\sqrt A$. At each midpoint $z$, compare $z^2$ with $A$ by integer cross-multiplication and retain the half containing the root. Equality gives the exact root immediately. A final interval of width at most $\delta$ requires at most
\begin{equation}
t=\max\left\{0,\left\lceil\log_2\frac{U-L}{\delta}\right\rceil\right\}\label{eq:J.7}
\end{equation}
bisections. The stopping rule compares the current rational width with $\delta$. The final upper endpoint $\widehat\sigma$ satisfies $\widehat\sigma\ge\sqrt A\ge L$ and $\widehat\sigma-\sqrt A\le\delta$. For a known upper bound $U_u\ge\|u\|_2$ we have
\begin{equation}
\left\|\frac u{\widehat\sigma}-\frac u{\sqrt A}\right\|_2
=\frac{\|u\|_2|\widehat\sigma-\sqrt A|}{\widehat\sigma\sqrt A}
\le\frac{U_u\delta}{L^2}.\label{eq:J.8}
\end{equation}
Thus, for a normalized-vector tolerance $\tau$, choose $\delta\le\tau L^2/(2\max\{1,U_u\})$ and round $u/\widehat\sigma$ with the remaining budget of $\tau/2$ before returning it. On the fixed NoPE range this takes only $O_T(\log(1/\tau)+1)$ bisections. The endpoints have representations with denominator at most the initial fixed common denominator times $2^t$. The bit costs of each square comparison and the final division are polynomial in the input bit length and the requested precision.

We use the same bisection for the head scale. Here the radicand is the positive integer $A=d_h$, and the endpoints $L=1$ and $U=d_h+1$ bracket $\sqrt{d_h}$. Since $\widehat\sigma,\sqrt{d_h}\ge L$, the reciprocal error is at most $\delta/L^2$. The precision requested in Appendix~J.3 therefore determines a sufficient $\delta$, and the routine returns $1/\widehat\sigma$. This computation acts on rational data accessible to the bit machine. Lemma~\ref{result:lem:E.root-lower} gives the loader's internal interface for a one-sided square-root approximation of an analog coordinate.

\subsection{The sequential update at one position, its error, and its bit cost}
\label{sec:J.5}
On input $(k,\mu,S,1^q)$, the simulator sets $\eta=2^{-q}$ and uses Section~\ref{sec:I.4} to choose $\xi=\eta/C_{\rm ev}$ and $\zeta_\ell=\xi/M_\ell$. In raw-token mode it sets the block input $h$ to the embedding $\operatorname{emb}(\mu)$. In feedback mode it takes the latest final-layer hidden vector from $S$. It then carries out the following steps layer by layer.
\begin{enumerate}[label=(\arabic*)]
 \item Save the input $h$ for this layer. Each head uses it to compute $q_i=W_Qh+b_Q$, $k_i=W_Kh+b_K$, and $v_i=W_Vh+b_V$ exactly. Round the current $k_i,v_i$ according to \eqref{eq:J.1} and write them to this head's cache with vector errors at most $\zeta_\ell$ each.
 \item Each head reads sources $1,\ldots,k+1$ in order, including the current key and value just written. Use Section~\ref{sec:J.3} to compute a head output $\widehat o_a$ to accuracy $\zeta_\ell$. Store the result before proceeding to the next head.
 \item Once all heads have finished, use the output projection, both residual updates, ReLU, and the normalization algorithm of Section~\ref{sec:J.4} to compute
\begin{equation}
\begin{aligned}
r_1&=h+W_O\operatorname{Concat}_a(\widehat o_a),\\
t&=\operatorname{LNApprox}(r_1),\\
r_2&=t+W_2\rho(W_1t+b_1)+b_2,\\
h_{\mathrm{next}}&=\operatorname{LNApprox}(r_2).
\end{aligned}\label{eq:J.9}
\end{equation}
 Any unspecified bias is zero. Rational affine maps, residual additions, and ReLU are evaluated exactly. The normalization budget covers numerical root finding and output rounding. Pass $h_{\rm next}$ to the next block and retain the KV vectors appended by each head.
 \item After the fixed number of layers, return the old KV vectors, the KV vectors added in this pass, and the new final-layer hidden vector. Release the temporary storage for the scores, head outputs, and FFN computations.
\end{enumerate}
Given the same block input and old cache, the writes, head evaluations, and two normalizations above yield errors of at most $\xi$ in both the hidden output and the new KV vectors, by \eqref{eq:I.11}. Applying the recurrence of Section~\ref{sec:I.4} across the layers bounds the maximum difference between the full output record and $F_{k,\mu}(S)$ by $\eta$. The block estimate also gives the local bound used in the prefill induction of Section~\ref{sec:I.3}.

\paragraph{The grid passed to the next call.} Let $d_*$ be the largest dimension of a persistent vector. Choose a fixed integer $c_{\rm store}\ge0$ such that
\[
 2^{c_{\rm store}}\ge2\sqrt{d_*}\,C_{\rm ev}\max_\ell M_\ell .
\]
Write each new persistent coordinate with $q+c_{\rm store}$ fractional bits. By \eqref{eq:J.1} the rounding error of the corresponding vector is at most $\zeta_\ell/2$. Its fixed range bounds the number of integer bits. Old KV vectors retain their encodings, and the time spent reading or copying them is charged at their original bit lengths.

\paragraph{Uniform choices at a row.}
The scale used by~\eqref{eq:J.1} is shared by all coordinates of a stored vector. At row $i$ use a single persistent grid for every new key, value and final output, taking the largest guard requirement over all heads and layers. For NoPE use $q_i+c_{\rm store}$ fractional bits as above. For geometric PE compute rational upper bounds $C_{\rm ev}(i),M_\ell(i)\ge1$ using the radii and allocations of Appendix~\ref{sec:J.6} at row $i$. Use $q_i+g_i$ fractional bits, where $g_i$ is the least nonnegative integer satisfying $2^{g_i}\ge4d_* C_{\rm ev}(i)\max_\ell M_\ell(i)$. The factor four accommodates the half budget reserved for PE. These finitely many bounds grow polynomially in $i+1$, so $g_i=O_T(\log(i+1)+1)$. Old rows are read on their original grids. In particular, two heads in the same block with identical key and value projections store identical key and value vectors even if their query projections differ. For each normalization compute one rational upper endpoint of the square root as in Appendix~\ref{sec:J.4}, divide every centered coordinate by this same number, then round coordinates separately. For the last normalization use the persistent grid for this output rounding. Equal coordinates consequently have equal stored encodings. For opposite exact inputs to the final coordinate rounding, the two rounded values sum to zero or to minus one grid unit.

The parameter $q_i=a(n+i+2)^{k_0}$ controls the full-record accuracy of a row. The supplied prompt length $n$ and the current row $i$ determine this parameter. Use the effective rational bounds of Appendix~\ref{sec:I.5} and the geometric bounds of Appendix~\ref{sec:J.6} when applicable. Fix the guards once as effective functions of these bounds, taking the least integer number of fractional bits satisfying each prescribed dyadic tolerance. Bounds used by several heads for their persistent writes are combined as above. Affine maps and ReLU act on the rational operands in~\eqref{eq:J.9}. The evaluator takes no control-state labels, decoded stack symbols or target stopping time as inputs.

\paragraph{Bit cost of a call.} Suppose the numerators and denominators of input numbers each have bit length at most $b_{\rm in}$. Projections and dot products in fixed dimension increase bit length by at most a fixed factor. A head scans $m=k+1$ sources and requests $b=q+O_T(\log(m+1)+1)$ bits of precision for the exponential. Equation~\eqref{eq:J.3} bounds the bit lengths of each Taylor sum and its intermediate integers. In computing the numerator and denominator in \eqref{eq:J.5}, even taking the product of the individual denominators as a common denominator costs at most the sum of their bit lengths. The scaled numerators still have polynomial bit length, and summing them adds at most $O(\log(m+1))$ bits. Round the output when the head finishes. Section~\ref{sec:J.4} bounds the rational endpoints and the number of bisections for both normalizations.

The layer count, head count, and vector dimensions are fixed. Accounting for temporary integer arithmetic, each sequential read and write, and each tape-head scan gives a single polynomial $P(k+1,b_{\rm in}+1,q+1)$ bounding the total bit time of a position update. In the run from an empty cache in Appendix~H.3, each newly stored coordinate satisfies the output bit-length bound above. We can therefore use this $P$ in the cost sum over the full observation window.

\subsection{Numerical budgets for geometric common-mode PE}
\label{sec:J.6}
\paragraph{First-layer growth and previously cached vectors.} Fix a horizon of $J=n+H+2$ positions and a model that adds $\operatorname{PE}(i)=-(i-1)\log B\,\mathbf1$ exactly once at the network input, for a fixed $B\in\mathbb Q$ with $B>1$. The base embeddings at raw-token positions are bounded. The base vectors at feedback positions come from the final normalization and hence also satisfy a fixed bound. Over the first $J$ positions, the first-layer input and Q/K/V norms are $O_T(J+1)$, and the first-layer logits are $O_T((J+1)^2)$. After the first normalization, the hidden vectors again satisfy a fixed bound, as do the Q/K/V vectors in subsequent blocks. Previously cached first-layer KV vectors retain the magnitudes they had when written, with an $O(J)$ upper bound. The fixed bound after normalization does not apply retroactively to those entries.

Suppose the maximum difference between two input records is $E$. The differences between the current first-layer Q/K/V vectors are bounded by their respective fixed projection norms times $E$. The old KV vectors differ by at most $E$. Substituting $Q_J,K_J^{\mathrm{key}},V_J=O(J+1)$ into the head estimate of Section~\ref{sec:I.2} bounds the head error by
\[
\delta_v+2V_J\gamma(K_J^{\mathrm{key}}\delta_q+Q_J\delta_k)
=O_T((J+1)^2E).
\]
The remaining layers, fixed in number, contribute only another fixed factor. Accounting also for the error in the new first-layer KV vectors and the identity copy of the old cache, we obtain the effective integer bound
\begin{equation}
K_J=\max\{2,\lceil C_0(J+1)^2\rceil\},\label{eq:J.10}
\end{equation}
for the full update at one position. This argument applies independently of the common-mode cancellation in the particular network of Appendix~\ref{sec:B}. The enlarged ranges and the constants used to allocate error within each module likewise admit effective polynomial bounds in $J$. Since the number of modules is fixed, this costs only $O(\log(J+1))$ additional guard bits.

\paragraph{Precision over all positions.} For general PE, we derive the cumulative error directly, without assuming that the fixed NoPE constant $C_{\mathrm{pre}}$ applies. Starting from an empty cache, iterate over all positions:
\[
E_{i+1}\le K_JE_i+\eta,\qquad E_0=0,\qquad E_i\le JK_J^J\eta.
\]

For the decision radius $r_*$ of Section~\ref{sec:H.2}, it suffices to choose $\eta\le r_*/(JK_J^J)$. To make this choice using only integers, find the least nonnegative integers $\kappa_J,c$ satisfying $K_J\le2^{\kappa_J}$ and $2^{-c}\le r_*$, respectively, and take
\[
q=J\kappa_J+\lceil\log_2J\rceil+c.
\]
The quantity $\lceil\log_2J\rceil$ is also computable from binary bit length. Since $\kappa_J=O_T(\log(J+1))$, this gives \eqref{eq:H.6}.

\paragraph{Evaluation of the positional encoding.} The integer part of each positional coordinate needs $O(\log(J+1))$ bits. To evaluate $\log B$ with a certified error, set
\[
z_B=\frac{B-1}{B+1}\in(0,1),\qquad
L_R=2\sum_{r=0}^{R-1}\frac{z_B^{2r+1}}{2r+1}.
\]
The power series for $\log B=2\operatorname{artanh}(z_B)$ has positive terms and gives
\begin{equation}
0<\log B-L_R=2\sum_{r=R}^\infty\frac{z_B^{2r+1}}{2r+1}
\le\frac{2z_B^{2R+1}}{(2R+1)(1-z_B^2)}.\label{eq:J.11}
\end{equation}
The right-hand side is a rational that can be compared exactly. Increase $R$ until the tail bound is at most the requested $\zeta$, then return $L_R$. Since $B$ is fixed and $z_B<1$, $R=O_B(b+1)$ terms suffice for $b$ bits of precision. The numerator and denominator of $z_B$ are fixed. The powers and the product of the odd denominators have bit lengths $O_B(R\log(R+1))$. Thus both the finite summation and the total running time are polynomial for the fixed model and base $B$.

If $|\widehat L-\log B|\le\zeta$, then at each position $i\le J$ the input-vector error satisfies
\[
\|(i-1)(\widehat L-\log B)\mathbf1\|_2\le\sqrt d\,J\zeta.
\]
After the $O(J^2)$ first-layer amplification and the fixed subsequent layers, the contribution to the hidden vector and new KV vectors for the full position is at most $C_{\mathrm{PE}}(J+1)^3\zeta$. We therefore allocate
\begin{equation}
\zeta\le\frac{\eta}{2C_{\mathrm{PE}}(J+1)^3},\qquad
\text{remaining numerical evaluation error}\le\eta/2.\label{eq:J.12}
\end{equation}
For a single standard call at row $i$, use $J=i$ and $\eta=2^{-q_i}$ in~\eqref{eq:J.12}. Evaluate the series for $\log B$ at this row's tolerance; all earlier numerical keys retain the values written at their respective rows. The required precision here is $q_i+O_T(\log(i+1)+1)$. For the analysis of an entire observation window, its length $J$ bounds all these position-dependent factors.

\paragraph{Head scaling, guard bits, and storage.} The first-layer dot products are $O(J^2)$, so the error in the irrational head scale is multiplied by this magnitude, as in Appendix~\ref{sec:J.3}. Softmax again starts by subtracting the maximum of the approximate rational logits. All exponential arguments are then nonpositive, avoiding the construction of $e^{O(J^2)}$. There are at most $J$ sources, and their value norms are $O(J)$. A per-term exponential error of $2^{-b}$ therefore contributes $O(J^2 2^{-b})$ to the head error. Even after accounting for the polynomial error-allocation factors, $b=q+O_T(\log(J+1)+1)$ suffices.

The current KV vectors are rounded before they participate in attention at that same position, so their rounding error can also be amplified by $O(J^2)$. Conservative precision bounds are
\begin{equation}
\begin{aligned}
q_{\mathrm{store}}&=q+O_T(\log(J+1)+1),\\
q_{\mathrm{work}}&=q+O_T(\log(J+1)+1).
\end{aligned}\label{eq:J.13}
\end{equation}

Over these growing ranges, the storage margin must depend on the horizon in place of the fixed NoPE constant $c_{\mathrm{store}}$. The integer parts of first-layer KV coordinates require an additional $O(\log(J+1))$ bits, giving
\[
b_{\mathrm{in}}=O_T(q_{\mathrm{store}}+\log(J+1)),
\]
\[
\text{cache size in bits}=O_T\bigl(J(q_{\mathrm{store}}+\log(J+1))\bigr).
\]
Temporary numerators and denominators in exact rational Taylor sums,
bisection, and summation are charged at their actual bit lengths.

\paragraph{Bit cost through the deadline.}
Fix a recognizer \(D\) with deadline \(H\), let \(J=n+2+H(n)\), and set
\[
  b=2+\max_{1\le i\le J}q_i+\lceil\log_2(J+1)\rceil.
\]
On a fixed multitape machine, counting $n$ with a binary counter
and evaluating the fixed polynomial $H$ by Horner's rule take
$O_D(n\log(n+2)+\log^2(J+2))$ steps. Comparing each stored acceptance
coordinate with the fixed rational upper threshold costs at most
$O_D(Jb^2)$ steps in total. The replay bound below absorbs both costs.
For NoPE, the numerator and denominator of each shifted attention score
have \(O_D(b)\) bits. For geometric PE, write \(z_B=u/v\) in lowest
terms and reduce the exact partial sum \(L_R\) from~\eqref{eq:J.11}
before using it. For \(R\ge1\), its reduced denominator divides
\[
  v^{2R-1}\operatorname{lcm}(1,\ldots,2R-1).
\]
The elementary bound \(\operatorname{lcm}(1,\ldots,m)\le 4^m\)
and \(0<L_R<\log B\) imply that the reduced numerator and denominator
each have \(O_B(R)=O_D(b)\) bits. The product-denominator representation
can be formed using successive powers and products in \(O_D(b)\)
arithmetic operations on \(O_D(b\log(b+2))\)-bit integers. A final
Euclidean reduction costs \(O_D((b\log(b+2))^3)\) bit operations per
position. With this representation, the fixed-dimensional score
computations also give \(O_D(b)\)-bit numerators and denominators
for geometric PE.

For an exponential evaluated at \(x=s/t\) with Taylor order \(r=O_D(b)\),
the integer term numerators over the denominator in~\eqref{eq:J.3}
satisfy \(U_0=t^{r-1}(r-1)!\) and
\(U_{j+1}=U_j s/(t(j+1))\) for \(0\le j<r-1\).
Thus \(O_D(b)\) arithmetic operations on \(O_D(b^2)\)-bit integers
suffice per exponential. With schoolbook arithmetic, the \(O_D(J^2)\)
exponential calls cost \(O_D(J^2b^5)\) steps on a fixed deterministic
multitape Turing machine. At position \(i\), the sums in~\eqref{eq:J.5}
take \(O_D(i)\) operations on integers of \(O_D(i b^2)\) bits, for
a total of \(O_D(J^4b^4)\) steps over all positions. The bisections,
cache scans and, for geometric PE, the evaluation and reduction of
\(L_R\) fit within these bounds. The total multitape time is therefore
\[
  O_D(J^2b^5+J^4b^4).
\]

For geometric PE, Section~2.2 gives \(b=O_D(J^2)\), so both terms
are \(O_D(J^{12})\). For NoPE, \(b=O_D(J^9)\), and the terms are
\(O_D(J^{47})\) and \(O_D(J^{40})\), respectively.
A deterministic single-tape Turing machine can simulate \(T\) steps
of a fixed multitape machine in \(O(T^2)\) steps. This gives single-tape
time \(O_D(J^{24})\) for geometric PE and \(O_D(J^{94})\) for NoPE.
In Theorem~2, \(J=O(n+t(n))\). In Theorem~4, \(J=O(h(n))\) since
\(h(n)=t(n)+(n+1)^9\).
\section{Correct decoding for an unrestricted number of target transitions}
\label{sec:K.run}

We prove the simulation guarantee used in Sections~\ref{sec:4}--\ref{sec:6}. Each recognizer uses a single fixed schedule $q_i=a(n+i+2)^{k_0}$ from the first prompt row onward. Its feedback input and its acceptance coordinate are taken from the finite output of Appendix~\ref{sec:J}. The comparison below follows a computation of arbitrary duration on the same frozen caches.

\paragraph{Decoding and separation.}
Write $B=B_s$ for the stack base, $N=n+2$, and $I_0$ for the absolute position of the reference handoff. In the geometric construction $I_0=N$ by Appendix~\ref{sec:B.standard-run}. In the NoPE construction $I_0\le N+C(n+1)^9$ by Appendix~\ref{sec:G.5}, with the same block order as in the query calibration. Handoff installs both stacks, the initial control and its acceptance bit. The first target transition takes place at $I_0+1$.

For the stored output $y\in\mathbb R^{2p}$ use the positive-half carrier $\kappa=y_h$ and each positive-half stack coordinate $y_s$ to decode $\widehat S=y_s/\kappa$ in its specified storage units, as in Appendix~\ref{sec:A.robust-run}. The mathematical reference stack $S$ encodes a finite string of length $L$. The target circuit of Appendix~\ref{sec:A.robust-run} has a fixed rational margin $\gamma>0$ about the set of legal top-digit values, including the empty stack. Choose $\gamma$ small enough that $|\widehat S-S|\le\gamma$ guarantees the correct top indicator and the required register bounds. Once the old symbols and state have been selected, a branch acts affinely on each stack separately. Popping a nonempty stack multiplies its input error by $B$ and decreases its length by one. Pushing divides its input error by $B$ and increases its length by one. Popping an empty stack returns the constant zero. The other stack can affect the digit to be pushed only through its correctly decoded symbol. Thus for each branch $f$ and either stack, if $\widehat S$ and $S$ have the same selected case and the reference successor length is $L'$, then
\begin{equation}
 B^{L'}|f(\widehat S)-f(S)|\le B^L|\widehat S-S|.
 \label{eq:K.transport}
\end{equation}
This also holds for a composition of a pop and one or two pushes, for an identity branch, and for an absorbing halt. A uniform upper bound on either length after $t$ target transitions is $n+2t+2$.

\paragraph{A numerical row after handoff.}
Fix the \emph{actual} history of KV entries before row $i$. Compare the incoming stored feedback vector to a paired vector with the same carrier and the same two decoded stack values, the prescribed Boolean fields and target state, and all other fields at their target values. In particular, the NoPE initialization flag remains set. Denote the Euclidean difference of these vectors by $r$. In a small fixed neighborhood of the target representation, Appendix~\ref{sec:A.robust-run} gives a positive lower bound on the carrier, a fixed output margin for the Boolean correction and a uniform bound on the work fields. These bounds apply to nearby stacks with the same decoded symbols. We maintain $\kappa\ge1/4$ at every target entry. The scale estimate in Appendix~\ref{sec:A.robust-run} gives a clean block-output scale greater than $1/2$ for an entry scale of at least $1/4$. This leaves a fixed margin for the numerical comparisons below.

For NoPE, the two heads of each read pair stored identical keys and values at matching past positions, by their projections and the common write grid in Appendix~\ref{sec:J.5}. On the paired comparison input their queries agree within each pair during the target phase, so the two exact contributions cancel on these actual histories. On this comparison input $\pi=0$, so every loader selector is zero.
Choose the decoding margin $\gamma\le(1-U_s)/(8B_s)$. Both stack ratios
then lie in the enlarged interval $\mathcal I_s$ of
Section~\ref{sec:G.1}. The bound on each loader increment makes both
ReLU terms in the corresponding gate of~\eqref{eq:A.uniform-selection}
vanish. The buffered target tests of Section~\ref{sec:A.robust-run}
select the intended target branch.For geometric PE the input head still reads the original prompt and the generated rows. Its bounded observations occupy the two read slots, and the zero EOS marker disables their transfer to the target fields (Appendix~\ref{sec:B.standard-run}). Thus in each case the exact row on the comparison input and the actual history executes the required branch. It outputs a paired target vector with stack ratios $f(\widehat S)$ and the designated new control. Its physical scale is allowed to depend on the history.

Put $\eta_i=2^{-q_i}$. The finite numerical update on its own input differs from the exact update on that same input by at most $\eta_i$ in the returned record, by Lemma~\ref{result:lem:H.1} or Appendix~\ref{sec:J.6}. Replacing the incoming hidden vector by the paired comparison vector while keeping all old entries fixed costs at most $C_1 r$ at output. For NoPE this is Appendix~\ref{sec:I.2}. For the native geometric head the query is constant, the value projection annihilates the shared positional input and all stored values are bounded. The construction-specific bound in Appendix~\ref{sec:I.2} uses $\delta_q=0$ in~\eqref{eq:I.6}. These same comparisons at intermediate layers, using the block budgets in Appendix~\ref{sec:I.4}, bound the perturbation at the last FFN by $C_2(r+\eta_i)$. The geometric budgets at row $i$ allow the same tolerance at each normalized block output. All constants here are fixed by the constructed decoder.

When $r+\eta_i$ is below a fixed threshold, the output at this row therefore activates the correct plateaus of the final FFN. The full residual on the actual rational operands is then exactly paired with cleared target work slots and Boolean fields equal to zero or the carrier before the last normalization (Appendix~\ref{sec:A.robust-run}). Appendix~\ref{sec:J.4} divides these centered coordinates by one common rational square-root approximation. The final coordinatewise rounding leaves zero fields zero, rounds equal coordinates equally, and changes a pair sum by at most one unit of the persistent grid. Consequently the distance to the next paired comparison vector, \emph{with its own newly decoded stack values}, is at most $C_3\eta_i$. In contrast, the stack errors accumulated from older rows remain to be estimated. On the bounded set with carriers bounded below, $y\mapsto y_s/y_h$ is Lipschitz. The error in either new stack relative to the selected affine update on the incoming decoded stacks is therefore at most $C_4(r+\eta_i)$. The same estimates and the strict scale margin preserve the numerical carrier bound. The numerical rule evaluates the fixed FFN by rational arithmetic and rounds its output. Stack decoding enters only the correctness argument.

\paragraph{Handoff and the first target row.}
Choose a small constant $\epsilon_0>0$, to be decreased below, and require the full-record error through the handoff to be at most
\[
    e_n=\epsilon_0 B^{-n-4}.
\]
The acceptance coordinate before handoff is zero in the reference computation. At handoff the reference output is paired, has the required control and acceptance bit, and has a fixed positive carrier. Norm comparison therefore bounds both the errors in the decoded stacks and the distance $r$ from the stored output to its target comparison vector by $C_5 e_n$. With $e_n$ sufficiently small the numerical handoff carrier is at least $1/4$. For the geometric head, Appendix~\ref{sec:B.standard-run} also bounds the input to the final FFN at EOS, so its cleanup is active and its generated raw-value fields are zero from the first feedback position. The estimate at $I_0$ itself requires no target-mode cleanup invariant at the preceding loading row.

Take $J_0=N+C(n+1)^9$ for NoPE, with $C$ an integer majorant, and $J_0=N$ for geometric PE. Through the reference handoff Lemma~\ref{result:lem:H.1} and Appendix~\ref{sec:J.6} give a maximum error at most $J_0 K_{J_0}^{J_0}2^{-a(n+2)^{k_0}}$ from the empty record, with $K_{J_0}=\Lambda$ for NoPE and $K_{J_0}=O_T((J_0+1)^2)$ for geometric PE. The logarithm of $J_0 K_{J_0}^{J_0}/e_n$ is
$O((n+2)\log(n+2))$ for geometric PE and
$O((n+2)^9)$ for NoPE. Hence $k_0=2$ suffices
for geometric PE and $k_0=9$ suffices for NoPE.
In each case, choose the fixed integer $a$ large enough
for the bound to hold for every $n\ge 0$. The bound $J_0$ concerns the loader only and supplies no deadline for the target machine.

At the first target row $i=I_0+1$ the perturbation estimate just proved gives update error at most $C_4(C_5e_n+\eta_i)$. Since the incoming stack lengths are at most $n$ and the successor lengths are at most $n+4$, multiplying by $B^{L'}$ charges at most a fixed multiple of $\epsilon_0$ for the handoff error. On every later row the incoming distance $r$ is at most $C_3\eta_{i-1}$, regardless of the stack errors that have already accumulated.

\paragraph{Uniform induction.}
Write $S_t^u,L_t^u$ for the reference value and length of stack $u\in\{\mathrm{left},\mathrm{right}\}$ after $t$ transitions and define
\[
 U_t=\max_u B^{L_t^u}|\widehat S_t^u-S_t^u|.
\]
At handoff $U_0\le C_5B^n e_n$. If all transitions through $t-1$ have the intended branches and $U_{t-1}\le\gamma$, both stack tops are correct at the start of transition $t$. Equation~\eqref{eq:K.transport} transports the existing error through its affine branch. The preceding row estimates bound the new error. Combining them, as long as these conditions hold, gives
\begin{equation}
 U_t\le C_6\epsilon_0+
 C_7\sum_{j=1}^t B^{n+2j+2}
       \bigl(2^{-q_{I_0+j-1}}+2^{-q_{I_0+j}}\bigr).
 \label{eq:K.sum}
\end{equation}
Here $C_6$ covers the handoff and the exceptional first transition. Since $I_0\ge n+2$ and $k_0\ge1$, the infinite sum is at most
\[
  2B^2\,2^{-3a}(B2^{-a})^n
  \sum_{j\ge1}(B^2 2^{-a})^j .
\]
Choose $\epsilon_0$ and then choose the fixed integer $a$ large enough for the handoff estimate, the row margins, and the right side of~\eqref{eq:K.sum} to be below $\gamma/2$. These same choices work for all $n,t$. Induction now gives the intended control and symbols at every transition and keeps both stacks in their decoding neighborhoods. In particular $U_t$ also distinguishes the entire finite reference stack if $\gamma$ is decreased below a fixed top-digit margin. Successive mathematical pops of its $L_t^u$ nonzero digits amplify the original error by at most $B^{L_t^u}$, and the final remainder lies in the empty-stack neighborhood.

Finally decrease $\epsilon_0$ and increase $a$ if required to separate the stored positive-coordinate readout at every observation. Before handoff its reference value is zero. At handoff and later it represents zero or the carrier according to the target state, including when the initial state accepts. Choose a fixed positive rational $c\le1/4$ below the reference handoff carrier bound. The handoff and pre-handoff errors can be made smaller than $c/8$. On later target commits a positive acceptance slot is written identically to the positive carrier, and a zero slot is written as zero. Fixed rational thresholds $c/4$ and $c/2$ therefore separate all the required observations. Thus the no-deadline guarantee uses the actual stored outputs for the entire run.

\end{document}